\documentclass{article}
\usepackage{microtype}
\usepackage{graphicx}
\usepackage{booktabs}
\usepackage{array}
\usepackage{balance,needspace}
\usepackage[hyperfootnotes=false]{hyperref}

\usepackage[preprint]{icml2027}
\hypersetup{pdfsubject={Preprint}}
\usepackage{amsmath,amssymb,mathtools,amsthm}
\usepackage{tikz}
\usepackage{pgfplots,pgfplotstable}
\usetikzlibrary{arrows.meta,calc,positioning,fit}
\pgfplotsset{compat=1.18}
\definecolor{PIink}{HTML}{18364C}
\definecolor{PIblue}{HTML}{155EA1}
\definecolor{PIteal}{HTML}{087975}
\definecolor{PIgold}{HTML}{E4A038}
\definecolor{PIrust}{HTML}{B64D13}
\definecolor{PIviolet}{HTML}{77509B}
\definecolor{PIslate}{HTML}{586F87}
\definecolor{PImist}{HTML}{756B5E}
\definecolor{PIline}{HTML}{9AAEBE}
\definecolor{PIlight}{HTML}{F0F6F9}
\definecolor{PIgreen}{HTML}{57801F}
\newcommand{\PIfont}{\normalfont\rmfamily\small}
\newcommand{\PItext}{\PIfont\color{PIink}}
\newcommand{\PIhead}[1]{{\PItext\bfseries #1}}
\newcommand{\PIgraphic}[2]{\csname PIasset@#2\endcsname{#1}}
\expandafter\def\csname PIasset@basis/01-06\endcsname#1{\includegraphics[#1]{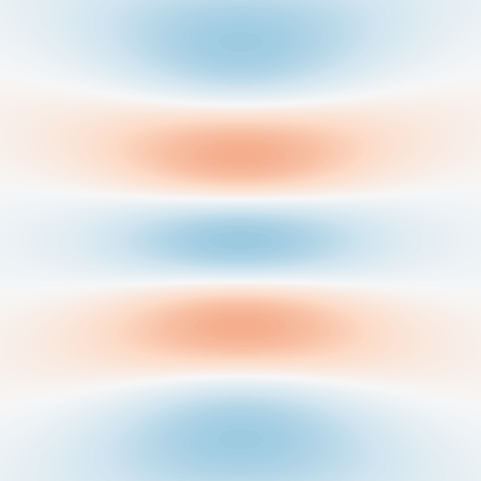}}
\expandafter\def\csname PIasset@basis/01-08\endcsname#1{\includegraphics[#1]{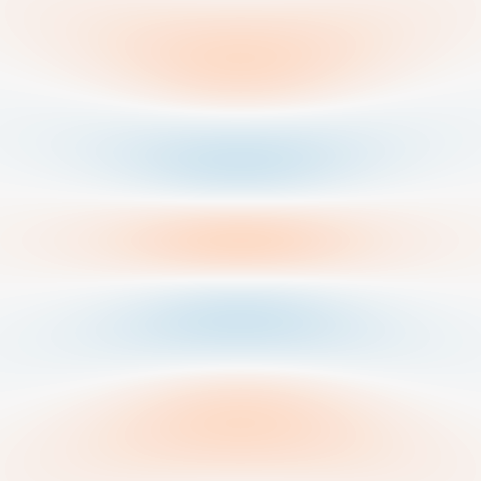}}
\expandafter\def\csname PIasset@basis/01-10\endcsname#1{\includegraphics[#1]{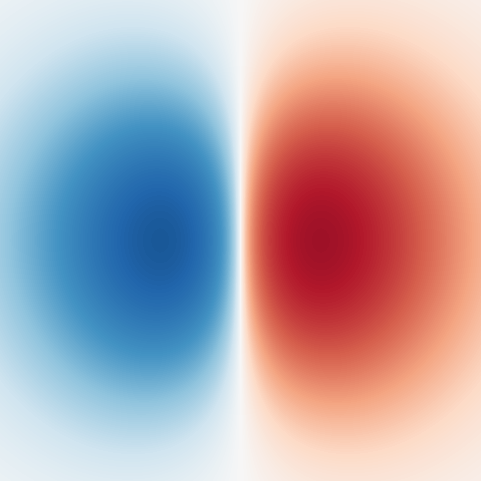}}
\expandafter\def\csname PIasset@basis/01-11\endcsname#1{\includegraphics[#1]{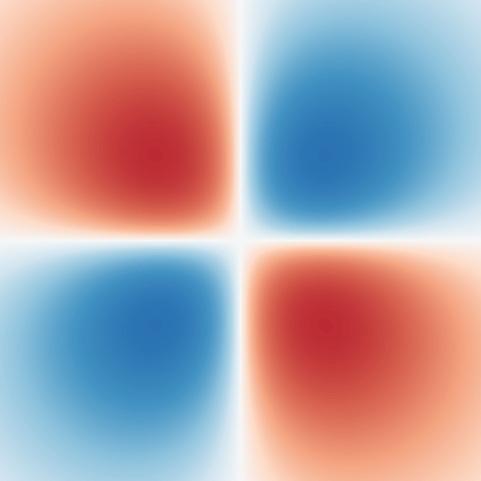}}
\expandafter\def\csname PIasset@basis/01-20\endcsname#1{\includegraphics[#1]{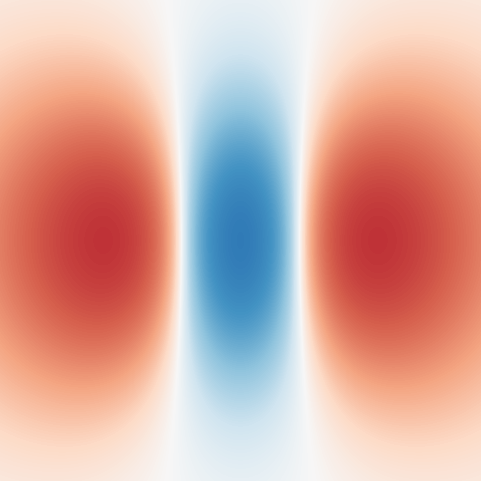}}
\expandafter\def\csname PIasset@basis/01-62\endcsname#1{\includegraphics[#1]{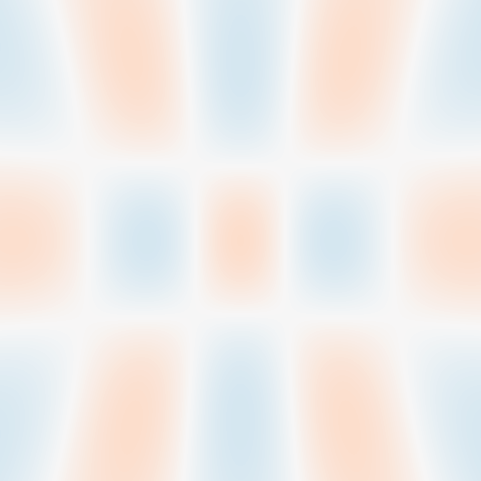}}
\expandafter\def\csname PIasset@basis/03-06\endcsname#1{\includegraphics[#1]{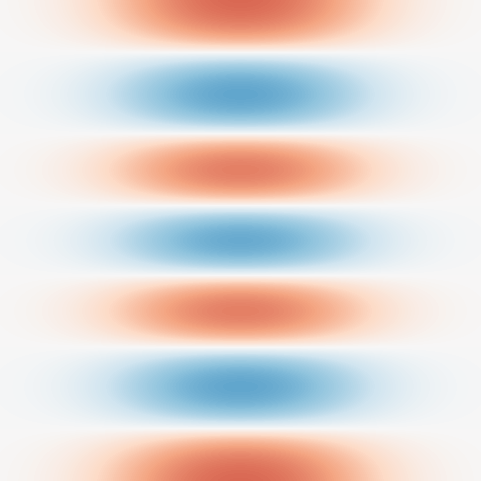}}
\expandafter\def\csname PIasset@basis/03-08\endcsname#1{\includegraphics[#1]{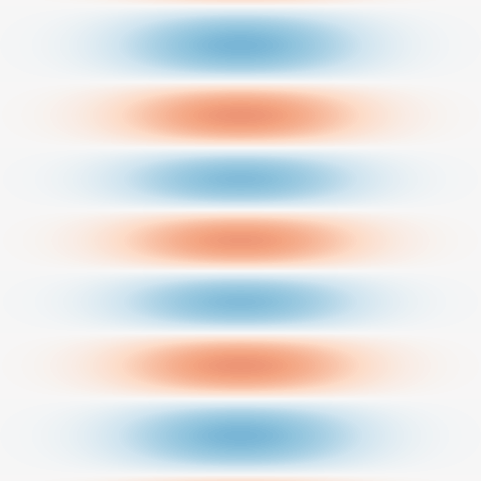}}
\expandafter\def\csname PIasset@basis/03-10\endcsname#1{\includegraphics[#1]{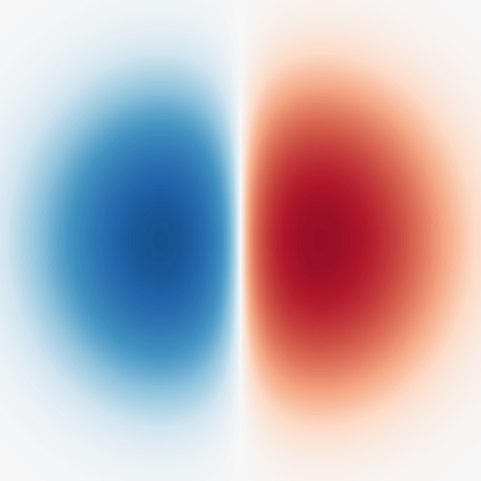}}
\expandafter\def\csname PIasset@basis/03-11\endcsname#1{\includegraphics[#1]{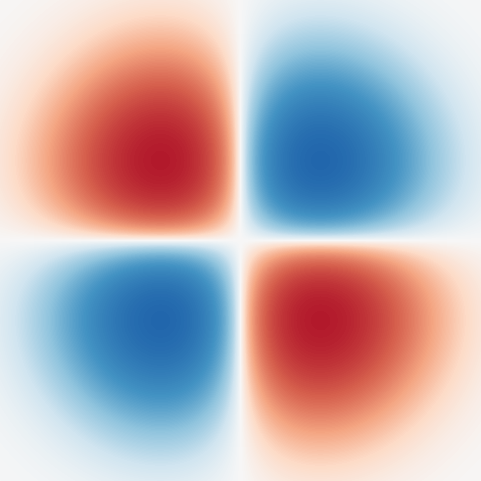}}
\expandafter\def\csname PIasset@basis/03-20\endcsname#1{\includegraphics[#1]{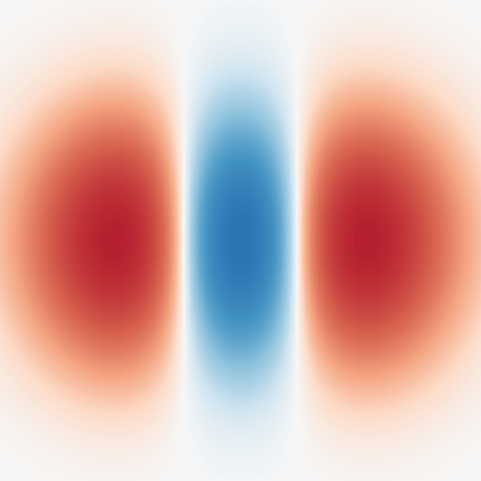}}
\expandafter\def\csname PIasset@basis/03-62\endcsname#1{\includegraphics[#1]{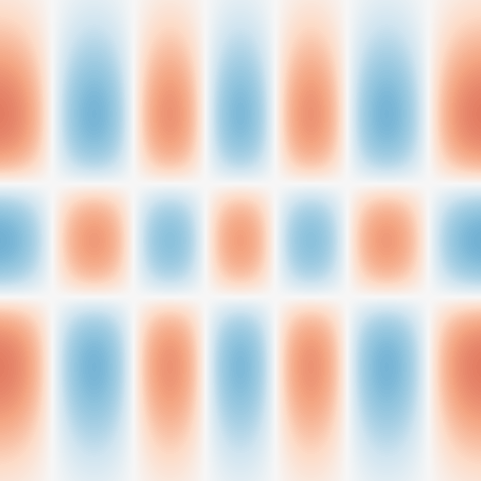}}
\expandafter\def\csname PIasset@basis/04-06\endcsname#1{\includegraphics[#1]{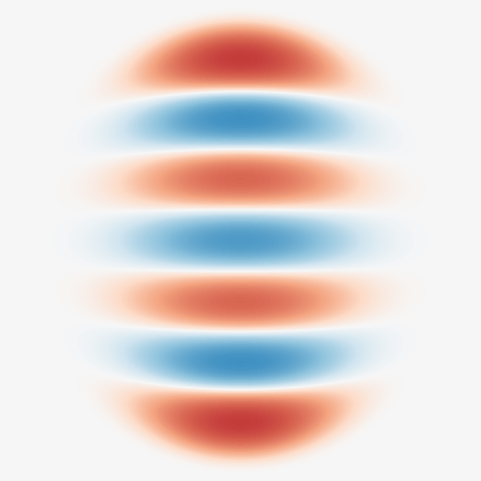}}
\expandafter\def\csname PIasset@basis/04-08\endcsname#1{\includegraphics[#1]{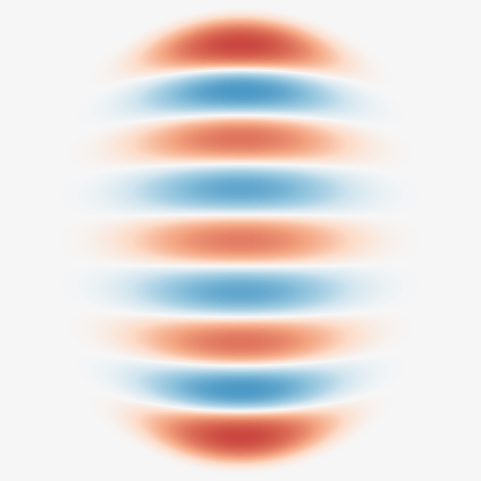}}
\expandafter\def\csname PIasset@basis/04-10\endcsname#1{\includegraphics[#1]{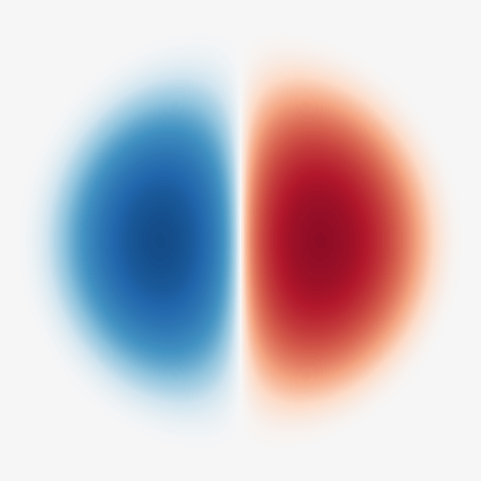}}
\expandafter\def\csname PIasset@basis/04-11\endcsname#1{\includegraphics[#1]{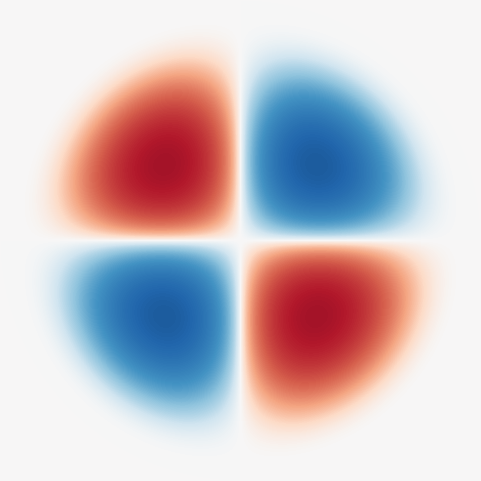}}
\expandafter\def\csname PIasset@basis/04-20\endcsname#1{\includegraphics[#1]{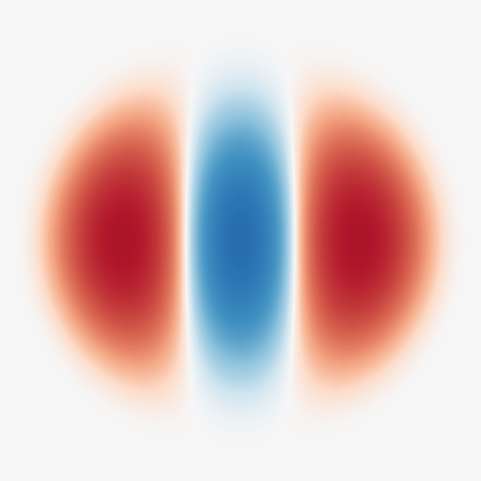}}
\expandafter\def\csname PIasset@basis/04-62\endcsname#1{\includegraphics[#1]{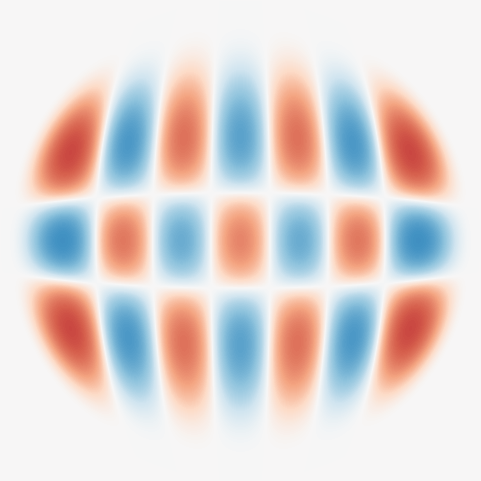}}
\expandafter\def\csname PIasset@basis/05-06\endcsname#1{\includegraphics[#1]{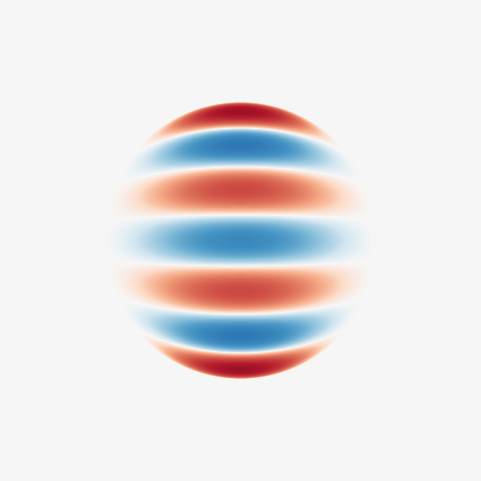}}
\expandafter\def\csname PIasset@basis/05-08\endcsname#1{\includegraphics[#1]{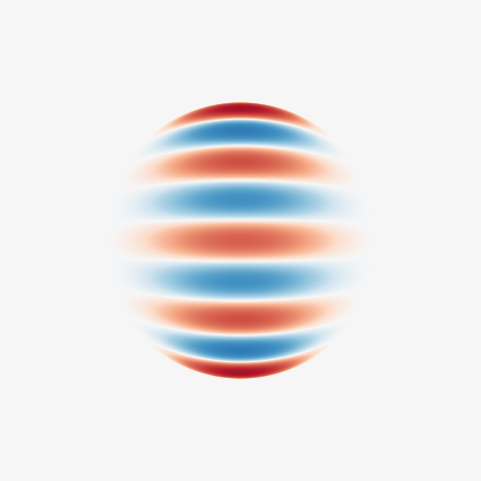}}
\expandafter\def\csname PIasset@basis/05-10\endcsname#1{\includegraphics[#1]{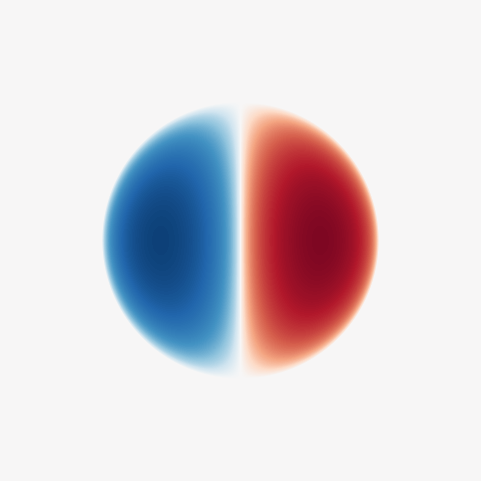}}
\expandafter\def\csname PIasset@basis/05-11\endcsname#1{\includegraphics[#1]{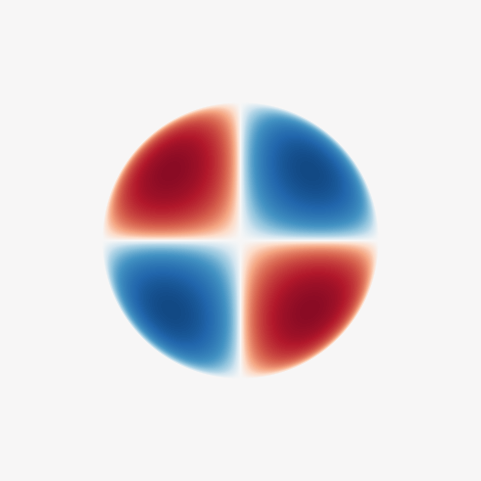}}
\expandafter\def\csname PIasset@basis/05-20\endcsname#1{\includegraphics[#1]{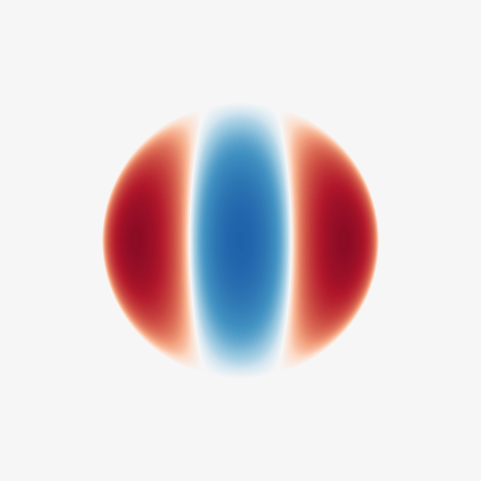}}
\expandafter\def\csname PIasset@basis/05-62\endcsname#1{\includegraphics[#1]{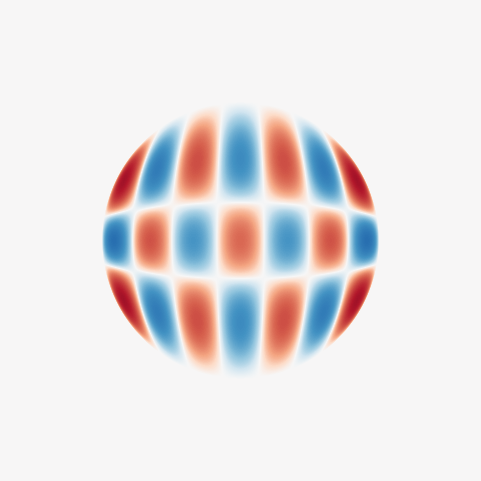}}
\expandafter\def\csname PIasset@basis/07-06\endcsname#1{\includegraphics[#1]{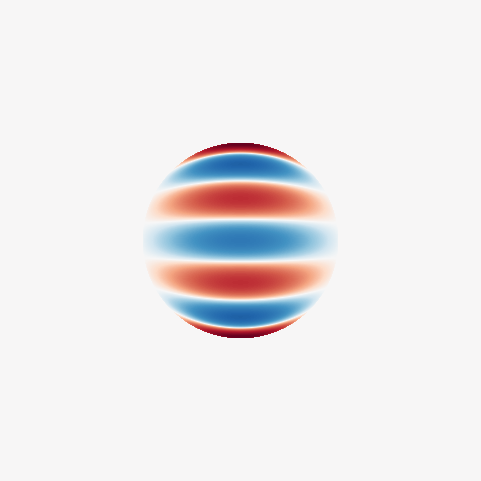}}
\expandafter\def\csname PIasset@basis/07-08\endcsname#1{\includegraphics[#1]{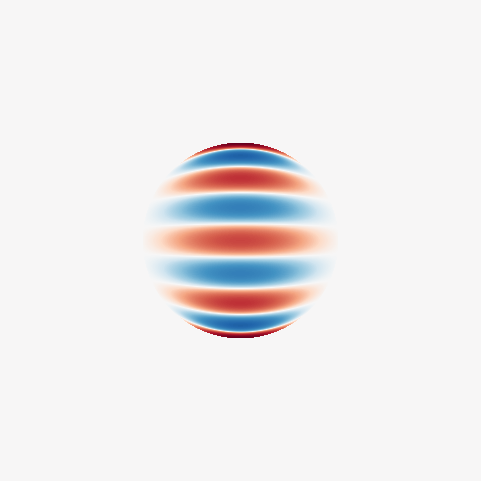}}
\expandafter\def\csname PIasset@basis/07-10\endcsname#1{\includegraphics[#1]{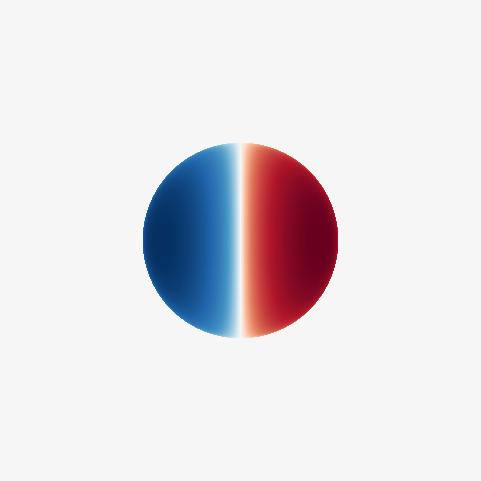}}
\expandafter\def\csname PIasset@basis/07-11\endcsname#1{\includegraphics[#1]{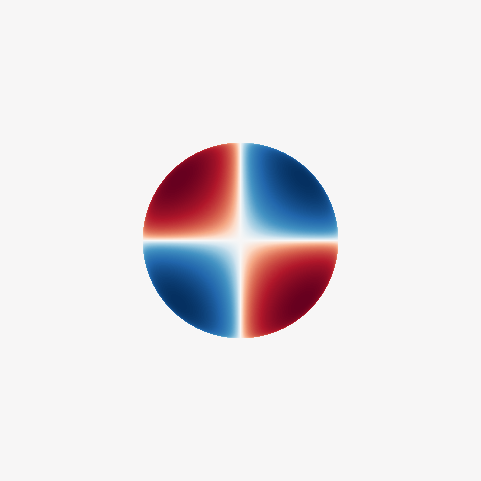}}
\expandafter\def\csname PIasset@basis/07-20\endcsname#1{\includegraphics[#1]{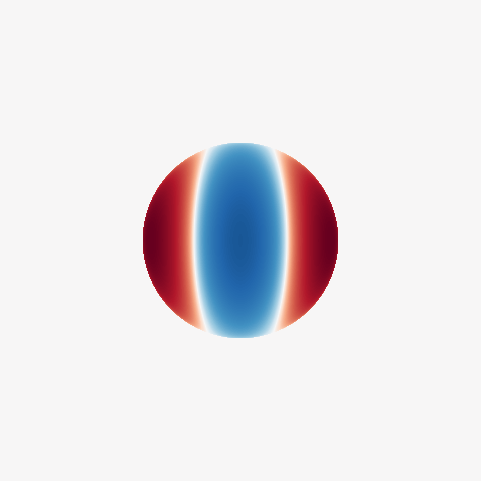}}
\expandafter\def\csname PIasset@basis/07-62\endcsname#1{\includegraphics[#1]{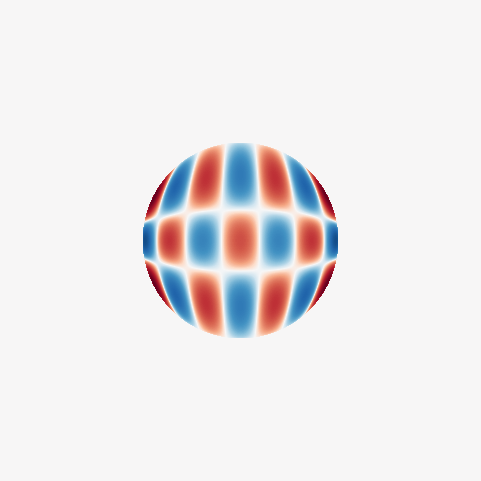}}
\expandafter\def\csname PIasset@comparisons/div2k24_gaussian\endcsname#1{\includegraphics[#1]{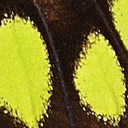}}
\expandafter\def\csname PIasset@comparisons/div2k24_gaussian_error\endcsname#1{\includegraphics[#1]{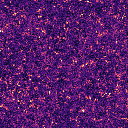}}
\expandafter\def\csname PIasset@comparisons/div2k24_gt\endcsname#1{\includegraphics[#1]{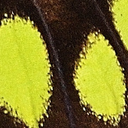}}
\expandafter\def\csname PIasset@comparisons/div2k24_hermite\endcsname#1{\includegraphics[#1]{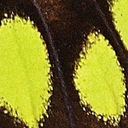}}
\expandafter\def\csname PIasset@comparisons/div2k24_hermite_error\endcsname#1{\includegraphics[#1]{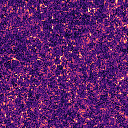}}
\expandafter\def\csname PIasset@comparisons/div2k24_matched\endcsname#1{\includegraphics[#1]{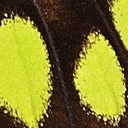}}
\expandafter\def\csname PIasset@comparisons/div2k24_matched_error\endcsname#1{\includegraphics[#1]{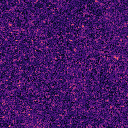}}
\expandafter\def\csname PIasset@comparisons/div2k24_scene\endcsname#1{\includegraphics[#1]{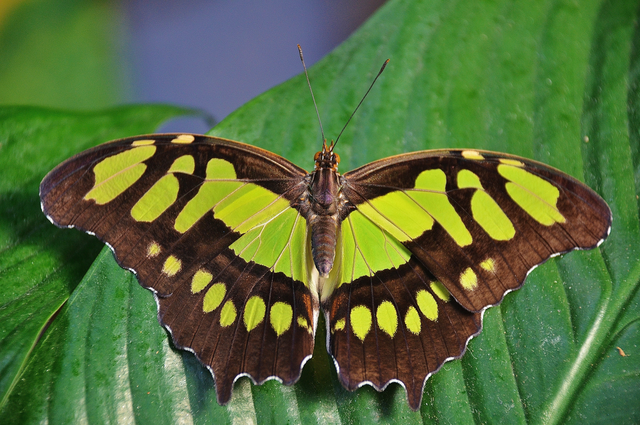}}
\expandafter\def\csname PIasset@comparisons/kodak_gaussian\endcsname#1{\includegraphics[#1]{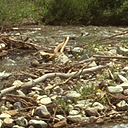}}
\expandafter\def\csname PIasset@comparisons/kodak_gaussian_error\endcsname#1{\includegraphics[#1]{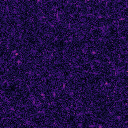}}
\expandafter\def\csname PIasset@comparisons/kodak_gt\endcsname#1{\includegraphics[#1]{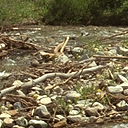}}
\expandafter\def\csname PIasset@comparisons/kodak_hermite\endcsname#1{\includegraphics[#1]{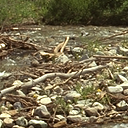}}
\expandafter\def\csname PIasset@comparisons/kodak_hermite_error\endcsname#1{\includegraphics[#1]{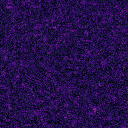}}
\expandafter\def\csname PIasset@comparisons/kodak_matched\endcsname#1{\includegraphics[#1]{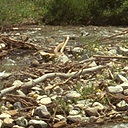}}
\expandafter\def\csname PIasset@comparisons/kodak_matched_error\endcsname#1{\includegraphics[#1]{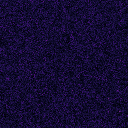}}
\expandafter\def\csname PIasset@comparisons/kodak_scene\endcsname#1{\includegraphics[#1]{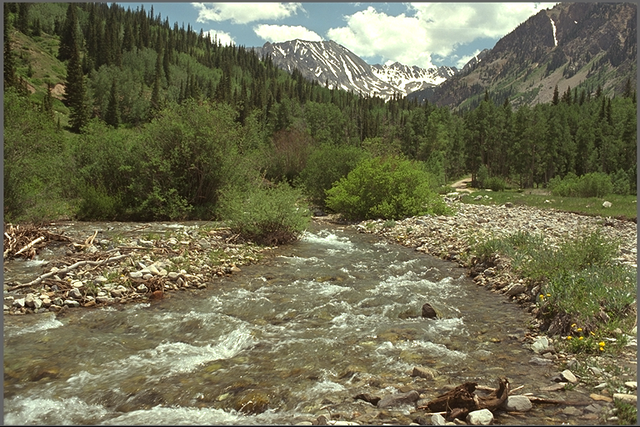}}
\expandafter\def\csname PIasset@comparisons/trails2400_gipp\endcsname#1{\includegraphics[#1]{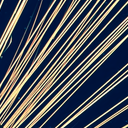}}
\expandafter\def\csname PIasset@comparisons/trails2400_matched\endcsname#1{\includegraphics[#1]{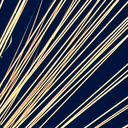}}
\expandafter\def\csname PIasset@comparisons/trails400_gipp\endcsname#1{\includegraphics[#1]{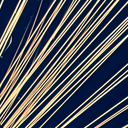}}
\expandafter\def\csname PIasset@comparisons/trails400_matched\endcsname#1{\includegraphics[#1]{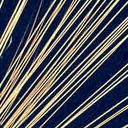}}
\expandafter\def\csname PIasset@comparisons/trails80_gipp\endcsname#1{\includegraphics[#1]{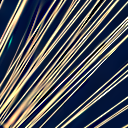}}
\expandafter\def\csname PIasset@comparisons/trails80_gt\endcsname#1{\includegraphics[#1]{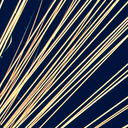}}
\expandafter\def\csname PIasset@comparisons/trails80_matched\endcsname#1{\includegraphics[#1]{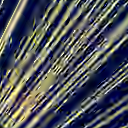}}
\expandafter\def\csname PIasset@comparisons/trails80_scene\endcsname#1{\includegraphics[#1]{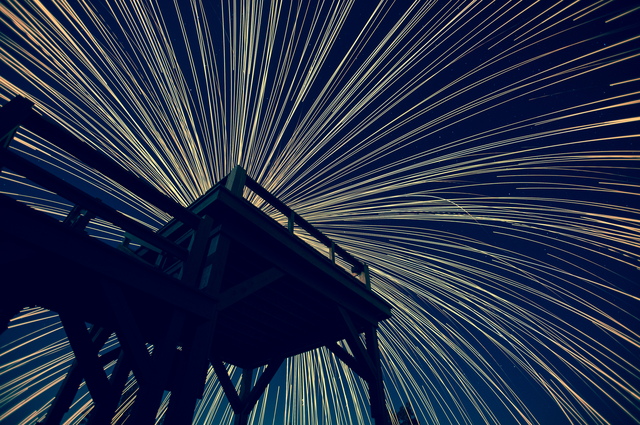}}
\expandafter\def\csname PIasset@envelope\endcsname#1{\includegraphics[#1]{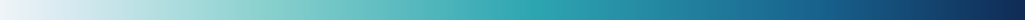}}
\expandafter\def\csname PIasset@envelopes/01\endcsname#1{\includegraphics[#1]{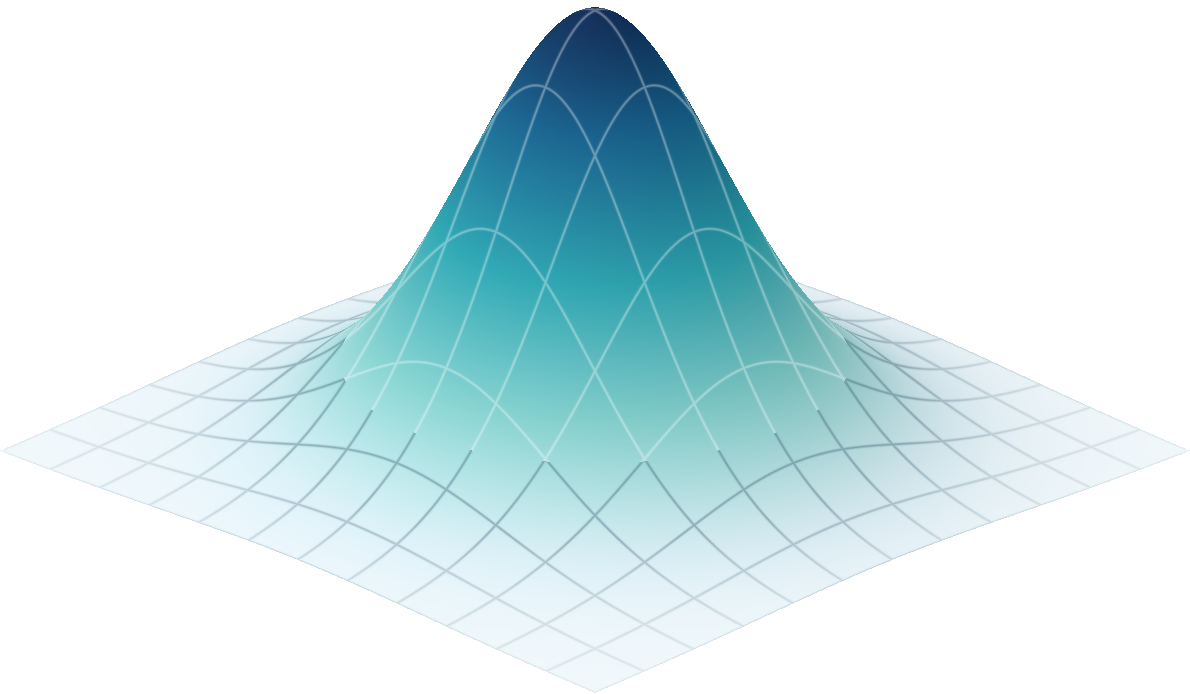}}
\expandafter\def\csname PIasset@envelopes/03\endcsname#1{\includegraphics[#1]{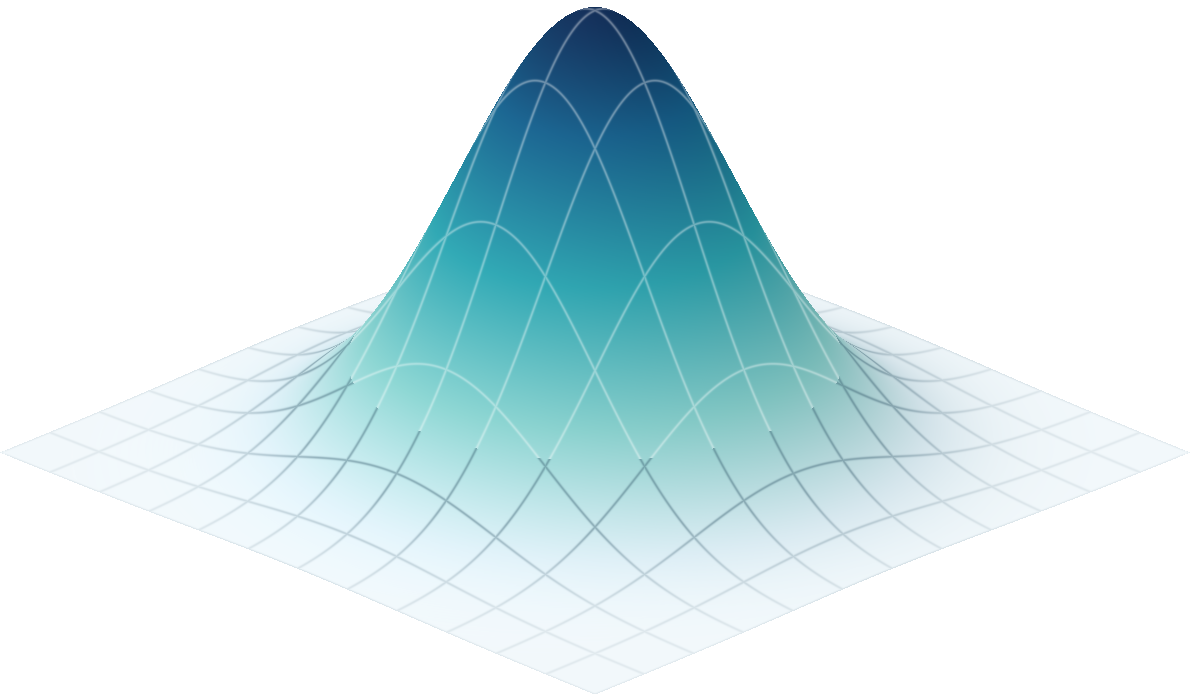}}
\expandafter\def\csname PIasset@envelopes/05\endcsname#1{\includegraphics[#1]{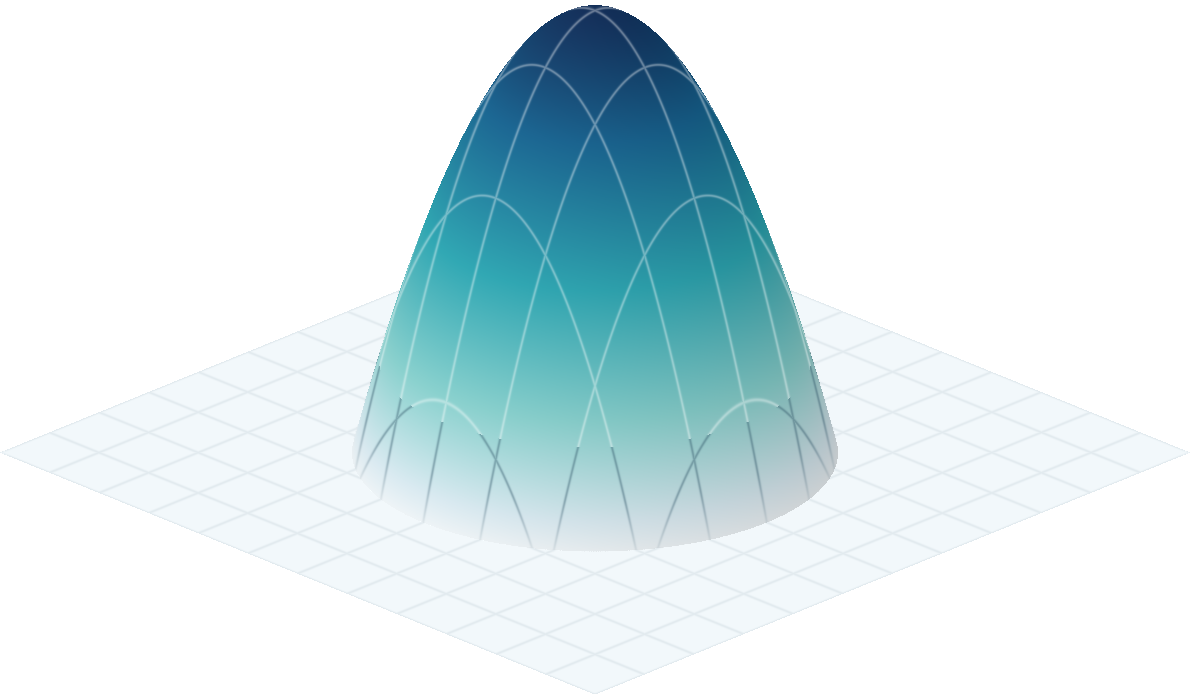}}
\expandafter\def\csname PIasset@envelopes/07\endcsname#1{\includegraphics[#1]{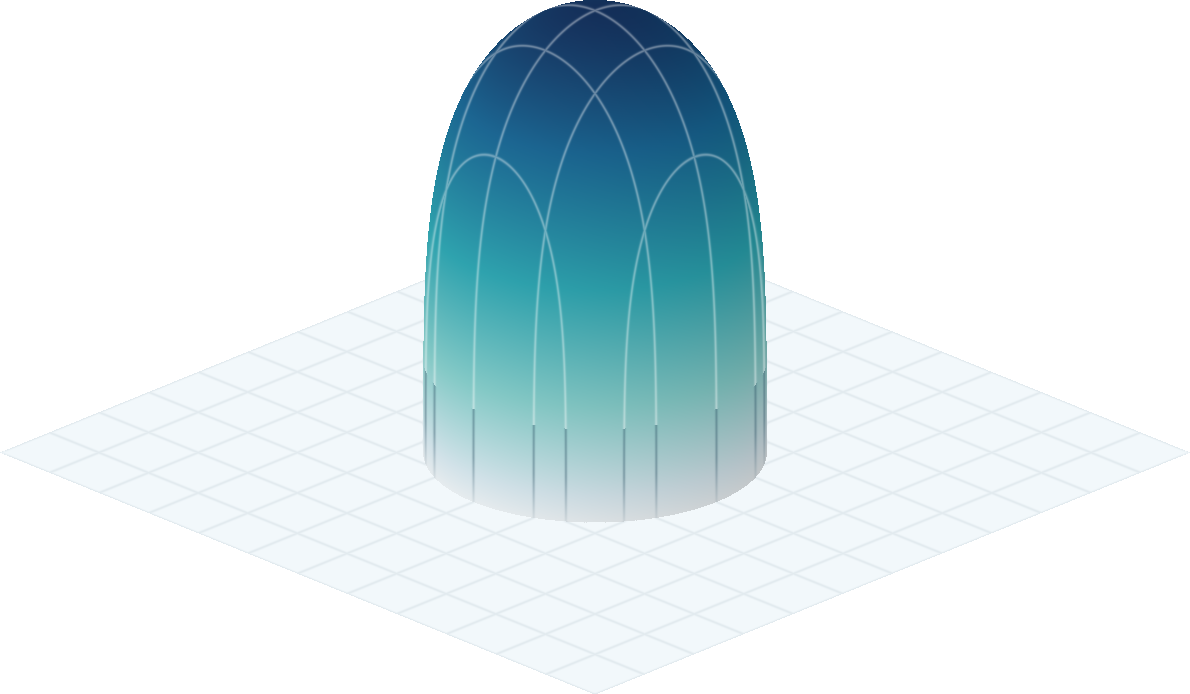}}
\expandafter\def\csname PIasset@error\endcsname#1{\includegraphics[#1]{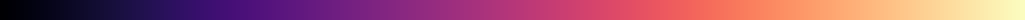}}
\expandafter\def\csname PIasset@gfes/signed\endcsname#1{\includegraphics[#1]{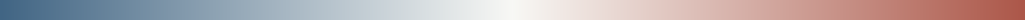}}
\expandafter\def\csname PIasset@gfes/theory_envelope\endcsname#1{\includegraphics[#1]{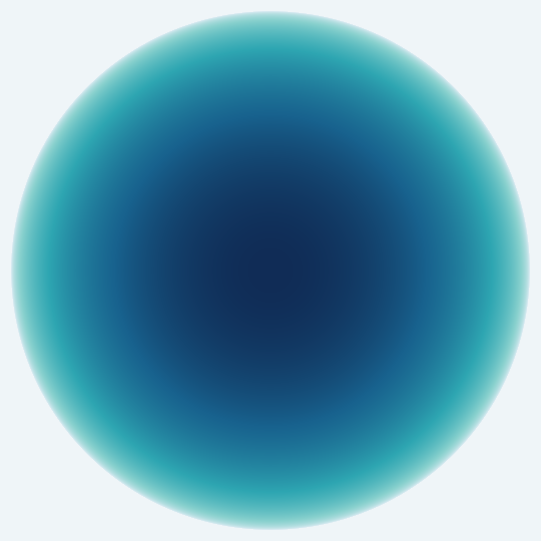}}
\expandafter\def\csname PIasset@gfes/theory_product\endcsname#1{\includegraphics[#1]{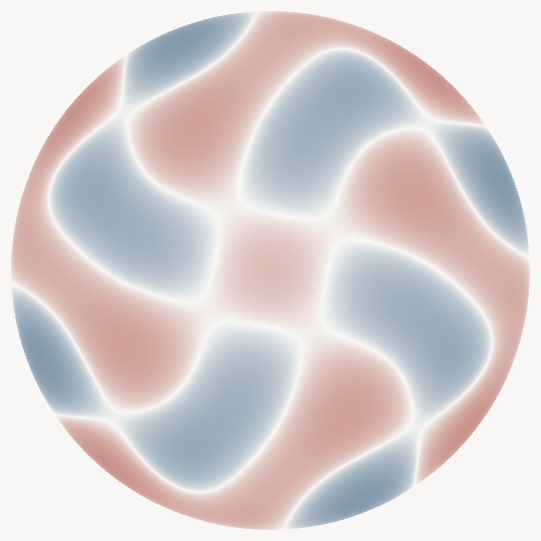}}
\expandafter\def\csname PIasset@gfes/theory_signal\endcsname#1{\includegraphics[#1]{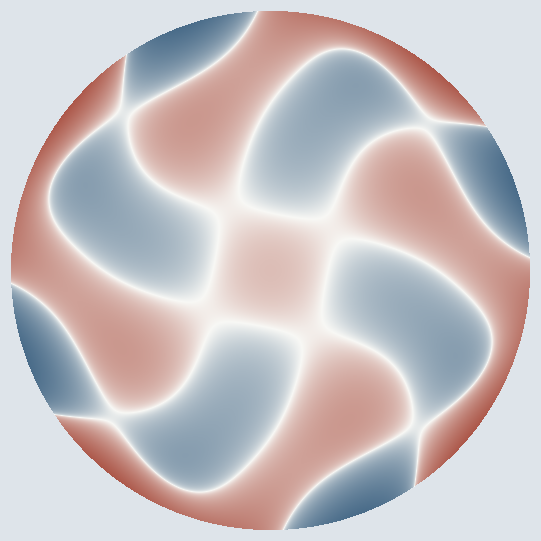}}
\expandafter\def\csname PIasset@gray\endcsname#1{\includegraphics[#1]{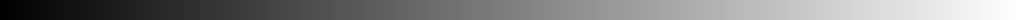}}
\expandafter\def\csname PIasset@magnitude/01-08\endcsname#1{\includegraphics[#1]{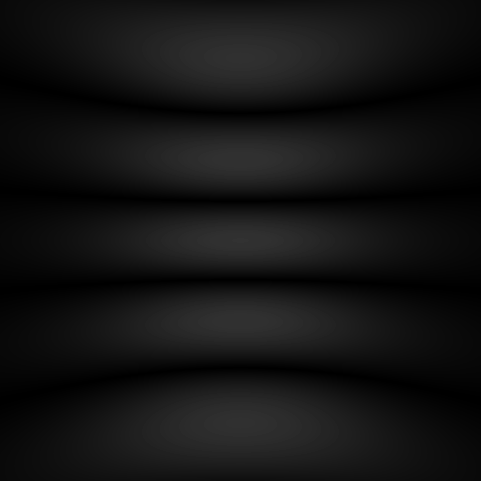}}
\expandafter\def\csname PIasset@magnitude/01-62\endcsname#1{\includegraphics[#1]{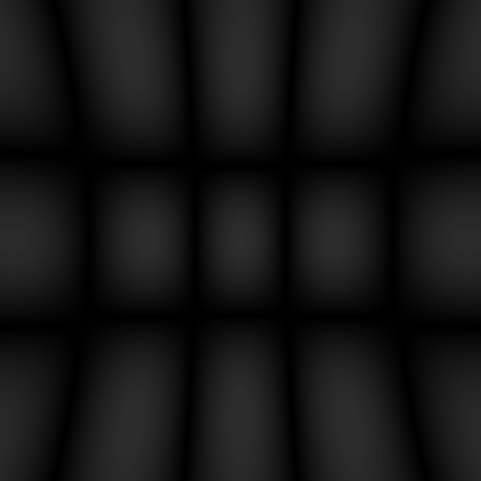}}
\expandafter\def\csname PIasset@magnitude/03-08\endcsname#1{\includegraphics[#1]{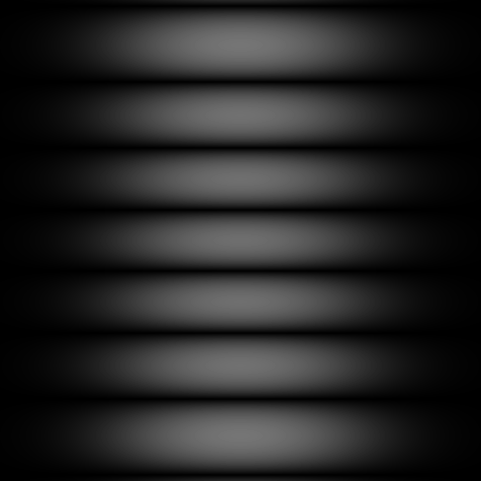}}
\expandafter\def\csname PIasset@magnitude/03-62\endcsname#1{\includegraphics[#1]{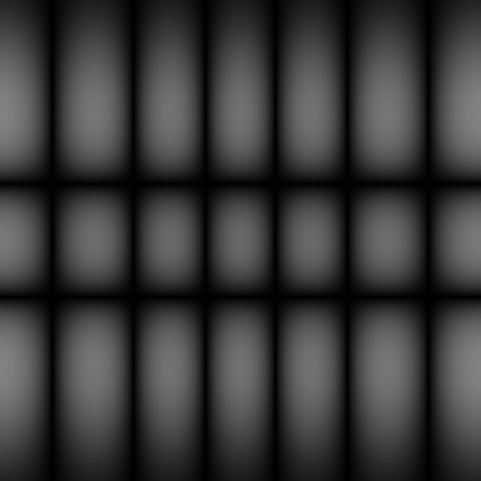}}
\expandafter\def\csname PIasset@magnitude/05-08\endcsname#1{\includegraphics[#1]{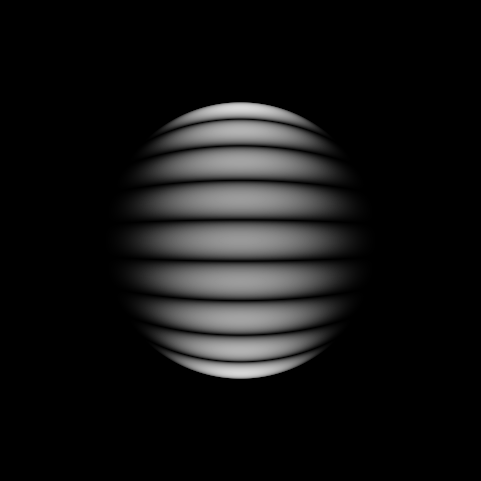}}
\expandafter\def\csname PIasset@magnitude/05-62\endcsname#1{\includegraphics[#1]{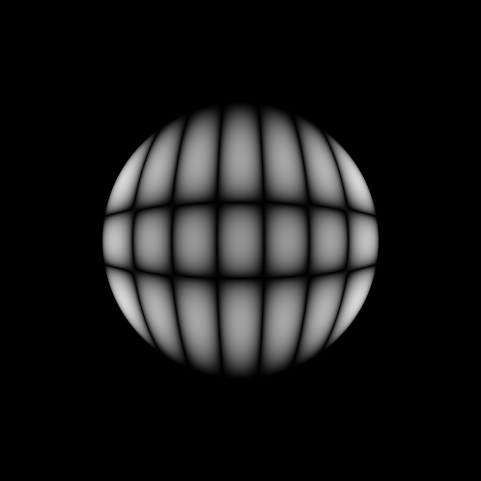}}
\expandafter\def\csname PIasset@magnitude/07-08\endcsname#1{\includegraphics[#1]{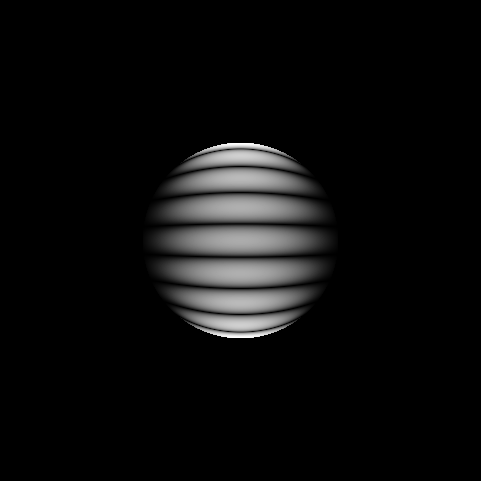}}
\expandafter\def\csname PIasset@magnitude/07-62\endcsname#1{\includegraphics[#1]{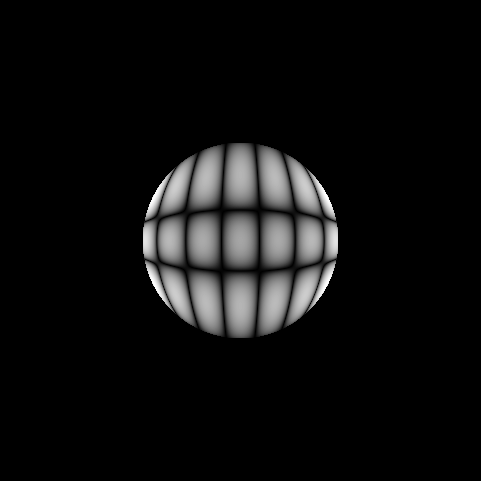}}
\expandafter\def\csname PIasset@matching/bands\endcsname#1{\includegraphics[#1]{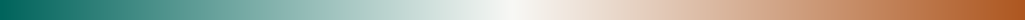}}
\expandafter\def\csname PIasset@matching/blue\endcsname#1{\includegraphics[#1]{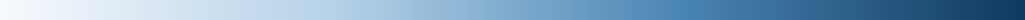}}
\expandafter\def\csname PIasset@matching/fixed_06\endcsname#1{\includegraphics[#1]{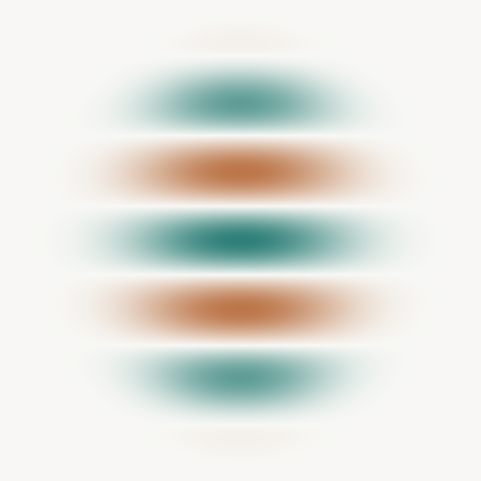}}
\expandafter\def\csname PIasset@matching/fixed_08\endcsname#1{\includegraphics[#1]{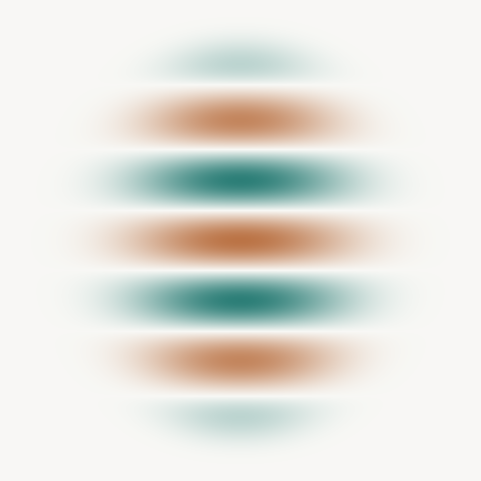}}
\expandafter\def\csname PIasset@matching/fixed_gram\endcsname#1{\includegraphics[#1]{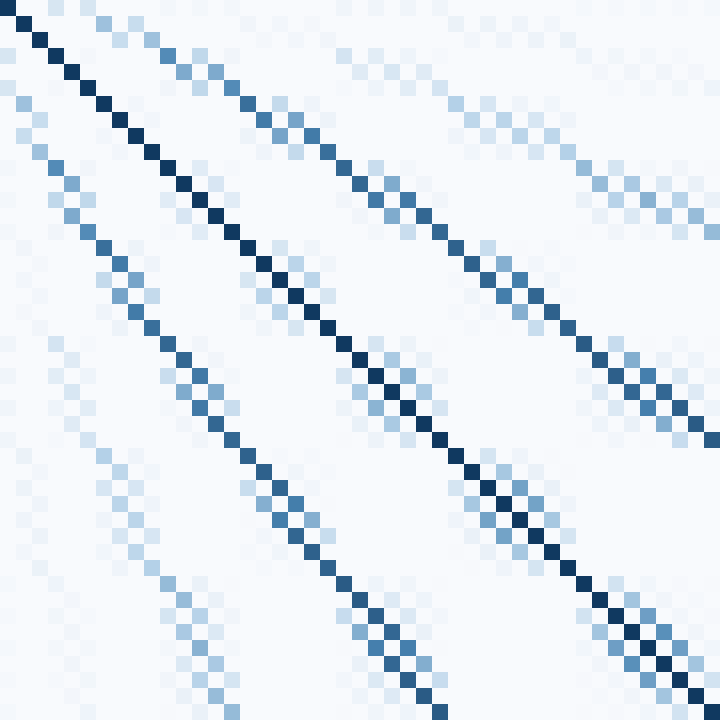}}
\expandafter\def\csname PIasset@matching/fixed_gram_pixels\endcsname#1{\includegraphics[#1]{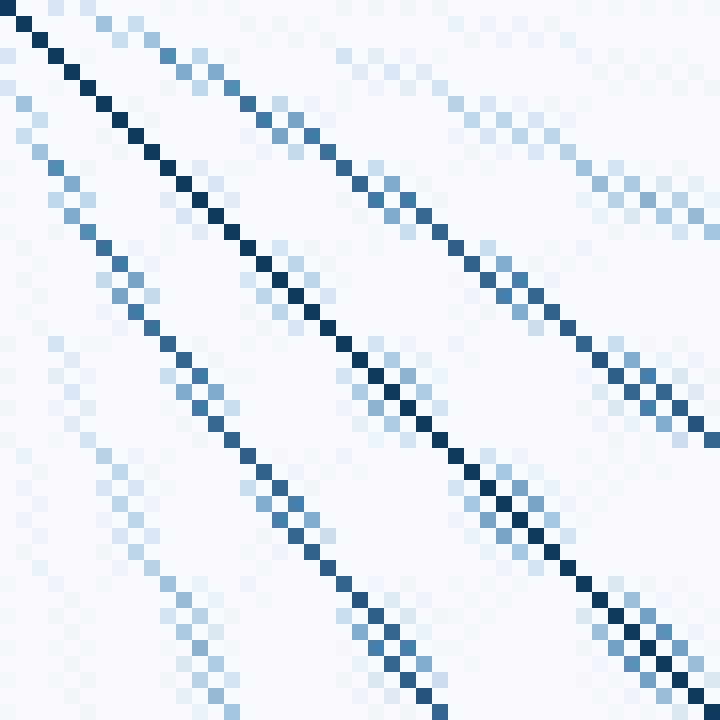}}
\expandafter\def\csname PIasset@matching/matched_06\endcsname#1{\includegraphics[#1]{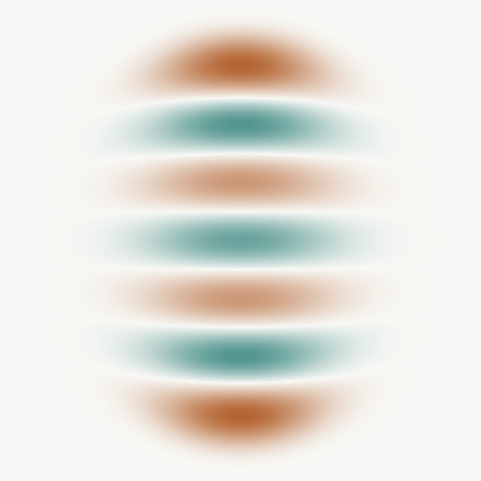}}
\expandafter\def\csname PIasset@matching/matched_08\endcsname#1{\includegraphics[#1]{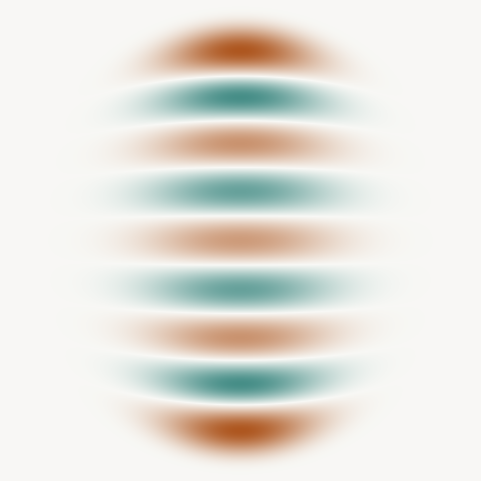}}
\expandafter\def\csname PIasset@matching/matched_gram\endcsname#1{\includegraphics[#1]{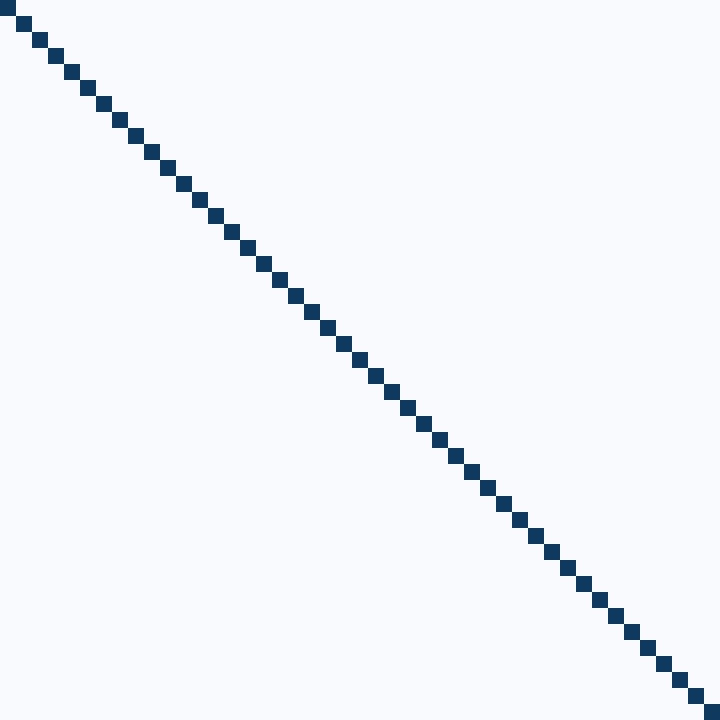}}
\expandafter\def\csname PIasset@matching/matched_gram_pixels\endcsname#1{\includegraphics[#1]{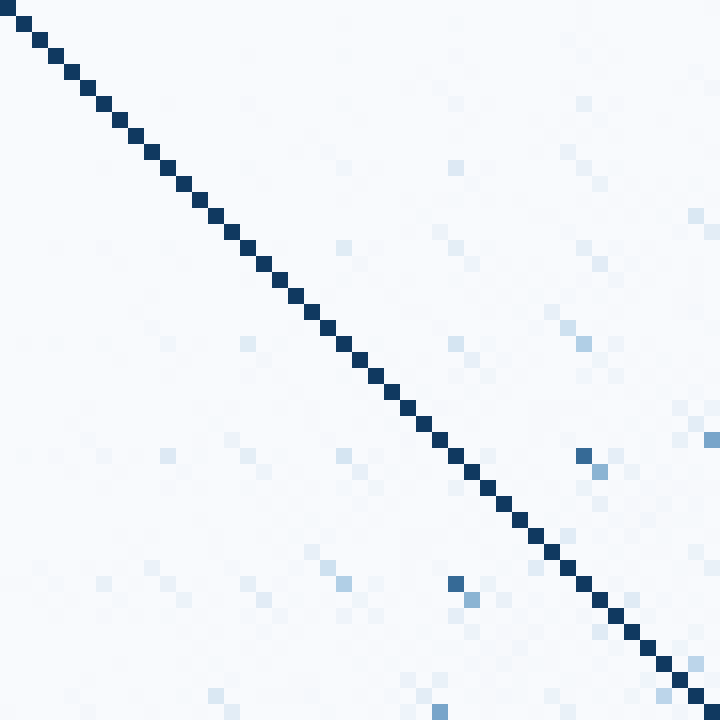}}
\expandafter\def\csname PIasset@primitives/011_01\endcsname#1{\includegraphics[#1]{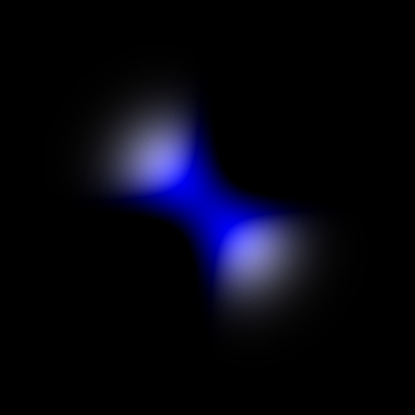}}
\expandafter\def\csname PIasset@primitives/011_02\endcsname#1{\includegraphics[#1]{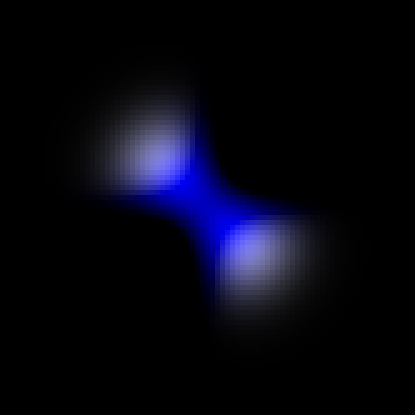}}
\expandafter\def\csname PIasset@primitives/011_03\endcsname#1{\includegraphics[#1]{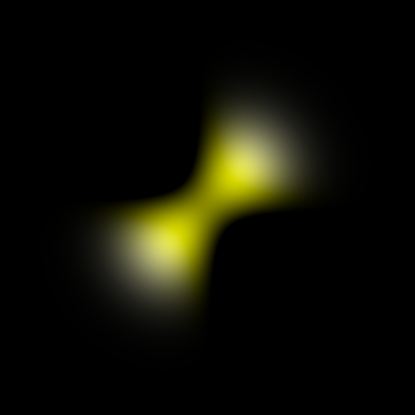}}
\expandafter\def\csname PIasset@primitives/011_04\endcsname#1{\includegraphics[#1]{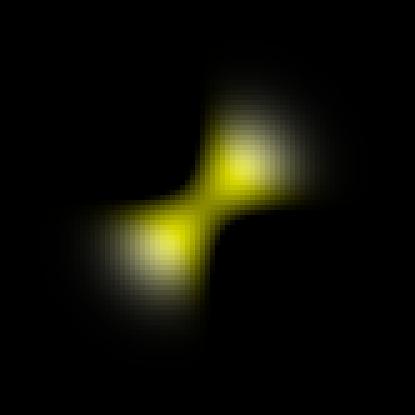}}
\expandafter\def\csname PIasset@primitives/011_05\endcsname#1{\includegraphics[#1]{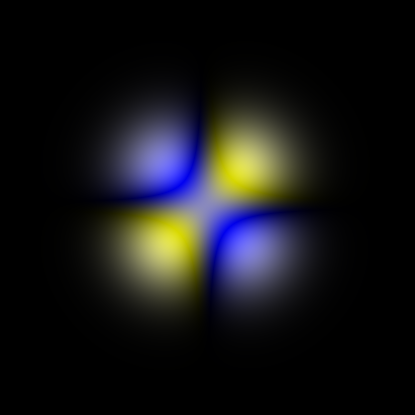}}
\expandafter\def\csname PIasset@primitives/011_06\endcsname#1{\includegraphics[#1]{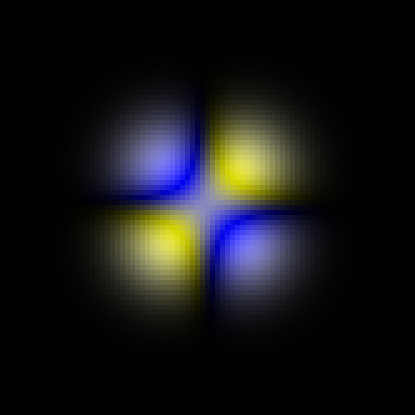}}
\expandafter\def\csname PIasset@primitives/011_07\endcsname#1{\includegraphics[#1]{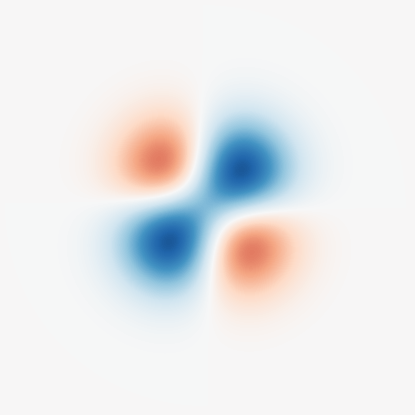}}
\expandafter\def\csname PIasset@primitives/011_08\endcsname#1{\includegraphics[#1]{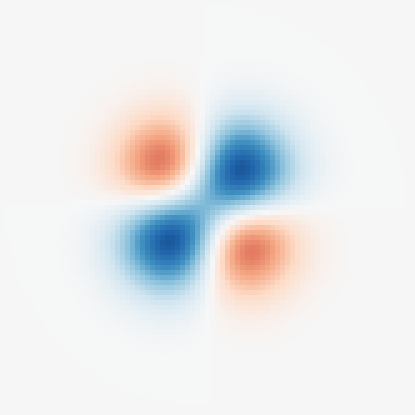}}
\expandafter\def\csname PIasset@primitives/023_01\endcsname#1{\includegraphics[#1]{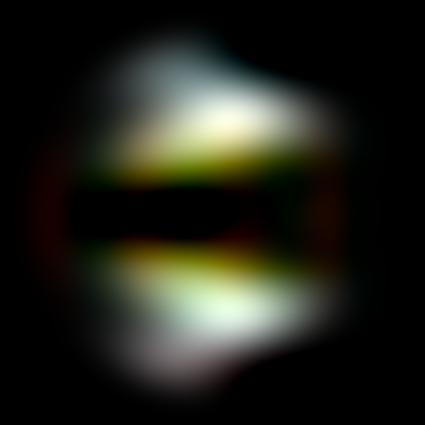}}
\expandafter\def\csname PIasset@primitives/023_02\endcsname#1{\includegraphics[#1]{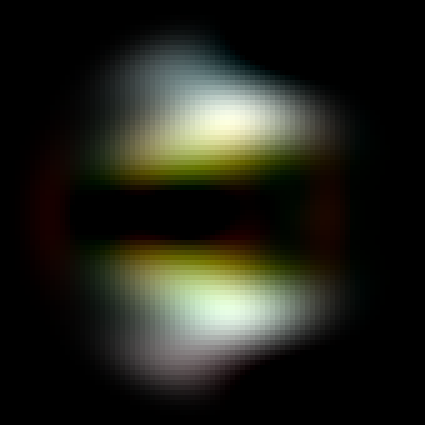}}
\expandafter\def\csname PIasset@primitives/023_03\endcsname#1{\includegraphics[#1]{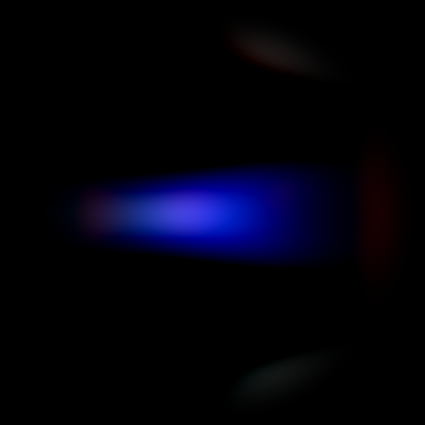}}
\expandafter\def\csname PIasset@primitives/023_04\endcsname#1{\includegraphics[#1]{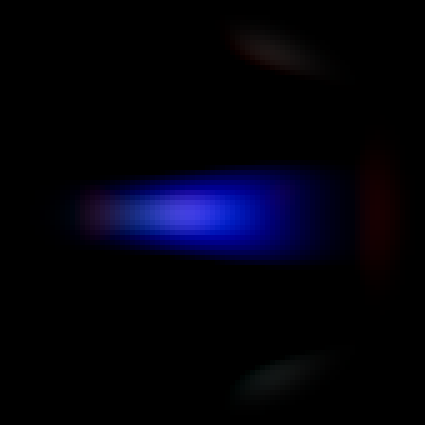}}
\expandafter\def\csname PIasset@primitives/023_05\endcsname#1{\includegraphics[#1]{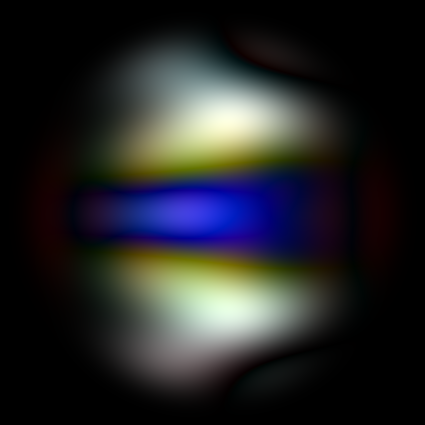}}
\expandafter\def\csname PIasset@primitives/023_06\endcsname#1{\includegraphics[#1]{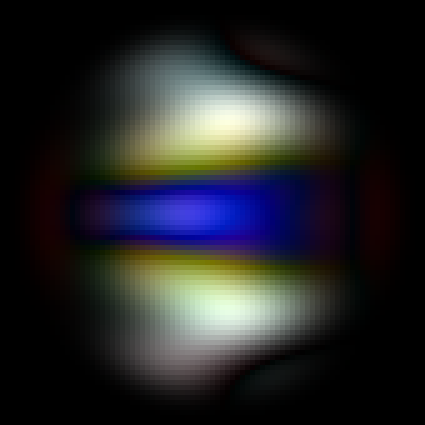}}
\expandafter\def\csname PIasset@primitives/023_07\endcsname#1{\includegraphics[#1]{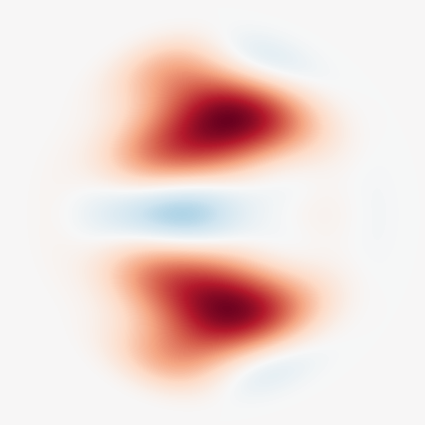}}
\expandafter\def\csname PIasset@primitives/023_08\endcsname#1{\includegraphics[#1]{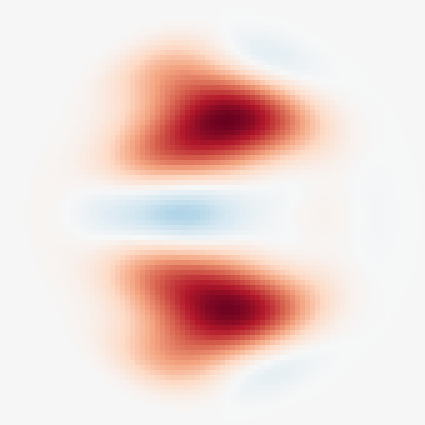}}
\expandafter\def\csname PIasset@primitives/026_01\endcsname#1{\includegraphics[#1]{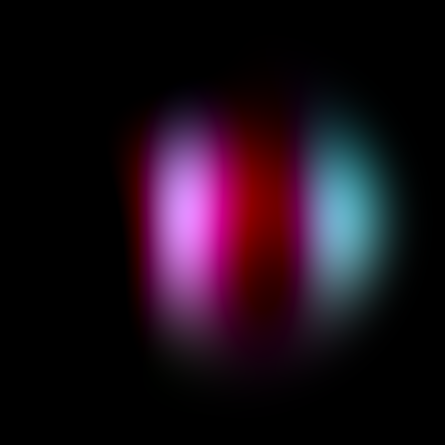}}
\expandafter\def\csname PIasset@primitives/026_02\endcsname#1{\includegraphics[#1]{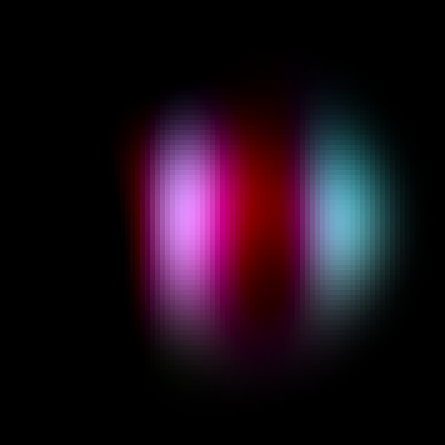}}
\expandafter\def\csname PIasset@primitives/026_03\endcsname#1{\includegraphics[#1]{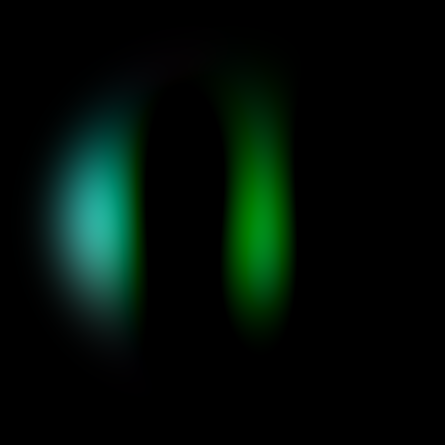}}
\expandafter\def\csname PIasset@primitives/026_04\endcsname#1{\includegraphics[#1]{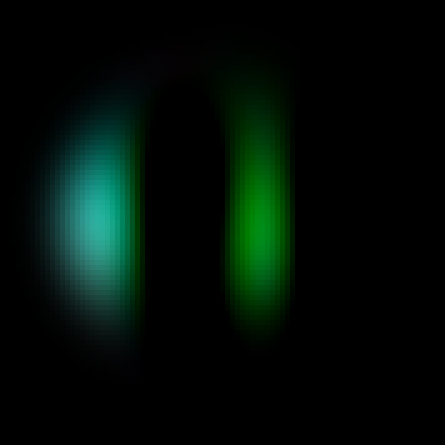}}
\expandafter\def\csname PIasset@primitives/026_05\endcsname#1{\includegraphics[#1]{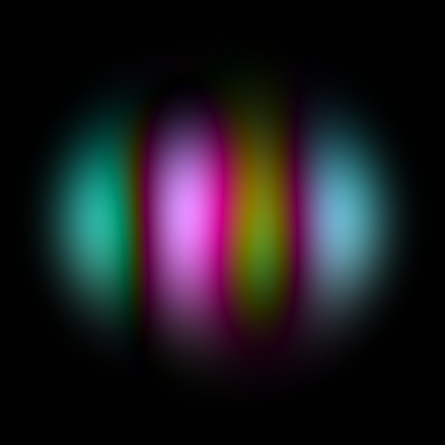}}
\expandafter\def\csname PIasset@primitives/026_06\endcsname#1{\includegraphics[#1]{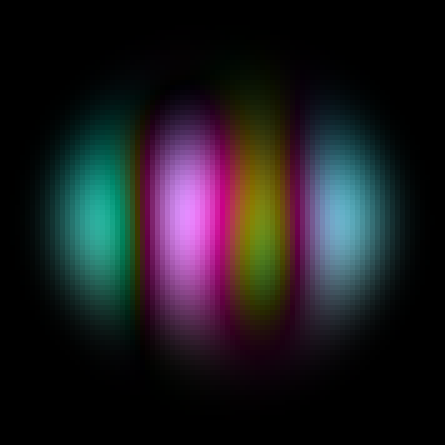}}
\expandafter\def\csname PIasset@primitives/026_07\endcsname#1{\includegraphics[#1]{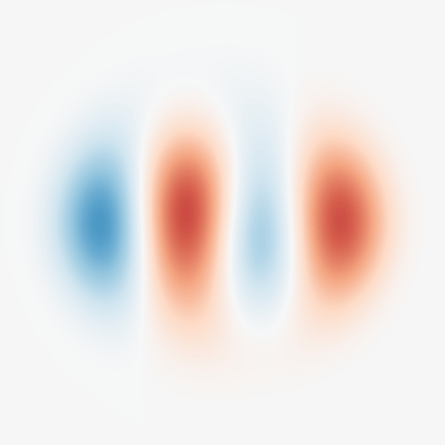}}
\expandafter\def\csname PIasset@primitives/026_08\endcsname#1{\includegraphics[#1]{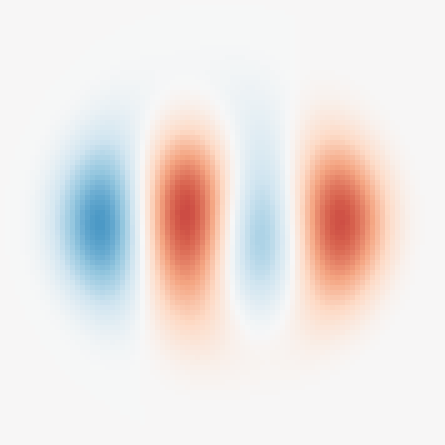}}
\expandafter\def\csname PIasset@primitives/047_01\endcsname#1{\includegraphics[#1]{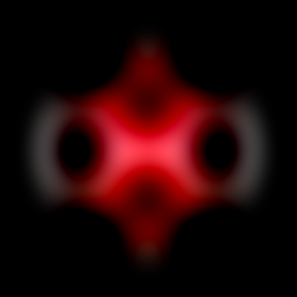}}
\expandafter\def\csname PIasset@primitives/047_02\endcsname#1{\includegraphics[#1]{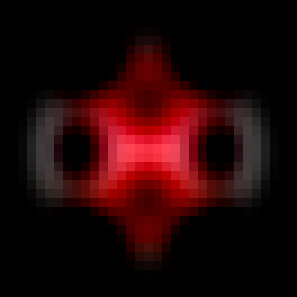}}
\expandafter\def\csname PIasset@primitives/047_03\endcsname#1{\includegraphics[#1]{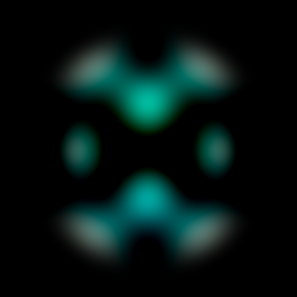}}
\expandafter\def\csname PIasset@primitives/047_04\endcsname#1{\includegraphics[#1]{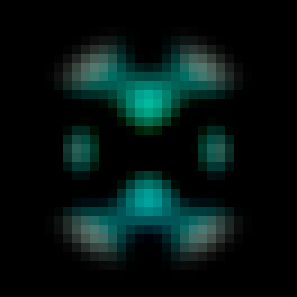}}
\expandafter\def\csname PIasset@primitives/047_05\endcsname#1{\includegraphics[#1]{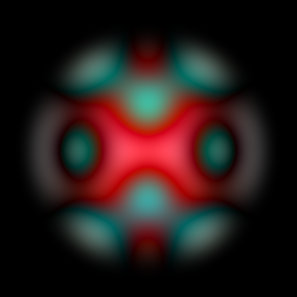}}
\expandafter\def\csname PIasset@primitives/047_06\endcsname#1{\includegraphics[#1]{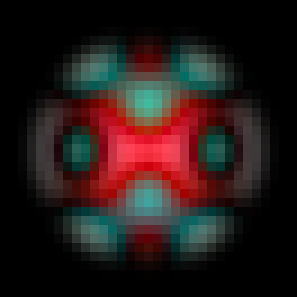}}
\expandafter\def\csname PIasset@primitives/047_07\endcsname#1{\includegraphics[#1]{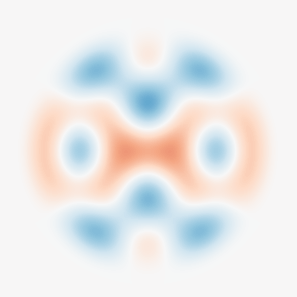}}
\expandafter\def\csname PIasset@primitives/047_08\endcsname#1{\includegraphics[#1]{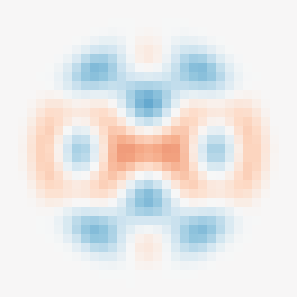}}
\expandafter\def\csname PIasset@primitives/084_01\endcsname#1{\includegraphics[#1]{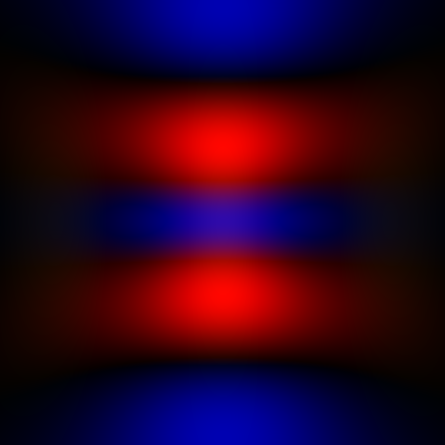}}
\expandafter\def\csname PIasset@primitives/084_02\endcsname#1{\includegraphics[#1]{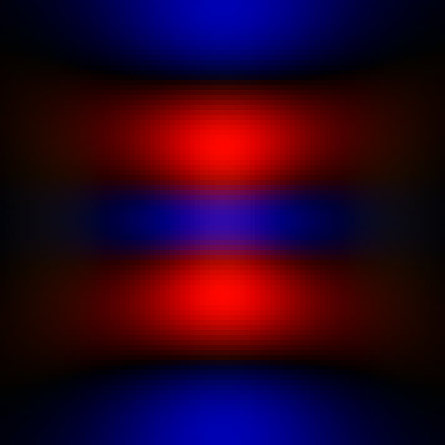}}
\expandafter\def\csname PIasset@primitives/084_03\endcsname#1{\includegraphics[#1]{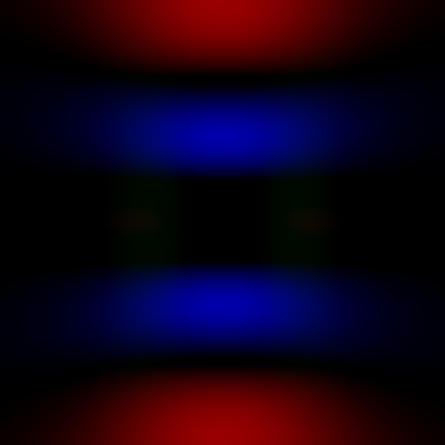}}
\expandafter\def\csname PIasset@primitives/084_04\endcsname#1{\includegraphics[#1]{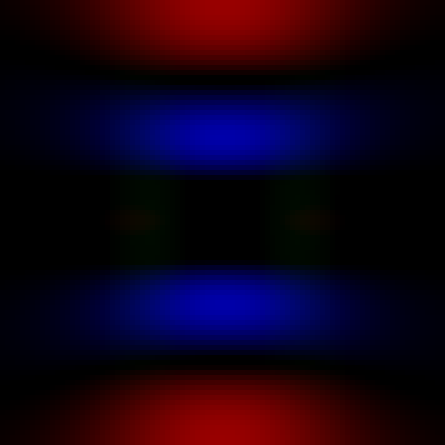}}
\expandafter\def\csname PIasset@primitives/084_05\endcsname#1{\includegraphics[#1]{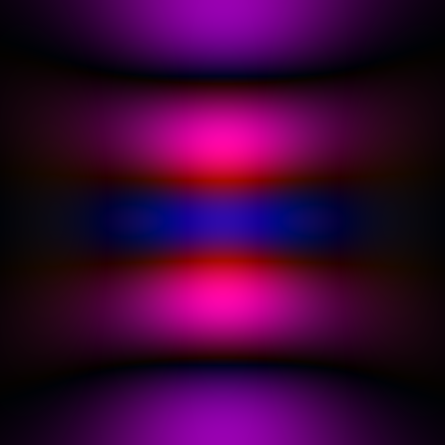}}
\expandafter\def\csname PIasset@primitives/084_06\endcsname#1{\includegraphics[#1]{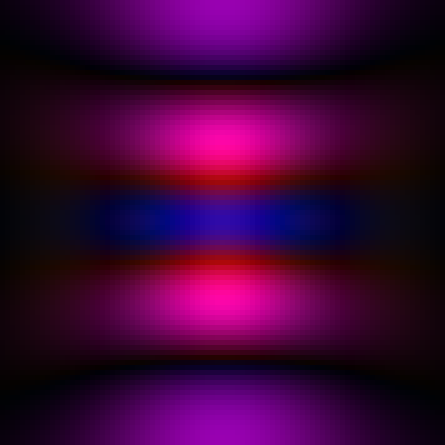}}
\expandafter\def\csname PIasset@primitives/084_07\endcsname#1{\includegraphics[#1]{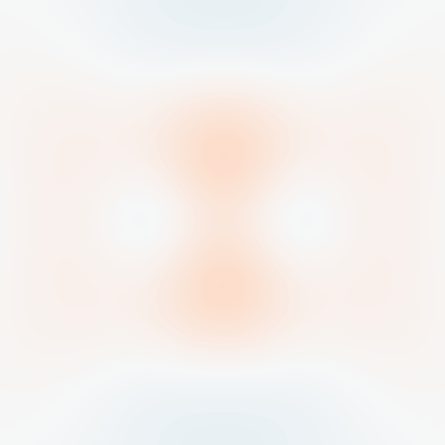}}
\expandafter\def\csname PIasset@primitives/084_08\endcsname#1{\includegraphics[#1]{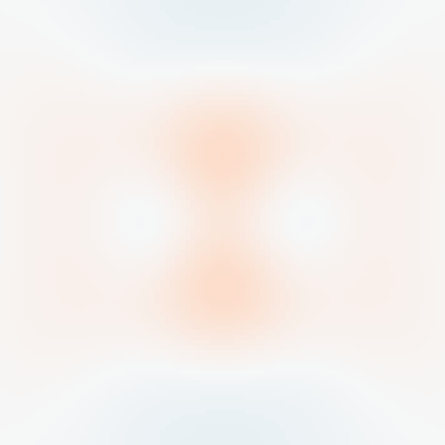}}
\expandafter\def\csname PIasset@primitives/102_01\endcsname#1{\includegraphics[#1]{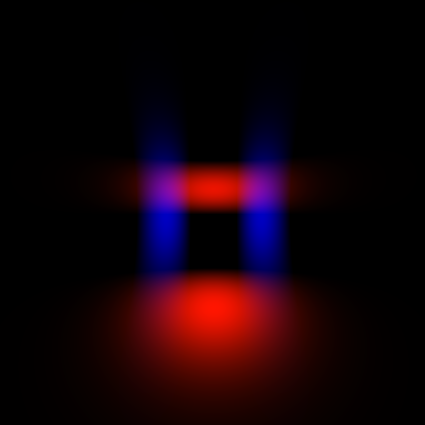}}
\expandafter\def\csname PIasset@primitives/102_02\endcsname#1{\includegraphics[#1]{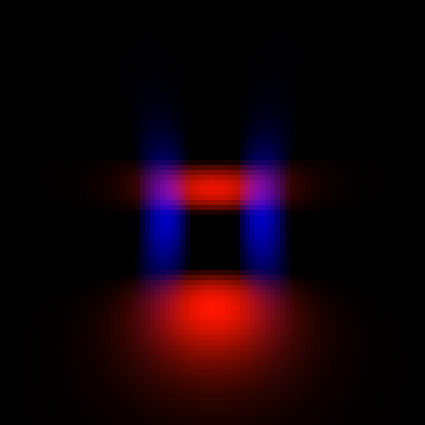}}
\expandafter\def\csname PIasset@primitives/102_03\endcsname#1{\includegraphics[#1]{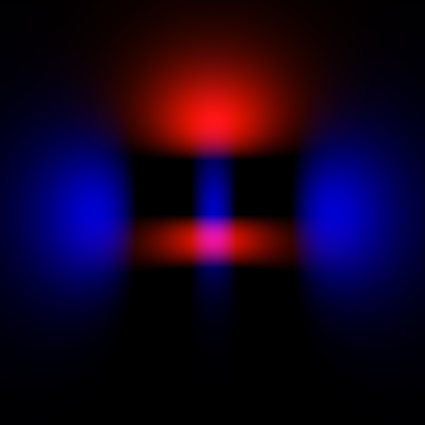}}
\expandafter\def\csname PIasset@primitives/102_04\endcsname#1{\includegraphics[#1]{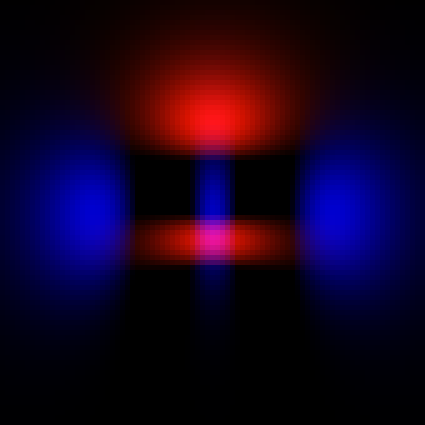}}
\expandafter\def\csname PIasset@primitives/102_05\endcsname#1{\includegraphics[#1]{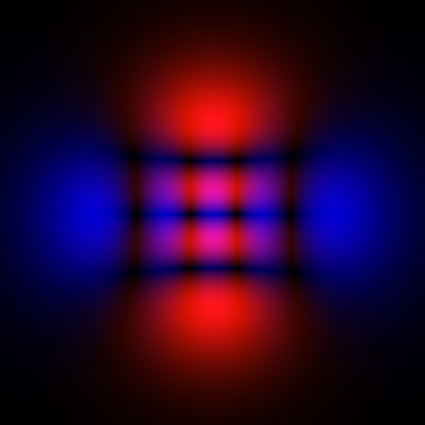}}
\expandafter\def\csname PIasset@primitives/102_06\endcsname#1{\includegraphics[#1]{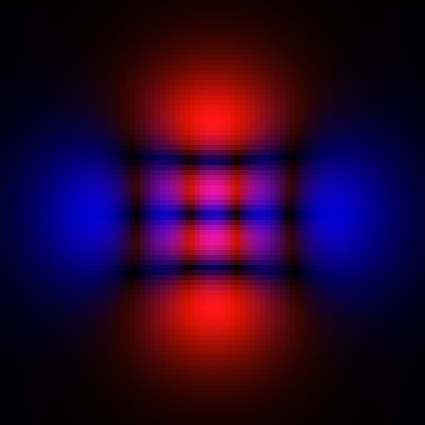}}
\expandafter\def\csname PIasset@primitives/102_07\endcsname#1{\includegraphics[#1]{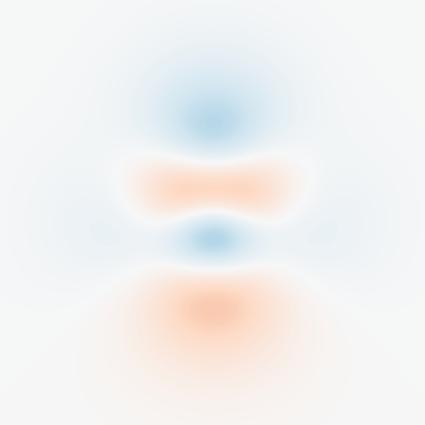}}
\expandafter\def\csname PIasset@primitives/102_08\endcsname#1{\includegraphics[#1]{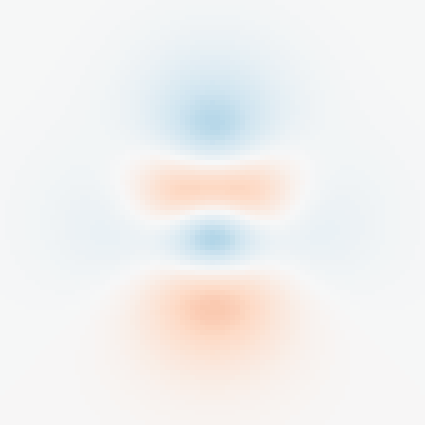}}
\expandafter\def\csname PIasset@primitives/116_01\endcsname#1{\includegraphics[#1]{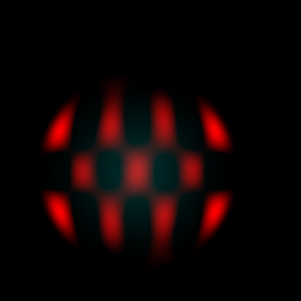}}
\expandafter\def\csname PIasset@primitives/116_02\endcsname#1{\includegraphics[#1]{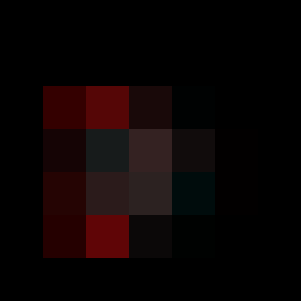}}
\expandafter\def\csname PIasset@primitives/116_03\endcsname#1{\includegraphics[#1]{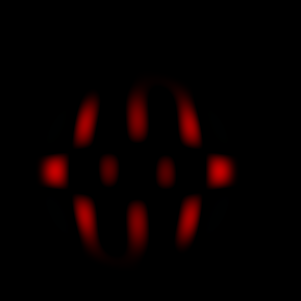}}
\expandafter\def\csname PIasset@primitives/116_04\endcsname#1{\includegraphics[#1]{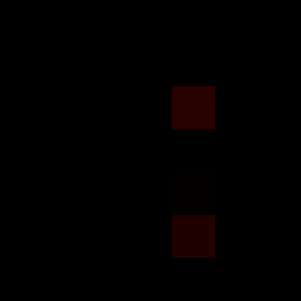}}
\expandafter\def\csname PIasset@primitives/116_05\endcsname#1{\includegraphics[#1]{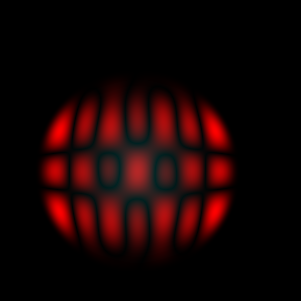}}
\expandafter\def\csname PIasset@primitives/116_06\endcsname#1{\includegraphics[#1]{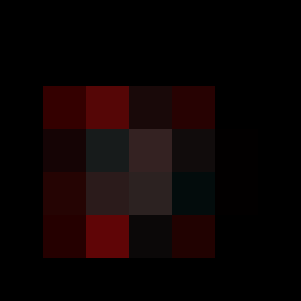}}
\expandafter\def\csname PIasset@primitives/116_07\endcsname#1{\includegraphics[#1]{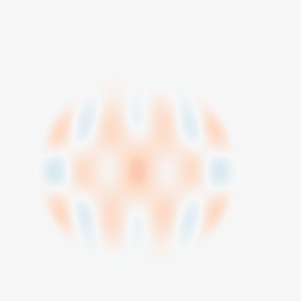}}
\expandafter\def\csname PIasset@primitives/116_08\endcsname#1{\includegraphics[#1]{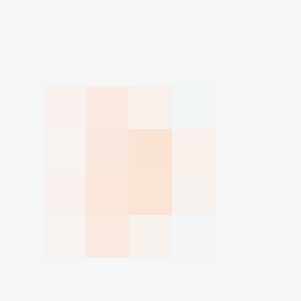}}
\expandafter\def\csname PIasset@primitives/118_01\endcsname#1{\includegraphics[#1]{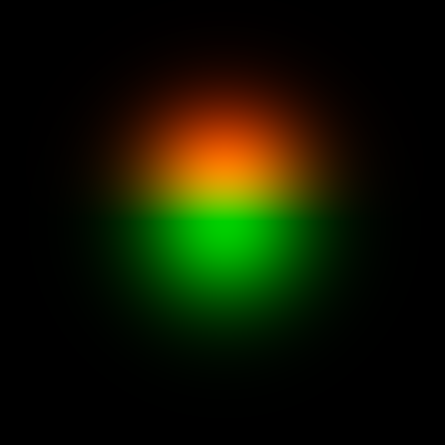}}
\expandafter\def\csname PIasset@primitives/118_02\endcsname#1{\includegraphics[#1]{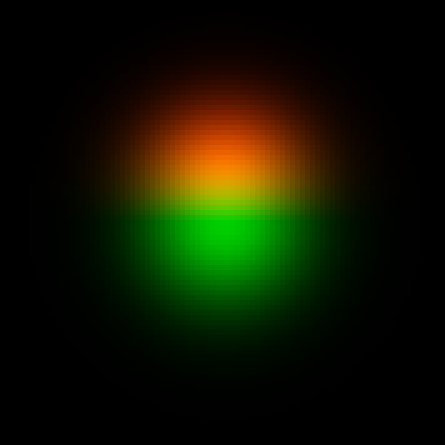}}
\expandafter\def\csname PIasset@primitives/118_03\endcsname#1{\includegraphics[#1]{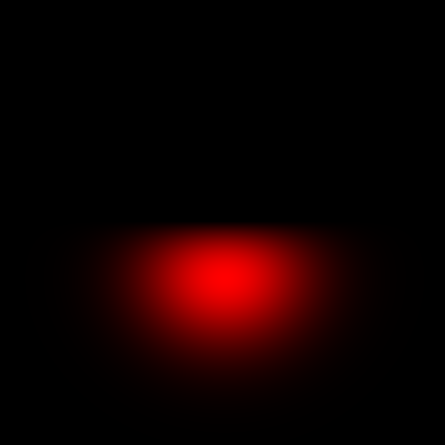}}
\expandafter\def\csname PIasset@primitives/118_04\endcsname#1{\includegraphics[#1]{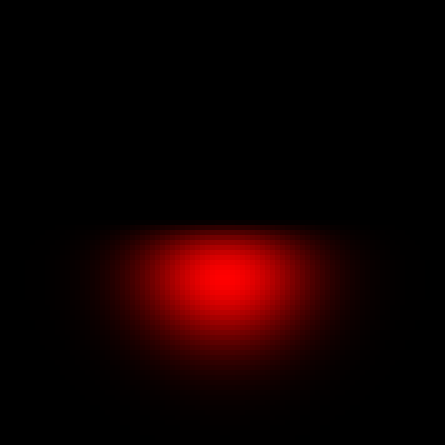}}
\expandafter\def\csname PIasset@primitives/118_05\endcsname#1{\includegraphics[#1]{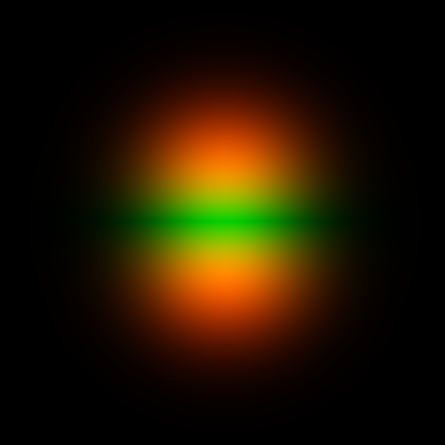}}
\expandafter\def\csname PIasset@primitives/118_06\endcsname#1{\includegraphics[#1]{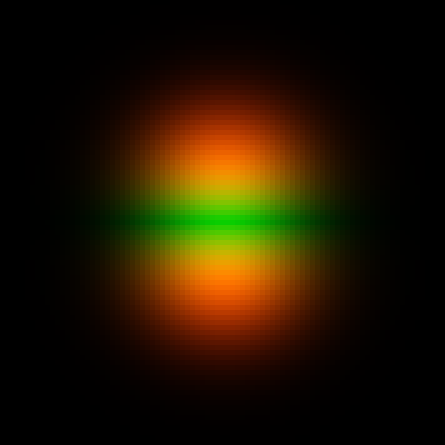}}
\expandafter\def\csname PIasset@primitives/118_07\endcsname#1{\includegraphics[#1]{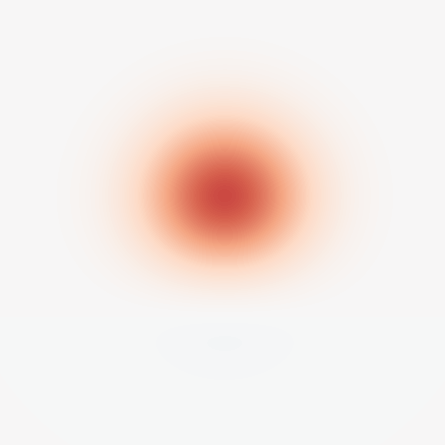}}
\expandafter\def\csname PIasset@primitives/118_08\endcsname#1{\includegraphics[#1]{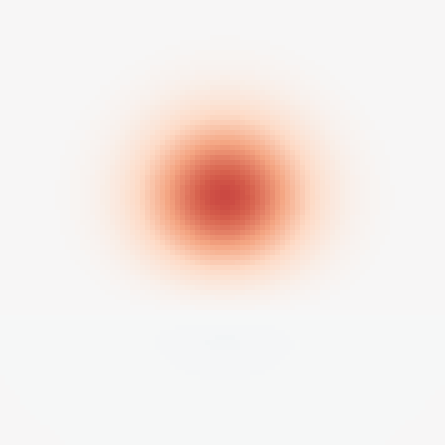}}
\expandafter\def\csname PIasset@primitives/136_01\endcsname#1{\includegraphics[#1]{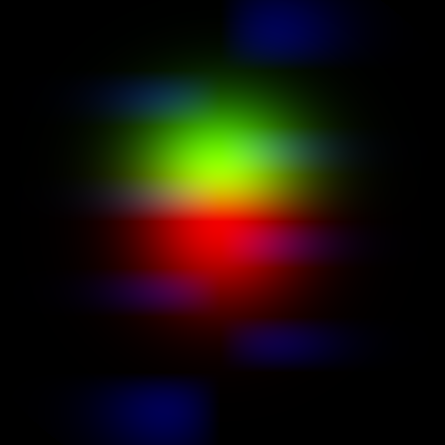}}
\expandafter\def\csname PIasset@primitives/136_02\endcsname#1{\includegraphics[#1]{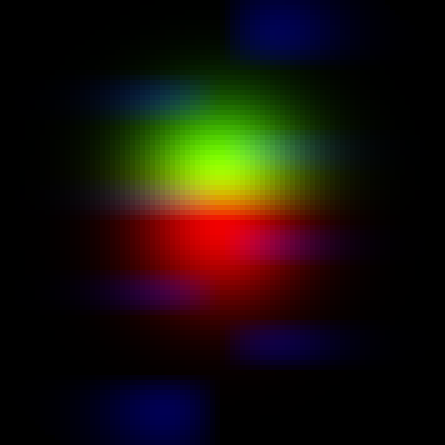}}
\expandafter\def\csname PIasset@primitives/136_03\endcsname#1{\includegraphics[#1]{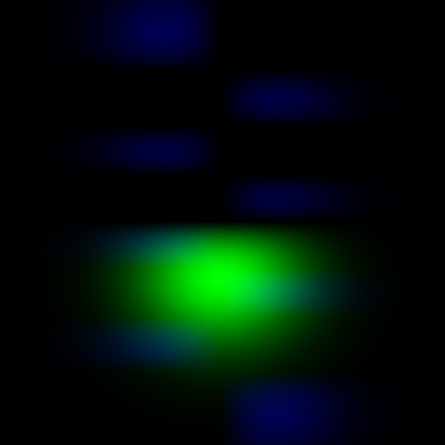}}
\expandafter\def\csname PIasset@primitives/136_04\endcsname#1{\includegraphics[#1]{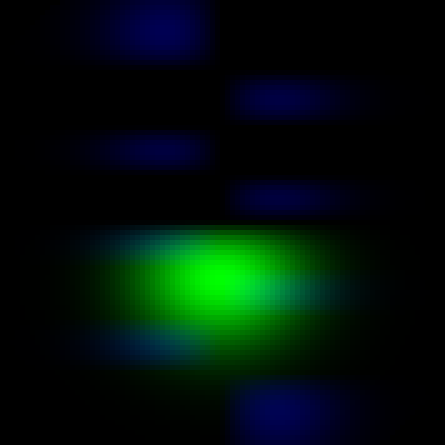}}
\expandafter\def\csname PIasset@primitives/136_05\endcsname#1{\includegraphics[#1]{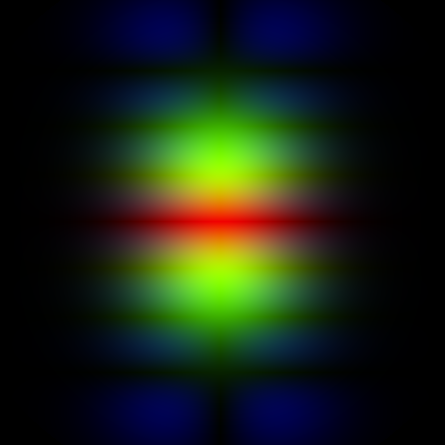}}
\expandafter\def\csname PIasset@primitives/136_06\endcsname#1{\includegraphics[#1]{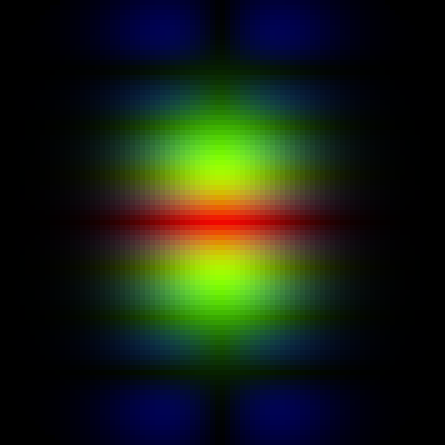}}
\expandafter\def\csname PIasset@primitives/136_07\endcsname#1{\includegraphics[#1]{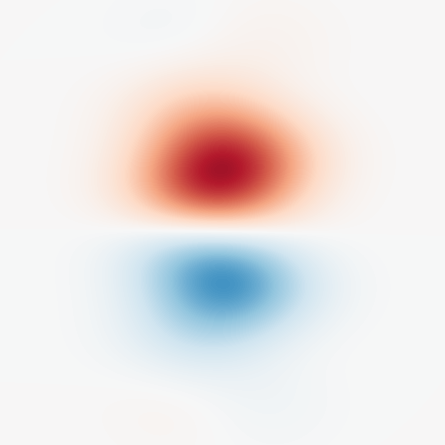}}
\expandafter\def\csname PIasset@primitives/136_08\endcsname#1{\includegraphics[#1]{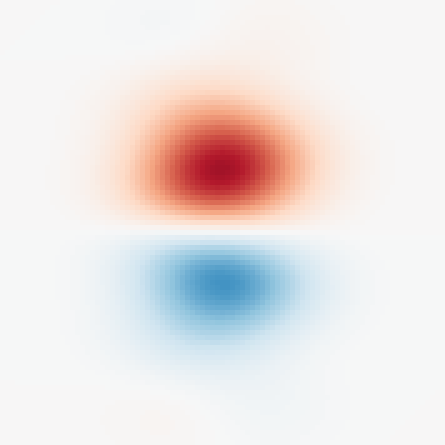}}
\expandafter\def\csname PIasset@primitives/192_01\endcsname#1{\includegraphics[#1]{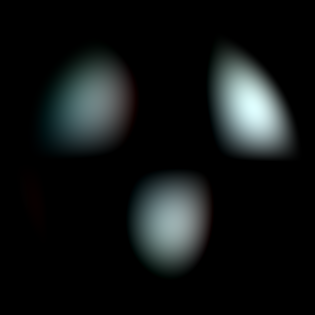}}
\expandafter\def\csname PIasset@primitives/192_02\endcsname#1{\includegraphics[#1]{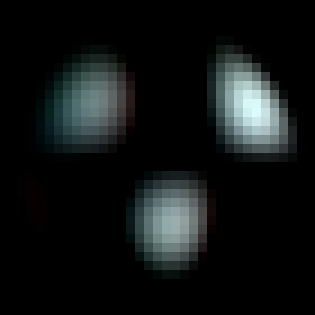}}
\expandafter\def\csname PIasset@primitives/192_03\endcsname#1{\includegraphics[#1]{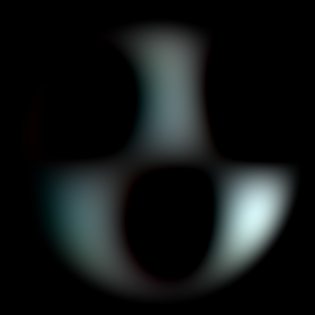}}
\expandafter\def\csname PIasset@primitives/192_04\endcsname#1{\includegraphics[#1]{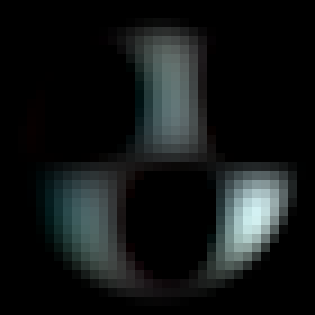}}
\expandafter\def\csname PIasset@primitives/192_05\endcsname#1{\includegraphics[#1]{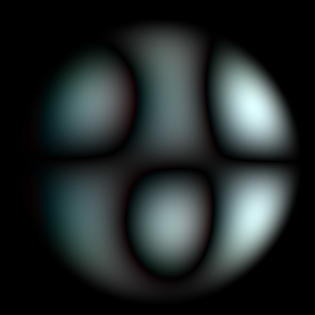}}
\expandafter\def\csname PIasset@primitives/192_06\endcsname#1{\includegraphics[#1]{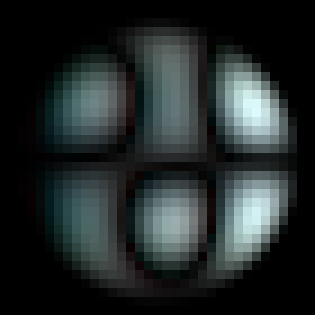}}
\expandafter\def\csname PIasset@primitives/192_07\endcsname#1{\includegraphics[#1]{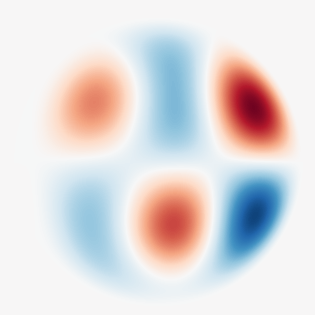}}
\expandafter\def\csname PIasset@primitives/192_08\endcsname#1{\includegraphics[#1]{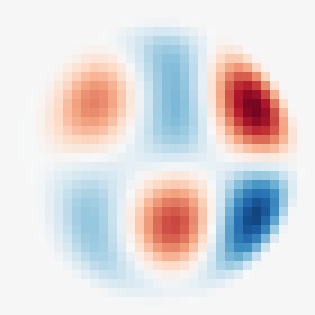}}
\expandafter\def\csname PIasset@primitives/200_01\endcsname#1{\includegraphics[#1]{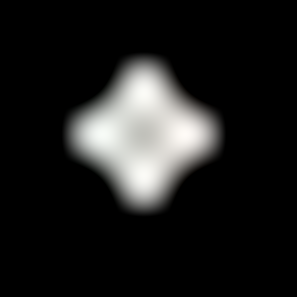}}
\expandafter\def\csname PIasset@primitives/200_02\endcsname#1{\includegraphics[#1]{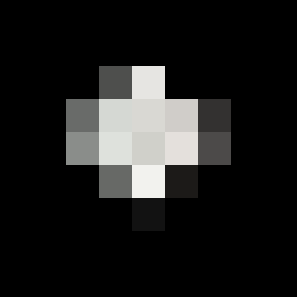}}
\expandafter\def\csname PIasset@primitives/200_03\endcsname#1{\includegraphics[#1]{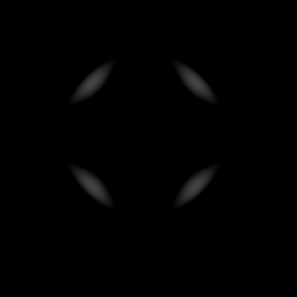}}
\expandafter\def\csname PIasset@primitives/200_04\endcsname#1{\includegraphics[#1]{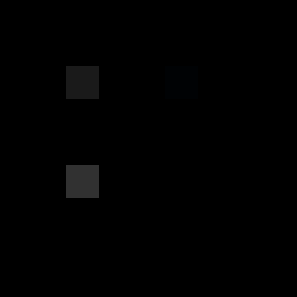}}
\expandafter\def\csname PIasset@primitives/200_05\endcsname#1{\includegraphics[#1]{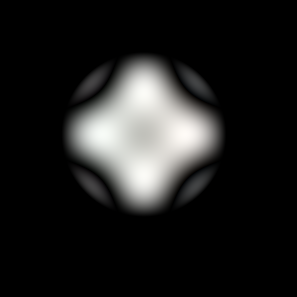}}
\expandafter\def\csname PIasset@primitives/200_06\endcsname#1{\includegraphics[#1]{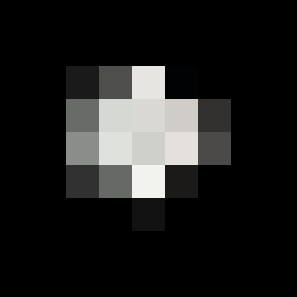}}
\expandafter\def\csname PIasset@primitives/200_07\endcsname#1{\includegraphics[#1]{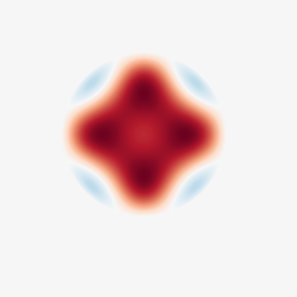}}
\expandafter\def\csname PIasset@primitives/200_08\endcsname#1{\includegraphics[#1]{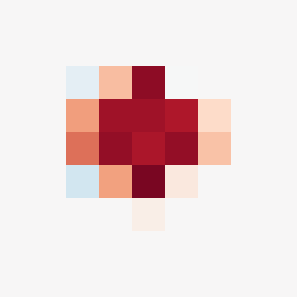}}
\expandafter\def\csname PIasset@primitives/203_01\endcsname#1{\includegraphics[#1]{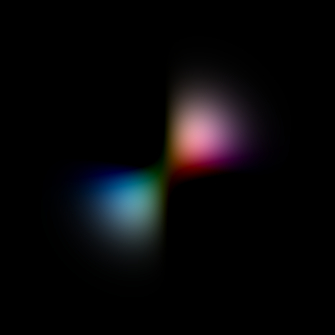}}
\expandafter\def\csname PIasset@primitives/203_02\endcsname#1{\includegraphics[#1]{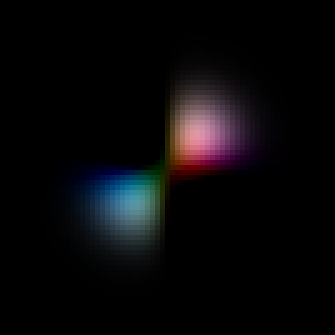}}
\expandafter\def\csname PIasset@primitives/203_03\endcsname#1{\includegraphics[#1]{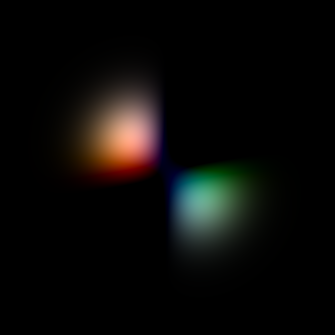}}
\expandafter\def\csname PIasset@primitives/203_04\endcsname#1{\includegraphics[#1]{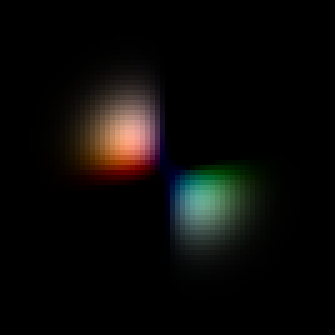}}
\expandafter\def\csname PIasset@primitives/203_05\endcsname#1{\includegraphics[#1]{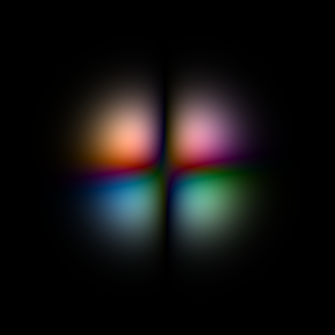}}
\expandafter\def\csname PIasset@primitives/203_06\endcsname#1{\includegraphics[#1]{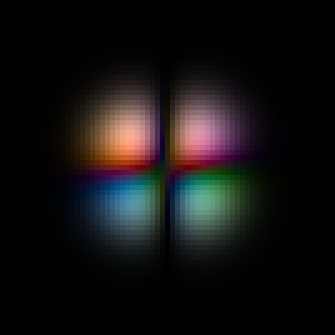}}
\expandafter\def\csname PIasset@primitives/203_07\endcsname#1{\includegraphics[#1]{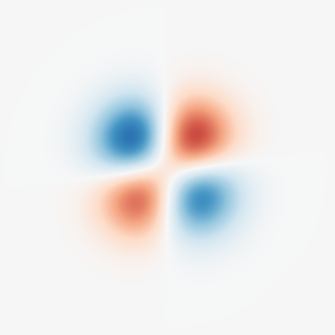}}
\expandafter\def\csname PIasset@primitives/203_08\endcsname#1{\includegraphics[#1]{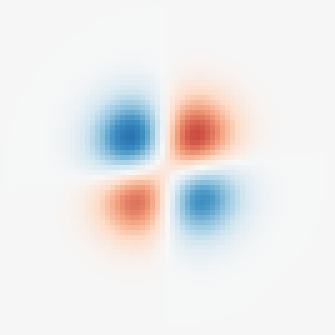}}
\expandafter\def\csname PIasset@primitives/219_01\endcsname#1{\includegraphics[#1]{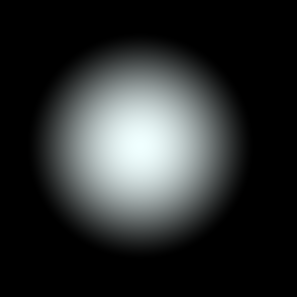}}
\expandafter\def\csname PIasset@primitives/219_02\endcsname#1{\includegraphics[#1]{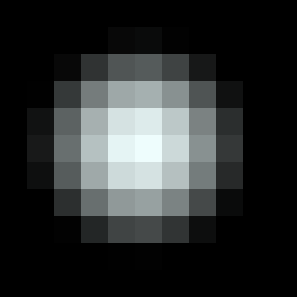}}
\expandafter\def\csname PIasset@primitives/219_03\endcsname#1{\includegraphics[#1]{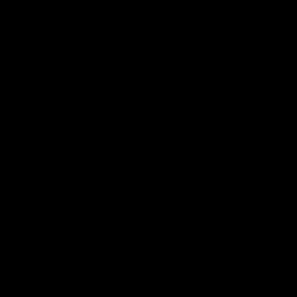}}
\expandafter\def\csname PIasset@primitives/219_04\endcsname#1{\includegraphics[#1]{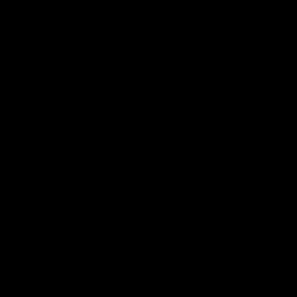}}
\expandafter\def\csname PIasset@primitives/219_05\endcsname#1{\includegraphics[#1]{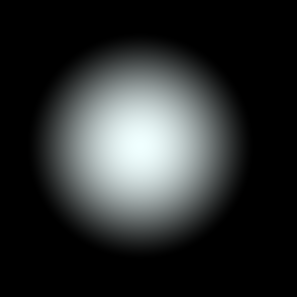}}
\expandafter\def\csname PIasset@primitives/219_06\endcsname#1{\includegraphics[#1]{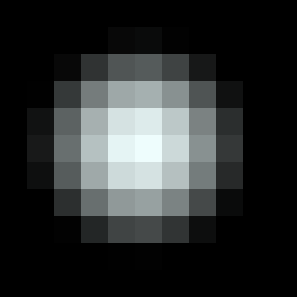}}
\expandafter\def\csname PIasset@primitives/219_07\endcsname#1{\includegraphics[#1]{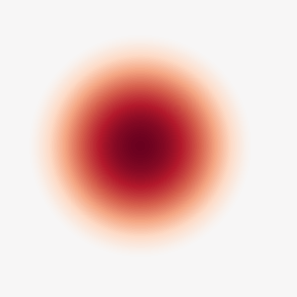}}
\expandafter\def\csname PIasset@primitives/219_08\endcsname#1{\includegraphics[#1]{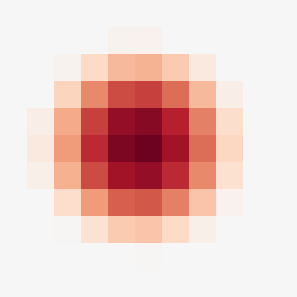}}
\expandafter\def\csname PIasset@primitives/222_01\endcsname#1{\includegraphics[#1]{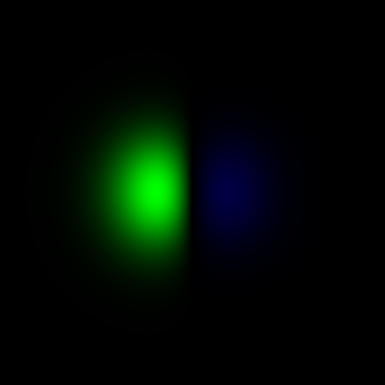}}
\expandafter\def\csname PIasset@primitives/222_02\endcsname#1{\includegraphics[#1]{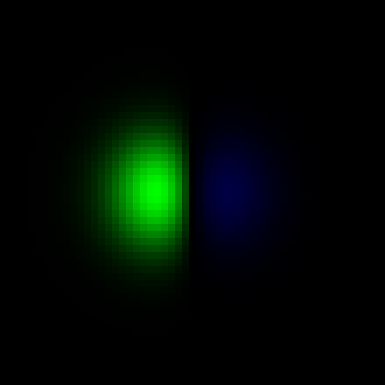}}
\expandafter\def\csname PIasset@primitives/222_03\endcsname#1{\includegraphics[#1]{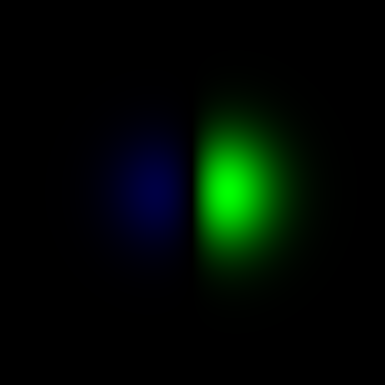}}
\expandafter\def\csname PIasset@primitives/222_04\endcsname#1{\includegraphics[#1]{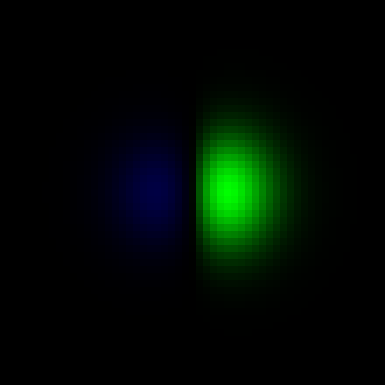}}
\expandafter\def\csname PIasset@primitives/222_05\endcsname#1{\includegraphics[#1]{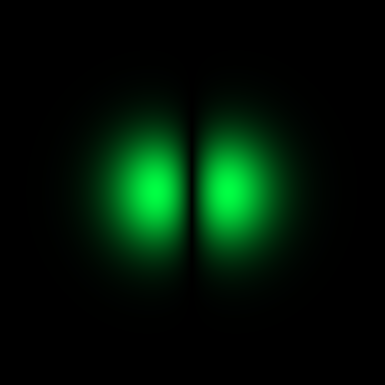}}
\expandafter\def\csname PIasset@primitives/222_06\endcsname#1{\includegraphics[#1]{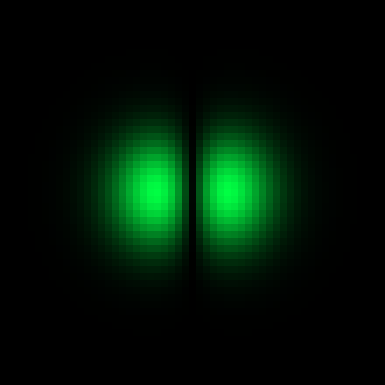}}
\expandafter\def\csname PIasset@primitives/222_07\endcsname#1{\includegraphics[#1]{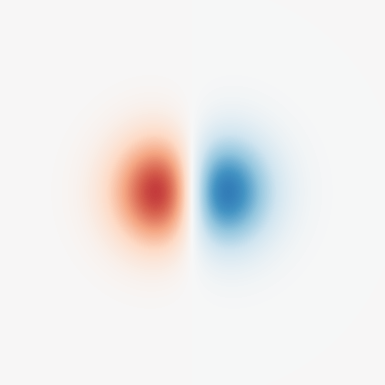}}
\expandafter\def\csname PIasset@primitives/222_08\endcsname#1{\includegraphics[#1]{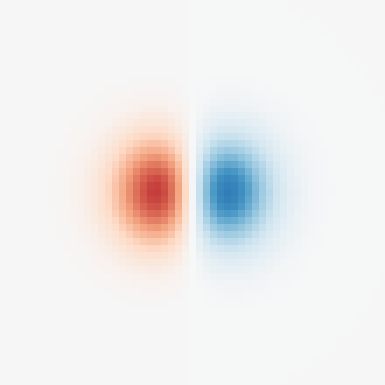}}
\expandafter\def\csname PIasset@primitives/231_01\endcsname#1{\includegraphics[#1]{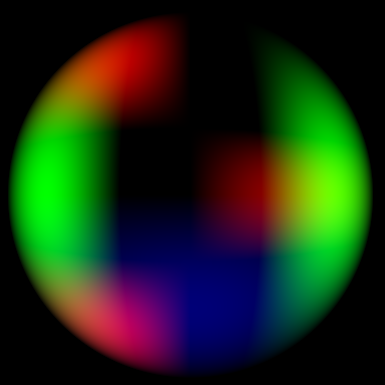}}
\expandafter\def\csname PIasset@primitives/231_02\endcsname#1{\includegraphics[#1]{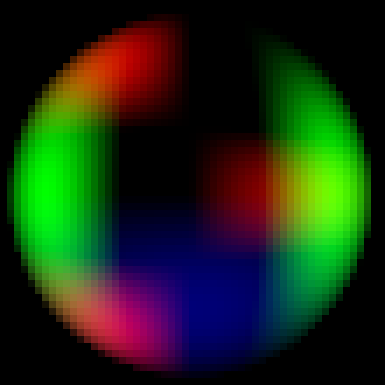}}
\expandafter\def\csname PIasset@primitives/231_03\endcsname#1{\includegraphics[#1]{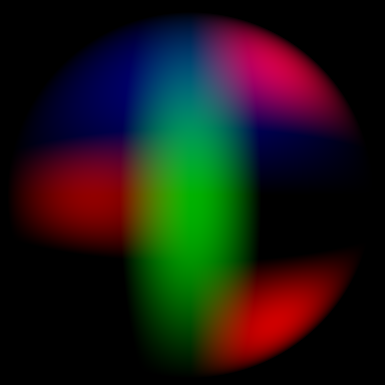}}
\expandafter\def\csname PIasset@primitives/231_04\endcsname#1{\includegraphics[#1]{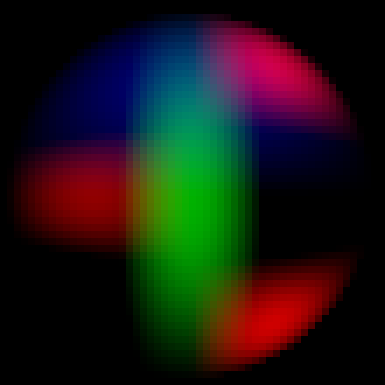}}
\expandafter\def\csname PIasset@primitives/231_05\endcsname#1{\includegraphics[#1]{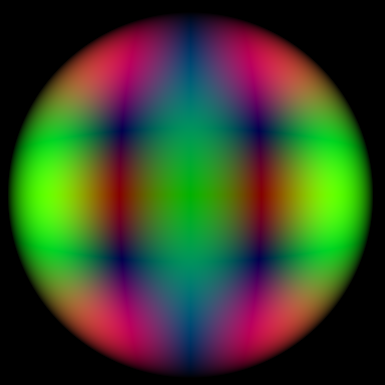}}
\expandafter\def\csname PIasset@primitives/231_06\endcsname#1{\includegraphics[#1]{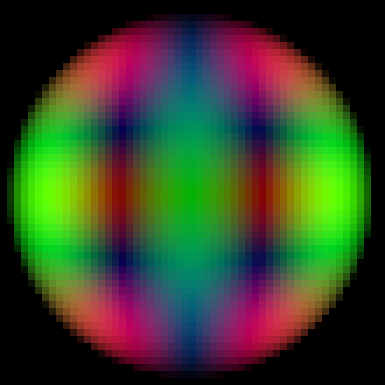}}
\expandafter\def\csname PIasset@primitives/231_07\endcsname#1{\includegraphics[#1]{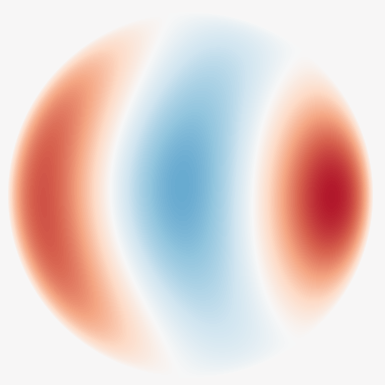}}
\expandafter\def\csname PIasset@primitives/231_08\endcsname#1{\includegraphics[#1]{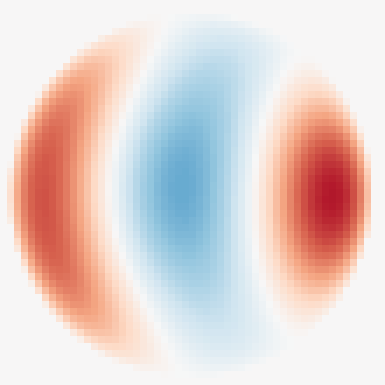}}
\expandafter\def\csname PIasset@primitives/247_01\endcsname#1{\includegraphics[#1]{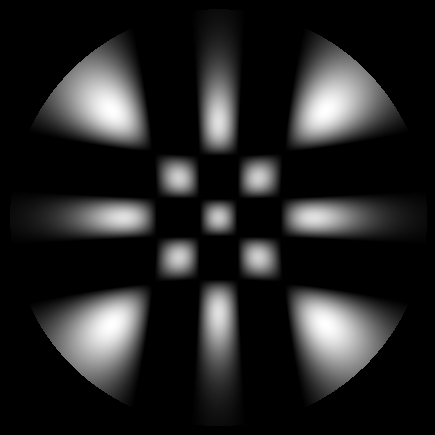}}
\expandafter\def\csname PIasset@primitives/247_02\endcsname#1{\includegraphics[#1]{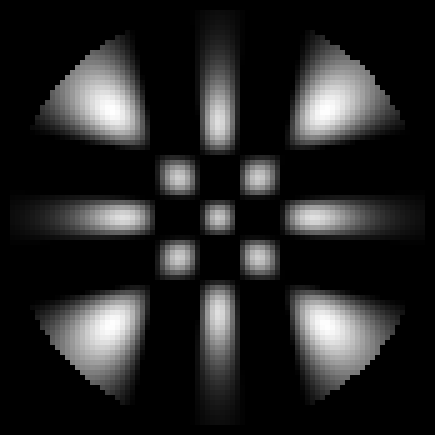}}
\expandafter\def\csname PIasset@primitives/247_03\endcsname#1{\includegraphics[#1]{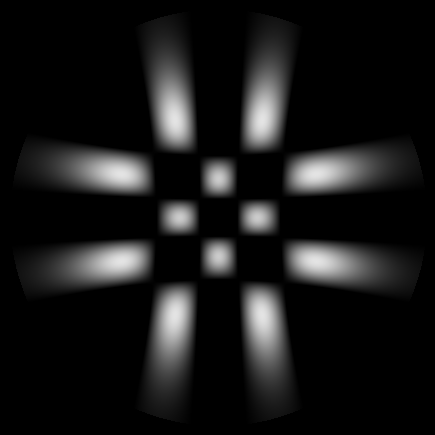}}
\expandafter\def\csname PIasset@primitives/247_04\endcsname#1{\includegraphics[#1]{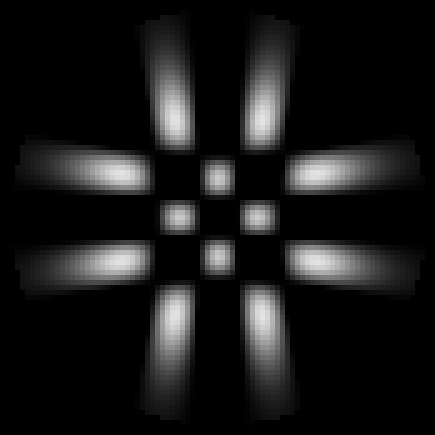}}
\expandafter\def\csname PIasset@primitives/247_05\endcsname#1{\includegraphics[#1]{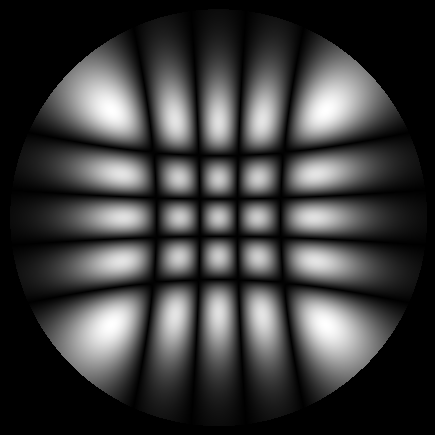}}
\expandafter\def\csname PIasset@primitives/247_06\endcsname#1{\includegraphics[#1]{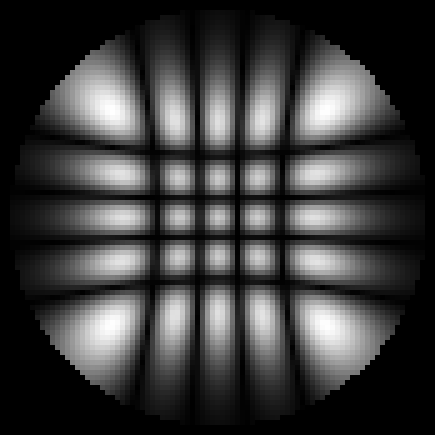}}
\expandafter\def\csname PIasset@primitives/247_07\endcsname#1{\includegraphics[#1]{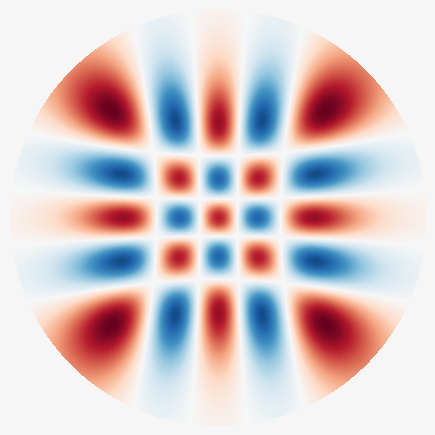}}
\expandafter\def\csname PIasset@primitives/247_08\endcsname#1{\includegraphics[#1]{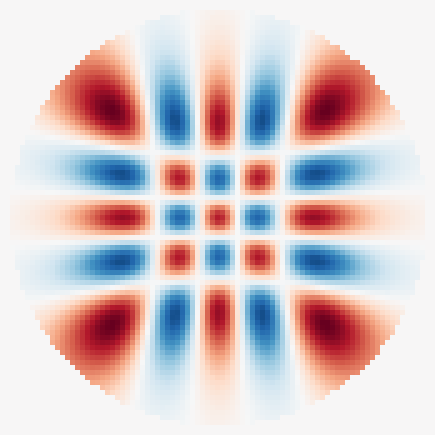}}
\expandafter\def\csname PIasset@primitives/248_01\endcsname#1{\includegraphics[#1]{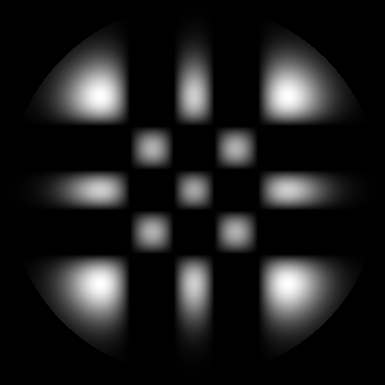}}
\expandafter\def\csname PIasset@primitives/248_02\endcsname#1{\includegraphics[#1]{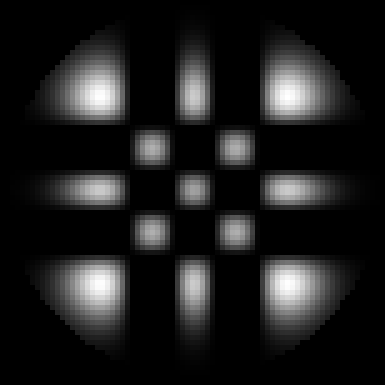}}
\expandafter\def\csname PIasset@primitives/248_03\endcsname#1{\includegraphics[#1]{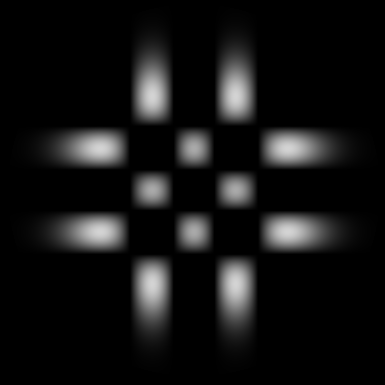}}
\expandafter\def\csname PIasset@primitives/248_04\endcsname#1{\includegraphics[#1]{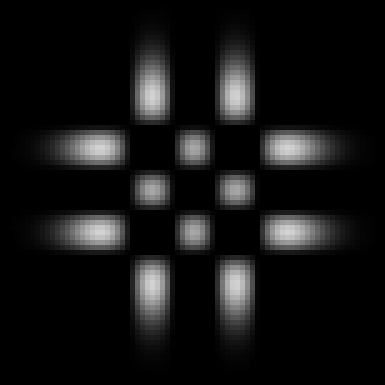}}
\expandafter\def\csname PIasset@primitives/248_05\endcsname#1{\includegraphics[#1]{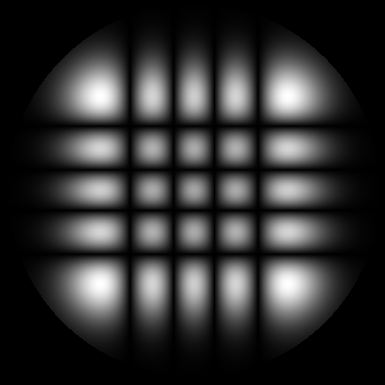}}
\expandafter\def\csname PIasset@primitives/248_06\endcsname#1{\includegraphics[#1]{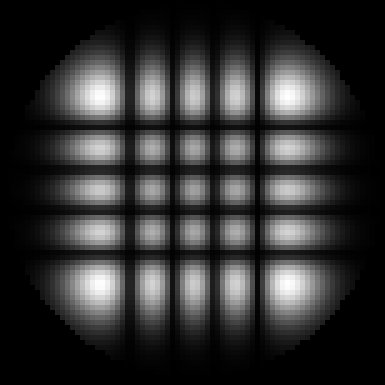}}
\expandafter\def\csname PIasset@primitives/248_07\endcsname#1{\includegraphics[#1]{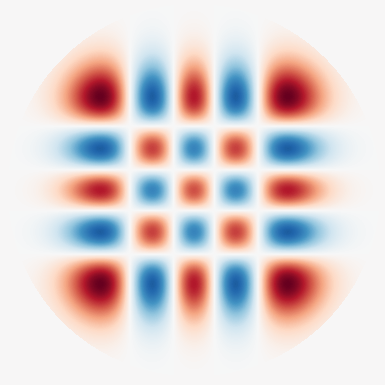}}
\expandafter\def\csname PIasset@primitives/248_08\endcsname#1{\includegraphics[#1]{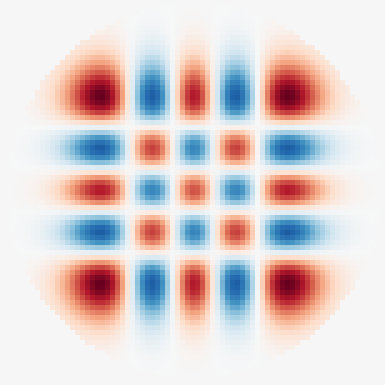}}
\expandafter\def\csname PIasset@primitives/249_01\endcsname#1{\includegraphics[#1]{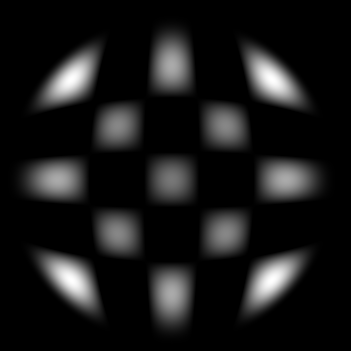}}
\expandafter\def\csname PIasset@primitives/249_02\endcsname#1{\includegraphics[#1]{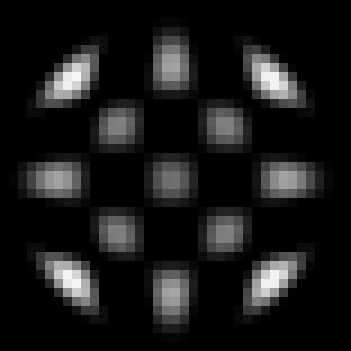}}
\expandafter\def\csname PIasset@primitives/249_03\endcsname#1{\includegraphics[#1]{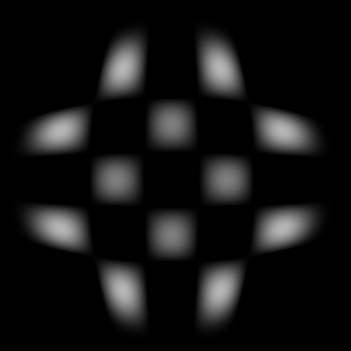}}
\expandafter\def\csname PIasset@primitives/249_04\endcsname#1{\includegraphics[#1]{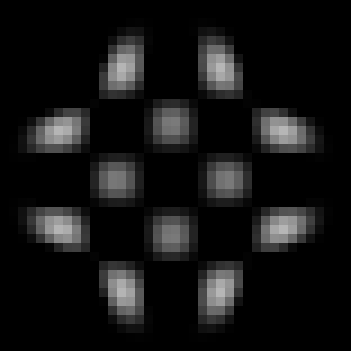}}
\expandafter\def\csname PIasset@primitives/249_05\endcsname#1{\includegraphics[#1]{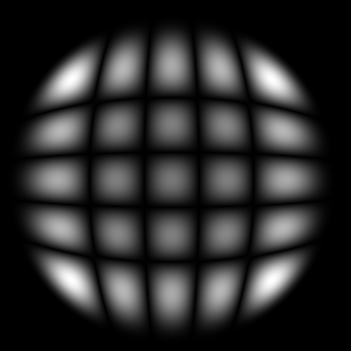}}
\expandafter\def\csname PIasset@primitives/249_06\endcsname#1{\includegraphics[#1]{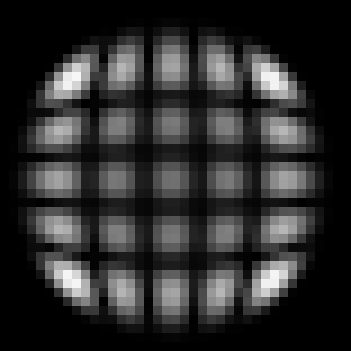}}
\expandafter\def\csname PIasset@primitives/249_07\endcsname#1{\includegraphics[#1]{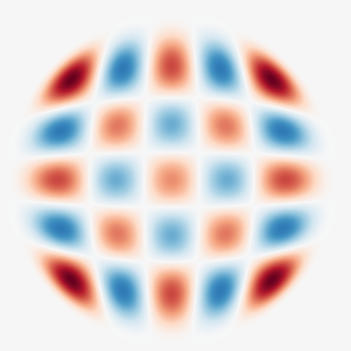}}
\expandafter\def\csname PIasset@primitives/249_08\endcsname#1{\includegraphics[#1]{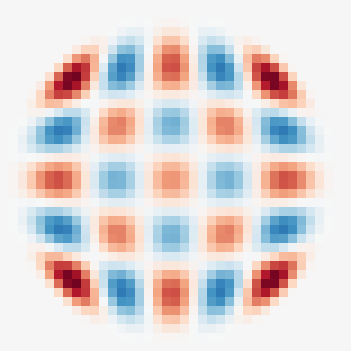}}
\expandafter\def\csname PIasset@primitives/253_01\endcsname#1{\includegraphics[#1]{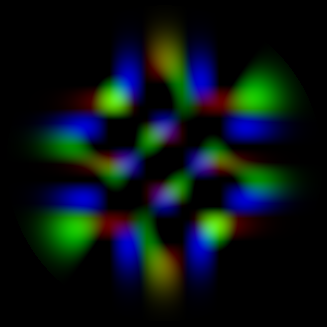}}
\expandafter\def\csname PIasset@primitives/253_02\endcsname#1{\includegraphics[#1]{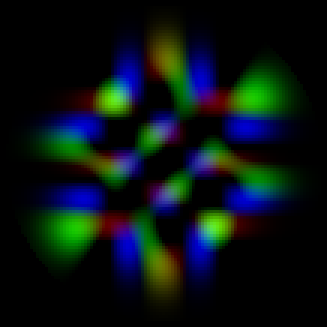}}
\expandafter\def\csname PIasset@primitives/253_03\endcsname#1{\includegraphics[#1]{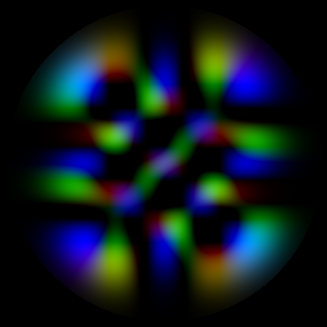}}
\expandafter\def\csname PIasset@primitives/253_04\endcsname#1{\includegraphics[#1]{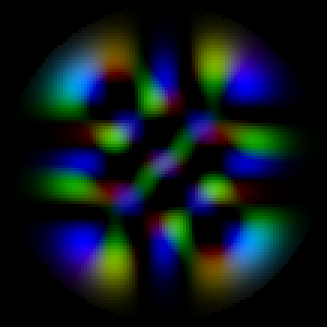}}
\expandafter\def\csname PIasset@primitives/253_05\endcsname#1{\includegraphics[#1]{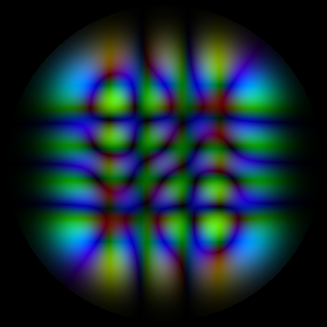}}
\expandafter\def\csname PIasset@primitives/253_06\endcsname#1{\includegraphics[#1]{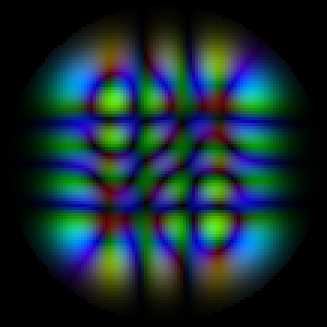}}
\expandafter\def\csname PIasset@primitives/253_07\endcsname#1{\includegraphics[#1]{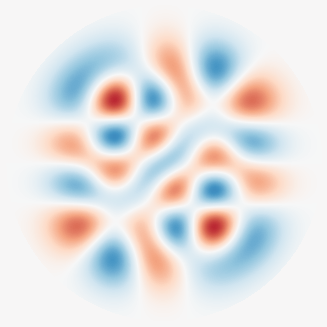}}
\expandafter\def\csname PIasset@primitives/253_08\endcsname#1{\includegraphics[#1]{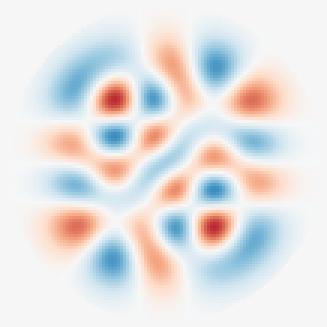}}
\expandafter\def\csname PIasset@primitives/256_01\endcsname#1{\includegraphics[#1]{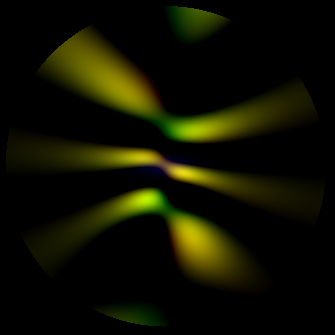}}
\expandafter\def\csname PIasset@primitives/256_02\endcsname#1{\includegraphics[#1]{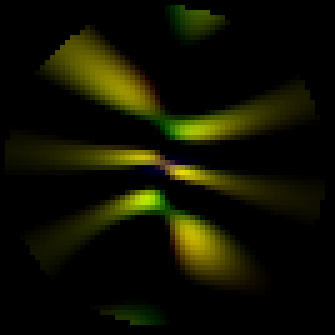}}
\expandafter\def\csname PIasset@primitives/256_03\endcsname#1{\includegraphics[#1]{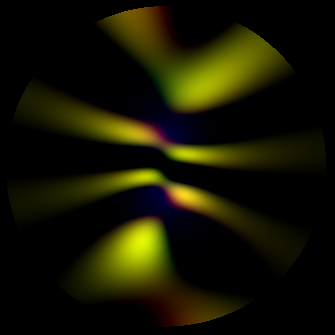}}
\expandafter\def\csname PIasset@primitives/256_04\endcsname#1{\includegraphics[#1]{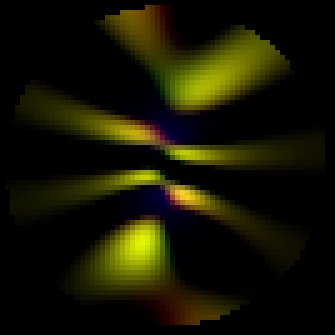}}
\expandafter\def\csname PIasset@primitives/256_05\endcsname#1{\includegraphics[#1]{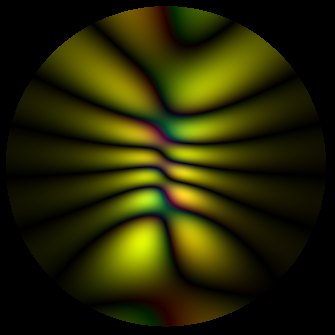}}
\expandafter\def\csname PIasset@primitives/256_06\endcsname#1{\includegraphics[#1]{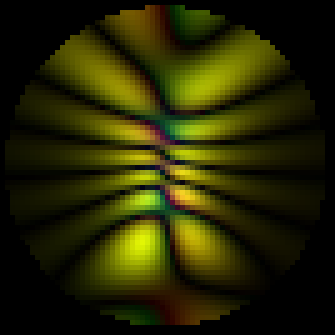}}
\expandafter\def\csname PIasset@primitives/256_07\endcsname#1{\includegraphics[#1]{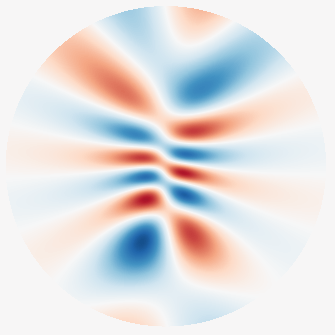}}
\expandafter\def\csname PIasset@primitives/256_08\endcsname#1{\includegraphics[#1]{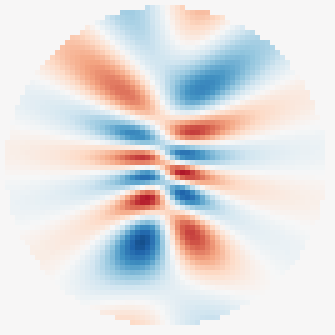}}
\expandafter\def\csname PIasset@reconstruction/0814_80k_gi_error\endcsname#1{\includegraphics[#1]{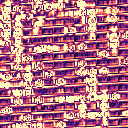}}
\expandafter\def\csname PIasset@reconstruction/0814_80k_gi_rgb\endcsname#1{\includegraphics[#1]{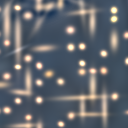}}
\expandafter\def\csname PIasset@reconstruction/0814_80k_gipp_error\endcsname#1{\includegraphics[#1]{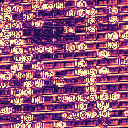}}
\expandafter\def\csname PIasset@reconstruction/0814_80k_gipp_rgb\endcsname#1{\includegraphics[#1]{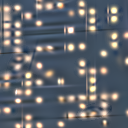}}
\expandafter\def\csname PIasset@reconstruction/0814_80k_gt\endcsname#1{\includegraphics[#1]{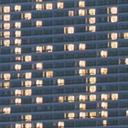}}
\expandafter\def\csname PIasset@reconstruction/0814_80k_lig_error\endcsname#1{\includegraphics[#1]{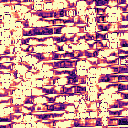}}
\expandafter\def\csname PIasset@reconstruction/0814_80k_lig_rgb\endcsname#1{\includegraphics[#1]{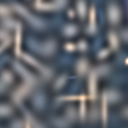}}
\expandafter\def\csname PIasset@reconstruction/0814_80k_location\endcsname#1{\includegraphics[#1]{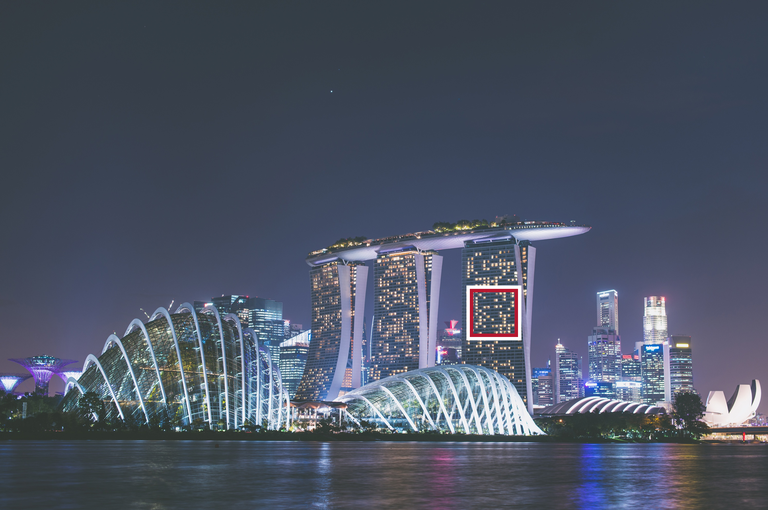}}
\expandafter\def\csname PIasset@reconstruction/0814_80k_pearson_error\endcsname#1{\includegraphics[#1]{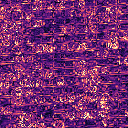}}
\expandafter\def\csname PIasset@reconstruction/0814_80k_pearson_rgb\endcsname#1{\includegraphics[#1]{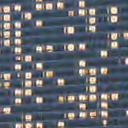}}
\expandafter\def\csname PIasset@reconstruction/0814_80k_wipes_error\endcsname#1{\includegraphics[#1]{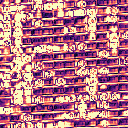}}
\expandafter\def\csname PIasset@reconstruction/0814_80k_wipes_rgb\endcsname#1{\includegraphics[#1]{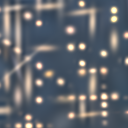}}
\expandafter\def\csname PIasset@reconstruction/0822_gi_error\endcsname#1{\includegraphics[#1]{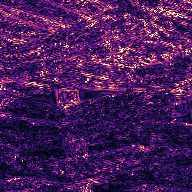}}
\expandafter\def\csname PIasset@reconstruction/0822_gi_rgb\endcsname#1{\includegraphics[#1]{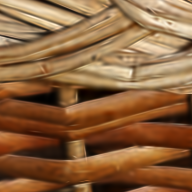}}
\expandafter\def\csname PIasset@reconstruction/0822_gipp_error\endcsname#1{\includegraphics[#1]{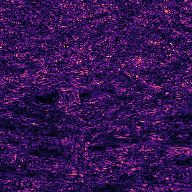}}
\expandafter\def\csname PIasset@reconstruction/0822_gipp_rgb\endcsname#1{\includegraphics[#1]{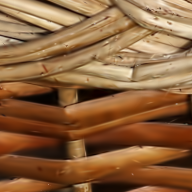}}
\expandafter\def\csname PIasset@reconstruction/0822_gt\endcsname#1{\includegraphics[#1]{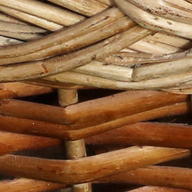}}
\expandafter\def\csname PIasset@reconstruction/0822_lig_error\endcsname#1{\includegraphics[#1]{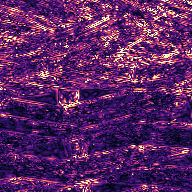}}
\expandafter\def\csname PIasset@reconstruction/0822_lig_rgb\endcsname#1{\includegraphics[#1]{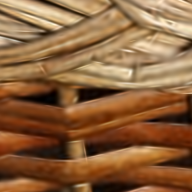}}
\expandafter\def\csname PIasset@reconstruction/0822_location\endcsname#1{\includegraphics[#1]{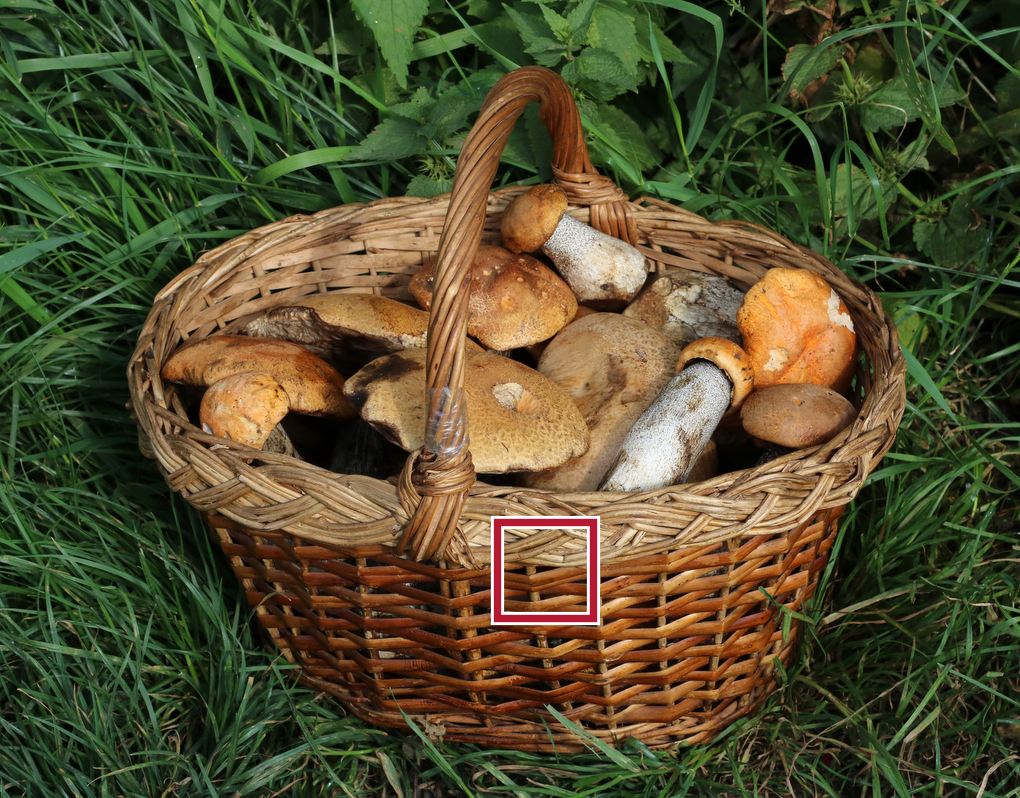}}
\expandafter\def\csname PIasset@reconstruction/0822_pearson_error\endcsname#1{\includegraphics[#1]{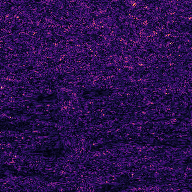}}
\expandafter\def\csname PIasset@reconstruction/0822_pearson_rgb\endcsname#1{\includegraphics[#1]{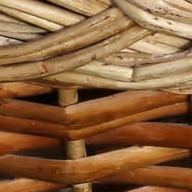}}
\expandafter\def\csname PIasset@reconstruction/0822_wipes_error\endcsname#1{\includegraphics[#1]{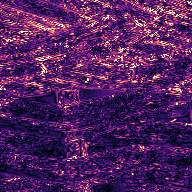}}
\expandafter\def\csname PIasset@reconstruction/0822_wipes_rgb\endcsname#1{\includegraphics[#1]{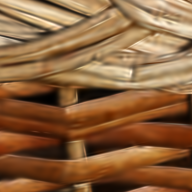}}
\expandafter\def\csname PIasset@reconstruction/0826_400k_gi_error\endcsname#1{\includegraphics[#1]{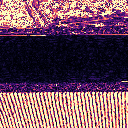}}
\expandafter\def\csname PIasset@reconstruction/0826_400k_gi_rgb\endcsname#1{\includegraphics[#1]{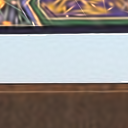}}
\expandafter\def\csname PIasset@reconstruction/0826_400k_gipp_error\endcsname#1{\includegraphics[#1]{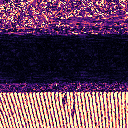}}
\expandafter\def\csname PIasset@reconstruction/0826_400k_gipp_rgb\endcsname#1{\includegraphics[#1]{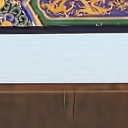}}
\expandafter\def\csname PIasset@reconstruction/0826_400k_gt\endcsname#1{\includegraphics[#1]{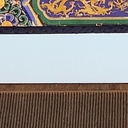}}
\expandafter\def\csname PIasset@reconstruction/0826_400k_lig_error\endcsname#1{\includegraphics[#1]{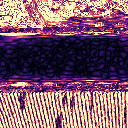}}
\expandafter\def\csname PIasset@reconstruction/0826_400k_lig_rgb\endcsname#1{\includegraphics[#1]{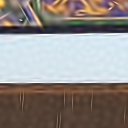}}
\expandafter\def\csname PIasset@reconstruction/0826_400k_location\endcsname#1{\includegraphics[#1]{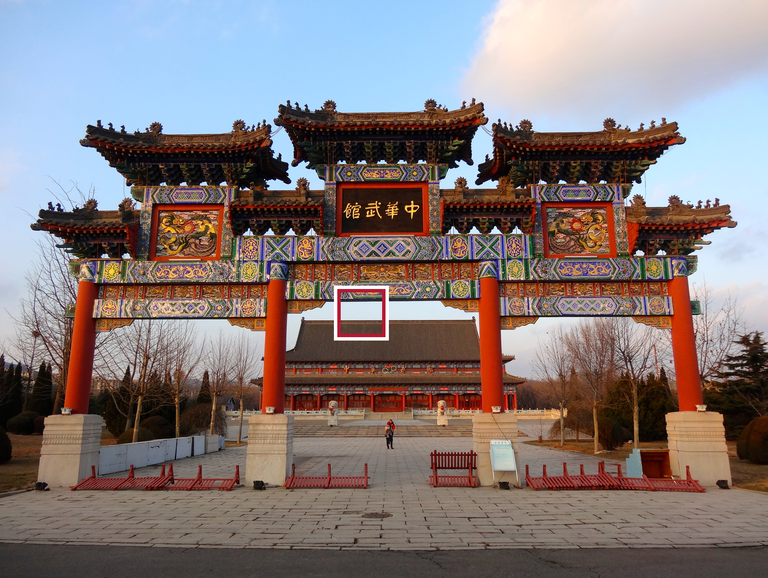}}
\expandafter\def\csname PIasset@reconstruction/0826_400k_pearson_error\endcsname#1{\includegraphics[#1]{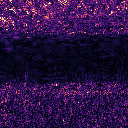}}
\expandafter\def\csname PIasset@reconstruction/0826_400k_pearson_rgb\endcsname#1{\includegraphics[#1]{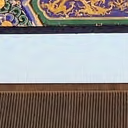}}
\expandafter\def\csname PIasset@reconstruction/0826_400k_wipes_error\endcsname#1{\includegraphics[#1]{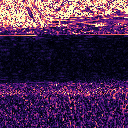}}
\expandafter\def\csname PIasset@reconstruction/0826_400k_wipes_rgb\endcsname#1{\includegraphics[#1]{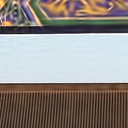}}
\expandafter\def\csname PIasset@reconstruction/0856_gi_error\endcsname#1{\includegraphics[#1]{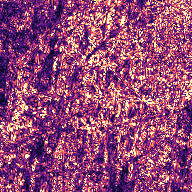}}
\expandafter\def\csname PIasset@reconstruction/0856_gi_rgb\endcsname#1{\includegraphics[#1]{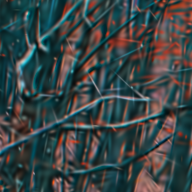}}
\expandafter\def\csname PIasset@reconstruction/0856_gipp_error\endcsname#1{\includegraphics[#1]{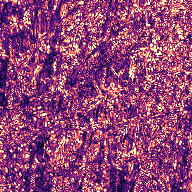}}
\expandafter\def\csname PIasset@reconstruction/0856_gipp_rgb\endcsname#1{\includegraphics[#1]{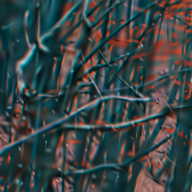}}
\expandafter\def\csname PIasset@reconstruction/0856_gt\endcsname#1{\includegraphics[#1]{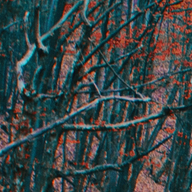}}
\expandafter\def\csname PIasset@reconstruction/0856_lig_error\endcsname#1{\includegraphics[#1]{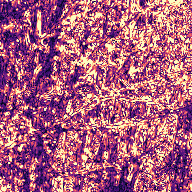}}
\expandafter\def\csname PIasset@reconstruction/0856_lig_rgb\endcsname#1{\includegraphics[#1]{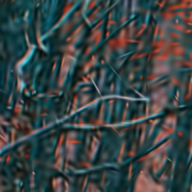}}
\expandafter\def\csname PIasset@reconstruction/0856_location\endcsname#1{\includegraphics[#1]{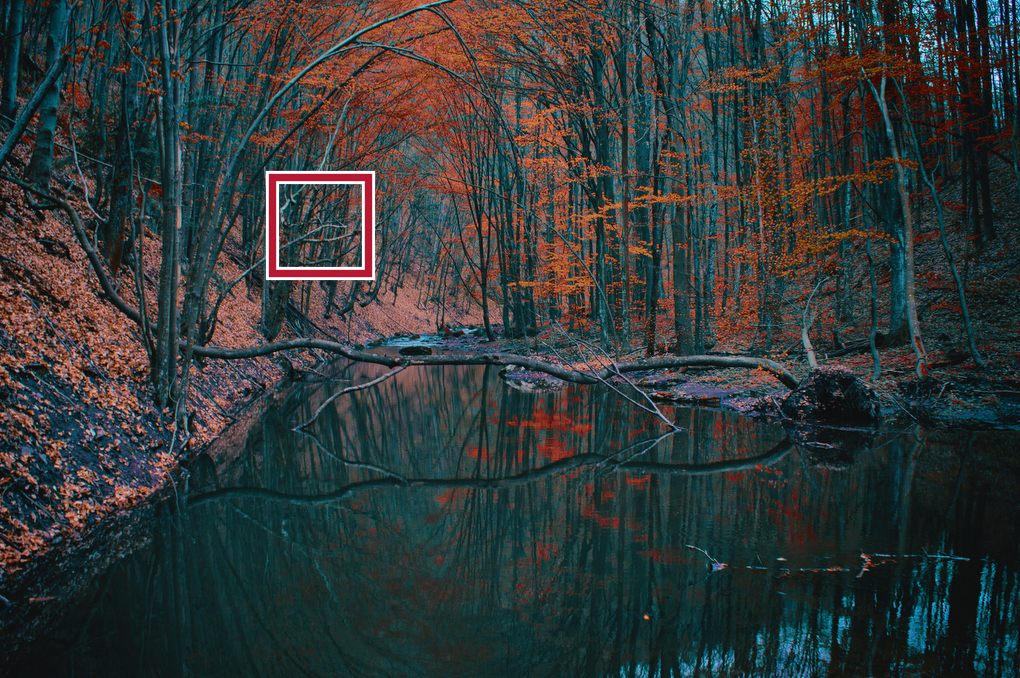}}
\expandafter\def\csname PIasset@reconstruction/0856_pearson_error\endcsname#1{\includegraphics[#1]{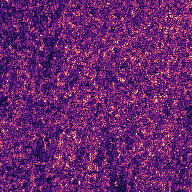}}
\expandafter\def\csname PIasset@reconstruction/0856_pearson_rgb\endcsname#1{\includegraphics[#1]{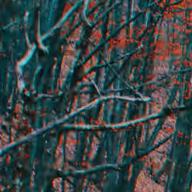}}
\expandafter\def\csname PIasset@reconstruction/0856_wipes_error\endcsname#1{\includegraphics[#1]{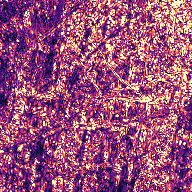}}
\expandafter\def\csname PIasset@reconstruction/0856_wipes_rgb\endcsname#1{\includegraphics[#1]{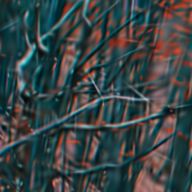}}
\expandafter\def\csname PIasset@reconstruction/0869_400k_gi_error\endcsname#1{\includegraphics[#1]{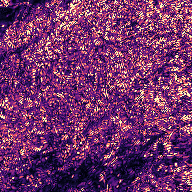}}
\expandafter\def\csname PIasset@reconstruction/0869_400k_gi_rgb\endcsname#1{\includegraphics[#1]{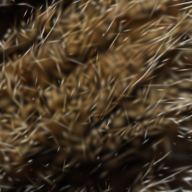}}
\expandafter\def\csname PIasset@reconstruction/0869_400k_gipp_error\endcsname#1{\includegraphics[#1]{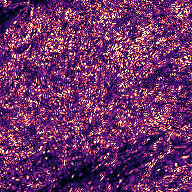}}
\expandafter\def\csname PIasset@reconstruction/0869_400k_gipp_rgb\endcsname#1{\includegraphics[#1]{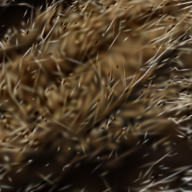}}
\expandafter\def\csname PIasset@reconstruction/0869_400k_gt\endcsname#1{\includegraphics[#1]{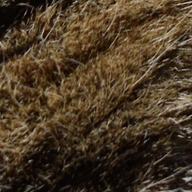}}
\expandafter\def\csname PIasset@reconstruction/0869_400k_lig_error\endcsname#1{\includegraphics[#1]{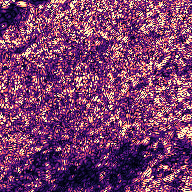}}
\expandafter\def\csname PIasset@reconstruction/0869_400k_lig_rgb\endcsname#1{\includegraphics[#1]{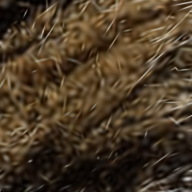}}
\expandafter\def\csname PIasset@reconstruction/0869_400k_location\endcsname#1{\includegraphics[#1]{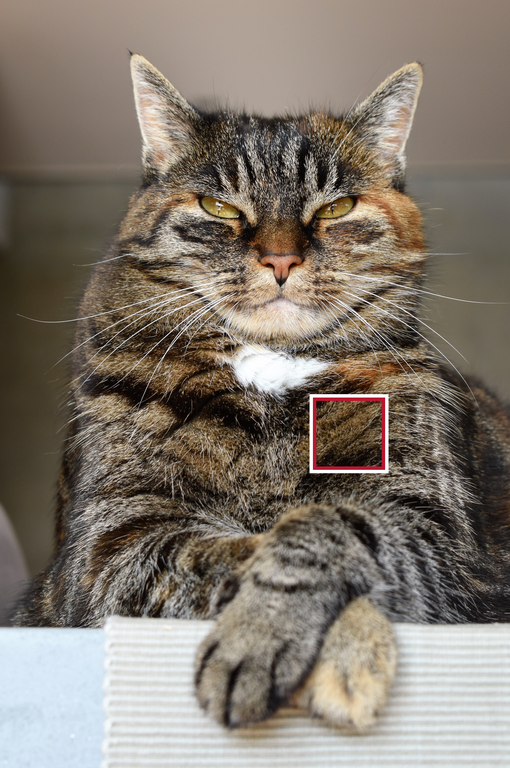}}
\expandafter\def\csname PIasset@reconstruction/0869_400k_pearson_error\endcsname#1{\includegraphics[#1]{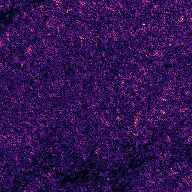}}
\expandafter\def\csname PIasset@reconstruction/0869_400k_pearson_rgb\endcsname#1{\includegraphics[#1]{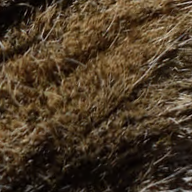}}
\expandafter\def\csname PIasset@reconstruction/0869_400k_wipes_error\endcsname#1{\includegraphics[#1]{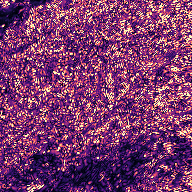}}
\expandafter\def\csname PIasset@reconstruction/0869_400k_wipes_rgb\endcsname#1{\includegraphics[#1]{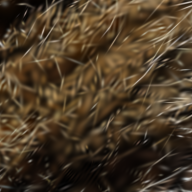}}
\expandafter\def\csname PIasset@reconstruction/0873_80k_gi_error\endcsname#1{\includegraphics[#1]{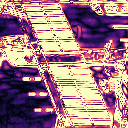}}
\expandafter\def\csname PIasset@reconstruction/0873_80k_gi_rgb\endcsname#1{\includegraphics[#1]{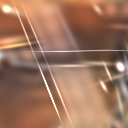}}
\expandafter\def\csname PIasset@reconstruction/0873_80k_gipp_error\endcsname#1{\includegraphics[#1]{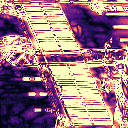}}
\expandafter\def\csname PIasset@reconstruction/0873_80k_gipp_rgb\endcsname#1{\includegraphics[#1]{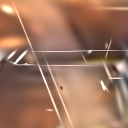}}
\expandafter\def\csname PIasset@reconstruction/0873_80k_gt\endcsname#1{\includegraphics[#1]{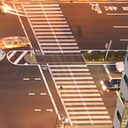}}
\expandafter\def\csname PIasset@reconstruction/0873_80k_lig_error\endcsname#1{\includegraphics[#1]{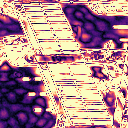}}
\expandafter\def\csname PIasset@reconstruction/0873_80k_lig_rgb\endcsname#1{\includegraphics[#1]{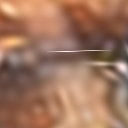}}
\expandafter\def\csname PIasset@reconstruction/0873_80k_location\endcsname#1{\includegraphics[#1]{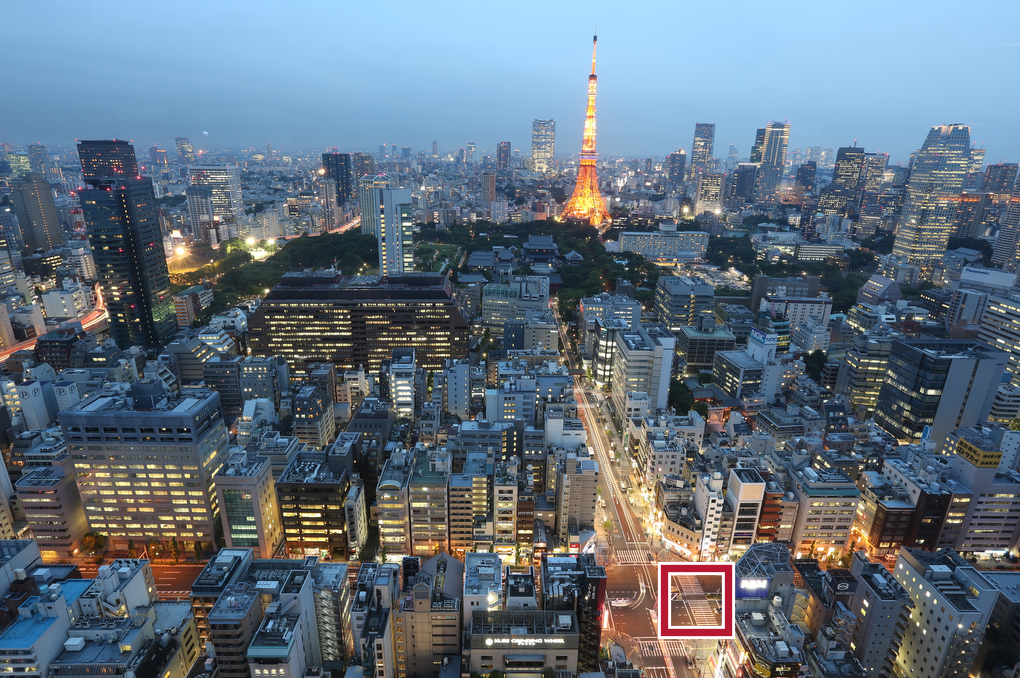}}
\expandafter\def\csname PIasset@reconstruction/0873_80k_pearson_error\endcsname#1{\includegraphics[#1]{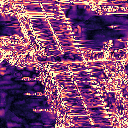}}
\expandafter\def\csname PIasset@reconstruction/0873_80k_pearson_rgb\endcsname#1{\includegraphics[#1]{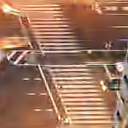}}
\expandafter\def\csname PIasset@reconstruction/0873_80k_wipes_error\endcsname#1{\includegraphics[#1]{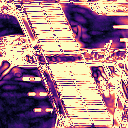}}
\expandafter\def\csname PIasset@reconstruction/0873_80k_wipes_rgb\endcsname#1{\includegraphics[#1]{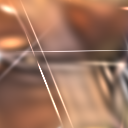}}
\expandafter\def\csname PIasset@reconstruction/0879_80k_gi_error\endcsname#1{\includegraphics[#1]{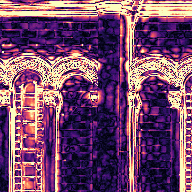}}
\expandafter\def\csname PIasset@reconstruction/0879_80k_gi_rgb\endcsname#1{\includegraphics[#1]{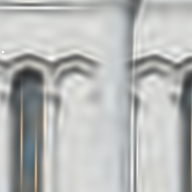}}
\expandafter\def\csname PIasset@reconstruction/0879_80k_gipp_error\endcsname#1{\includegraphics[#1]{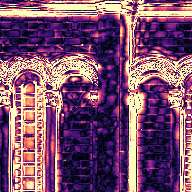}}
\expandafter\def\csname PIasset@reconstruction/0879_80k_gipp_rgb\endcsname#1{\includegraphics[#1]{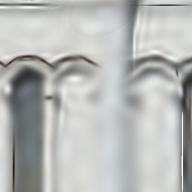}}
\expandafter\def\csname PIasset@reconstruction/0879_80k_gt\endcsname#1{\includegraphics[#1]{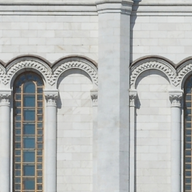}}
\expandafter\def\csname PIasset@reconstruction/0879_80k_lig_error\endcsname#1{\includegraphics[#1]{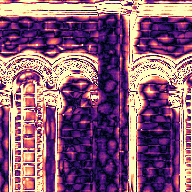}}
\expandafter\def\csname PIasset@reconstruction/0879_80k_lig_rgb\endcsname#1{\includegraphics[#1]{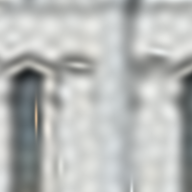}}
\expandafter\def\csname PIasset@reconstruction/0879_80k_location\endcsname#1{\includegraphics[#1]{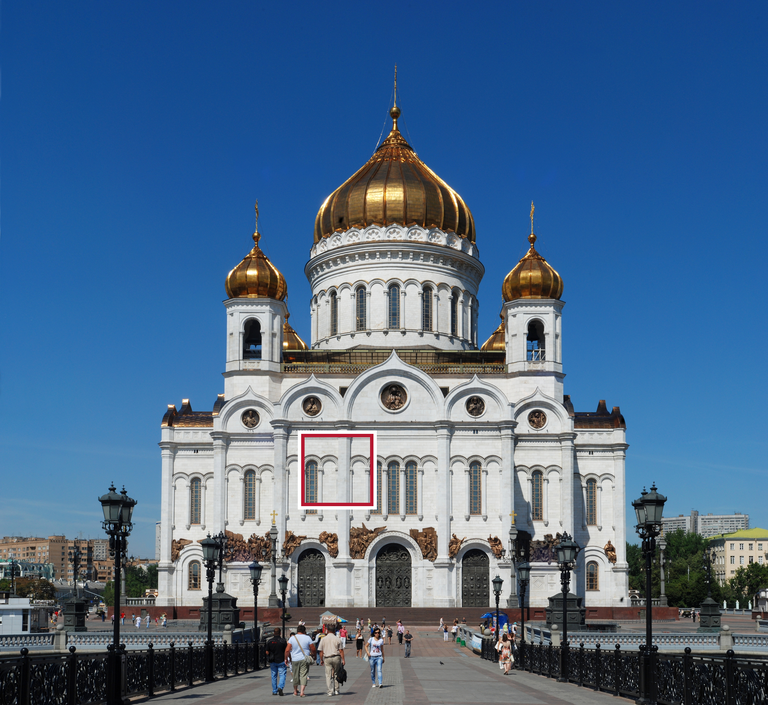}}
\expandafter\def\csname PIasset@reconstruction/0879_80k_pearson_error\endcsname#1{\includegraphics[#1]{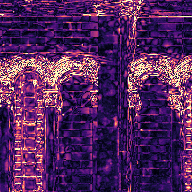}}
\expandafter\def\csname PIasset@reconstruction/0879_80k_pearson_rgb\endcsname#1{\includegraphics[#1]{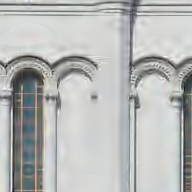}}
\expandafter\def\csname PIasset@reconstruction/0879_80k_wipes_error\endcsname#1{\includegraphics[#1]{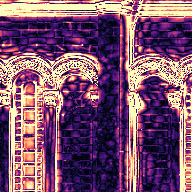}}
\expandafter\def\csname PIasset@reconstruction/0879_80k_wipes_rgb\endcsname#1{\includegraphics[#1]{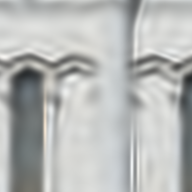}}
\expandafter\def\csname PIasset@reconstruction/0880_80k_gi_error\endcsname#1{\includegraphics[#1]{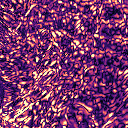}}
\expandafter\def\csname PIasset@reconstruction/0880_80k_gi_rgb\endcsname#1{\includegraphics[#1]{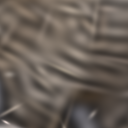}}
\expandafter\def\csname PIasset@reconstruction/0880_80k_gipp_error\endcsname#1{\includegraphics[#1]{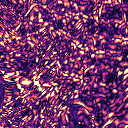}}
\expandafter\def\csname PIasset@reconstruction/0880_80k_gipp_rgb\endcsname#1{\includegraphics[#1]{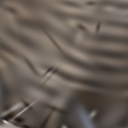}}
\expandafter\def\csname PIasset@reconstruction/0880_80k_gt\endcsname#1{\includegraphics[#1]{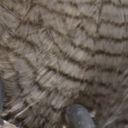}}
\expandafter\def\csname PIasset@reconstruction/0880_80k_lig_error\endcsname#1{\includegraphics[#1]{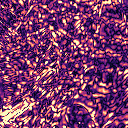}}
\expandafter\def\csname PIasset@reconstruction/0880_80k_lig_rgb\endcsname#1{\includegraphics[#1]{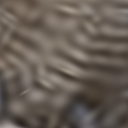}}
\expandafter\def\csname PIasset@reconstruction/0880_80k_location\endcsname#1{\includegraphics[#1]{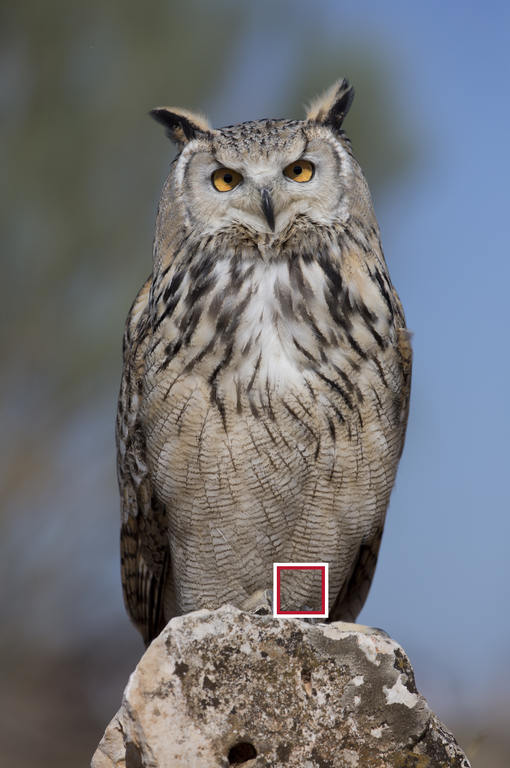}}
\expandafter\def\csname PIasset@reconstruction/0880_80k_pearson_error\endcsname#1{\includegraphics[#1]{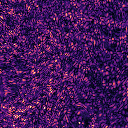}}
\expandafter\def\csname PIasset@reconstruction/0880_80k_pearson_rgb\endcsname#1{\includegraphics[#1]{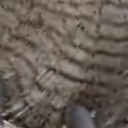}}
\expandafter\def\csname PIasset@reconstruction/0880_80k_wipes_error\endcsname#1{\includegraphics[#1]{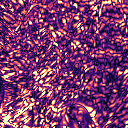}}
\expandafter\def\csname PIasset@reconstruction/0880_80k_wipes_rgb\endcsname#1{\includegraphics[#1]{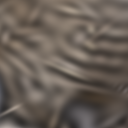}}
\expandafter\def\csname PIasset@reconstruction/0882_80k_gi_error\endcsname#1{\includegraphics[#1]{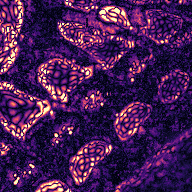}}
\expandafter\def\csname PIasset@reconstruction/0882_80k_gi_rgb\endcsname#1{\includegraphics[#1]{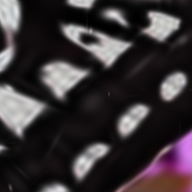}}
\expandafter\def\csname PIasset@reconstruction/0882_80k_gipp_error\endcsname#1{\includegraphics[#1]{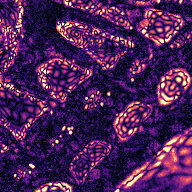}}
\expandafter\def\csname PIasset@reconstruction/0882_80k_gipp_rgb\endcsname#1{\includegraphics[#1]{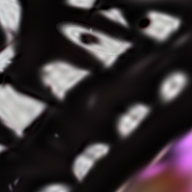}}
\expandafter\def\csname PIasset@reconstruction/0882_80k_gt\endcsname#1{\includegraphics[#1]{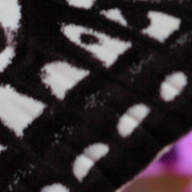}}
\expandafter\def\csname PIasset@reconstruction/0882_80k_lig_error\endcsname#1{\includegraphics[#1]{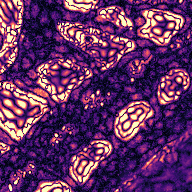}}
\expandafter\def\csname PIasset@reconstruction/0882_80k_lig_rgb\endcsname#1{\includegraphics[#1]{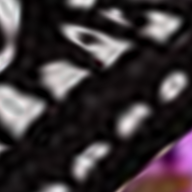}}
\expandafter\def\csname PIasset@reconstruction/0882_80k_location\endcsname#1{\includegraphics[#1]{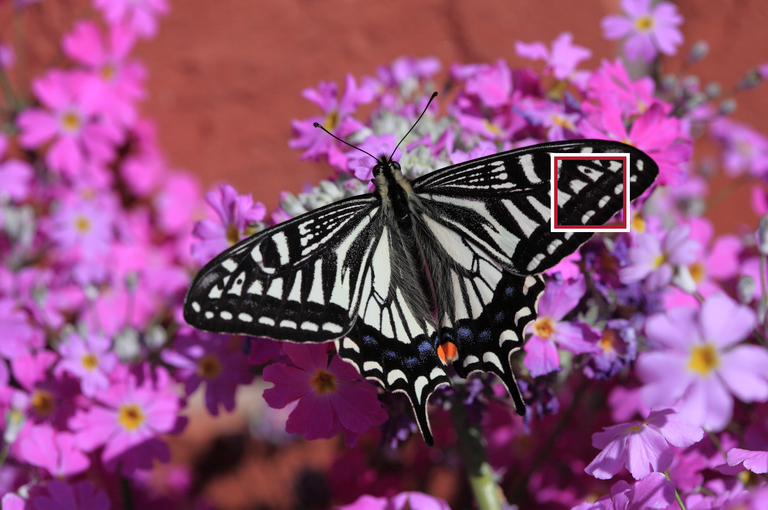}}
\expandafter\def\csname PIasset@reconstruction/0882_80k_pearson_error\endcsname#1{\includegraphics[#1]{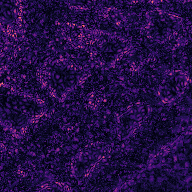}}
\expandafter\def\csname PIasset@reconstruction/0882_80k_pearson_rgb\endcsname#1{\includegraphics[#1]{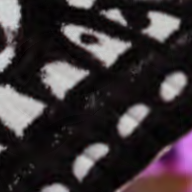}}
\expandafter\def\csname PIasset@reconstruction/0882_80k_wipes_error\endcsname#1{\includegraphics[#1]{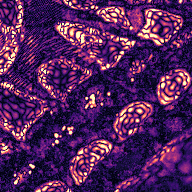}}
\expandafter\def\csname PIasset@reconstruction/0882_80k_wipes_rgb\endcsname#1{\includegraphics[#1]{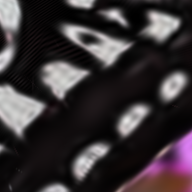}}
\expandafter\def\csname PIasset@reconstruction/kodim04_80k_gi_error\endcsname#1{\includegraphics[#1]{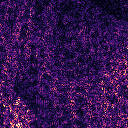}}
\expandafter\def\csname PIasset@reconstruction/kodim04_80k_gi_rgb\endcsname#1{\includegraphics[#1]{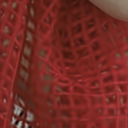}}
\expandafter\def\csname PIasset@reconstruction/kodim04_80k_gipp_error\endcsname#1{\includegraphics[#1]{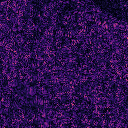}}
\expandafter\def\csname PIasset@reconstruction/kodim04_80k_gipp_rgb\endcsname#1{\includegraphics[#1]{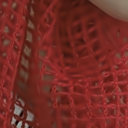}}
\expandafter\def\csname PIasset@reconstruction/kodim04_80k_gt\endcsname#1{\includegraphics[#1]{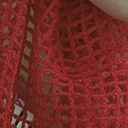}}
\expandafter\def\csname PIasset@reconstruction/kodim04_80k_lig_error\endcsname#1{\includegraphics[#1]{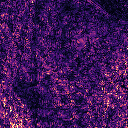}}
\expandafter\def\csname PIasset@reconstruction/kodim04_80k_lig_rgb\endcsname#1{\includegraphics[#1]{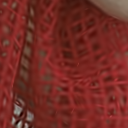}}
\expandafter\def\csname PIasset@reconstruction/kodim04_80k_location\endcsname#1{\includegraphics[#1]{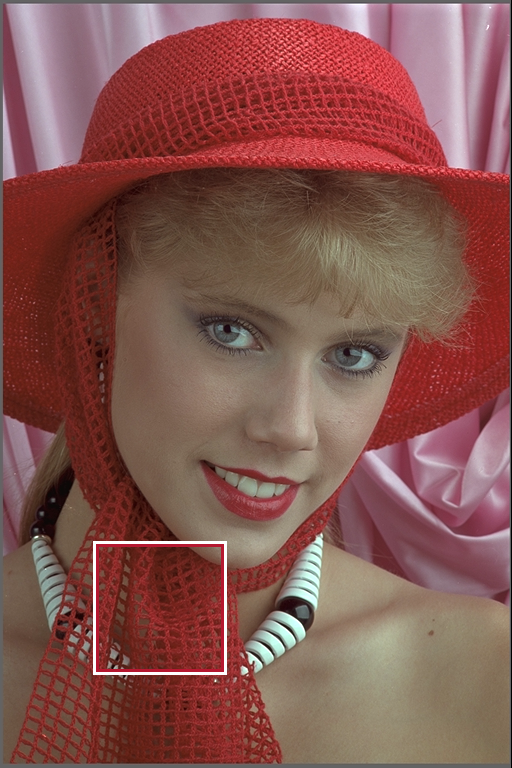}}
\expandafter\def\csname PIasset@reconstruction/kodim04_80k_pearson_error\endcsname#1{\includegraphics[#1]{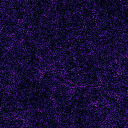}}
\expandafter\def\csname PIasset@reconstruction/kodim04_80k_pearson_rgb\endcsname#1{\includegraphics[#1]{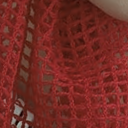}}
\expandafter\def\csname PIasset@reconstruction/kodim04_80k_wipes_error\endcsname#1{\includegraphics[#1]{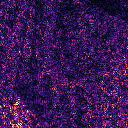}}
\expandafter\def\csname PIasset@reconstruction/kodim04_80k_wipes_rgb\endcsname#1{\includegraphics[#1]{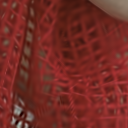}}
\expandafter\def\csname PIasset@reconstruction/kodim08_gi_error\endcsname#1{\includegraphics[#1]{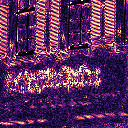}}
\expandafter\def\csname PIasset@reconstruction/kodim08_gi_rgb\endcsname#1{\includegraphics[#1]{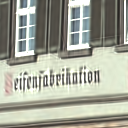}}
\expandafter\def\csname PIasset@reconstruction/kodim08_gipp_error\endcsname#1{\includegraphics[#1]{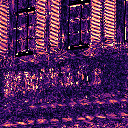}}
\expandafter\def\csname PIasset@reconstruction/kodim08_gipp_rgb\endcsname#1{\includegraphics[#1]{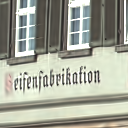}}
\expandafter\def\csname PIasset@reconstruction/kodim08_gt\endcsname#1{\includegraphics[#1]{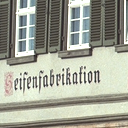}}
\expandafter\def\csname PIasset@reconstruction/kodim08_lig_error\endcsname#1{\includegraphics[#1]{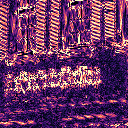}}
\expandafter\def\csname PIasset@reconstruction/kodim08_lig_rgb\endcsname#1{\includegraphics[#1]{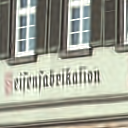}}
\expandafter\def\csname PIasset@reconstruction/kodim08_location\endcsname#1{\includegraphics[#1]{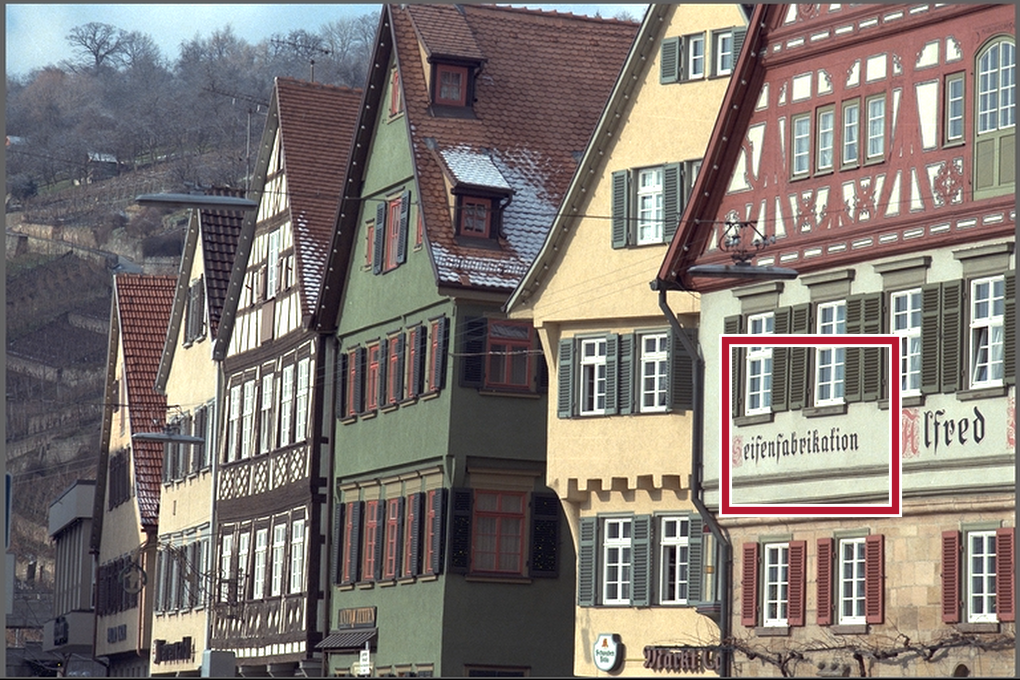}}
\expandafter\def\csname PIasset@reconstruction/kodim08_pearson_error\endcsname#1{\includegraphics[#1]{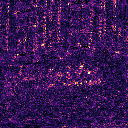}}
\expandafter\def\csname PIasset@reconstruction/kodim08_pearson_rgb\endcsname#1{\includegraphics[#1]{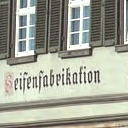}}
\expandafter\def\csname PIasset@reconstruction/kodim08_wipes_error\endcsname#1{\includegraphics[#1]{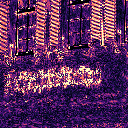}}
\expandafter\def\csname PIasset@reconstruction/kodim08_wipes_rgb\endcsname#1{\includegraphics[#1]{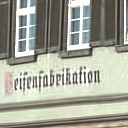}}
\expandafter\def\csname PIasset@reconstruction/kodim16_40k_gi_error\endcsname#1{\includegraphics[#1]{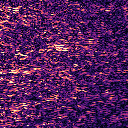}}
\expandafter\def\csname PIasset@reconstruction/kodim16_40k_gi_rgb\endcsname#1{\includegraphics[#1]{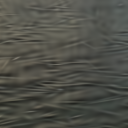}}
\expandafter\def\csname PIasset@reconstruction/kodim16_40k_gipp_error\endcsname#1{\includegraphics[#1]{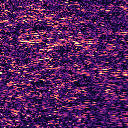}}
\expandafter\def\csname PIasset@reconstruction/kodim16_40k_gipp_rgb\endcsname#1{\includegraphics[#1]{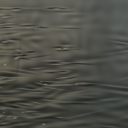}}
\expandafter\def\csname PIasset@reconstruction/kodim16_40k_gt\endcsname#1{\includegraphics[#1]{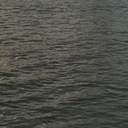}}
\expandafter\def\csname PIasset@reconstruction/kodim16_40k_lig_error\endcsname#1{\includegraphics[#1]{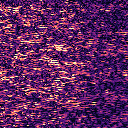}}
\expandafter\def\csname PIasset@reconstruction/kodim16_40k_lig_rgb\endcsname#1{\includegraphics[#1]{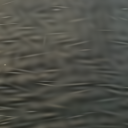}}
\expandafter\def\csname PIasset@reconstruction/kodim16_40k_location\endcsname#1{\includegraphics[#1]{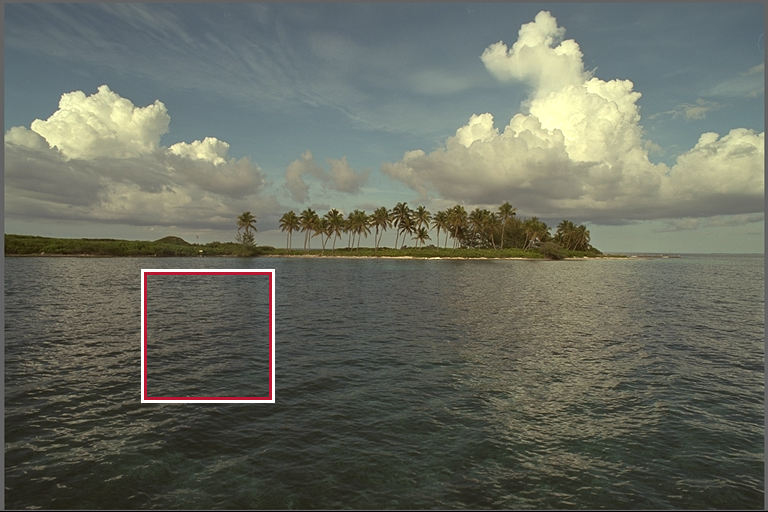}}
\expandafter\def\csname PIasset@reconstruction/kodim16_40k_pearson_error\endcsname#1{\includegraphics[#1]{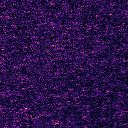}}
\expandafter\def\csname PIasset@reconstruction/kodim16_40k_pearson_rgb\endcsname#1{\includegraphics[#1]{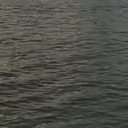}}
\expandafter\def\csname PIasset@reconstruction/kodim16_40k_wipes_error\endcsname#1{\includegraphics[#1]{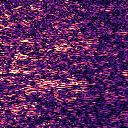}}
\expandafter\def\csname PIasset@reconstruction/kodim16_40k_wipes_rgb\endcsname#1{\includegraphics[#1]{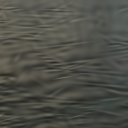}}
\expandafter\def\csname PIasset@reconstruction/kodim18_80k_gi_error\endcsname#1{\includegraphics[#1]{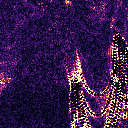}}
\expandafter\def\csname PIasset@reconstruction/kodim18_80k_gi_rgb\endcsname#1{\includegraphics[#1]{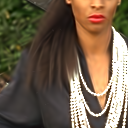}}
\expandafter\def\csname PIasset@reconstruction/kodim18_80k_gipp_error\endcsname#1{\includegraphics[#1]{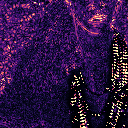}}
\expandafter\def\csname PIasset@reconstruction/kodim18_80k_gipp_rgb\endcsname#1{\includegraphics[#1]{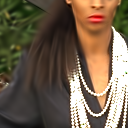}}
\expandafter\def\csname PIasset@reconstruction/kodim18_80k_gt\endcsname#1{\includegraphics[#1]{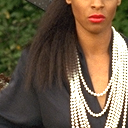}}
\expandafter\def\csname PIasset@reconstruction/kodim18_80k_lig_error\endcsname#1{\includegraphics[#1]{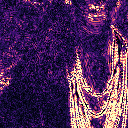}}
\expandafter\def\csname PIasset@reconstruction/kodim18_80k_lig_rgb\endcsname#1{\includegraphics[#1]{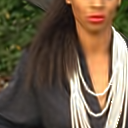}}
\expandafter\def\csname PIasset@reconstruction/kodim18_80k_location\endcsname#1{\includegraphics[#1]{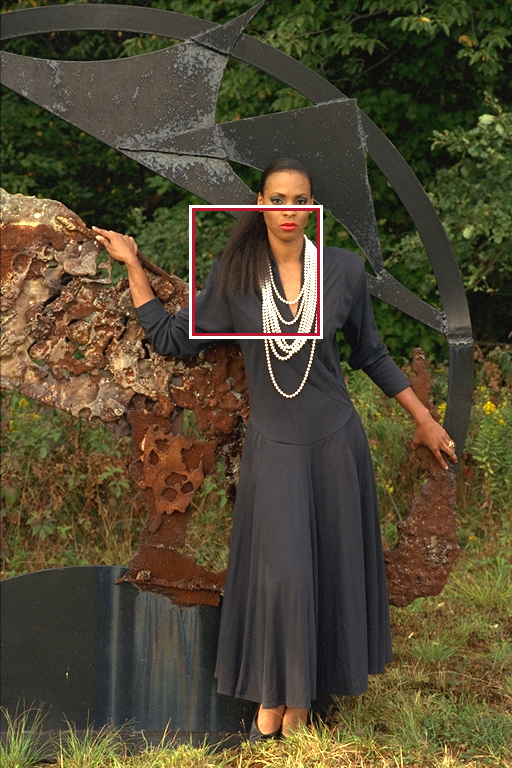}}
\expandafter\def\csname PIasset@reconstruction/kodim18_80k_pearson_error\endcsname#1{\includegraphics[#1]{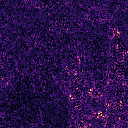}}
\expandafter\def\csname PIasset@reconstruction/kodim18_80k_pearson_rgb\endcsname#1{\includegraphics[#1]{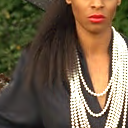}}
\expandafter\def\csname PIasset@reconstruction/kodim18_80k_wipes_error\endcsname#1{\includegraphics[#1]{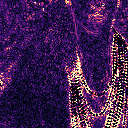}}
\expandafter\def\csname PIasset@reconstruction/kodim18_80k_wipes_rgb\endcsname#1{\includegraphics[#1]{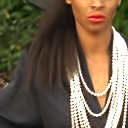}}
\expandafter\def\csname PIasset@reconstruction/kodim24_80k_gi_error\endcsname#1{\includegraphics[#1]{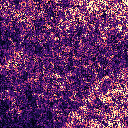}}
\expandafter\def\csname PIasset@reconstruction/kodim24_80k_gi_rgb\endcsname#1{\includegraphics[#1]{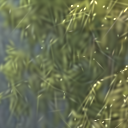}}
\expandafter\def\csname PIasset@reconstruction/kodim24_80k_gipp_error\endcsname#1{\includegraphics[#1]{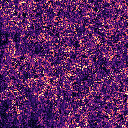}}
\expandafter\def\csname PIasset@reconstruction/kodim24_80k_gipp_rgb\endcsname#1{\includegraphics[#1]{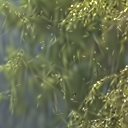}}
\expandafter\def\csname PIasset@reconstruction/kodim24_80k_gt\endcsname#1{\includegraphics[#1]{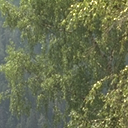}}
\expandafter\def\csname PIasset@reconstruction/kodim24_80k_lig_error\endcsname#1{\includegraphics[#1]{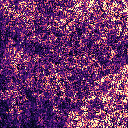}}
\expandafter\def\csname PIasset@reconstruction/kodim24_80k_lig_rgb\endcsname#1{\includegraphics[#1]{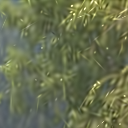}}
\expandafter\def\csname PIasset@reconstruction/kodim24_80k_location\endcsname#1{\includegraphics[#1]{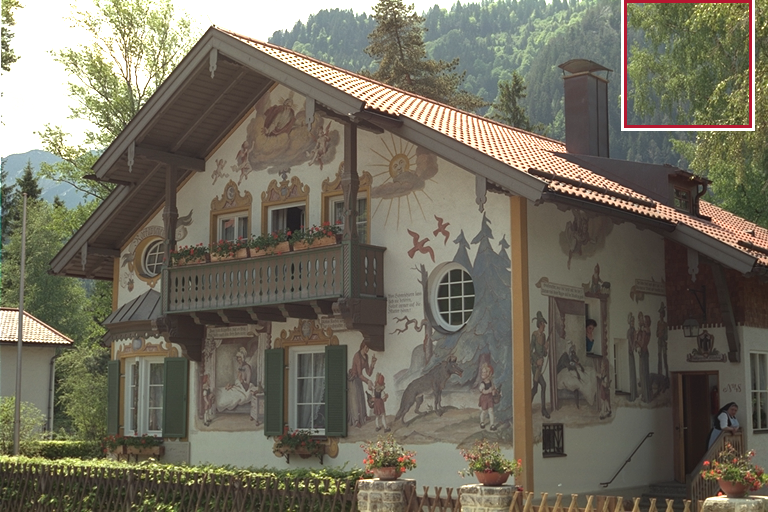}}
\expandafter\def\csname PIasset@reconstruction/kodim24_80k_pearson_error\endcsname#1{\includegraphics[#1]{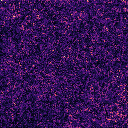}}
\expandafter\def\csname PIasset@reconstruction/kodim24_80k_pearson_rgb\endcsname#1{\includegraphics[#1]{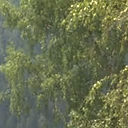}}
\expandafter\def\csname PIasset@reconstruction/kodim24_80k_wipes_error\endcsname#1{\includegraphics[#1]{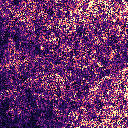}}
\expandafter\def\csname PIasset@reconstruction/kodim24_80k_wipes_rgb\endcsname#1{\includegraphics[#1]{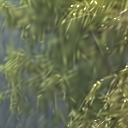}}
\expandafter\def\csname PIasset@signed\endcsname#1{\includegraphics[#1]{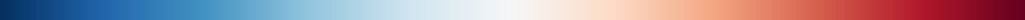}}
\expandafter\def\csname PIasset@teaser/1_continuous\endcsname#1{\includegraphics[#1]{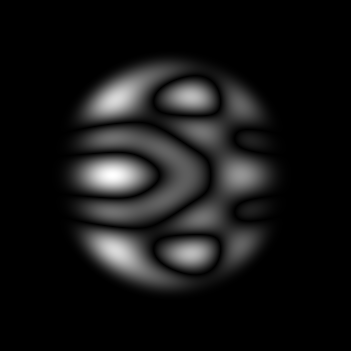}}
\expandafter\def\csname PIasset@teaser/1_sampled\endcsname#1{\includegraphics[#1]{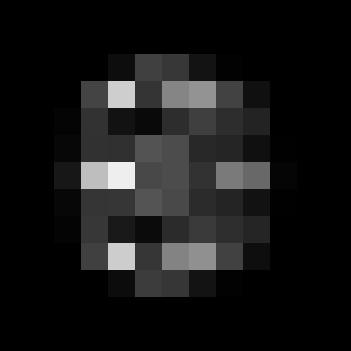}}
\expandafter\def\csname PIasset@teaser/2_continuous\endcsname#1{\includegraphics[#1]{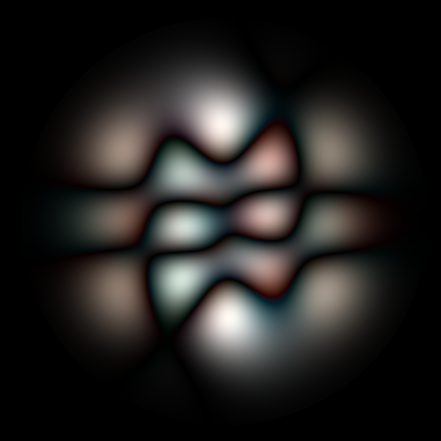}}
\expandafter\def\csname PIasset@teaser/2_sampled\endcsname#1{\includegraphics[#1]{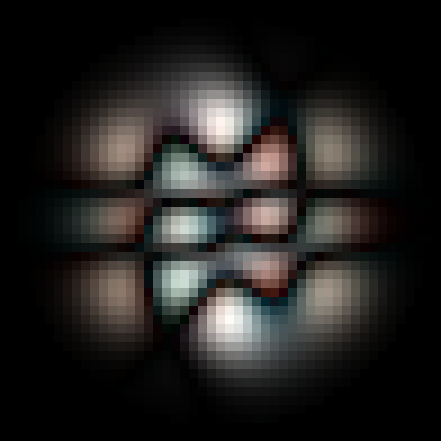}}
\expandafter\def\csname PIasset@teaser/3_continuous\endcsname#1{\includegraphics[#1]{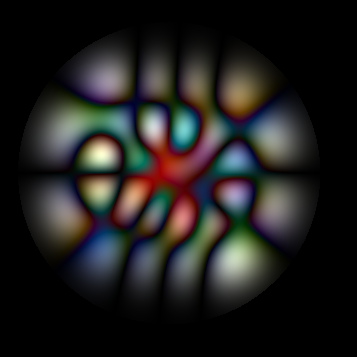}}
\expandafter\def\csname PIasset@teaser/3_sampled\endcsname#1{\includegraphics[#1]{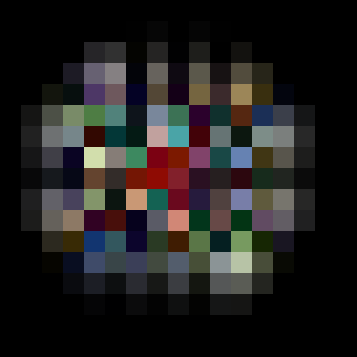}}
\expandafter\def\csname PIasset@teaser/4_continuous\endcsname#1{\includegraphics[#1]{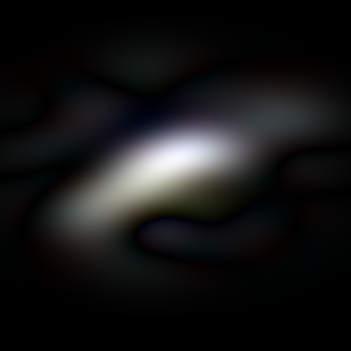}}
\expandafter\def\csname PIasset@teaser/4_sampled\endcsname#1{\includegraphics[#1]{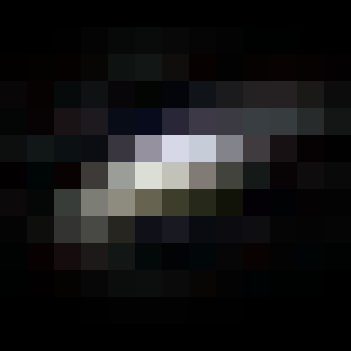}}
\expandafter\def\csname PIasset@teaser/5_continuous\endcsname#1{\includegraphics[#1]{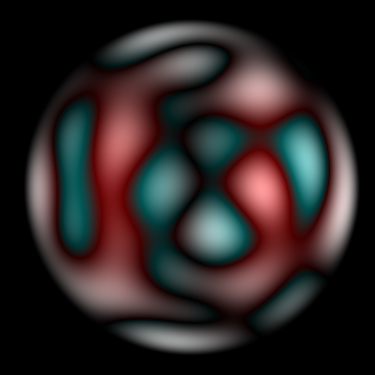}}
\expandafter\def\csname PIasset@teaser/5_sampled\endcsname#1{\includegraphics[#1]{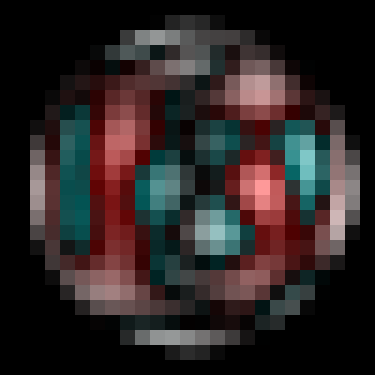}}
\expandafter\def\csname PIasset@teaser/6_continuous\endcsname#1{\includegraphics[#1]{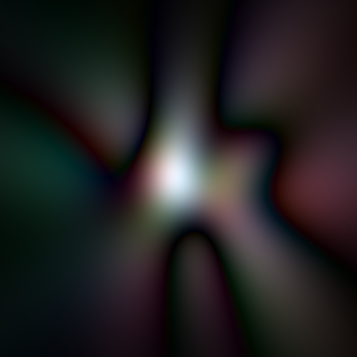}}
\expandafter\def\csname PIasset@teaser/6_sampled\endcsname#1{\includegraphics[#1]{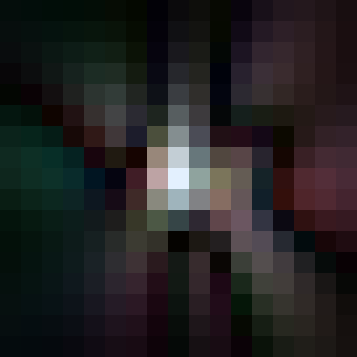}}
\expandafter\def\csname PIasset@teaser/context\endcsname#1{\includegraphics[#1]{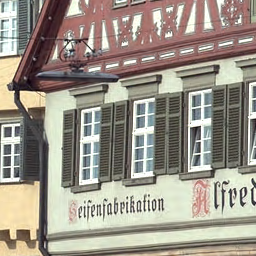}}
\newcommand{\PIimg}[2]{\PIgraphic{width=#1}{#2}}
\newcommand{\PIcell}[2]{\raisebox{-.5\height}{\PIimg{#1}{#2}}}
\newcommand{\PIgram}[3][PIrust]{%
  \begin{tikzpicture}[baseline=(map.center)]
    \node[inner sep=0pt,outer sep=0pt] (map) {\PIimg{#2}{matching/#3}};
    \coordinate (cell) at ($(map.south west)!{44.5/45}!(map.south east)$);
    \coordinate (row) at ($(map.north west)!{27.5/45}!(map.south west)$);
    \draw[overlay,#1,line width=.8pt] (cell |- row) circle[radius=2.5pt];
  \end{tikzpicture}}
\newcommand{\PIbar}[4]{%
 \mbox{#2\kern3pt\raisebox{.15ex}{\PIgraphic{width=55pt,height=4.5pt}{#1}}\kern3pt#3\kern4pt#4}}
\newcommand{\PIsigned}{\PIbar{signed}{\textminus1}{+1}{signed response}}
\newcommand{\PIsoften}[1]{\tikz[baseline=(tile.south)]{%
 \node[inner sep=0pt,outer sep=0pt] (tile) {#1};
 \fill[black!67,opacity=.18] (tile.south west) rectangle (tile.north east);}}
\newcommand{\PIerror}{0\kern3pt\raisebox{.15ex}{\PIsoften{\includegraphics[width=55pt,height=4.5pt]{figure/assets/error.png}}}\kern3pt$\geq$0.10\kern4pt RGB RMSE}
\newcommand{\PIlabel}[1]{\textbf{\color{PIblue}#1}}
\pgfplotsset{
 pi axis/.style={
  axis lines*=left,axis line style={PIink,line width=.6pt},tick style={PIslate,line width=.55pt},
  tick align=outside,major tick length=2pt,
  tick label style={font=\PItext},label style={font=\PItext},
  title style={font=\PIfont\bfseries,text=PIink},
  /pgf/number format/assume math mode=true,
  scaled ticks=false,yticklabel style={/pgf/number format/1000 sep={}},
  ymajorgrids=true,grid style={PIline,line width=.55pt},
  every axis plot/.append style={line join=round},
  legend style={draw=none,font=\PItext,fill=none},
 },
}
\tikzset{
 pi ours/.style={PIblue,solid,line width=1.35pt,mark=*,mark size=1.75pt,
   mark options={draw=white,line width=.55pt,fill=PIblue,solid}},
 pi gipp/.style={PIrust,solid,mark=square*,mark size=1.25pt,line width=1pt},
 pi lig/.style={PIgreen,solid,mark=triangle*,mark size=1.75pt,line width=.95pt},
 pi gic/.style={PIslate,dashed,mark=o,mark options={solid},mark size=1.55pt,line width=.75pt},
 pi gir/.style={PImist,dotted,mark=triangle,mark options={solid},mark size=1.85pt,line width=.86pt},
 pi wc/.style={PIteal,dashed,mark=diamond*,mark options={solid},mark size=1.65pt,line width=.8pt},
 pi wr/.style={PIviolet,dashdotted,mark=square,mark options={solid},mark size=1.2pt,line width=.75pt}
}
\pgfplotstableread[col sep=comma,row sep=\\]{%
patch_psnr_db\\
27.153990399655015\\
28.690067185535213\\
25.92861292610653\\
26.97495434442105\\
32.61724905207688\\
22.940555860921382\\
24.978367580160857\\
22.01703746932513\\
25.10546230725106\\
33.34071314171019\\
19.821439713941512\\
23.016249119381502\\
17.318281754741843\\
19.7163766063608\\
27.486859465135993\\
22.261972875591695\\
22.0887505323053\\
20.499450951319286\\
21.37295329982054\\
27.511763078667055\\
24.825706684158853\\
25.23467094105647\\
23.182787026300776\\
24.112682474415674\\
28.77782985401693\\
26.325639551521935\\
26.49976225498898\\
25.773962418067793\\
25.83568543539495\\
31.545968310740513\\
29.621889432896143\\
29.391909893348135\\
26.444034965176144\\
28.621507887048537\\
35.82084724743712\\
26.66399367801086\\
26.70019462313528\\
23.649896654139727\\
26.02355150632452\\
34.82746576442508\\
32.886829763922606\\
34.50171859654914\\
31.89342201122526\\
32.707057140067604\\
38.92428347842291\\
29.374068166368716\\
29.438461652305964\\
28.36851606210997\\
28.940906286092464\\
34.694067127163294\\
26.908631921065943\\
28.879677791635242\\
26.20698548509275\\
26.59994999597675\\
33.415410069477346\\
30.278884027498503\\
33.17409173952551\\
28.32013904725901\\
29.206777737685222\\
34.883690877211365\\
18.48953917154376\\
18.689543633297813\\
17.429384891406308\\
18.183451902287942\\
23.8501474882351\\
26.58638274455643\\
27.086329495040005\\
25.268070342509713\\
25.810306728017558\\
33.781372276926156\\
}\PIregions
\newcommand{\PIscore}[1]{%
  \pgfplotstablegetelem{#1}{patch_psnr_db}\of\PIregions
  \pgfmathprintnumber[fixed,precision=2,fixed zerofill,assume math mode]{\pgfplotsretval}}
\newcommand{\PIcrop}[2]{\PIcell{.155\linewidth}{reconstruction/#1_#2}}
\newcommand{\PIcroperror}[2]{\raisebox{-.5\height}{\PIsoften{\PIimg{.155\linewidth}{reconstruction/#1_#2_error}}}}
\newcommand{\PIcroplocation}[1]{%
  \raisebox{-.5\height}{%
    \PIgraphic{width=.155\linewidth,height=.155\linewidth,keepaspectratio}{reconstruction/#1_location}}}
\newcommand{\PIcropblock}[3]{%
 \textbf{#2} & \PIlabel{\PIscore{\number\numexpr#3+4\relax}} &
 \PIscore{#3} & \PIscore{\number\numexpr#3+1\relax} &
 \PIscore{\number\numexpr#3+2\relax} & \PIscore{\number\numexpr#3+3\relax}\\\noalign{\vskip 2pt}
 \PIcrop{#1}{gt}&\PIcrop{#1}{pearson_rgb}&\PIcrop{#1}{gi_rgb}&
 \PIcrop{#1}{gipp_rgb}&\PIcrop{#1}{lig_rgb}&\PIcrop{#1}{wipes_rgb}\\\noalign{\vskip 2pt}
 \PIcroplocation{#1}&\PIcroperror{#1}{pearson}&\PIcroperror{#1}{gi}&
 \PIcroperror{#1}{gipp}&\PIcroperror{#1}{lig}&\PIcroperror{#1}{wipes}\\\noalign{\vskip 6pt}}
\newcommand{\PIcropgrid}[1]{%
 \begingroup\PItext
 \setlength{\tabcolsep}{2.2pt}
 \begin{tabular}{@{}cccccc@{}}
 \PIhead{GT}&\PIlabel{PearsonImage}&\PIhead{GI (RS)}&
 \PIhead{GI++}&\PIhead{LIG}&\PIhead{WIPES (RS)}\\\noalign{\vskip 4pt}
 #1
 \multicolumn{3}{l}{RGB crops and PSNR (dB) above, locations and errors below}&
 \multicolumn{3}{r}{\PIerror}
 \end{tabular}
 \endgroup}
\graphicspath{{figure/}}
\newtheorem{proposition}{Proposition}[section]
\newcommand{\R}{\mathbb R}
\newcommand{\bx}{\mathbf x}
\newcommand{\bz}{\mathbf z}
\newcommand{\bI}{\mathbf I}
\newcommand{\bc}{\mathbf c}
\newcommand{\br}{\mathbf r}
\newcommand{\bF}{\mathbf F}

\newcommand{\inner}[2]{\left\langle #1,#2\right\rangle}
\DeclareMathOperator{\SSE}{SSE}
\DeclareMathOperator{\softplus}{softplus}
\DeclareMathOperator{\diag}{diag}
\DeclareMathOperator{\He}{He}
\icmltitlerunning{PearsonImage: Image Representation by Adaptive Generalized Fourier Expansion Splatting}

\begin{document}
\twocolumn[
  \icmltitle{PearsonImage: Image Representation by\texorpdfstring{\\}{ }Adaptive Generalized Fourier Expansion Splatting}
  %
% authors.tex
\begin{icmlauthorlist}
  \icmlauthor{Hanhai Zhou}{uestc}
  \icmlauthor{Bing Zeng}{uestc}
\end{icmlauthorlist}
\icmlaffiliation{uestc}{University of Electronic Science and Technology of China}
\icmlcorrespondingauthor{Bing Zeng}{eezeng@uestc.edu.cn}
  \icmlkeywords{Image representation, splatting, orthogonal polynomials, sparse approximation}
  \vskip 0.3in
]
\printAffiliationsAndNotice{}

%
% 00_abstract.tex
\begin{abstract}
An image splat's spatial envelope determines more than its footprint.
Changing the envelope reweights each term in a local texture expansion and can make previously orthogonal modes highly correlated.
We introduce PearsonImage, a form of Generalized Fourier Expansion Splatting that pairs a learned Pearson envelope with a sparse polynomial signal.
For Beta, Gaussian, and Student-$t$ profiles, we derive a closed-form Cartesian basis matched to the squared envelope.
Within each splat, the rendered modes are orthogonal and have equal energy on the continuous plane.
We allocate a fixed parameter budget among splats, spatial modes, and RGB channel groups by predicted error reduction per added scalar.
A splat can directly activate an eighth-degree mode with one amplitude, skipping all 36 lower-degree modes, including the constant.
Matching the basis improves mean PSNR over fixed Hermite expansions in all four settings by up to 1.79\,dB.
PearsonImage achieves state-of-the-art mean PSNR for image splatting at all 15 evaluated parameter budgets, surpassing GaussianImage++ by an average of 9.02\,dB on Kodak and 8.97\,dB on DIV2K.
\end{abstract}
%
% 01_introduction.tex
\section{Introduction}
\label{sec:intro}

\emph{What can a single splat represent?}
Imagine tracing a vertical line down a window shutter. The brightness rises and falls with each slat. In GaussianImage (GI), a splat carries one RGB vector weighted by a Gaussian envelope \citep{zhang2024gaussianimage}. Whatever its scale or orientation, that Gaussian peaks only once along the line. Resolving the alternating bands takes several splats.

GaussianImage++ (GI++) adds splats where reconstruction errors are large \citep{li2026gaussianimage++}. Each new splat needs two coordinates and three color values even before accounting for its footprint. Those same scalars could describe the bands within an existing splat.

\Needspace*{2\baselineskip}
To draw those bands, we replace the constant RGB vector with a function of local position. This local signal defines the pattern. Multiplying it by a spatial envelope controls how far the pattern extends. We expand the signal in an orthogonal basis \citep[Sec.~11.6]{kreyszig2011advanced} and call this framework \emph{Generalized Fourier Expansion \mbox{Splatting}} (GFES). We develop \mbox{\textbf{PearsonImage}} within this framework.

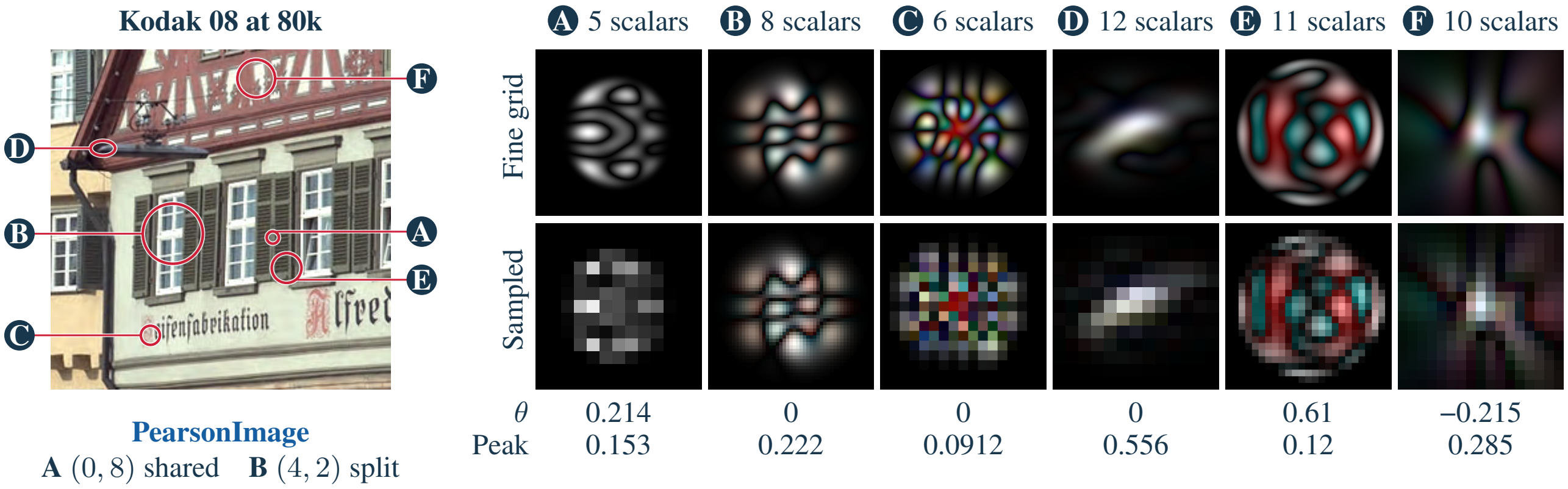
\begin{figure*}[t]
\centering
\begingroup\PItext
\definecolor{PIrim}{HTML}{CE2039}
\newlength{\PIthumb}
\newlength{\PIphoto}
\setlength{\PIthumb}{.1048\linewidth}
\setlength{\PIphoto}{\dimexpr2\PIthumb+2.5pt\relax}
\tikzset{
  term marker/.style={circle,minimum size=9.4pt,inner sep=0pt,outer sep=0pt,
                       font=\PIfont\bfseries,text=white,fill=PIink},
  rim halo/.style={draw=white,line width=1.45pt,opacity=.82},
  rim color/.style={draw=PIrim,line width=.78pt},
  lead halo/.style={draw=white,line width=1.15pt,opacity=.8},
  lead color/.style={draw=PIrim,line width=.55pt}}
\newcommand{\PIterm}[2]{%
  \tikz[baseline=(key.base)]{\node[term marker] (key) {#1};}%
  \kern3pt#2\ifnum#2=1\ scalar\else\ scalars\fi}
\pgfplotstableread[col sep=comma,row sep=\\]{%
cx,cy,rx,ry,degrees\\
0.6537351608276367,0.5526968240737915,0.018015110328742992,0.018015110328742992,-0.0\\
0.3592514991760254,0.5414308309555054,0.08848015563105163,0.08848015563105163,-0.0\\
0.29318761825561523,0.8408184051513672,0.02811636276672704,0.02811636276672704,-0.0\\
0.15322136878967285,0.28965049982070923,0.03604028536210602,0.021934618879493953,-0.0\\
0.6944959163665771,0.6425079107284546,0.04392578273347173,0.04392578273347173,-0.0\\
0.6049046516418457,0.08418816328048706,0.05559928329684007,0.05559928329684007,-0.0\\
}\PIfootprints
\newcommand{\PIget}[3]{%
  \pgfplotstablegetelem{#1}{#2}\of\PIfootprints\let#3\pgfplotsretval}
\begin{minipage}[t]{.284\linewidth}
\centering
\begin{tabular}[t]{@{}c@{}}
\PIhead{Kodak 08 at 80k}\\\noalign{\vskip 3pt}
\begin{tikzpicture}[line cap=round]
 \node[inner sep=0pt,outer sep=0pt] (photo) {\PIimg{\PIphoto}{teaser/context}};
 \begin{scope}[shift={(photo.north west)}]
  % Paint all halos first to keep both outlines continuous at intersections.
  \foreach \pass [count=\layernum] in {halo,color}{
   % Only the margin (left 0, right 1) and leader angles are placement choices.
   \foreach \idx/\letterid/\side/\ang in {0/A/1/75,1/B/0/180,2/C/0/180,3/D/0/180,4/E/1/-52,5/F/1/0}{
    \PIget{\idx}{cx}{\cx}\PIget{\idx}{cy}{\cy}
    \PIget{\idx}{rx}{\rx}\PIget{\idx}{ry}{\ry}
    \PIget{\idx}{degrees}{\rot}
    \begin{scope}[shift={(\cx\PIphoto,-\cy\PIphoto)},rotate=\rot]
      \begin{scope}
        \clip (photo.south west) rectangle (photo.north east);
        \draw[rim \pass] (0,0) ellipse [x radius=\rx\PIphoto,y radius=\ry\PIphoto];
      \end{scope}
      \coordinate (rim) at ({cos(\ang)*\rx*\PIphoto},{sin(\ang)*\ry*\PIphoto});
    \end{scope}
    \coordinate (margin) at ({\side*\PIphoto+(2*\side-1)*9.7pt},0);
    \draw[lead \pass] (rim) -- (margin |- rim);
    \ifnum\layernum=2 \node[term marker] at (margin |- rim) {\letterid};\fi
   }
  }
 \end{scope}
\end{tikzpicture}\\\noalign{\vskip 6pt}
\PIlabel{PearsonImage}\\[1pt]
\textbf{A} $(0,8)$ shared\quad\textbf{B} $(4,2)$ split
\end{tabular}
\end{minipage}\hfill
\begin{minipage}[t]{.698\linewidth}
\centering
\setlength{\tabcolsep}{1.05pt}
\newcommand{\Tpanel}[2]{\PIcell{\PIthumb}{teaser/#1_#2}}
\newcommand{\Trow}[1]{\Tpanel{1}{#1}&\Tpanel{2}{#1}&\Tpanel{3}{#1}&%
  \Tpanel{4}{#1}&\Tpanel{5}{#1}&\Tpanel{6}{#1}}
\begin{tabular}[t]{@{}r*{6}{c}@{}}
 & \PIterm{A}{5} & \PIterm{B}{8} & \PIterm{C}{6} & \PIterm{D}{12} & \PIterm{E}{11} & \PIterm{F}{10}\\\noalign{\vskip 3pt}
 \rotatebox[origin=c]{90}{Fine grid}&\Trow{continuous}\\\noalign{\vskip 2.5pt}
 \rotatebox[origin=c]{90}{Sampled}&\Trow{sampled}\\\noalign{\vskip 3pt}
 $\theta$ & 0.214 & 0 & 0 & 0 & 0.61 & \textminus0.215\\
 Peak & 0.153 & 0.222 & 0.0912 & 0.556 & 0.12 & 0.285
\end{tabular}
\end{minipage}
\endgroup
\caption{Six fitted splats from Kodak 08. Counts refer to signal amplitudes. A shares all five amplitudes across RGB. One of them controls mode $(0,8)$. B uses three independent amplitudes for $(4,2)$. C, D and F use a constant. Red contours mark the $10^{-5}$ envelope level. Each column shows absolute RGB contributions normalized by their peak over both grids. Figure~\ref{fig:signed} separates positive and negative responses.}
\label{fig:teaser}
\end{figure*}

One polynomial of degree $d$ can change sign up to $d$ times along a line, brightening one slat and darkening the next. Each splat can select such a mode directly and share its amplitude across any subset of RGB channels (Figure~\ref{fig:teaser}).

%
% figure/fig01_teaser.tex

\emph{Where should a pattern end?}
The bands should stop at the window frame. Suppose the envelope falls to half its peak there. At twice that distance along the same ray, a Gaussian must fall to one sixteenth of its peak, regardless of scale. A compact Beta envelope can already be zero there, while a heavy-tailed Student-$t$ envelope retains more weight than the Gaussian. Both profiles have been used for scene reconstruction \citep{beta,student}. We learn a shape parameter that varies the envelope continuously from Beta through Gaussian to Student-$t$.

The envelope also affects how distinct two patterns are. Consider Hermite polynomials for spatially varying color \citep{hogs,federico2027rbs}. The sixth and eighth modes along one axis are orthogonal under a Gaussian envelope. Under a Beta envelope they can look similar up to a sign (Figure~\ref{fig:matching}). Each mode contributes one envelope factor to the inner product, so the \emph{squared envelope} determines orthogonality \citep{martens1990hermite}. Matching this weight changes what one coefficient can draw while preserving the polynomial space.

On the shutter, one amplitude suffices if all three channels need the same alternating correction. If red needs the opposite correction from green and blue, one more scalar can split the amplitude into two. Beyond the footprint, a new splat may be more useful. We rank these options by predicted error reduction per added scalar.

We make three contributions.
\begin{itemize}
 \item We introduce PearsonImage, a GFES representation with a learned Pearson envelope and a sparse local signal. Each splat can select any admissible degree directly.
 \item We derive a closed-form Cartesian basis matched to the squared envelope across Beta, Gaussian and Student-$t$ profiles. At fixed geometry, the rendered modes of one splat are orthogonal and have equal energy on the continuous plane.
 \item We allocate a common scalar budget across splats, geometry, envelope shape and local signals. The same rule selects spatial modes and groups their RGB channels at every degree, including zero.
\end{itemize}

PearsonImage achieves the highest mean PSNR among the methods evaluated at all 15 budgets across Kodak and DIV2K (Figure~\ref{fig:curves}). The gains over GI++ average 9.02 and 8.97\,dB, respectively. On Kodak at 480k scalars, free selection through degree four outperforms ordered selection through degree eight by 3.40\,dB (Section~\ref{sec:degree}).
%
% 07_pearsonimage.tex
\section{PearsonImage}
\label{sec:pearson}

%
% 05_gfes.tex
\subsection{Generalized Fourier Expansion Splatting}
\label{sec:gfes}

\begin{figure}[!ht]
\centering
\begingroup\PItext
\setlength{\tabcolsep}{2pt}
% Analytic example in local coordinates. Three signed coefficients shared across RGB.
\newcommand{\Gcell}[1]{\PIcell{.278\linewidth}{gfes/theory_#1}}
\begin{tabular}{@{}ccccc@{}}
 \PIhead{Envelope} && \PIhead{Local signal} && \PIhead{Contribution}\\
 $W_i$ && $\bF_i$ && $W_i\bF_i$\\\noalign{\vskip 3pt}
 \Gcell{envelope} & $\times$ & \Gcell{signal} & $=$ & \Gcell{product}\\\noalign{\vskip 4pt}
 0\kern3pt\raisebox{.15ex}{\includegraphics[width=44pt,height=4.5pt]{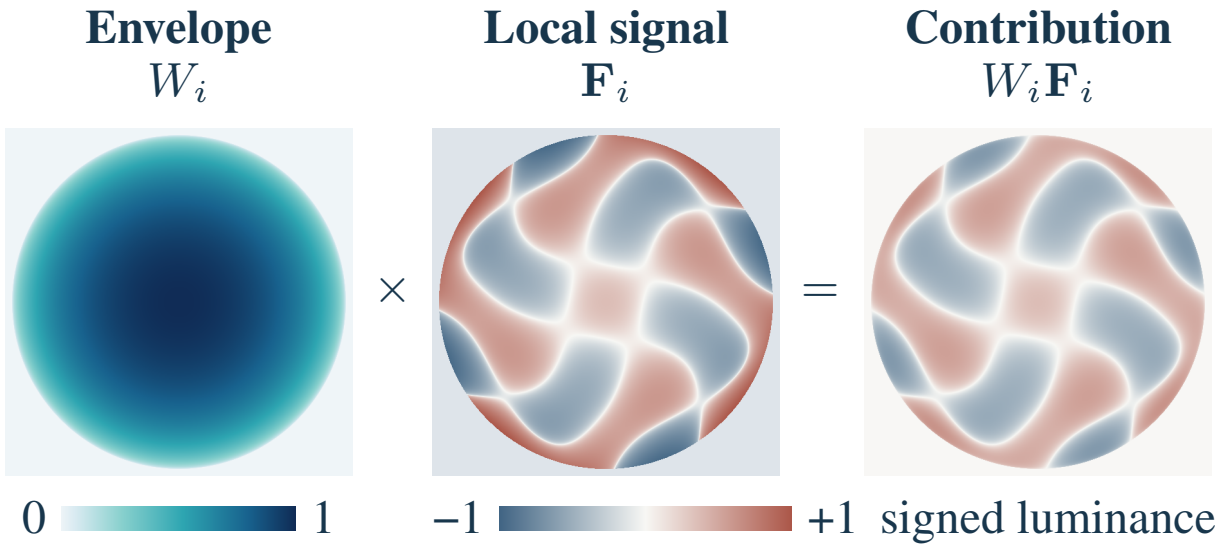}}\kern3pt1
 && \multicolumn{3}{c@{}}{\PIbar{gfes/signed}{\textminus1}{+1}{signed luminance}}
\end{tabular}
\endgroup
\caption{An analytic GFES example. Three modes form a pinwheel. The Beta envelope ($\theta=2$) attenuates it toward the rim. Signal and product share a nonlinear luminance scale. Gray masks the signal outside the disk.}
\label{fig:gfes}
\end{figure}

GFES expresses the contribution of splat $i$ as the product of a spatial envelope at $\bx$ and an RGB signal at $\bz$ (Figures~\ref{fig:teaser} and~\ref{fig:gfes}),
\begin{equation}
 \underbrace{\vphantom{\sum_k}W_i(\bx)}_{\text{envelope}}\,
 \underbrace{\sum_k \bc_{i,k}\phi_{i,k}(\bz)}_{\text{RGB signal }\bF_i(\bz)} .
 \label{eq:gfes}
\end{equation}
RGB coefficients $\bc_{i,k}$ weight the orthonormal basis functions $\phi_{i,k}$. In 3D Gaussian Splatting (3DGS), spherical harmonics describe color as a function of viewing direction $\bz$ \citep{kerbl20233d}. In PearsonImage, $\bz$ gives the local coordinates of $\bx$ within a splat.

%
% figure/fig02_gfes.tex

For a single image splat, omit $i$. Each local polynomial $\phi_k$ yields a rendered mode $\psi_k(\bx)=W(\bx)\phi_k(\bz)$. Each mode contributes one envelope factor to the inner product \citep{martens1990hermite},
\begin{equation}
 \inner{\psi_j}{\psi_k}
 =\int_{\R^2} W(\bx)^2\phi_j(\bz)\phi_k(\bz)\,d\bx.
 \label{eq:measure}
\end{equation}
Our affine coordinate map has a constant Jacobian. Thus the rendered modes $\psi_k$ are orthogonal on the plane precisely when the polynomials $\phi_k$ are orthogonal under the \emph{squared envelope} in local coordinates (Appendix~\ref{app:localization}).

In PearsonImage, $W_i(\bx)=G_{\theta_i}(q_i)$ with squared local radius $q_i=\|\bz_i\|^2$. The shape $\theta_i$ therefore controls both the envelope and the weight for the expansion.

\subsection{Adaptive Pearson Envelopes}
\begin{figure}[!b]
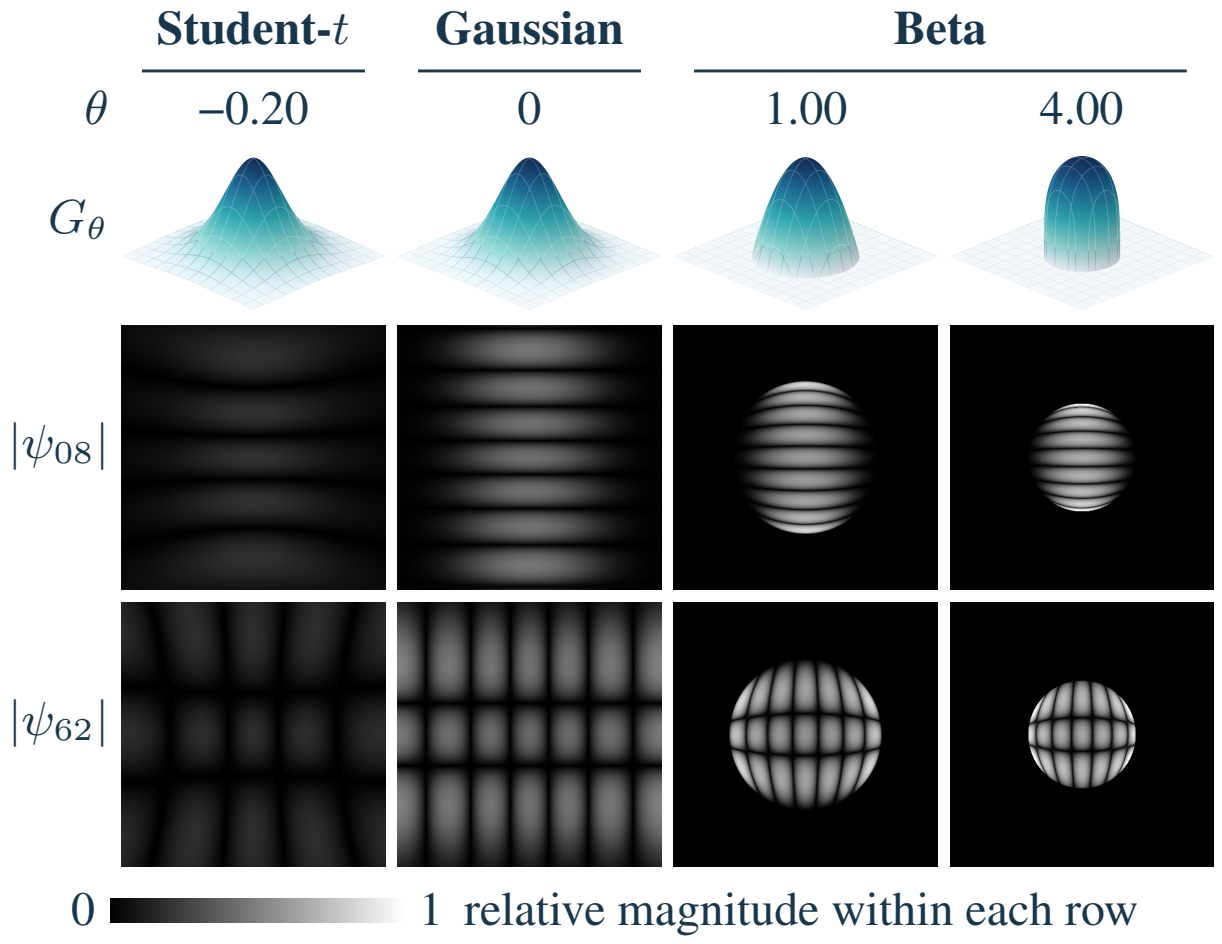

\centering
\begingroup\PItext
\setlength{\cmidrulewidth}{.55pt}
\setlength{\tabcolsep}{1.2pt}
\newcommand{\Psurface}[1]{\PIcell{.211\linewidth}{envelopes/#1}}
\newcommand{\Pmode}[1]{$|\psi_{#1}|$ &
  \PIcell{.211\linewidth}{magnitude/01-#1}&\PIcell{.211\linewidth}{magnitude/03-#1}&
  \PIcell{.211\linewidth}{magnitude/05-#1}&\PIcell{.211\linewidth}{magnitude/07-#1}}
\begin{tabular}{@{}rcccc@{}}
 & \PIhead{Student-$t$} & \PIhead{Gaussian} & \multicolumn{2}{c}{\PIhead{Beta}}\\
 \cmidrule(lr){2-2}\cmidrule(lr){3-3}\cmidrule(lr){4-5}
 $\theta$ & \textminus0.20 & 0 & 1.00 & 4.00\\\noalign{\vskip 3pt}
 $G_\theta$ &\Psurface{01}&\Psurface{03}&\Psurface{05}&\Psurface{07}\\\noalign{\vskip 3pt}
 \Pmode{08}\\\noalign{\vskip 2.6pt}\Pmode{62}\\\noalign{\vskip 4pt}
\end{tabular}\par
\PIbar{gray}{0}{1}{relative magnitude within each row}
\endgroup
\caption{Analytic Pearson envelopes and rendered modes at four prescribed values of $\theta$. The last two rows show $|\psi_{08}|$ and $|\psi_{62}|$ on the same scale as their signed counterparts in Appendix~\ref{app:atlas}.}
\label{fig:modes}
\end{figure}

We model envelope decay with the generalized $q$-Gaussian family \citep{bercher}, which also describes adaptive radial basis functions \citep{silva2010qgaussian}. We reserve $q$ for squared local radius and use $\theta$ for shape. With $(t)_+=\max(t,0)$, the profile is
\begin{equation}
 G_\theta(q)=
 \begin{cases}
  \displaystyle\left(1-\frac{\theta q}{2}\right)_+^{\frac{1}{\theta}},&\theta\ne 0,\\[5pt]
  \displaystyle\exp\left(-\frac{q}{2}\right),&\theta=0 .
 \end{cases}
 \label{eq:envelope}
\end{equation}
For $\theta>0$, the Pearson II (Beta) profile has radius $\sqrt{2/\theta}$. For $\theta<0$, the Pearson VII (Student-$t$) profile has heavy tails (Figure~\ref{fig:modes}). Both approach the Gaussian as $\theta\to0$. Unequal axis scales turn circular level sets in the local plane into ellipses in the image.

%
% figure/fig03_pearson.tex

\paragraph{Rendering.}
Let $\mathcal A_i$ contain the spatial modes selected for splat $i$. Each index $k=(m,n)$ specifies a polynomial of total degree $m+n$. Any mode, including the constant $(0,0)$, can be omitted. Summing Eq.~\eqref{eq:gfes} over $N$ splats gives
\begin{equation}
 \widehat{\bI}(\bx)=
 \sum_{i=1}^N G_{\theta_i}(q_i)
 \underbrace{\sum_{k\in\mathcal A_i}
 \bc_{i,k}\phi_k^{(\theta_i)}(\bz_i)}_{\bF_i(\bz_i)} .
 \label{eq:render}
\end{equation}
At every degree, including the constant $\phi_{00}^{(\theta)}=1$, we partition the active RGB channels into groups. Each group shares one trainable amplitude in $\bc_{i,k}$. Inactive channels have zero weight. Thus $(a,0,0)$ and $(a,a,a)$ cost one scalar each, $(a,b,b)$ costs two and $(a,b,c)$ costs three. We sum signed contributions and clip RGB to $[0,1]$ only for checkpoint selection and evaluation.

\paragraph{Weight for the expansion.}
For $\bz=(u,v)^\top$ and $q=u^2+v^2$, the weight $G_\theta(q)^2$ in Eq.~\eqref{eq:measure} has finite mass when $\theta>-2$. Its normalized form is
\begin{equation}
 \rho_\theta(u,v)=\frac{2+\theta}{2\pi}\,G_\theta(q)^2.
 \label{eq:weight}
\end{equation}
We make the local polynomials orthonormal under $\rho_\theta$. Normalizing the weight keeps the constant $1$ at unit norm for every shape. Squaring preserves the Pearson family up to a change of scale, $G_\theta(q)^2=G_{\theta/2}(2q)$ (Appendix~\ref{app:radial}).

\paragraph{Keeping the envelope energy fixed.}
Orthonormality equalizes mode energies within a splat, but they vary with $\theta$ through $\int G_\theta^2\,du\,dv$. We center $\bx$, rotate into the local axes and divide by the scales $s_x,s_y$. A further division by $\sqrt{1+\theta/2}$ cancels the shape dependence,
\begin{equation}
 \|W\|_2^2
 =\underbrace{s_xs_y\left(1+\frac{\theta}{2}\right)}_{\text{area factor}}
  \underbrace{\frac{2\pi}{2+\theta}}_{\int G_\theta^2\,du\,dv}
 =\pi s_xs_y .
 \label{eq:area-correction}
\end{equation}
The envelope and the signal use the same corrected coordinates (Appendix~\ref{app:localization}).

\subsection{Envelope-Matched Polynomial Bases}
Higher-degree polynomials grow faster in the tails, restricting the admissible Student-$t$ profiles. All modes through degree $K$ have finite energy exactly when
\begin{equation}
 \theta>-\frac{2}{K+1}.
 \label{eq:moment}
\end{equation}
We use $K=8$, giving 45 local polynomials including the constant and a shape range of $\theta>-2/9$ with no upper bound (Appendix~\ref{app:moments}).

\begin{table*}[t]
\caption{\textbf{Orthogonal polynomial families underlying PearsonImage.} Each mode is the normalized product of a degree-$r$ polynomial in $q$ and a degree-$\ell$ harmonic polynomial ($\sigma$ selects cosine or sine). At each degree $d=\ell+2r=m+n$, Eq.~\eqref{eq:cartesian} uses the same orthogonal matrix for all three envelopes to form the Cartesian terms $\phi_{mn}^{(\theta)}$ selected during fitting.}
\label{tab:families}
\centering%
% table/table01_families.tex
\begingroup
\setlength{\tabcolsep}{0pt}
\renewcommand{\arraystretch}{1.25}
\small
\begin{tabular*}{\linewidth}{@{\extracolsep{\fill}}lccc@{}}
\toprule
Envelope & Support in $q$ & Radial polynomial $R_{\ell r}^{(\theta)}$ & 2D orthogonal modes $\chi_{\ell r\sigma}^{(\theta)}$ \\
\midrule
Beta ($\theta>0$) & $[0,2/\theta)$ & Jacobi & Real generalized Zernike \\
\midrule[0.25pt]
Gaussian ($\theta=0$) & $[0,\infty)$ & Generalized Laguerre & Harmonic $\times$ generalized Laguerre \\
\midrule[0.25pt]
Student-$t$ ($\theta<0$) & $[0,\infty)$ & Romanovski--Jacobi & Harmonic $\times$ Romanovski--Jacobi \\
\bottomrule
\end{tabular*}%
\endgroup%
\end{table*}

\paragraph{From radius to the plane.}
Radial symmetry lets us construct orthogonal modes separately for each angular frequency. We then mix modes of the same degree to obtain Cartesian indices $(m,n)$ that stay fixed as $\theta$ varies.

Each mode in Table~\ref{tab:families} pairs a radial polynomial in $q$ with a harmonic polynomial in $(u,v)$. For Beta envelopes, Jacobi factors yield real generalized Zernike polynomials on the rescaled disk \citep{wuensche2005zernike}. Let $\boldsymbol\chi_d^{(\theta)}$ collect the $d+1$ orthonormal modes of degree $d$.

\Needspace*{8\baselineskip}
\paragraph{Keeping the same index across shapes.}
At the Gaussian limit we choose an orthogonal matrix $O_d$ so that $O_d^\top$ maps the modes to Hermite products along the local axes. This matrix stays fixed as $\theta$ varies,
\begin{equation}
 \boldsymbol\phi_d^{(\theta)}=O_d^\top\boldsymbol\chi_d^{(\theta)},
 \qquad d=m+n .
 \label{eq:cartesian}
\end{equation}
At fixed $(m,n)$, $\phi_{mn}^{(\theta)}$ varies continuously with $\theta$ and can depend on both coordinates. The mixing preserves orthonormality and adds no trainable parameters (Appendix~\ref{app:gaussian}).

%
% figure/fig04_matching.tex
\begin{figure}[!b]
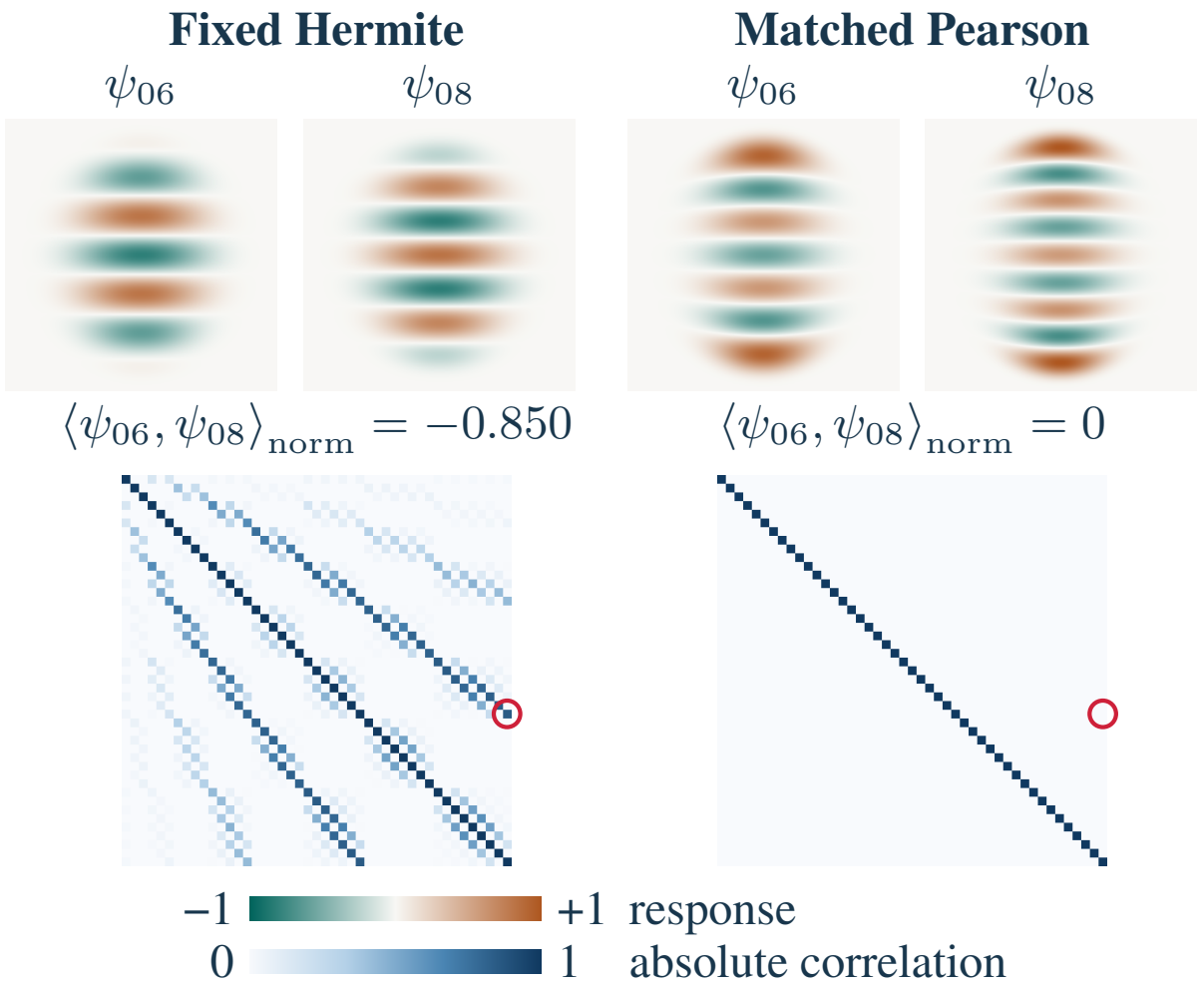

\centering
\begingroup\PItext
\definecolor{PIpairRed}{HTML}{CE2039}
\setlength{\tabcolsep}{2.5pt}
\newcommand{\PIpair}[1]{\PIcell{.218\linewidth}{matching/#1_06}&\PIcell{.218\linewidth}{matching/#1_08}}
\begin{tabular}{@{}cc@{\hskip 10pt}cc@{}}
 \multicolumn{2}{c}{\PIhead{Fixed Hermite}} &
 \multicolumn{2}{c}{\PIhead{Matched Pearson}}\\
 $\psi_{06}$ & $\psi_{08}$ & $\psi_{06}$ & $\psi_{08}$\\\noalign{\vskip 1pt}
 \PIpair{fixed}&\PIpair{matched}\\\noalign{\vskip 2pt}
 \multicolumn{2}{c}{$\inner{\psi_{06}}{\psi_{08}}_{\mathrm{norm}}=-0.850$} &
 \multicolumn{2}{c}{$\inner{\psi_{06}}{\psi_{08}}_{\mathrm{norm}}=0$}\\\noalign{\vskip 4pt}
 \multicolumn{2}{c}{\PIgram[PIpairRed]{.313\linewidth}{fixed_gram}} &
 \multicolumn{2}{c}{\PIgram[PIpairRed]{.313\linewidth}{matched_gram}}\\\noalign{\vskip 3pt}
\end{tabular}\par
\begin{tabular}{@{}l@{}}
 \PIbar{matching/bands}{\textminus1}{+1}{response}\\
 \PIbar{matching/blue}{\phantom{\textminus}0}{1\phantom{+}}{absolute correlation}
\end{tabular}
\endgroup
\caption{Under splat~A's Beta envelope, the numbers give the signed normalized inner products on the plane. The Gram matrices show absolute values for all 45 modes. Red circles mark the entry for $\psi_{06}$ and $\psi_{08}$ in each matrix.}
\label{fig:matching}
\end{figure}

\paragraph{Equal energy at fixed geometry.}
By orthonormality under $\rho_\theta$, Eqs.~\eqref{eq:measure} and~\eqref{eq:area-correction} give
\begin{equation}
 \inner{\psi_j}{\psi_k}=
 \begin{cases}
 \pi s_xs_y,&j=k,\\
 0,&j\ne k .
 \end{cases}
 \label{eq:energy}
\end{equation}
Varying $\theta$ redistributes energy while preserving its total (Figure~\ref{fig:modes}). At a fixed shape, the rendered modes of a single splat are orthogonal over the full support of the envelope. Modes on different splats need not be orthogonal.

\subsection{Sparse Local Representations}
\label{sec:sparse}

The basis fixes the lower powers in $\phi_{08}^{(\theta)}$. One amplitude controls the whole pattern without activating any lower-degree mode, even the constant. Channels can also select different degrees. Splat \#136 in Figure~\ref{panel:signed-high} uses $(0,0)$ in red, $(0,1)$ in green and $(1,7)$ in blue.

Matched modes and Hermite products span the same polynomial space through degree eight. Even with the envelope fixed, expressing one matched mode can take several Hermite coefficients.

For example, under splat~A's Beta envelope, the normalized inner product of the sixth and eighth Hermite modes is $-0.850$. The corresponding matched modes are orthogonal (Figure~\ref{fig:matching}).

\paragraph{What one coefficient can explain.}
Hold the current fit fixed. Adding $a\psi_k$ to a nonempty channel group $\mathcal S$ changes each residual $r_c$ in the group to $r_c-a\psi_k$. Minimizing over $a$ reduces squared error by
\begin{equation}
 \mathrm{gain}(k,\mathcal S)=
 \frac{\bigl(\sum_{c\in \mathcal S}\inner{r_c}{\psi_k}\bigr)^2}
 {|\mathcal S|\,\|\psi_k\|^2}.
 \label{eq:mode-gain}
\end{equation}
For a residual of $(2a,-a,-a)\psi_k$, the inner products cancel. A shared RGB amplitude gives zero gain. Two amplitudes, one for red and one shared by green and blue, fit it exactly.

On the plane, $\|\psi_k\|^2=\pi s_xs_y$. Gains add across distinct matched modes of one splat or disjoint channel groups on one mode. Among mutually orthogonal, compatible one-scalar candidates, the $M$ largest gains give the best $M$ additions \citep{devore1998nonlinear} (Proposition~\ref{prop:bestm}).

\paragraph{From the plane to the pixel grid.}
Sampling can break orthogonality and equal energy (Appendix~\ref{app:sampling}). Consider splat~A's active mode $(0,8)$ and candidate $(0,6)$. Their normalized inner product in the matched basis changes from zero to $-0.522$ at the 69 pixel centers within the cutoff (Figure~\ref{fig:pixel-gram}).

With sampled inner products and energies, Eq.~\eqref{eq:mode-gain} remains exact for one addition with positive energy. Joint scores must also account for overlap.

%
% figure/selection_cost.tex
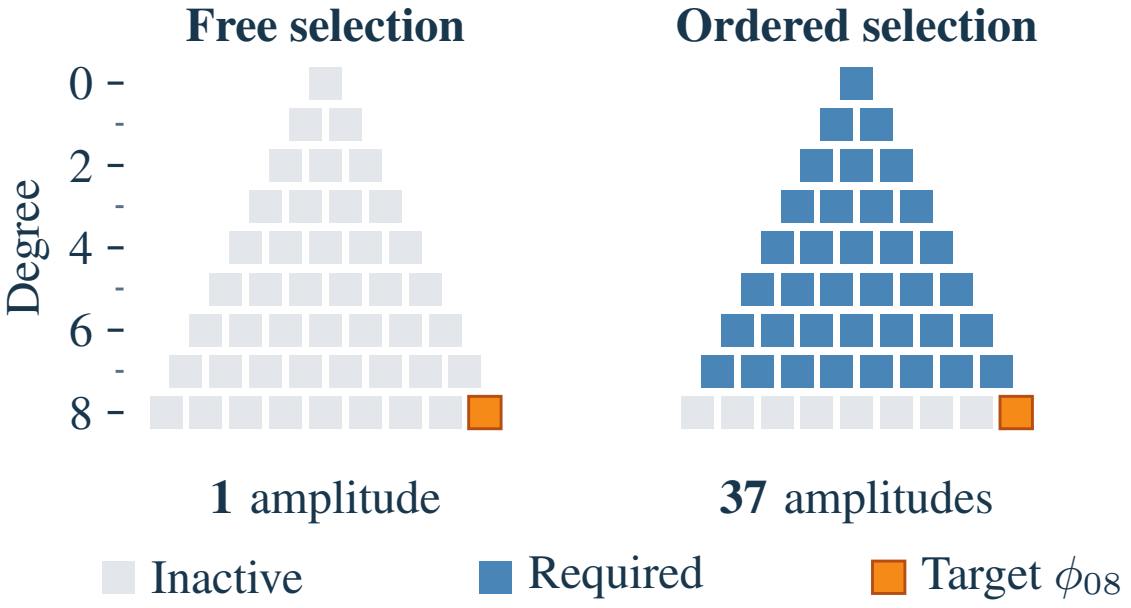
\begin{figure}[!t]
\centering
\begingroup\PItext
\definecolor{PIrequired}{HTML}{4985B6}
\definecolor{PIunused}{HTML}{E3E7EB}
\definecolor{PItarget}{HTML}{F58A19}
\begin{tikzpicture}[x=1pt,y=-1pt,font=\PItext,inner sep=0pt,
  slot/.style={minimum size=6.1pt,fill=PIunused},
  required/.style={slot,fill=PIrequired},
  target/.style={slot,fill=PItarget,draw=PIrust,line width=.55pt},
  count/.style={anchor=base,font=\PItext}]
 \node[rotate=90] at (7,31) {Degree};
 \foreach \d in {0,2,...,8}{
   \node at (17,7.75*\d) {\d};
   \draw[PIink,line width=.6pt] (22,7.75*\d) -- (25,7.75*\d);
 }
 \foreach \d in {1,3,...,7}{
   \draw[PIslate,line width=.55pt] (23.5,7.75*\d) -- (25,7.75*\d);
 }
 % Left to right within degree d, the indices run from (d,0) to (0,d).
 \newcommand{\PIcost}[2]{\PIhead{#1}\kern3pt#2}
 \foreach \centerx/\ordered/\titletext in {63/0/Free selection,163/1/Ordered selection}{
   \node[anchor=base] at (\centerx,-8) {\PIhead{\titletext}};
   \node[count] at (\centerx,81) {\ifnum\ordered=0\PIcost{1}{amplitude}\else\PIcost{37}{amplitudes}\fi};
   \foreach \d in {0,...,8}{
     \foreach \n in {0,...,\d}{
       \def\cellstyle{slot}
       \ifnum\ordered=1\ifnum\d<8\def\cellstyle{required}\fi\fi
       \ifnum\n=8\def\cellstyle{target}\fi
       \node[\cellstyle] at ({\centerx+7.5*(\n-\d/2)},7.75*\d) {};
     }
   }
 }
 \foreach \pos/\key/\term in {24/slot/Inactive,95/required/Required,169/target/Target $\phi_{08}$}{
   \node[\key] at (\pos,93) {};
   \node[anchor=west] at (\pos+6,93) {\term};
 }
\end{tikzpicture}\par
\endgroup
\caption{Minimum signal cost of selecting $\phi_{08}$. Each square represents one spatial mode. Ordered selection requires all 36 lower-degree modes, including the constant. Neither rule requires the other eight modes of degree eight.}
\label{fig:selection-cost}
\end{figure}
% Queue the two-column PSNR plot one page ahead of the main results.
%
% figure/fig06_psnr.tex
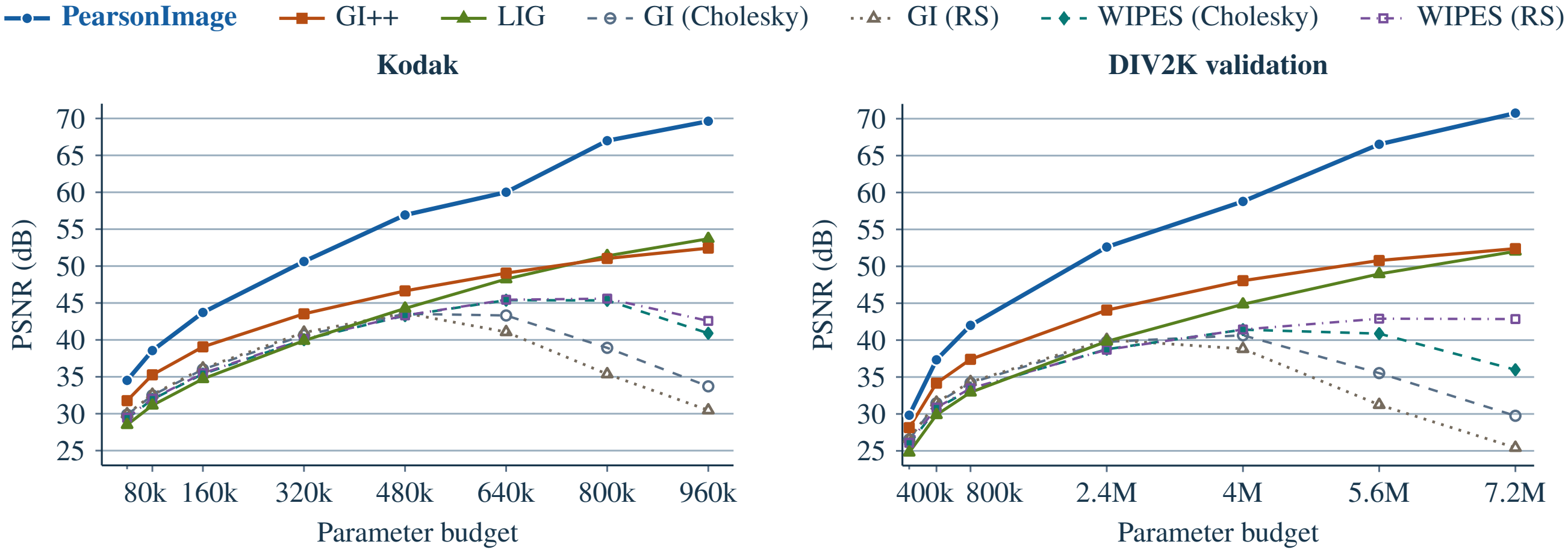
\begin{figure*}[t]
\centering
\begingroup\PItext
\pgfplotstableread[col sep=comma,row sep=\\]{%
k,ours,gipp,gic,gir,lig,wc,wr\\
40,34.51407416377521,31.767425,29.86556172816781,29.94795676969755,28.496716666666668,29.3433625,29.455479166666667\\
80,38.55314425967989,35.26878333333333,32.48486508409033,32.584216689050315,31.133291666666665,31.9438,32.033320833333335\\
160,43.714278872227844,39.05885833333333,36.006849193352956,36.151469760755006,34.71756666666667,35.38055416666667,35.480354166666665\\
320,50.62134856168181,43.53093333333334,40.636691608401925,40.99676918269158,39.89867916666667,40.0267375,40.1174875\\
480,56.92210887046228,46.639745833333336,43.53462837090625,43.63727362870408,44.265054166666665,43.288608333333336,43.32205833333333\\
640,60.00559303500707,49.049933333333335,43.309298658810214,41.07454141283572,48.23982083333333,45.379041666666666,45.4412625\\
800,66.98505146234474,51.029870833333334,38.92331146727747,35.36369934061704,51.384879166666664,45.34981666666667,45.588970833333335\\
960,69.62518353180876,52.430879166666664,33.708178132876,30.472902612476663,53.69980833333334,40.89510416666667,42.5754\\
}\PIKodak
\pgfplotstableread[col sep=comma,row sep=\\]{%
k,ours,gipp,gic,gir,lig,wc,wr\\
80,29.824295685457585,28.14579,26.540087780237887,26.611847814174396,24.794349,25.909073,26.088746\\
400,37.33112421398623,34.17014,31.446302859225376,31.548093764404054,29.872748,30.705608,30.856271\\
800,42.00034421933181,37.397932,34.211396120592475,34.33658623445685,32.927168,33.349466,33.466317000000004\\
2400,52.61198548689691,44.065781,39.7665450658354,40.04752913831998,39.826055,38.765651,38.698106\\
4000,58.788184389441724,48.055487,40.653038594357966,38.81681815084489,44.862841,41.416721,41.441305\\
5600,66.53054102317898,50.786667,35.53140910514749,31.24164386303021,48.96777,40.880245,42.903281\\
7200,70.75286525449032,52.395898,29.74876942862733,25.424359257246177,52.021246,35.982299,42.853733\\
}\PIDiv
\newcommand{\PSNRplot}[2]{%
 \addplot[pi #1] table[x=k,y=#1] #2;}
\newcommand{\PSNRaxis}[3]{%
\begin{tikzpicture}
\begin{axis}[pi axis,width=.497\linewidth,height=158pt,title={#1},ylabel={PSNR (dB)},
 xlabel={Parameter budget},ymin=23,ymax=72,ytick={25,30,35,40,45,50,55,60,65,70},
 enlarge x limits=false,minor tick length=1.2pt, #3]
 \PSNRplot{gic}{#2}\PSNRplot{gir}{#2}
 \PSNRplot{wc}{#2}\PSNRplot{wr}{#2}
 \PSNRplot{lig}{#2}\PSNRplot{gipp}{#2}\PSNRplot{ours}{#2}
\end{axis}
\end{tikzpicture}}
%
% figure/psnr_legend.tex
\newcommand{\PSNRkey}[2]{\tikz[baseline=-.55ex]{%
 \draw[pi #1] plot[mark repeat=2,mark phase=2] coordinates {(0,0) (.25,0) (.5,0)};}\kern3pt#2}
% The legend and axes share one set of plot styles.
\noindent\PSNRkey{ours}{\PIlabel{PearsonImage}}\hfill
\PSNRkey{gipp}{GI++}\hfill
\PSNRkey{lig}{LIG}\hfill
\PSNRkey{gic}{GI (Cholesky)}\hfill
\PSNRkey{gir}{GI (RS)}\hfill
\PSNRkey{wc}{WIPES (Cholesky)}\hfill
\PSNRkey{wr}{WIPES (RS)}\par\smallskip
% Keep each first sample as a minor tick. Offset only the two closest labels.
\PSNRaxis{Kodak}{\PIKodak}{xmin=0,xmax=1000,minor xtick={40},
 xtick={80,160,320,480,640,800,960},
 xticklabels={\makebox[9pt][r]{80k},\makebox[14pt][l]{160k},320k,480k,640k,800k,960k}}
\hfill
\PSNRaxis{DIV2K validation}{\PIDiv}{xmin=0,xmax=7420,minor xtick={80},
 xtick={400,800,2400,4000,5600,7200},
 xticklabels={\makebox[11pt][r]{400k},\makebox[3pt][l]{800k},2.4M,4M,5.6M,7.2M}}
\endgroup
\caption{Mean PSNR versus parameter budget on Kodak and DIV2K. Each point averages 24 Kodak images or 100 DIV2K validation images. Tables~\ref{tab:kodak} and~\ref{tab:div2k} report all budgets.}
\label{fig:curves}
\end{figure*}
%
% 09_optimization.tex
\Needspace*{9\baselineskip}
\section{Budgeted Optimization}
\label{sec:optimization}

\subsection{Parameter Budget}

We alternate allocation decisions with Adam updates \citep{adam} that minimize mean squared error (MSE) on unclipped RGB.

The initial grid shares one shape parameter. Later splats default to a Gaussian. Size, aspect ratio, rotation and a local shape offset each cost one scalar when active. Shape $\theta$ can cross zero subject to Eq.~\eqref{eq:moment} (Appendix~\ref{app:parameters}).

Each splat needs two center coordinates and at least one amplitude. Let $p_i$ count its active geometry and shape options and $g_{i,k}$ its channel groups on mode $k$. The number $P$ of trainable scalars includes one shared shape parameter and cannot exceed the budget $B$,
\begin{equation}
 P=2N+1+\sum_{i=1}^N\left(p_i+\sum_{k\in\mathcal A_i}g_{i,k}\right)\le B .
 \label{eq:budget}
\end{equation}
Figure~\ref{fig:selection-cost} counts only amplitudes. With its center, a new splat costs at least three scalars. The rendering file also stores discrete indices (Appendix~\ref{app:indices}).

\subsection{Error Reduction per Parameter}
As in matching pursuit \citep{mallat}, we use the residual $\br=\bI-\widehat{\bI}$ to guide allocation. An edit changes the image by $\Delta\bI$ at a cost of $\Delta P>0$ scalars. Summing over pixels and RGB channels, we predict the reduction in the sum of squared errors (SSE) per added scalar,
\begin{equation}
 \mathrm{score}=
 \frac{2\inner{\br}{\Delta\bI}-\|\Delta\bI\|^2}{\Delta P}.
 \label{eq:score}
\end{equation}
For one optimally fitted amplitude, the numerator equals the gain in Eq.~\eqref{eq:mode-gain} evaluated on pixels. Dividing by $\Delta P$ lets us compare edits of different costs. Since proposals can overlap, Proposition~\ref{prop:bestm} does not apply to all edits.

\paragraph{Reallocating channels.}
For each of the 45 modes, we add its contribution back to the residual and refit each eligible channel grouping. We rank equal-cost edits by SSE reduction and removals by SSE increase per scalar freed (Appendix~\ref{app:regroup}).

\Needspace*{5\baselineskip}
\paragraph{Changing the footprint.}
Changes in geometry or shape compete with new amplitudes. Each proposed $\theta$ requires recomputing the coordinates, envelope and polynomials on pixels.

\subsection{Growth and Exchange}
We fit the grid amplitudes jointly at two resolutions and revise the allocation at step 120. Over 20 growth rounds, new splats at residual peaks compete with refinements to existing splats. For each proposed footprint, we select a mode and a channel group, then test a joint fit with a second amplitude (Appendix~\ref{app:projection}). With $R$ rounds left, the current round may spend at most $\lceil(B-P)/R\rceil$ scalars.

During growth, we score proposals using fitted amplitudes and initialize accepted edits to preserve the current image. New splats keep their proposed geometry and shape but start with zero amplitudes. New offsets and channels on existing splats start at zero, and split groups inherit the original amplitude. Adam then refines all active parameters. Grid revision and exchange use the fitted values directly.

Five exchange rounds free scalars by removing parameters or entire splats. We accept only batches that lower unclipped full-resolution MSE within budget. The last 2,400 steps refine a fixed allocation. We keep the state with the lowest full-resolution MSE after clipping RGB (Algorithm~\ref{alg:fit}).
%
% 11_experiments.tex
\section{Experiments}
\label{sec:experiments}

%
% figure/fig07_reconstruction.tex
\begin{figure*}[t]
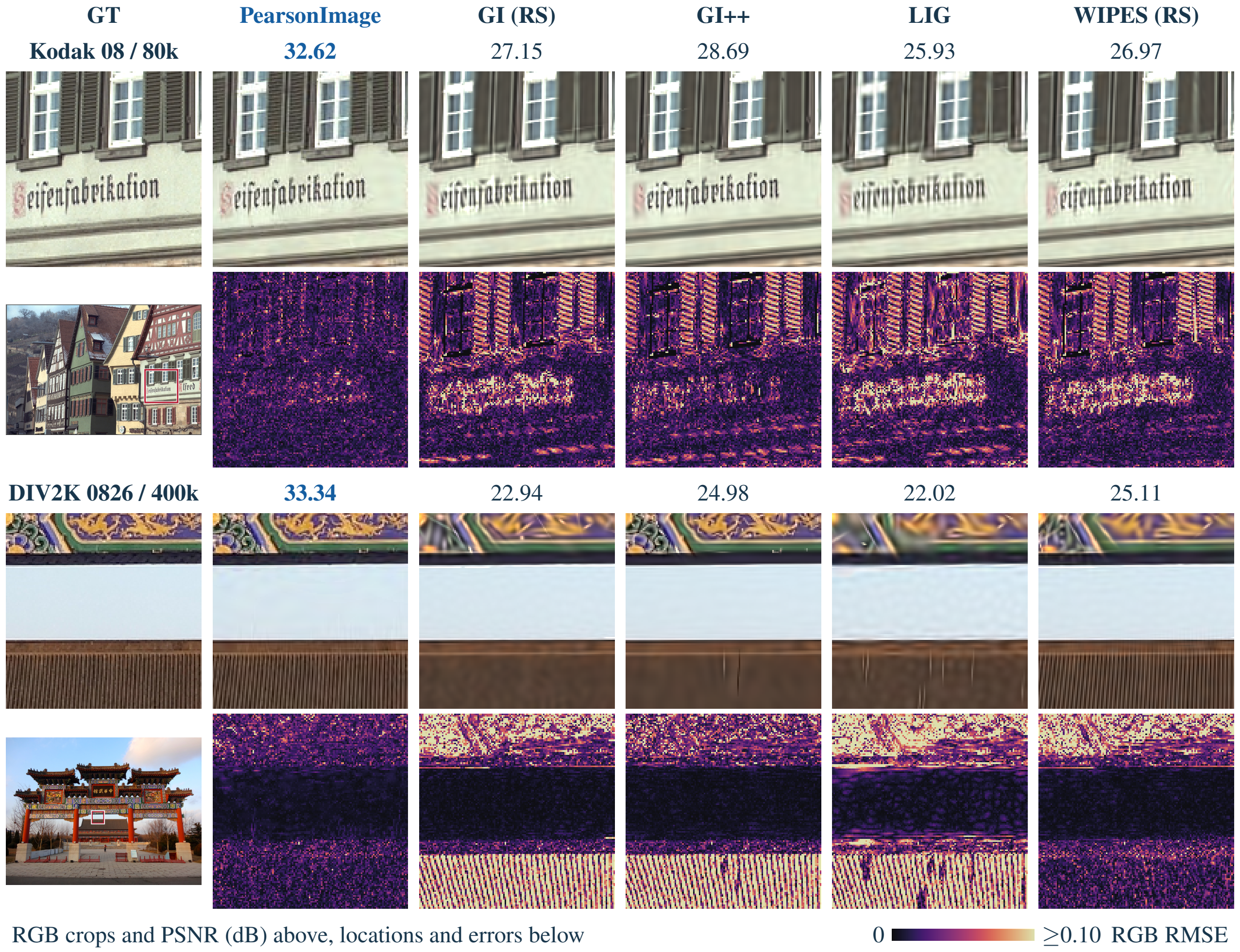

\centering
\PIcropgrid{%
 \PIcropblock{kodim08}{Kodak 08 / 80k}{0}
 \PIcropblock{0826_400k}{DIV2K 0826 / 400k}{5}}
\caption{Local reconstructions on Kodak and DIV2K at matched budgets. PSNR is measured on the $128\times128$ crops. All error maps share a scale capped at 0.10. Figures~\ref{fig:more-crops} and~\ref{fig:div2k-crops} show additional examples. Kodak 08 GT photo by Alfons Rudolph.}
\label{fig:crops}
\end{figure*}

\begin{table}[!b]
\caption{\textbf{Mean PSNR (dB) at four budgets.} Column maxima in bold. Tables~\ref{tab:kodak} and~\ref{tab:div2k} cover all 15 budgets.}
\centering\label{tab:main}
%
% table/table02_results.tex
\begingroup
\setlength{\tabcolsep}{0pt}
\renewcommand{\arraystretch}{1.22}
\small
\begin{tabular*}{\linewidth}{@{\extracolsep{\fill}}l*{4}{c}@{}}
\toprule
Dataset & \multicolumn{2}{c}{Kodak} & \multicolumn{2}{c@{}}{DIV2K} \\
\cmidrule(lr){2-3}\cmidrule(l){4-5}
Method / Budget & \makebox[28pt]{80k} & \makebox[28pt]{480k} & \makebox[28pt]{400k} & \makebox[28pt]{2.4M} \\
\midrule
GI (Cholesky) & 32.48 & 43.53 & 31.45 & 39.77 \\
GI (RS) & 32.58 & 43.64 & 31.55 & 40.05 \\
GI++ & 35.27 & 46.64 & 34.17 & 44.07 \\
LIG & 31.13 & 44.27 & 29.87 & 39.83 \\
WIPES (Cholesky) & 31.94 & 43.29 & 30.71 & 38.77 \\
WIPES (RS) & 32.03 & 43.32 & 30.86 & 38.70 \\
\midrule
\textbf{PearsonImage} & \textbf{38.55} & \textbf{56.92} & \textbf{37.33} & \textbf{52.61} \\
\bottomrule
\end{tabular*}%
\endgroup%
\end{table}
\subsection{Reconstruction Under a Scalar Budget}
We fit all 24 Kodak images \citep{kodak} at eight budgets (40k to 960k) and all 100 DIV2K validation images \citep{Agustsson_2017_CVPR_Workshops,timofte2017methods} at seven (80k to 7.2M). All 892 PearsonImage fits start from scratch and run for 6,000 steps. Baselines use their own schedules and checkpoints (Appendix~\ref{app:protocol}).

\Needspace*{6\baselineskip}
We measure PSNR at native resolution under equal budgets. We reload PearsonImage and clip RGB to $[0,1]$. GI, unquantized GI++ and both levels of Large Images are Gaussians (LIG) \citep{zhu2025lig} use eight scalars per splat. WIPES \citep{zhang2025wipes} uses ten. We test Cholesky and rotation--scale (RS) variants of GI and WIPES.

PearsonImage achieves the highest mean PSNR at all 15 budgets (Figure~\ref{fig:curves}, Table~\ref{tab:main}). We average the gains over GI++ across images at each budget, then give each budget equal weight. The resulting gains are \textbf{9.02\,dB} on Kodak and \textbf{8.97\,dB} on DIV2K. GI++ is the strongest baseline except at 800k and 960k on Kodak, where LIG leads. Against the best baseline at each Kodak budget, our mean gain is 8.82\,dB.

\paragraph{Local reconstruction.}
On DIV2K at 400k, PearsonImage improves crop PSNR over GI++ by 8.36\,dB on roof slats and 1.71\,dB on a basket (Figures~\ref{fig:crops} and~\ref{fig:div2k-crops}). Across all budgets, PearsonImage achieves higher full-image PSNR than GI++ on all 192 Kodak image--budget pairs and 693 of 700 DIV2K pairs (Figure~\ref{fig:paired-distribution}).

\subsection{Computational Efficiency}
\label{sec:efficiency}
For each frame, the renderer combines the selected modes and their amplitudes into three polynomials per splat, one per color channel, and rebuilds the spatial index (Appendix~\ref{app:execution}). On an A100 PCIe 40\,GB GPU, fitting a Kodak image at 480k takes 23.31\,s on average. After graph capture, full-frame rendering averages 4,181~FPS.

\Needspace*{4\baselineskip}
On Kodak, PearsonImage fits faster than GI++ at all eight budgets and renders faster at seven. At 960k, throughput is 1,584~FPS for PearsonImage and 1,604~FPS for GI++.

On DIV2K, both metrics favor PearsonImage up to 2.4M. At that budget, fitting an image takes 76.37\,s for PearsonImage and 209.40\,s for GI++, with rendering rates of 940 and 672~FPS, respectively. GI++ renders faster at 4M and above and fits faster at 5.6M and 7.2M.

Both methods time 100 frames after one evaluation pass. Training schedules differ, and we could not verify the baseline hardware (Appendix~\ref{app:protocol}).

\begin{table}[!b]
\caption{\textbf{Envelope, basis and degree ablations.} Mean PSNR (dB) over 24 Kodak or 100 DIV2K images. K denotes the maximum degree. The first two rows use Hermite products. The last three match the basis to the learned envelope.}
\centering\label{tab:controls}
%
% table/table03_signal.tex
\begingroup
\setlength{\tabcolsep}{0pt}
\renewcommand{\arraystretch}{1.15}
\small
\begin{tabular*}{\linewidth}{@{\extracolsep{\fill}}lcccc@{}}
\toprule
Dataset & \multicolumn{2}{c}{Kodak} & \multicolumn{2}{c@{}}{DIV2K} \\
\cmidrule(lr){2-3}\cmidrule(l){4-5}
Model / Budget & 80k & 480k & 400k & 2.4M \\
\midrule
Gaussian-K8 & 38.437 & 54.269 & 37.285 & 51.573 \\
Pearson--Hermite-K8 & 38.467 & 55.131 & 37.263 & 51.798 \\
\midrule
Pearson-K4 & 37.660 & 52.755 & 36.679 & 50.183 \\
Pearson-K6 & 38.180 & 55.483 & 37.057 & 51.586 \\
Pearson-K8 & \textbf{38.553} & \textbf{56.922} & \textbf{37.331} & \textbf{52.612} \\
\bottomrule
\end{tabular*}%
\endgroup%
\end{table}

\subsection{Envelope and Basis Ablations}
\label{sec:controls}
All three K8 models in Table~\ref{tab:controls} allow free mode selection and adaptive RGB grouping. Gaussian-K8 uses a Gaussian envelope with Hermite products. Pearson--Hermite-K8 learns the envelope shape and rescales coordinates while retaining the Hermite basis. Pearson-K8 also matches the basis to the envelope. We fit each model independently under the same budget and compute paired PSNR differences before rounding.

\paragraph{Learning the envelope.}
Relative to Gaussian-K8, Pearson--Hermite-K8 gains 0.030\,dB at 80k and 0.862\,dB at 480k on Kodak. On DIV2K, it loses 0.022\,dB at 400k and gains 0.225\,dB at 2.4M.

\begin{table}[!t]
\caption{\textbf{Interaction between envelope and signal degree.} Mean PSNR (dB) over 24 Kodak images at 480k. The bottom-right entry is the difference in PSNR gains from K0 to K8 (Pearson minus Gaussian), computed per image before rounding.}
\label{tab:envelope-degree}
\centering%
% table/table04_envelope_degree.tex
\begingroup
\small
\setlength{\tabcolsep}{0pt}
\renewcommand{\arraystretch}{1.15}
\begin{tabular*}{\linewidth}{@{\extracolsep{\fill}}lccc@{}}
\toprule
Envelope & K0 & K8 & K8 $-$ K0 \\
\midrule
Gaussian & 48.396 & 54.269 & +5.873 \\
Pearson & 49.366 & \textbf{56.922} & \textbf{+7.557} \\
\midrule
Pearson $-$ Gaussian & +0.969 & +2.653 & \textbf{+1.684} \\
\bottomrule
\end{tabular*}%
\endgroup%
\end{table}

\paragraph{Matching the basis.}
Pearson-K8 gains 0.086 to \textbf{1.791\,dB} over Pearson--Hermite-K8 on Kodak and 0.068 to \textbf{0.814\,dB} on DIV2K (Figure~\ref{fig:control-crops}). With Hermite modes normalized to equal continuous energy, the gain still averages 1.770\,dB on Kodak at 480k (Appendix~\ref{app:normalization-allocation}). Pearson-K8 leads Gaussian-K8 by 1.039\,dB on DIV2K at 2.4M (Table~\ref{tab:contrasts}).

\paragraph{Envelope and signal degree.}
At K0, the envelope sets the entire spatial profile of a splat. At K8, its shape also determines the pattern a single matched mode can draw. On Kodak at 480k, raising the cap from K0 to K8 yields a larger gain with Pearson than with Gaussian on all 24 images. The extra gain averages 1.684\,dB (Table~\ref{tab:envelope-degree}). This comparison includes both basis matching and budget reallocation. Each fit chooses its own splats, spatial modes and channel groups.

\Needspace*{5\baselineskip}
\paragraph{Budget dependence.}
At $\theta=0$, matched modes are Hermite products, so matching leaves the rendered signal unchanged for fixed coefficients. In Pearson-K8, the share of nonconstant amplitudes on splats with the default Gaussian shape falls from 60.43\% at 80k to 2.35\% at 480k on Kodak and from 62.28\% at 400k to 4.99\% at 2.4M on DIV2K (Table~\ref{tab:contrasts}). This leaves more scope for matching at larger budgets, though grid density and mode selection also change.

\paragraph{Mode correlations on pixels.}
To isolate the change in mode correlations, we hold geometry, envelopes and mode indices fixed and evaluate both bases at the same pixel centers. On DIV2K at 2.4M, matching reduces mean absolute correlation from 0.0748 to 0.0158 on the Pearson-K8 fits (Table~\ref{tab:pixel-modes}). Across images, this reduction correlates only weakly with the PSNR gain after independent refitting, which allows the splats and active modes to change. Even when matching lowers correlations, sampling can still change mode energies substantially (Table~\ref{tab:pixel-energy}).

\Needspace*{7\baselineskip}
\subsection{Degree Selection and Parameter Allocation}
\label{sec:degree}
\paragraph{Value of higher degrees.}
With free selection, K8 improves PSNR over K6 on 246 of 248 image--budget pairs. Mean gains range from 0.274 to 1.439\,dB (Table~\ref{tab:degrees}).

\paragraph{Cost of ordering.}
Ordered selection requires all lower-degree modes, including the constant. Selecting an eighth-degree mode thus costs at least 37 amplitudes versus one with free selection (Figure~\ref{fig:selection-cost}). On Kodak at 480k, no splat reaches degree six under ordered K8. Even at K4, free selection outperforms ordered K8 on all 24 images by \textbf{3.399\,dB} on average. At K8, the gap grows to 7.567\,dB (Table~\ref{tab:spending}).

\paragraph{Degrees retained.}
On Kodak at 480k, 785,500 splats reach degree eight under free selection. None uses all 36 lower-degree modes. Among them, 99.80\% skip at least one entire degree between one and seven. Only 1,872 represent their entire signal with one amplitude on a single eighth-degree mode (Appendix~\ref{app:sparsity}).

\paragraph{Ranking additions.}
On Kodak at 480k, we compare ranking additions by predicted SSE reduction per scalar (Eq.~\eqref{eq:score}) with ranking by total SSE reduction. Accounting for cost improves PSNR on all 24 images by \textbf{4.759\,dB} on average and raises the budget share of nonconstant amplitudes from 22.08\% to 52.51\% (Appendix~\ref{app:normalization-allocation}).

\subsection{Adaptive RGB Coefficients}
\label{sec:rgb}
We fit four variants independently on Kodak at 480k (Appendix~\ref{app:rgb}). With three independent constant coefficients per splat, adaptive grouping of nonconstant modes improves mean PSNR by 3.169\,dB over RGB sharing. Letting splats omit the constant or regroup its channels adds \textbf{1.108\,dB} when nonconstant modes use adaptive groups but costs 0.385\,dB when they share amplitudes across RGB.

In Pearson-K8, active nonconstant modes average 1.05 amplitudes each. Of these modes, 38.89\% affect one channel and 36.13\% share an amplitude across RGB. Splat \#253 in Figure~\ref{panel:signed-high} uses three eighth-degree modes, one for green, one for blue and one shared by red and green.

\subsection{Limitations}
On DIV2K at 400k, Pearson-K8 gains only 0.047\,dB over Gaussian-K8 on average and loses on 33 of 100 images. On DIV2K 0828 at 80k, our fit merges adjacent light trails that GI++ separates (Figure~\ref{fig:trails}).
%
% 03_related_work.tex
\section{Related Work}
\label{sec:related}

\paragraph{2D Gaussian image representations.}
GI fits images with constant-color Gaussians \citep{zhang2024gaussianimage}, while LIG fits Gaussians at multiple resolutions \citep{zhu2025lig}. Image-GS and GI++ use reconstruction error to guide splat placement \citep{zhang2025image,li2026gaussianimage++}, whereas EA-GI uses local entropy \citep{chen2026entropy}.

Networks predict initial fits \citep{zeng2025instant}, Gaussian groups \citep{pan2026sgi} or placement densities \citep{zhou2026gaussifier}. PearsonImage uses the residual to place splats and refine their local signals.

\paragraph{Signals within a footprint.}
Gabor Splatting and WIPES use localized sinusoids \citep{wurster2024gabor,zhang2025wipes}. Gaussian--Hermite functions pair a Gaussian envelope with Hermite polynomials \citep{shapelets}. 2DGH uses these polynomials to modulate planar opacity in 3D \citep{yu20252dgh}. HOGS fits Gaussian--Hermite expansions to grayscale images and volumes \citep{hogs}.

In arbitrary-scale super-resolution, networks predict continuous Gaussian fields \citep{hu2025gaussiansr,chen2025gsasr,peng2026continuoussr}. Resonant Brane Splatting predicts RGB coefficients per Hermite mode and skips small coefficients at render time \citep{federico2027rbs}. Our basis recovers Hermite products at the Gaussian limit. We select modes and RGB groups during fitting at one scalar per group.

\paragraph{Learnable spatial envelopes.}
In 3D, splats can learn decay rates \citep{hamdi2024ges} or boundaries \citep{huang2025deformable}, use Beta or Student-$t$ profiles \citep{beta,student}, or switch families \citep{edward2026amps}. In image analysis, the squared window sets the orthogonality weight \citep{martens1990hermite}. S\'ersiclets link a radial basis to a galaxy's light profile \citep{andrae2011sersiclets}. We keep Cartesian indices fixed across three Pearson profiles and adapt the polynomials to the squared envelope.

\paragraph{Capacity allocation.}
Scene models adapt directional coefficients \citep{papantonakis2024reducing}, couple texture resolution to splitting \citep{papantonakis2025texturing} or prune splats and spherical Gaussian lobes jointly \citep{chen2026megs}. CP-GS trades Gaussian count for precision under a byte budget \citep{dong2026cpgs}. We rank new splats, modes and channel splits by predicted error reduction per added scalar.
%
% 13_conclusion.tex
\section{Conclusion}
The shutter illustrates why the cost of selecting a pattern matters. A single high-degree mode can draw alternating bands, yet an ordering rule can put that pattern out of reach. Free selection at K4 outperforms ordered selection at K8 on Kodak at 480k, and matching the basis improves mean PSNR in all four settings. The basis determines what one amplitude can express. The selection rule determines whether a splat can afford it. For a new family of splats, these findings suggest evaluating the patterns available at a small scalar cost alongside the full space they span.

\clearpage
\section*{Impact Statement}
This work advances explicit image representation for low-level vision. Beyond compact image storage and transmission, the proposed representation could benefit arbitrary-scale image super-resolution by allowing each splat to adapt both its spatial envelope and internal texture. As with other reconstruction methods, errors in fine details may affect applications that require high fidelity.

\section*{AI Disclosure Statement}
The authors conceived the GFES framework and proposed pairing a learnable Pearson envelope with a local orthogonal expansion. They designed PearsonImage to allocate a fixed scalar budget adaptively and to apply the same rules for mode selection and RGB grouping at every degree, including zero. They chose the experimental comparisons and determined which claims the results supported.

The authors used OpenAI Codex to help develop the method and derivations, implement training and rendering, design and run experiments, analyze results, review the literature, select crops, prepare figures and tables, and draft and revise the paper. Checks included numerical tests of the formulas and comparisons against exported models and per-image records. The authors take full responsibility for the paper.

% Keep each reference intact and balance the last bibliography page.
\begingroup
\interlinepenalty=10000
\bibliographystyle{icml2027}
\bibliography{references}
\balance
\endgroup

\clearpage
\onecolumn
\appendix
\numberwithin{equation}{section}
\numberwithin{figure}{section}
\numberwithin{table}{section}
%
% table/appendix_style.tex
% Center group labels using the row strut at the current table's line spacing.
\makeatletter
\newcommand{\GroupCenter}[2]{%
  \raisebox{\dimexpr(\ht\@arstrutbox+\dp\@arstrutbox)*(1-#1)/2\relax}[0pt][0pt]{#2}}
% A two-level heading also spans the space around the intervening partial rule.
\newcommand{\TwoRowHead}[1]{%
  \raisebox{\dimexpr(\ht\@arstrutbox+\dp\@arstrutbox+\aboverulesep
    +\cmidrulewidth+\belowrulesep)/2\relax}[0pt][0pt]{#1}}
\makeatother

% In w{r} columns, center the heading over the full numeric field.
% In the ICML text face a digit occupies .5em and a decimal or comma .25em.
\newcommand{\NumHead}[1]{\multicolumn{1}{c}{#1}}
%
% appendix/contents.tex
\section*{Appendix}
\makeatletter
% ICML suppresses the document-wide contents. Record just the two levels
% of appendix headings, using the section anchors already set by hyperref.
\renewcommand{\addcontentsline}[3]{%
  \begingroup
  \in@{,#2,}{,section,subsection,}%
  \ifin@
    \addtocontents{toc}{\protect\contentsline{#2}{#3}{\thepage}{\@currentHref}}%
  \fi
  \endgroup}
\begingroup
  \hypersetup{linktoc=all}
  \setlength{\parskip}{0pt}
  \renewcommand{\l@section}[2]{%
    \addvspace{1.65em}%
    \@dottedtocline{1}{0pt}{2em}{\bfseries #1}{\bfseries #2}}
  \renewcommand{\l@subsection}[2]{%
    \addvspace{.59em}%
    \@dottedtocline{2}{2em}{2.9em}{#1}{#2}}
  \@starttoc{toc}
\endgroup
\makeatother
\clearpage
%
% appendix/A_foundations.tex
\section{Mathematical Foundations of Generalized Fourier Expansion Splatting}
\label{app:foundations}

\subsection{Signal Coordinates and Orthogonal Projection}
Table~\ref{tab:gfes} compares the signal domains in Eq.~\eqref{eq:gfes}. In 3DGS, spherical harmonics are orthogonal under the surface measure on the sphere of viewing directions. In PearsonImage the signal and envelope vary over the same local plane, so the envelope enters the inner product between rendered modes.

\begin{table}[htbp]
\centering
\caption{\textbf{Spatial envelopes and signal expansions in GFES.} Each row describes a single splat. Compositing, visibility and parameter sharing are separate choices.}
\label{tab:gfes}
%
% table/tableA1_gfes.tex
\begingroup
\small
\setlength{\tabcolsep}{0pt}
\renewcommand{\arraystretch}{1.2}
\begin{tabular*}{.88\linewidth}{@{\extracolsep{\fill}}llll@{}}
\toprule
Representation & Spatial envelope $W_i$ & Signal domain & Expansion \\
\midrule
GaussianImage & Gaussian & Constant & RGB only \\
3DGS & Projected Gaussian & Viewing direction $S^2$ & Spherical harmonics \\
WIPES & Gaussian & Phase circle & DC and cosine \\
Gaussian--Hermite & Gaussian & Local coordinates & Hermite polynomials \\
\midrule
PearsonImage & Pearson $G_{\theta_i}(q_i)$ & Local coordinates & Matched local polynomials \\
\bottomrule
\end{tabular*}%
\endgroup%
\end{table}

Let $\nu$ be a measure on the signal domain. For a scalar signal $f$ and orthonormal functions $\{\phi_k\}$ in $L^2(\nu)$, the best approximation using a finite set $\mathcal A$ is $\Pi_{\mathcal A}f=\sum_{k\in\mathcal A}a_k\phi_k$ with $a_k=\inner{f}{\phi_k}_\nu$. Orthogonality of the projection residual to the selected span gives
\begin{equation}
 \left\|f-\sum_{k\in\mathcal A}\tilde a_k\phi_k\right\|_\nu^2
 =\|f\|_\nu^2-\sum_{k\in\mathcal A}|a_k|^2+
   \sum_{k\in\mathcal A}|\tilde a_k-a_k|^2 .
 \label{eq:projection}
\end{equation}
The measure $\nu$ determines which coefficients minimize the error. We choose it to match the error after rendering.

\subsection{Orthogonality Under Spatial Localization}
\label{app:localization}
\paragraph{The image plane and the local plane.}
For one PearsonImage splat, let $\boldsymbol\mu$ be its center, $R$ the rotation through angle $\alpha$ and $S=\diag(s_x,s_y)$ its positive axis scales. The envelope and the signal in Eq.~\eqref{eq:render} use
\begin{equation}
 \bz=T(\bx)=\frac{S^{-1}R^\top(\bx-\boldsymbol\mu)}{\sqrt{1+\frac{\theta}{2}}},
 \qquad q=\|\bz\|^2,\qquad W(\bx)=G_\theta(q).
 \label{eq:equalcoord}
\end{equation}
Write $\mathcal R f(\bx)=W(\bx)f(T(\bx))$ for the rendered contribution of a local signal $f$. The inverse coordinate map multiplies area by $s_xs_y(1+\theta/2)$. For any two local signals $f,h$ of finite energy, changing variables to $\bz=(u,v)^\top$ gives
\begin{equation}
 \begin{aligned}
 \inner{\mathcal R f}{\mathcal R h}
 &=s_xs_y\left(1+\frac{\theta}{2}\right)\int_{\R^2} f(\bz)h(\bz)G_\theta(q)^2\,du\,dv\\
 &=\pi s_xs_y\inner{f}{h}_{\rho_\theta}.
 \end{aligned}
 \label{eq:pearson-inner}
\end{equation}
The second line uses the normalization in Eq.~\eqref{eq:weight}, derived in Appendix~\ref{app:profile-moments}. Taking $f=h=1$ gives the envelope energy in Eq.~\eqref{eq:area-correction}. Taking two local basis functions gives Eq.~\eqref{eq:energy}.

\begin{proposition}[Localized isometry]
For a fixed envelope $W$ on $\Omega$ and a measurable coordinate map $T$, let $C=\int_\Omega W^2\,d\bx$ with $0<C<\infty$. Give each measurable set $A$ the fraction of envelope energy that maps into it,
\[
 \nu(A)=\frac{1}{C}\int_{\{\bx\in\Omega:\,T(\bx)\in A\}}W(\bx)^2\,d\bx .
\]
For $f,h\in L^2(\nu)$,
\begin{equation}
 \inner{\mathcal R f}{\mathcal R h}_{L^2(\Omega)}
 =C\inner{f}{h}_{L^2(\nu)}.
 \label{eq:isometry}
\end{equation}
\end{proposition}
\begin{proof}
By definition, $\nu$ is the distribution of $T(\bx)$ when $\bx$ has density $W^2/C$. Taking the expectation of $f(T(\bx))h(T(\bx))$ and multiplying by $C$ gives Eq.~\eqref{eq:isometry}.
\end{proof}
Sampling replaces the integral by a pixel sum and can change orthogonality. Cross terms between splats involve $W_iW_j$ and two coordinate maps, so Eq.~\eqref{eq:isometry} only guarantees orthogonality within each splat for a matching basis.

\subsection{Finite Energy and the Degree Limit}
\label{app:moments}
Let $\mathcal P_K$ be the space of bivariate polynomials through total degree $K$. The compact and Gaussian weights admit all degrees. Polynomials are dense on the weighted disk by uniform approximation of continuous functions and in the Gaussian case by Hermite completeness. For $\theta<0$, the squared profile decays as $q^{2/\theta}$. A degree-$K$ polynomial has angular mean square asymptotic to a positive multiple of $q^K$. Since $du\,dv=\tfrac12\,dq\,d\varphi$, the criterion for finite energy is
\begin{equation}
 \int_1^\infty q^{K+\frac{2}{\theta}}\,dq<\infty
 \quad\Longleftrightarrow\quad K+\frac{2}{\theta}<-1
 \quad\Longleftrightarrow\quad \theta>-\frac{2}{K+1}\quad(\theta<0).
\end{equation}
At equality the integral diverges logarithmically. We enforce this bound even for constant-color splats so they can acquire any degree through $K$ during training.

\subsection{Best \texorpdfstring{$M$}{M}-Term Approximation With Channel Groups}
\label{app:bestm}
Fix one splat on the continuous plane and hold the current prediction fixed. Write $\mathbf 1_{\mathcal S}$ for the indicator vector of a nonempty subset $\mathcal S$ of the RGB channels. A candidate $j=(k,\mathcal S)$ adds one scalar amplitude times $\mathbf v_j=\mathbf 1_{\mathcal S}\psi_k$. For two candidates $(k,\mathcal S)$ and $(l,\mathcal T)$, Eq.~\eqref{eq:energy} gives
\begin{equation}
 \inner{\mathbf 1_{\mathcal S}\psi_k}{\mathbf 1_{\mathcal T}\psi_l}
 = |\mathcal S\cap \mathcal T|\,C\,\delta_{kl},\qquad C=\pi s_xs_y .
 \label{eq:group-inner}
\end{equation}
Thus different spatial modes are orthogonal. On a given mode, two groups are orthogonal exactly when they share no channel.

\begin{proposition}[Optimal subset within a splat]
\label{prop:bestm}
Consider a fixed collection of one-scalar additions to a splat with matched modes. On each mode, let the proposed groups be pairwise disjoint and use only channels outside its current groups. Write $b_j=\inner{\br}{\mathbf v_j}$ and $E_j=\|\mathbf v_j\|^2=|\mathcal S|C$ for $j=(k,\mathcal S)$. Among all subsets of $M$ additions, choosing the $M$ largest $b_j^2/E_j$ and setting $a_j=b_j/E_j$ minimizes squared error.
\end{proposition}
\begin{proof}
For a subset $\mathcal J$, Eq.~\eqref{eq:group-inner} eliminates the cross terms. Completing the square gives
\begin{equation}
 \left\|\br-\sum_{j\in\mathcal J}a_j\mathbf v_j\right\|^2
 =\|\br\|^2-\sum_{j\in\mathcal J}\frac{b_j^2}{E_j}
 +\sum_{j\in\mathcal J}E_j\left(a_j-\frac{b_j}{E_j}\right)^2 .
 \label{eq:shared-projection}
\end{equation}
The stated amplitudes make the last sum zero. Maximizing the middle sum of gains then gives the stated subset.
\end{proof}

For one addition, $b_j^2/E_j$ is Eq.~\eqref{eq:mode-gain}. With all three channels tied, $E_j=3C$. With independent channels, three scalars give a total gain of $\sum_c\inner{r_c}{\psi_k}^2/C$. Alternative partitions of the same channels can overlap, so the proposition does not rank all partitions together. On a pixel grid the single-addition formula still holds with the sampled energy whenever it is positive. Distinct sampled modes can have nonzero cross terms.

\subsection{Degree Truncation and Sparse Selection}
Let $\Pi_K$ project onto $\mathcal P_K$ in $L^2(\rho_\theta)$ and let $\mathcal A$ select a subset of the indices $\mathcal J_K=\{(m,n):m,n\ge0,\ m+n\le K\}$. For a local signal $f$ and an orthonormal basis of $\mathcal P_K$ under $\rho_\theta$, Eqs.~\eqref{eq:projection} and~\eqref{eq:pearson-inner} give
\begin{equation}
 \|\mathcal R f-\mathcal R\Pi_{\mathcal A} f\|^2
 = C\left(\underbrace{\|f-\Pi_K f\|_{\rho_\theta}^2}_{\text{degree truncation}}
       +\underbrace{\sum_{k\in\mathcal J_K\setminus\mathcal A}
             |\inner{f}{\phi_k}_{\rho_\theta}|^2}_{\text{omitted coefficients}}\right).
 \label{eq:errors}
\end{equation}
At fixed geometry and envelope, changing the basis preserves the first term. An orthogonal change of basis can redistribute energy between retained and omitted coefficients, changing the second term. For fixed Hermite products under a non-Gaussian envelope, the selected modes generally have a non-diagonal Gram matrix. Computing the best projection then requires accounting for their cross terms. The fixed-Hermite control in Table~\ref{tab:controls} measures the effect of the basis after each model selects and fits its own terms.
%
% appendix/B_polynomials.tex
\section{Explicit Construction of Pearson Orthogonal Polynomials}
\label{app:polys}

For a selected index $(m,n)$, the renderer needs one polynomial $\phi_{mn}^{(\theta)}$ of degree $d=m+n$. We construct all $d+1$ polynomials of that degree together. Radial symmetry lets us start with angular frequency $\ell$ and radial degree $r$, where $\ell+2r=d$. We then convert to Cartesian indices within each degree.
\[
 \underbrace{R_{\ell r}^{(\theta)}(q)}_{\text{radial polynomial}}
 \quad\xrightarrow{\ \text{add angular variation and normalize}\ }\quad
 \underbrace{\chi_{\ell r\sigma}^{(\theta)}(u,v)}_{\text{two-dimensional polynomial}}
 \quad\xrightarrow{\ \text{mix within degree }d\ }\quad
 \underbrace{\phi_{mn}^{(\theta)}(u,v)}_{\text{Cartesian term}} .
\]
Here $\sigma$ distinguishes the cosine and sine components. The first two stages depend on $\theta$. The last uses the same matrix $O_d$ for every shape, as in Eq.~\eqref{eq:cartesian}. Training selects the final Cartesian terms.

Throughout this appendix $(u,v)$ are the components of the local coordinate $\bz$ in Eq.~\eqref{eq:equalcoord}. Assume $\theta>-2/(K+1)$, and set
\begin{equation}
 q=u^2+v^2,\qquad h(q)=1-\frac{\theta q}{2},\qquad
 A_j=2+j\theta,\qquad P_s=\prod_{j=1}^s A_j,\qquad P_0=1 .
\end{equation}
The interval $J_\theta$ of integration in $q$ is $[0,2/\theta)$ for positive $\theta$ and $[0,\infty)$ otherwise. All factors $A_j$ with $1\le j\le K+1$ are positive.

\paragraph{Gaussian limit of the envelope.}
For $|\theta q/2|<1$, expanding the logarithm in Eq.~\eqref{eq:envelope} gives
\begin{equation}
 \log G_\theta(q)
 =-\frac{q}{2}\sum_{j=0}^\infty\frac{\left(\frac{\theta q}{2}\right)^j}{j+1}
 =-\frac{q}{2}-\frac{\theta q^2}{8}+O(\theta^2q^3).
 \label{eq:center}
\end{equation}
The first shape-dependent term is fourth order in local distance. In $(u,v)$ the envelope has value one, zero gradient and Hessian $-I_2$ at the center. At fixed $q$ the expansion gives the Gaussian limit and $\partial_\theta G_\theta(q)|_{\theta=0}=-q^2e^{-q/2}/8$.

\subsection{Moments of the Squared Envelope}
\label{app:profile-moments}
Write $I_s=\int_{J_\theta}q^sG_\theta(q)^2\,dq$. On the interior of $J_\theta$ we have
\begin{equation}
 \frac{d}{dq}\left[h(q)G_\theta(q)^2\right]=-\frac{A_1}{2}G_\theta(q)^2.
\end{equation}
At the right endpoint $q^s h(q)G_\theta(q)^2$ vanishes by compact support, exponential decay or $s+1+2/\theta<0$ on the negative branch. Integration gives $I_0=2/A_1$. For $s>0$ the term at the origin also vanishes, giving $A_1 I_s=2s I_{s-1}-s\theta I_s$. Hence
\begin{equation}
 I_s=\frac{2s}{A_{s+1}}I_{s-1}=\frac{2^{s+1}s!}{P_{s+1}},
 \qquad Z_\theta=\pi I_0=\frac{2\pi}{2+\theta}.
\end{equation}
Averaging powers of $\cos\varphi$ and $\sin\varphi$ over the circle gives the moments of the normalized weight $\rho_\theta$ in Eq.~\eqref{eq:weight},
\begin{equation}
 \mathbb E_{\rho_\theta}[q^s]=\frac{2^s s!\,P_1}{P_{s+1}},\qquad
 \mathbb E_{\rho_\theta}[u^{2a}v^{2b}]
 =\frac{(2a-1)!!(2b-1)!!\,P_1}{P_{a+b+1}} .
 \label{eq:moments}
\end{equation}
We use $(-1)!!=1$, $s\le K$ and $a+b\le K$. An integrable monomial odd in either coordinate has zero mean by reflection. Equation~\eqref{eq:moments} therefore determines the entire Gram matrix of monomials through degree $K$.

\paragraph{Low-order polynomials.}
Table~\ref{tab:low} gives the first six Cartesian polynomials for checking the general construction. Substituting the moments from Eq.~\eqref{eq:moments} into their pairwise inner products under $\rho_\theta$ gives the identity matrix.

\begin{table}[htbp]
\centering
\caption{\textbf{The first six local polynomials in the Cartesian basis.} The coefficients $b_+$ and $b_-$ normalize radial and directional variation before mixing. The shape superscript is suppressed.}
\label{tab:low}
%
% table/tableB1_low_orders.tex
\begingroup
\small
\setlength{\tabcolsep}{0pt}
\renewcommand{\arraystretch}{1.5}
\begin{tabular*}{.64\linewidth}{@{\extracolsep{\fill}}ccl@{}}
\toprule
Degree & Local polynomial & Expression in $(u,v)$ \\
\midrule
0 & $\phi_{00}$ & $1$ \\
1 & $\phi_{10},\,\phi_{01}$ & $\sqrt{A_2}\,u,\quad\sqrt{A_2}\,v$ \\
\GroupCenter{3}{2} & $\phi_{20}$ & $\tfrac12[b_+(U+V)+b_-(U-V)]$ \\
 & $\phi_{11}$ & $\sqrt{A_2 A_3}\,uv$ \\
 & $\phi_{02}$ & $\tfrac12[b_+(U+V)-b_-(U-V)]$ \\
\midrule
\multicolumn{3}{@{}c@{}}{$A_j=2+j\theta,\qquad U=u^2-1/A_2,\qquad V=v^2-1/A_2$} \\
\multicolumn{3}{@{}c@{}}{$b_+=\sqrt{A_2^2 A_3/(2A_1)},\qquad b_-=\sqrt{A_2 A_3/2}$} \\
\bottomrule
\end{tabular*}%
\endgroup%
\end{table}

% Let the polynomial table precede the construction it illustrates.
\newpage
\subsection{Construction at Arbitrary Admissible Degree}
\label{app:radial}
\paragraph{Angular and radial factors.}
We use the harmonic decomposition of multivariate polynomials \citep{dunkl2014orthogonal}. For each total degree $d\le K$, take $r=0,\ldots,\lfloor d/2\rfloor$ and $\ell=d-2r$. With $\varphi$ the polar angle of $(u,v)$, define
\begin{equation}
 H_{\ell,c}=\operatorname{Re}(u+\mathrm i v)^\ell=q^{\frac{\ell}{2}}\cos(\ell\varphi),
 \qquad H_{\ell,s}=\operatorname{Im}(u+\mathrm i v)^\ell=q^{\frac{\ell}{2}}\sin(\ell\varphi).
\end{equation}
Let $Y_{\ell,\sigma}$ denote the cosine ($\sigma=c$) or sine ($\sigma=s$). At $\ell=0$ we retain only $H_{0,c}=1$. The product factors as
\begin{equation}
 H_{\ell,\sigma}(u,v)R_{\ell r}^{(\theta)}(q)
   =\underbrace{q^{\frac{\ell}{2}} R_{\ell r}^{(\theta)}(q)}_{\text{full radial profile}}
    \underbrace{Y_{\ell,\sigma}(\varphi)}_{\text{angular factor}}.
\end{equation}
The polynomial $R_{\ell r}^{(\theta)}$ in Table~\ref{tab:families} has degree $r$ in $q$. The full radial profile has degree $d=\ell+2r$ in $\sqrt q$. For two products with the same angular factor, the powers $q^{\ell/2}$ multiply to $q^\ell$. Since $du\,dv=\tfrac12\,dq\,d\varphi$, their inner product under $\rho_\theta$ is proportional to
\begin{equation}
 \int_{J_\theta} R_{\ell r}^{(\theta)}(q) R_{\ell r'}^{(\theta)}(q)\,
                      q^\ell G_\theta(q)^2\,dq .
 \label{eq:radial-product}
\end{equation}

\paragraph{One finite formula for the three branches.}
Dropping the superscript for brevity, define a monic polynomial by
\begin{equation}
 R_{\ell r}(q)=
  \sum_{j=0}^{r}(-2)^{r-j}\binom rj
  \frac{(\ell+r)!}{(\ell+j)!}\,
  \frac{P_{d-r+j}}{P_d}\,q^j .
 \label{eq:radial}
\end{equation}
The last term is $q^r$. The coefficients remain finite at zero shape. To derive them, start from the Rodrigues expression
\begin{equation}
 R_{\ell r}(q)=
 \frac{(-2)^rP_{d-r}}{P_d\,q^\ell G_\theta(q)^2}
 \frac{d^r}{dq^r}\left[q^{\ell+r}h(q)^r G_\theta(q)^2\right].
 \label{eq:rodrigues}
\end{equation}
On the interior, $(h^a G_\theta^2)'=-(A_a/2)h^{a-1}G_\theta^2$. In the product rule, let $a$ of the $r$ derivatives act on $h^rG_\theta^2$ and the remaining $r-a$ on $q^{\ell+r}$. After dividing out the weight we get
\begin{equation}
 \frac{1}{q^\ell G_\theta^2}
 \frac{d^r}{dq^r}\left[q^{\ell+r}h^rG_\theta^2\right]
 =\sum_{a=0}^r\binom ra\frac{(\ell+r)!}{(\ell+a)!}
 \left(-\frac{1}{2}\right)^a\frac{P_r}{P_{r-a}}\,q^a h^{r-a}.
 \label{eq:leibniz}
\end{equation}
For $\theta=0$, $h=1$ and each summand contributes a single power of $q$. For $\theta\ne0$, expanding $h^{r-a}$ and collecting $q^j$ uses the convolution
\[
 \sum_{a=0}^j\binom ja\frac{(\ell+j)!}{(\ell+a)!}\theta^{j-a}\frac{P_r}{P_{r-a}}
 =\frac{P_{\ell+r+j}}{P_{\ell+r}}.
\]
Dividing both sides by $\theta^j j!$ gives Vandermonde's identity for the two upper indices $r+2/\theta$ and $\ell+j$. Since $\ell+r=d-r$, multiplying by the prefactor in Eq.~\eqref{eq:rodrigues} gives Eq.~\eqref{eq:radial}. The polynomial extends to the endpoints by continuity.

\paragraph{Jacobi, Laguerre and finite Jacobi systems.}
For $\theta\ne0$, substitute $x=1-\theta q$ in Eq.~\eqref{eq:radial-product}. Up to a positive constant the measure becomes
\begin{equation}
 q^\ell G_\theta(q)^2\,dq \ \propto\
 \begin{cases}
 (1-x)^\ell(1+x)^{\frac{2}{\theta}}|dx|,& -1<x<1,\quad\theta>0,\\[3pt]
 (x-1)^\ell(x+1)^{\frac{2}{\theta}}|dx|,& 1<x<\infty,\quad\theta<0 .
 \end{cases}
\end{equation}
The positive branch is the classical Jacobi system. The negative branch gives a finite Jacobi system on a half-line, also called Romanovski--Jacobi polynomials. Finiteness follows from $2r+\ell+2/\theta<-1$. The Gaussian case has weight $q^\ell e^{-q}$ and uses generalized Laguerre polynomials. With the standard normalizations of \citet{dlmf}, matching the leading coefficient in $q$ yields
\begin{equation}
 R_{\ell r}^{(\theta)}(q)=
 \begin{cases}
 \displaystyle\frac{(-2)^r r!\,P_{d-r}}{P_d}
    P_r^{\left(\ell,\,\frac{2}{\theta}\right)}(1-\theta q),&\theta\ne0,\\[5pt]
 (-1)^r r!\,L_r^{(\ell)}(q),&\theta=0 .
 \end{cases}
 \label{eq:jacobi}
\end{equation}
Here $P_r^{(\alpha,\beta)}$ denotes a Jacobi polynomial, whereas $P_s$ without superscripts is the finite product defined above.
Equation~\eqref{eq:jacobi} makes explicit how the envelope shape enters the radial basis. A related example in galaxy image analysis is the s\'ersiclet expansion, where the S\'ersic index controls both the radial weight and the oscillation scale of the associated Laguerre polynomials \citep{andrae2011sersiclets}.

\paragraph{Generalized Zernike polynomials.}
For $\theta>0$ let $z=\sqrt{\theta/2}\,(u+\mathrm i v)$ and $\gamma=2/\theta$. The squared envelope on the unit disk becomes $(1-|z|^2)^\gamma$. Jacobi symmetry gives
\begin{equation}
 (u+\mathrm i v)^\ell P_r^{(\ell,\gamma)}(1-\theta q)
 \ \propto\ z^\ell P_r^{(\gamma,\ell)}(2|z|^2-1).
\end{equation}
The right-hand side is a disk polynomial of index $(r+\ell,r)$ up to a constant \citep[Eq.~18.37.1]{dlmf}. Taking its real and imaginary parts gives the generalized Zernike polynomials. The ordinary Zernike weight is uniform, corresponding to $\gamma=0$. For finite positive shape the disk weight is nonuniform.

\subsection{Orthogonality and Normalization}
\label{app:mixing}
\begin{proposition}[Finite Pearson basis]
\label{prop:basis}
For $\theta>-2/(K+1)$, the normalized polynomials $\chi_{\ell r\sigma}^{(\theta)}$ with $\ell+2r\le K$ form an orthonormal basis of $\mathcal P_K$ under $\rho_\theta$. Any orthogonal mixing within each degree preserves this property.
\end{proposition}
\begin{proof}
Angular integration annihilates products with distinct frequencies or orthogonal sine and cosine factors. The mean square of the angular factor is $c_0=1$ and $c_\ell=1/2$ for $\ell>0$. At fixed angular index put $F(q)=q^{\ell+r}h^rG_\theta^2$. Pairing Eq.~\eqref{eq:rodrigues} with $q^j$ in the radial measure and integrating $r$ times by parts yields
\begin{equation}
 \int_{J_\theta} q^j R_{\ell r}(q)\,q^\ell G_\theta(q)^2\,dq
 = \frac{2^rP_{d-r}}{P_d}\int_{J_\theta}
 F(q)\,\frac{d^r q^j}{dq^r}\,dq,\qquad 0\le j\le r .
\end{equation}
At zero the powers of $q$ in $F$ eliminate every boundary term. At a compact edge at least the factor $h^{1+2/\theta}$ remains. The Gaussian tail dominates all powers, and for negative $\theta$ each boundary term at infinity is at most of order $q^{\ell+r+j+1+2/\theta}$, which tends to zero by $j\le r$ and Eq.~\eqref{eq:moment}. Thus $R_{\ell r}$ is orthogonal to all lower radial degrees.

By monicity its squared norm uses the same integral with $j=r$. Repeated integration using $(h^aG_\theta^2)'=-(A_a/2)h^{a-1}G_\theta^2$ gives $\int_{J_\theta}F(q)\,dq=2^{d-r+1}(d-r)!\,P_r/P_{d+1}$. Including the angular factor and the normalization of the measure gives
\begin{equation}
 N_{\ell r}^2=\|H_{\ell,\sigma}R_{\ell r}\|_{\rho_\theta}^2
 =c_\ell\,2^d r!(d-r)!\,
     \frac{P_1P_rP_{d-r}}{P_{d+1}P_d},\qquad
 \chi_{\ell r\sigma}^{(\theta)}=\frac{H_{\ell,\sigma}R_{\ell r}}{N_{\ell r}}.
 \label{eq:radial-norm}
\end{equation}
Counting both angular factors for $\ell>0$ gives $d+1$ polynomials at degree $d$ and $(K+1)(K+2)/2=\dim\mathcal P_K$ in total. Orthogonal mixing preserves their identity Gram matrix.
\end{proof}

\subsection{Cartesian Mixing From the Gaussian Limit}
\label{app:gaussian}
The basis just constructed distinguishes angular frequencies. To label terms by the two local axes, we fix a reference at $\theta=0$, where the weight separates in $u$ and $v$. We determine the change of basis at this reference and apply it unchanged as the shape varies.

\paragraph{The reference basis.}
At $\theta=0$, $P_s=2^s$ and $\rho_0=\pi^{-1}\exp[-(u^2+v^2)]$. Taking the coefficientwise limit in Eq.~\eqref{eq:radial} from either side gives $(-1)^r r! L_r^{(\ell)}(q)$. The weight factors into two Gaussian densities with variance $1/2$. As in the conversion from polar to Cartesian shapelets \citep{massey2005polar}, we choose the change of basis at this shape to recover the normalized Hermite products
\begin{equation}
 \phi_{mn}^{(0)}(u,v)=\mathcal H_{mn}(u,v)
 =\frac{\He_m(\sqrt{2}u)\He_n(\sqrt{2}v)}{\sqrt{m!\,n!}},
 \qquad m+n\le K .
 \label{eq:hermite}
\end{equation}
Here $\He_m$ is the probabilists' Hermite polynomial. The products $\mathcal H_{mn}$ form an orthonormal basis of $\mathcal P_K$ under $\rho_0$.

\paragraph{Determining the matrix from leading terms.}
For each $d$, index the real polynomials by $\lambda=(\ell,r,\sigma)$ with $\ell+2r=d$. Both $\{\chi_\lambda^{(0)}\}$ and $\{\mathcal H_{d-k,k}\}_{k=0}^d$ are orthonormal bases of $\mathcal P_d\ominus\mathcal P_{d-1}$ under $\rho_0$, taking $\mathcal P_{-1}=\{0\}$. Hence an orthogonal matrix $O_d$ expresses the former in the latter. Matching the terms of degree $d$ determines all entries. Any difference left after matching would have degree at most $d-1$ and would be orthogonal to itself.

Let $h_{\lambda k}$ denote the coefficient of $u^{d-k}v^k$ in $H_{\ell,\sigma}q^r$. By monicity and Eq.~\eqref{eq:radial-norm}, its coefficient in $\chi_\lambda^{(0)}$ is $h_{\lambda k}/\sqrt{c_\ell r!(d-r)!}$. Only $\mathcal H_{d-k,k}$ contributes this monomial among the degree-$d$ Hermite products, with coefficient $2^{d/2}/\sqrt{(d-k)!\,k!}$. Their ratio gives the entry $O_{\lambda k}$. Applying the inverse transformation $O_d^\top$ to the normalized polynomials at any admissible $\theta$ now gives
\begin{equation}
 O_{\lambda k}=h_{\lambda k}
 \sqrt{\frac{(d-k)!\,k!}{c_\ell 2^d r!(d-r)!}},
 \qquad
 \phi_{d-k,k}^{(\theta)}=\sum_{\lambda}O_{\lambda k}\chi_{\ell r\sigma}^{(\theta)},
 \qquad 0\le k\le d .
 \label{eq:mixing}
\end{equation}
The entries of $O_d$ depend only on the degree and the angular and Cartesian indices. Proposition~\ref{prop:basis} therefore guarantees orthonormality at every admissible shape. The coefficients in Eqs.~\eqref{eq:radial} and~\eqref{eq:radial-norm} depend continuously on $\theta$, so the Cartesian polynomials converge coefficientwise to the Hermite products as $\theta\to0$.

Equations~\eqref{eq:radial}, \eqref{eq:radial-norm} and~\eqref{eq:mixing} recover Table~\ref{tab:low} for $d\le 2$. In Figure~\ref{fig:teaser}, splat~A scales the entire combination of angular orders $0,2,4,6,8$ in $\phi_{08}^{(\theta)}$ with one amplitude.

\subsection{Sampling the Continuous Representation}
\label{app:sampling}
Pixel $(i,j)$ has center $(i+0.5,j+0.5)$ in column--row order. In the coordinates of Eq.~\eqref{eq:equalcoord}, the condition $G_\theta(q)\ge\varepsilon$ with $\varepsilon=10^{-5}$ gives
\begin{equation}
 q\le q_\varepsilon(\theta)=
 \begin{cases}
 \displaystyle-\frac{2\bigl(\exp(\theta\log\varepsilon)-1\bigr)}{\theta},&\theta\ne0,\\[5pt]
 -2\log\varepsilon,&\theta=0 .
 \end{cases}
 \label{eq:cutoff}
\end{equation}
For $\theta>0$, the full disk $q<2/\theta$ is already the integration domain of the orthogonality proof. The numerical threshold further restricts that disk. For $\theta\le0$ it truncates an infinite domain. The threshold bounds the envelope alone, and a polynomial can amplify the discarded tail. We use the same criterion during fitting and evaluation. Equation~\eqref{eq:center} gives the envelope derivative at zero shape for fixed $q$. The full shape derivative also includes the dependence of $\bz$ and $\phi^{(\theta)}$ on $\theta$.

\paragraph{A sampled example.}
Splat~A in Figure~\ref{fig:teaser} has center $(649.35620117,269.49038696)$ in Kodak 08, scales $s_x=s_y=1.5$, zero rotation and $\theta\simeq 0.21440929$. It selects $(0,8)$ but omits $(0,6)$. At the 69 pixel centers within the cutoff, the two matched modes have normalized inner product $-0.52174$. The sum of squared $(0,8)$ samples divided by $\pi s_xs_y$ is $1.61631$. The full compact support contains exactly the same pixel centers. Here sampling accounts for the departure from Eq.~\eqref{eq:energy}. Keeping the envelope and coordinates fixed, Hermite products give normalized inner products of $-0.84971$ on the plane (Figure~\ref{fig:matching}) and $-0.79428$ on the pixel grid (Figure~\ref{fig:pixel-gram}).

\subsection{Rendered Modes Across Envelope Shapes}
\label{app:atlas}
\begin{figure}[!hp]
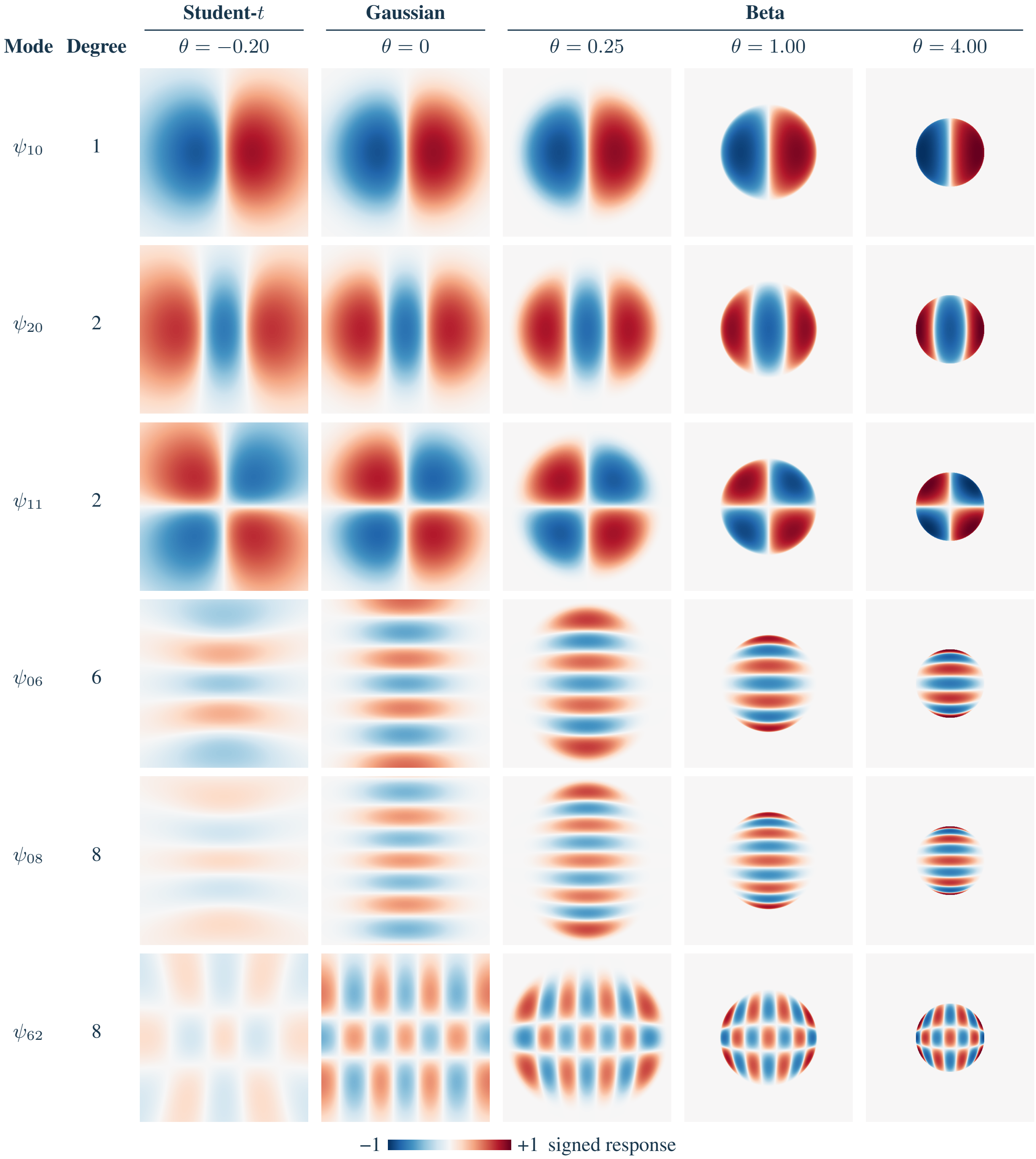

\centering
\begingroup\PItext
\setlength{\cmidrulewidth}{.55pt}
\setlength{\tabcolsep}{3pt}
% Use the same shape columns as Figure 3, with a shared scale per mode.
\newcommand{\PIatlasrow}[2]{%
  $\psi_{#1}$ & #2 &
  \PIcell{.154\linewidth}{basis/01-#1}&\PIcell{.154\linewidth}{basis/03-#1}&
  \PIcell{.154\linewidth}{basis/04-#1}&\PIcell{.154\linewidth}{basis/05-#1}&
  \PIcell{.154\linewidth}{basis/07-#1}}
\begin{tabular}{@{}ccccccc@{}}
 & & \PIhead{Student-$t$} & \PIhead{Gaussian} & \multicolumn{3}{c}{\PIhead{Beta}}\\
 \cmidrule(lr){3-3}\cmidrule(lr){4-4}\cmidrule(lr){5-7}
 \textbf{Mode} & \textbf{Degree} & $\theta=-0.20$ & $\theta=0$ &
 $\theta=0.25$ & $\theta=1.00$ & $\theta=4.00$\\\noalign{\vskip 4pt}
 \PIatlasrow{10}{1}\\\noalign{\vskip 4pt}
 \PIatlasrow{20}{2}\\\noalign{\vskip 4pt}
 \PIatlasrow{11}{2}\\\noalign{\vskip 4pt}
 \PIatlasrow{06}{6}\\\noalign{\vskip 4pt}
 \PIatlasrow{08}{8}\\\noalign{\vskip 4pt}
 \PIatlasrow{62}{8}\\\noalign{\vskip 6pt}
\end{tabular}\par
\PIsigned
\endgroup
\caption{Signed modes evaluated analytically at five prescribed shapes. Each row shares a scale, with red for positive and blue for negative values. The modes $\psi_{06}$ and $\psi_{08}$ remain orthogonal on the continuous plane in every column (Figure~\ref{fig:matching}). One coefficient yields horizontal bands with $\psi_{08}$ or oscillations along both axes with $\psi_{62}$.}
\label{fig:atlas}
\end{figure}

For Figures~\ref{fig:modes} and~\ref{fig:atlas} we evaluate the formulas at fixed shapes $\theta\in\{-0.2,0,0.25,1,4\}$. Figure~\ref{fig:modes} omits the $0.25$ column. We sample a common $481\times481$ grid over $[-3,3]^2$ before the area correction. For each shape we divide both coordinates by $\sqrt{1+\theta/2}$ to obtain $\bz$ in Eq.~\eqref{eq:equalcoord} and evaluate the rendered mode $\psi_{mn}$ without envelope truncation. For each mode, we divide by its peak absolute response over all grid points and all five shapes, then apply $D_a(z)=\operatorname{asinh}(az)/\operatorname{asinh}(a)$ with $a=20$.

%
% figure/figB1_atlas.tex
\clearpage
%
% appendix/C_optimization.tex
\section{Budgeted Approximation and Optimization}
\label{app:optimization}

\begin{algorithm}[htbp]
\caption{Fitting PearsonImage under a scalar budget. All images and budgets use the same schedule.}
\label{alg:fit}
%
% table/algorithm01_budget.tex
\begin{algorithmic}
\STATE \textbf{Input} RGB image $\bI$ with $\min(H,W)\ge 2$, scalar budget $B\ge4$, degree cap $K=8$.
\STATE Initialize grid geometry and shared shape (Eq.~\eqref{eq:grid-init}). Fit channel amplitudes at both resolutions (Eq.~\eqref{eq:grid-fit}).
\FOR{$t=1,\ldots,6000$}
  \STATE Render at half resolution for $t\leq 600$ and at full resolution thereafter.
  \IF{$t>600$ and at least one Adam update has followed the most recent addition}
    \STATE Record the current state if its clipped RGB MSE is the lowest so far.
  \ENDIF
  \STATE Take one Adam step on the unclipped RGB MSE.
  \IF{$t=120$}
    \STATE Refit channel groups and test changes to grid splats. Accept a batch only if full-resolution MSE decreases.
  \ELSIF{$t\in\{720,840,\ldots,3000\}$}
    \STATE Compare new splats, group refinements and footprint changes by predicted SSE reduction per added scalar.
    \STATE With $R$ rounds left (including this one), add up to $\lceil(B-P)/R\rceil$ scalars without raising full-resolution MSE.
  \ELSIF{$t\in\{3120,3240,\ldots,3600\}$}
    \STATE Pair additions with removals as needed. Consider equal-cost regroupings on untouched splats (Appendix~\ref{app:batch}). Accept only if $P\leq B$ and the unclipped full-image MSE decreases.
  \ENDIF
\ENDFOR
\STATE Score the final iterate and \textbf{return} the feasible state with the lowest clipped full-resolution RGB MSE.
\end{algorithmic}
\end{algorithm}

\subsection{Geometry and Shape Parameters}
\label{app:parameters}
Given a base scale $s_i^{(0)}$, each splat can adjust log size $b_i$, half the log aspect ratio $a_i$ and rotation $\alpha_i$. Inactive variables are zero. The two scales are
\begin{equation}
 s_{x,i}=s_i^{(0)}e^{b_i+a_i},\qquad
 s_{y,i}=s_i^{(0)}e^{b_i-a_i}.
 \label{eq:axes}
\end{equation}
Varying $a_i$ preserves $s_{x,i}s_{y,i}$. Grid splats share a learned scalar $\beta$. Let $g_i$ indicate grid membership and $t_i$ indicate an active shape offset $\Delta_i$. In Eq.~\eqref{eq:budget}, $p_i$ counts active geometry variables plus $t_i$. With $\softplus(x)=\log(1+e^x)$, we set
\begin{equation}
 \theta_i=\softplus(o+g_i\beta+t_i\Delta_i)-\softplus(o),
 \qquad o=\log\left(\exp\left(\frac{2}{9}\right)-1\right).
 \label{eq:shape}
\end{equation}
As $g_i\beta+t_i\Delta_i$ ranges over the real line, $\theta_i$ ranges over $(-2/9,\infty)$ and crosses zero at zero input.

\subsection{Initialization and Continuous Optimization}
Let $A=HW$ be the area of an image in pixels and let $B$ be its scalar budget. We initialize an approximately regular grid with
\begin{equation}
 N_0=\max\left(1,\left\lfloor\frac{B^3}{6(B^2+A^2)}\right\rfloor\right),
 \qquad s_{\mathrm{grid}}=0.48\sqrt{\frac{A}{N_0}},\qquad
 \theta_{\mathrm{grid},0}=\frac{B}{2(B+A)}.
 \label{eq:grid-init}
\end{equation}
The row count is $\lceil N_0/\lceil\sqrt{N_0 W/H}\rceil\rceil$. We split $N_0$ evenly, assigning any extras to the first rows. Centers lie at cell midpoints. We invert Eq.~\eqref{eq:shape} for $\beta$ with all local offsets inactive. Grid membership fixes the base scale and access to $\beta$ even as centers move.

\paragraph{Fitting the initial signal.}
For each candidate we fit one amplitude jointly to full-resolution pixels and the centers of complete $2\times2$ blocks, using the block means as coarse targets. For a given mode and channel, let $d_f,d_h$ be the inner products with the target and $E_f,E_h$ the squared mode norms at full and half resolution. A coarse sample represents four pixels, giving
\begin{equation}
 d=d_f+4d_h,\qquad E=E_f+4E_h,\qquad
 a^*=\frac{d}{E},\qquad \mathrm{gain}=\frac{d^2}{E}.
 \label{eq:grid-fit}
\end{equation}
We ignore zero-energy candidates. At the budgets tested, the full model can afford three initial amplitudes per grid site. We select the highest-gain mode independently in each channel and multiply its fitted amplitude by $0.55$. Channels selecting the same mode with exactly equal fitted amplitudes share a scalar. We omit zero-gain channels and discard sites left without a signal. When only one or two amplitudes fit, we use the joint search in Appendix~\ref{app:projection} with the same weighting for cross terms. The RGB ablation with an adaptive constant and shared nonconstant modes uses joint projection even for three amplitudes (Appendix~\ref{app:rgb}). These two sampling grids are combined only for initialization.

We minimize unclipped RGB MSE. For 600 steps we average complete $2\times2$ target blocks and render at their centers, then switch to full resolution. Adam \citep{adam} uses decays $(0.9,0.999)$ and denominator offset $10^{-12}$. Structural decisions use a fresh full-resolution render after Adam. The initial learning rates are $0.025$ for centers, $0.008$ for $b_i$, $0.009$ for $a_i$ and the shape variables, $0.014$ for rotation and $0.004$ for all signal amplitudes. At step $t$ we multiply them by
\begin{equation}
 0.012+0.988\,\frac{1+\cos\left(\frac{\pi(t-1)}{5999}\right)}{2}.
\end{equation}
Surviving variables retain their Adam moments and update counts. New variables start with zero moments and counts.

\subsection{Spatial Proposals and Their Costs}
\label{app:proposals}
At step 120 we revise existing grid splats using a full-resolution residual. The addition allowance is $L=\min(N_{\rm grid},B-P)$, where $N_{\rm grid}$ counts retained grid splats. Alongside the continuous proposals in Appendix~\ref{app:regroup}, we test $\theta\in\{-0.12,0,0.25,0.5,1\}$ with size multipliers $1,0.75,1.25$. Activating a local shape costs one scalar, or two with a size change. We invert Eq.~\eqref{eq:shape} and subtract $\beta$ to initialize the offset.

Growth runs every 120 steps from 720 through 3,000. With $R$ of the 20 rounds left, including the current round, the scalar allowance $Q$ and limit $C_{\rm site}$ on candidate centers are
\begin{equation}
 Q=\left\lceil\frac{B-P}{R}\right\rceil,\qquad
 C_{\rm site}=\min\!\left(A,\max\!\left(\left\lceil\frac{Q}{3}\right\rceil,
              \operatorname{round}(0.018B),1\right)\right).
\end{equation}
We score a candidate center by $\|\sum_{\bx\in V}\br(\bx)\|^2/|V|$, the SSE reduction from fitting a constant RGB correction on a window $V$. At image boundaries we zero-pad the residual and retain the full window area in the denominator. At each pixel we maximize over $3\times3$, $5\times5$, $11\times11$, $21\times21$, $3\times13$ and $13\times3$ windows. We prioritize positive scores that are local maxima in a $7\times7$ neighborhood. With stride $\min(4,\lfloor\sqrt{A/C_{\rm site}}\rfloor)$, we retain the highest-priority site in each cell, including partial cells, and take the top $C_{\rm site}$ sites.

At each site we multiply a base scale of 1.5 pixels by $1$, $0.5$, $\sqrt R$ (if $R>1$), $(0.4,2.5)$ or $(2.5,0.4)$. Each anisotropic pair changes only the aspect variable in Eq.~\eqref{eq:axes}, costing one scalar. For each footprint we try the five shapes above and fit one or two signal amplitudes. New splats use the Gaussian by default. A nonzero shape requires one offset. With two center coordinates and up to one geometry option, the total cost ranges from three to six scalars. For each site, combination of active parameters and cost, we keep the proposal with the largest predicted gain.

\subsection{Joint Projection of Two Signal Amplitudes}
\label{app:projection}
At a candidate site, we first choose the best sampled RGB mode $\mathbf v=\mathbf 1_{\mathcal S}\psi_k$ by Eq.~\eqref{eq:mode-gain}. The search covers all 45 spatial modes and all seven nonempty channel groups. We keep this one-amplitude proposal and also test a second amplitude. A second group on the same spatial mode must be disjoint from $\mathcal S$. For each eligible candidate $\mathbf w$, we remove the part already explained by $\mathbf v$ and compute the additional reduction in SSE,
\begin{equation}
 \mathbf w_\perp=\mathbf w-\mathbf v\frac{\inner{\mathbf v}{\mathbf w}}{\|\mathbf v\|^2},
 \qquad
 \Delta\SSE_{\rm extra}=\frac{\inner{\br}{\mathbf w_\perp}^2}{\|\mathbf w_\perp\|^2}.
 \label{eq:projection-extra}
\end{equation}
Here all inner products sum over sampled pixels and channels. We discard a direction if its remaining energy is at most $10^{-6}$ times its original energy plus $10^{-12}$. We choose the largest positive additional gain and refit both amplitudes in the original coordinates. This gives the least-squares solution for the selected pair. We do not enumerate all pairs.

During growth, we use the fitted amplitudes to score proposals. New splats retain their proposed geometry and shape but start with zero signal amplitudes. New geometry and shape variables on existing splats start at zero. For a split, each subgroup inherits the old amplitude. Newly covered channels start at zero. Grid revision and exchange use the fitted values directly.

\subsection{Channel Groups and Footprint Changes}
\label{app:regroup}
On an existing splat, fix a sampled spatial mode $\psi$ with current RGB coefficient $\bc$. To compare channel groupings, remove this contribution from the prediction, giving the residual $\widetilde{\br}=\br+\bc\psi$. A grouping $\mathcal G$ consists of disjoint nonempty channel sets. The empty grouping removes the mode. For $\|\psi\|^2>10^{-12}$ the best amplitude for group $\mathcal S$ and the net gain over the current prediction are
\begin{align}
 a_{\mathcal S}^*&=\frac{\sum_{c\in \mathcal S}\inner{\widetilde r_c}{\psi}}{|\mathcal S|\,\|\psi\|^2},\\
 \Delta\SSE(\mathcal G)
 &=\|\br\|^2-\|\widetilde{\br}\|^2
   +\sum_{\mathcal S\in\mathcal G}|\mathcal S|\,\|\psi\|^2(a_{\mathcal S}^*)^2 .
 \label{eq:regroup}
\end{align}
The last sum is additive because the groups cover disjoint channels. The first two terms account for replacing the old coefficient. The cost change is the difference between the new and old group counts.

Of the 15 possible groupings, including omission, we consider changes of $+1$, $0$ or $-1$ scalar. For each splat we retain the best signal change at each allowed cost across all modes. Growth allows only additions that preserve each existing group as a union of new groups. Grid revision and exchange also allow equal-cost replacements and removals. Removing the last amplitude requires dropping the entire splat, releasing its center and active options as well.

For geometry and shape, we differentiate the rendered RGB contribution by centered differences at $\pm0.02$ in Adam coordinates. If the squared norm of this derivative is at most $10^{-12}$, the increment is zero. Otherwise we project the residual onto the derivative and cap the increment at $\pm0.35$. We then rerender for Eq.~\eqref{eq:score}.

We propose activating rotation on its own only if the aspect ratio parameter is active or a nonconstant mode has a nonzero coefficient. If neither condition holds later, rotation remains active until explicitly removed. All three stages can also activate aspect and rotation together when both are absent. We take centered differences of the target RGB image with replicated borders and average the gradient outer products over channels and the valid part of a $7\times7$ window at the splat center. For the resulting matrix $T$, we fix the angle at $\tfrac12\operatorname{atan2}(2T_{xy},T_{xx}-T_{yy})$ before differentiating aspect. We take $\operatorname{atan2}(0,0)=0$. This choice of principal direction matters because a half-turn reverses odd-degree modes.

Every 120 steps from 3,120 through 3,600, exchange allows $J=\operatorname{round}(0.01B)$ scalars each for removals and additions. We use the same site search as in growth with $Q=J$ and $R=1$. Dropping a local shape offset restores the grid shape or, off the grid, a Gaussian.

\subsection{Choosing a Feasible Batch}
\label{app:batch}
Let $L_{\rm add}$ denote the addition allowance $L$, $Q$ or $J$ for the current stage. We rank additions with positive gain by decreasing SSE reduction per scalar, breaking ties by proposal order. We rank removals by increasing SSE cost per scalar released. Each list retains up to $\max(256,8L_{\rm add})$ proposals. Equal-cost changes form a separate list of up to $L_{\rm add}$ proposals ranked by positive SSE reduction.

\paragraph{Selecting compatible edits.}
We consider additions in rank order, allowing at most one edit per existing splat and one new splat per site. During growth, additions can use only the remaining budget. During exchange, if an addition exceeds the remaining budget, we consider compatible removals in rank order up to the removal limit. We accept the combination only if the removals free enough scalars and their total predicted increase in SSE is strictly smaller than the predicted reduction from the addition. Any unused scalars remain available for later proposals. During grid revision, we also accept compatible removals that reduce SSE on their own. Finally, we consider equal-cost changes on splats that have not yet been modified.

\paragraph{Full-image check.}
We evaluate the proposed batch against the current unclipped full-resolution MSE. During growth, the MSE may stay the same or decrease. Grid revision and exchange require a strict decrease. On rejection, we halve the smaller of the current allowance and the number of added scalars plus equal-cost edits, rounding down. We retry with the same ranked lists until a batch succeeds or the allowance reaches zero. In the latter case we retain the current layout. The last 2,400 updates refine a fixed layout. Among eligible iterates, we select the one with the lowest full-resolution MSE after clipping RGB.

\clearpage
\subsection{Evaluating a Sparse Expansion}
\label{app:execution}
\paragraph{From selected modes to RGB polynomials.}
For each splat, we expand the channel groups and combine the selected modes into three polynomials in the local coordinates. Each Cartesian mode preserves the parity of its two exponents. When both indices are even for all active modes, only 15 of the 45 monomials can contribute. We use a compact evaluation layout for these splats. The temporary monomial coefficients add no trainable scalars or file entries.

\paragraph{Graph replay.}
At full resolution we capture the forward pass, loss and backward pass in a CUDA graph for each active layout. Active amplitudes receive gradients even when their values are zero. Layout changes trigger recapture. On tile-intersection overflow we discard the pass and retry with a larger buffer before updating Adam or recording a checkpoint.

For repeated rendering we capture a separate CUDA graph for the fitted model. Each replay recomputes the transforms and polynomial coefficients, rebuilds the tile index, evaluates the envelope-weighted RGB signals and returns the full frame. We run one evaluation replay, then time 100 consecutive replays with synchronization at both ends. Setup and file access are excluded.

\begin{table}[htbp]
\centering
\caption{\textbf{Kodak resource use on an A100 PCIe 40\,GB.} Selection estimates parameter allocation time on the host without synchronizing at every decision. Capture measures the one-time cost of recording the rendering graph. We average times across images and report the maximum memory use observed during training. PyTorch's reserved memory includes allocated memory.}
\label{tab:resources}
%
% table/tableC1_resources.tex
\begingroup
\small
\setlength{\tabcolsep}{0pt}
\renewcommand{\arraystretch}{1.04}
\begin{tabular*}{\linewidth}{@{\extracolsep{\fill}}lc w{r}{2.75em} w{r}{2.25em} w{r}{3.5em} w{r}{2.75em}@{}}
\toprule
Dataset & Budget & \NumHead{Selection (s)} & \NumHead{Capture (ms)} & \NumHead{Allocated (MiB)} & \NumHead{Reserved (MiB)} \\
\midrule
\GroupCenter{8}{Kodak} & 40k & 3.58 & 20.46 & 199.71 & 322 \\
 & 80k & 3.68 & 17.67 & 259.30 & 382 \\
 & 160k & 4.11 & 18.43 & 265.78 & 390 \\
 & 320k & 5.31 & 19.55 & 279.75 & 458 \\
 & 480k & 7.59 & 35.17 & 295.25 & 568 \\
 & 640k & 10.05 & 20.57 & 327.02 & 710 \\
 & 800k & 12.61 & 28.66 & 447.76 & 942 \\
 & 960k & 15.05 & 29.28 & 560.87 & 1,138 \\
\bottomrule
\end{tabular*}
\endgroup\space
\end{table}

\subsection{Lossless Storage of Active Indices}
\label{app:indices}
We store the $P$ trainable values as FP32 numbers. A 65-byte header records image and model metadata, including the number of surviving grid splats at the start of the file. For each splat, four bits mark the active geometry and shape options and six bits give the number $s$ of selected spatial modes. We number all 45 modes from zero by increasing degree, then by increasing $n$ among indices $(m,n)$ of the same degree. For sorted mode indices $i_1<\cdots<i_s$, we store the subset rank $\sum_{j=1}^s\binom{i_j}{j}$ in $\lceil\log_2\binom{45}{s}\rceil$ bits.

Four more bits per selected mode identify its grouping among the 14 nonempty possibilities. The grouping determines how many FP32 amplitudes follow in the signal array. We pack the index bits across splats and round up to a whole byte only at the end. The total file size is $65+4P$ bytes plus this index stream.
%
% appendix/D_experiments.tex
\clearpage
\section{Supplementary Experiments}
\label{app:experiments}

\subsection{Complete Main Results}
\label{app:protocol}
Tables~\ref{tab:kodak} and~\ref{tab:div2k} cover 105 method--budget pairs. Each group of seven rows shares a parameter budget $B$ (k denotes $10^3$, M denotes $10^6$). We use unquantized models. PearsonImage follows Eq.~\eqref{eq:budget}. GI, GI++ and LIG use eight scalars per allowed Gaussian. WIPES uses ten, including two frequencies.

\paragraph{Baseline checkpoints.}
We report the recorded evaluations of the saved baseline models. GI and WIPES use the final state after 50,000 steps. GI++ starts with half the allowed number of Gaussians and adds more within the budget. At each of 50,000 steps, GI++ measures training PSNR before the update. If it improves, GI++ saves the parameters after the update. The reported scores use the restored checkpoint. LIG fits one eighth of the Gaussians at half resolution and the rest to the full-resolution residual. It uses the final state after 30,000 updates at each level.

\paragraph{Quality.}
Each budget covers the entire corresponding dataset at native resolution. With intensities in $[0,1]$, PSNR is $-10\log_{10}(\mathrm{MSE})$ in dB, using all three channels. We average per-image PSNR and multiscale structural similarity (MS-SSIM) \citep{wang2003multiscale}. We compute differences before rounding the means, using the precision available in the per-image records. Some baseline logs store scores to four decimal places. For PearsonImage, we score the reloaded representation in floating point before display quantization.

\begin{figure}[!htbp]
\centering
\begingroup\PItext
\pgfplotstableread[col sep=comma,row sep=\\]{%
ours_mb,ours,gipp_mb,gipp,gic_mb,gic,gir_mb,gir,lig_mb,lig,wc_mb,wc,wr_mb,wr\\
0.1904735,34.51407416377521,0.24289033333333335,31.767425,0.182909,29.86556172816781,0.182646,29.94795676969755,0.163204,28.496716666666668,0.179232,29.3433625,0.178972,29.455479166666667\\
0.38087775,38.55314425967989,0.48255966666666666,35.26878333333333,0.363005,32.48486508409033,0.362742,32.584216689050315,0.323076,31.133291666666665,0.355232,31.9438,0.354972,32.033320833333335\\
0.760953,43.714278872227844,0.9344583333333334,39.05885833333333,0.723005,36.006849193352956,0.722742,36.151469760755006,0.643076,34.71756666666667,0.707232,35.38055416666667,0.706972,35.480354166666665\\
1.5112300416666666,50.62134856168181,1.7839063333333331,43.53093333333334,1.443005,40.636691608401925,1.442742,40.99676918269158,1.28314,39.89867916666667,1.411232,40.0267375,1.410972,40.1174875\\
2.2663875416666666,56.92210887046228,2.5586503333333335,46.639745833333336,2.163005,43.53462837090625,2.162742,43.63727362870408,1.923076,44.265054166666665,2.115232,43.288608333333336,2.114972,43.32205833333333\\
3.013538125,60.00559303500707,3.241469,49.049933333333335,2.883005,43.309298658810214,2.882742,41.07454141283572,2.563268,48.23982083333333,2.819232,45.379041666666666,2.818972,45.4412625\\
3.7728890416666667,66.98505146234474,3.845253,51.029870833333334,3.603005,38.92331146727747,3.602742,35.36369934061704,3.203076,51.384879166666664,3.523232,45.34981666666667,3.522972,45.588970833333335\\
4.51233025,69.62518353180876,4.387621,52.430879166666664,4.323005,33.708178132876,4.322742,30.472902612476663,3.84314,53.69980833333334,4.227232,40.89510416666667,4.226972,42.5754\\
}\PIKodak
\pgfplotstableread[col sep=comma,row sep=\\]{%
ours_mb,ours,gipp_mb,gipp,gic_mb,gic,gir_mb,gir,lig_mb,lig,wc_mb,wc,wr_mb,wr\\
0.37989334999999996,29.824295685457585,0.48294292,28.14579,0.363005,26.540087780237887,0.362742,26.611847814174396,0.323076,24.794349,0.355232,25.909073,0.354972,26.088746\\
1.90258369,37.33112421398623,2.30982996,34.17014,1.803005,31.446302859225376,1.802742,31.548093764404054,1.603204,29.872748,1.763232,30.705608,1.762972,30.856271\\
3.80116039,42.00034421933181,4.5602542800000005,37.397932,3.603005,34.211396120592475,3.602742,34.33658623445685,3.203076,32.927168,3.523232,33.349466,3.522972,33.466317000000004\\
11.315260539999999,52.61198548689691,13.13553492,44.065781,10.803005,39.7665450658354,10.802742,40.04752913831998,9.603076,39.826055,10.563232,38.765651,10.562972,38.698106\\
18.85773616,58.788184389441724,20.5163522,48.055487,18.003005,40.653038594357966,18.002742,38.81681815084489,16.003076,44.862841,17.603232,41.416721,17.602972,41.441305\\
26.386461280000002,66.53054102317898,26.8240002,50.786667,25.203005,35.53140910514749,25.202742,31.24164386303021,22.40314,48.96777,24.643232,40.880245,24.642972,42.903281\\
33.850139770000006,70.75286525449032,32.33711892,52.395898,32.403005,29.74876942862733,32.402742,25.424359257246177,28.80314,52.021246,31.683232,35.982299,31.682972,42.853733\\
}\PIDiv
\newcommand{\StoragePlot}[2]{%
  \addplot[pi #1] table[x=#1_mb,y=#1] #2;}
\newcommand{\StorageAxis}[3]{%
\begin{tikzpicture}
\begin{axis}[pi axis,scale only axis,width=.89\linewidth,height=165pt,
 title={#1},xlabel={Mean file size (MB)},ylabel={PSNR (dB)},
 xmin=0,enlarge x limits=false,ymin=23,ymax=72,ytick={25,30,35,40,45,50,55,60,65,70},#3]
 \StoragePlot{gic}{#2}\StoragePlot{gir}{#2}
 \StoragePlot{wc}{#2}\StoragePlot{wr}{#2}
 \StoragePlot{lig}{#2}\StoragePlot{gipp}{#2}\StoragePlot{ours}{#2}
\end{axis}
\end{tikzpicture}}
%
% figure/psnr_legend.tex
\newcommand{\PSNRkey}[2]{\tikz[baseline=-.55ex]{%
 \draw[pi #1] plot[mark repeat=2,mark phase=2] coordinates {(0,0) (.25,0) (.5,0)};}\kern3pt#2}
% The legend and axes share one set of plot styles.
\noindent\PSNRkey{ours}{\PIlabel{PearsonImage}}\hfill
\PSNRkey{gipp}{GI++}\hfill
\PSNRkey{lig}{LIG}\hfill
\PSNRkey{gic}{GI (Cholesky)}\hfill
\PSNRkey{gir}{GI (RS)}\hfill
\PSNRkey{wc}{WIPES (Cholesky)}\hfill
\PSNRkey{wr}{WIPES (RS)}\par\smallskip
\StorageAxis{Kodak}{\PIKodak}{xmax=5,xtick={0,0.5,...,5}}\par\medskip
\StorageAxis{DIV2K validation}{\PIDiv}{xmax=36,xtick={0,4,...,36}}
\endgroup
\caption{Mean PSNR versus measured file size for FP32 models on Kodak and DIV2K. Each point corresponds to a budget in Figure~\ref{fig:curves}. We average file size and per-image RGB PSNR over 24 Kodak images or 100 DIV2K images. Both axes are linear. File sizes include all data in the original model files, including indices and serialization metadata where present.}
\label{fig:storage}
\end{figure}
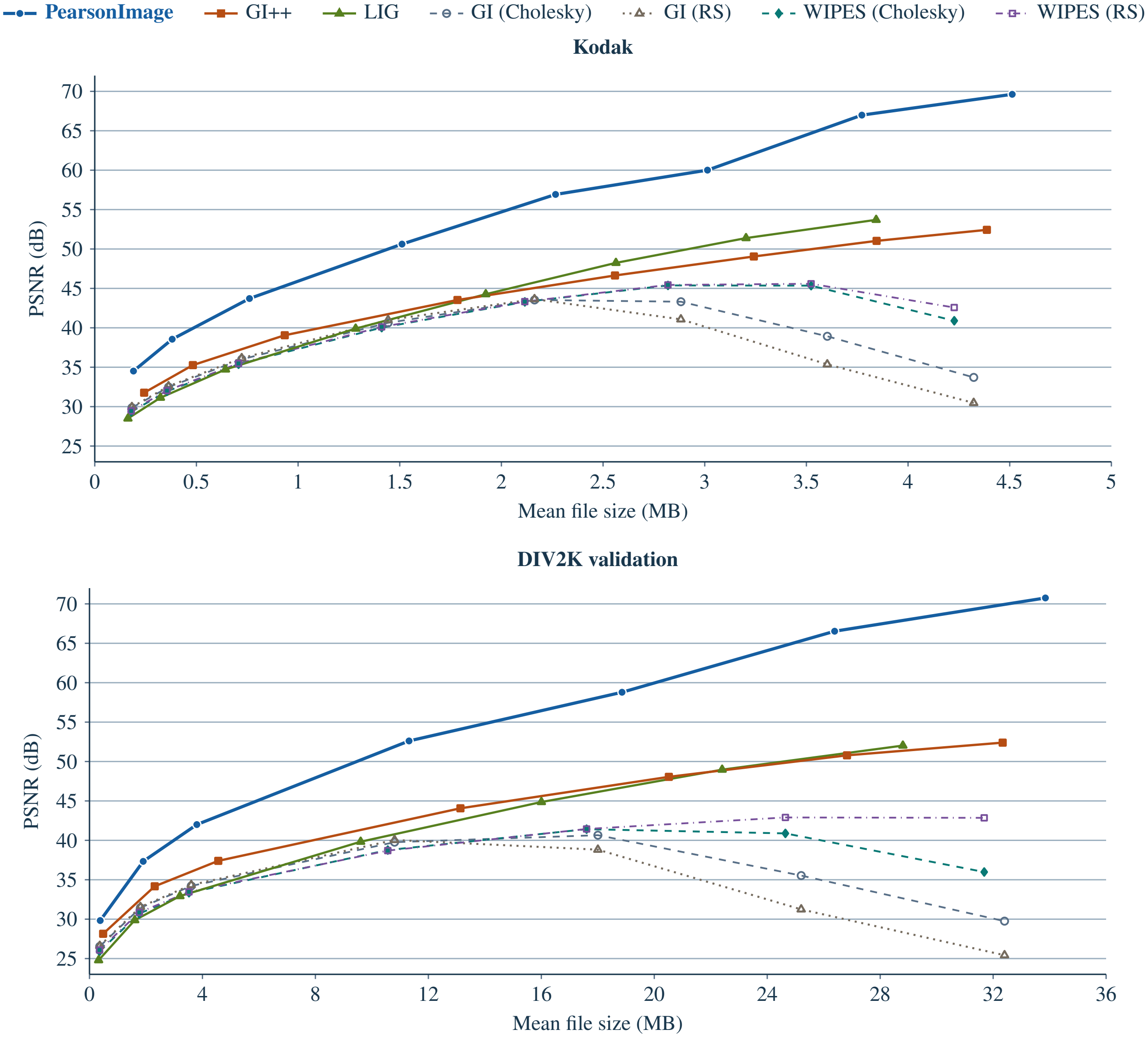

\paragraph{Representation size.}
The scalar budget counts active trainable values. Rendering also requires the selected geometry and shape fields, spatial mode indices and channel groups. The FP32 file occupies $4P+L_{\rm index}+65$ bytes, including $L_{\rm index}$ bytes for lossless indices and a 65-byte header (Appendix~\ref{app:indices}). At 80k and 480k on Kodak, the mean file sizes are 0.381 and 2.266\,MB, respectively, with $1\,\mathrm{MB}=10^6$ bytes. Figure~\ref{fig:storage} plots PSNR against measured file size for all seven configurations.

\paragraph{Timing.}
Train is the mean fitting time per image in seconds. Eval is the mean rendering time per frame in milliseconds. We average frame times and throughputs separately over images. For $n$ images with per-frame times $t_j$ in seconds, these means are $1000\sum_j t_j/n$ and $\sum_j(1/t_j)/n$, respectively. Inverting a dataset's mean FPS therefore need not recover its mean frame time.

We measure PearsonImage fitting and rendering times on an NVIDIA A100 PCIe 40\,GB GPU. Fitting time includes continuous updates, training graph capture, structure selection and best-state tracking. We exclude model initialization, file access and evaluation. After capturing the full-frame rendering graph (Appendix~\ref{app:execution}), we run one evaluation replay and synchronize the GPU. We then time 100 consecutive replays and synchronize before stopping the timer. For an elapsed time $T$ in seconds, throughput is $100/T$ FPS. Table~\ref{tab:resources} reports capture costs and peak training memory on Kodak.

The baseline timings come from the same runs as their quality scores. GaussianImage and WIPES use 100 forward passes. Neither timing loop explicitly synchronizes at its boundaries. After one evaluation pass, GaussianImage++ times 100 frames with synchronization at both ends of the loop. LIG times the forward passes at both levels and excludes upsampling and fusion. Differences in timing scope, synchronization and hardware limit cross-method speed comparisons.

\paragraph{Allocation and rendering setup.}
At 480k on Kodak the host timers attribute 7.59 of the 23.31 seconds per image to structure selection. The one-time rendering setup takes 35.17\,ms on average and is excluded from the timed replays.

\paragraph{Baseline PSNR at 4M and 7.2M on DIV2K.}
We compare independent fits at 4M and 7.2M on the same 100 images. At 7.2M, both GI variants have lower PSNR on every image. PSNR falls on 90 images for WIPES Cholesky and rises on 82 for WIPES RS.

To locate the errors at 7.2M, we identify each pixel channel whose prediction falls outside $[0,1]$ and measure its contribution to squared error \emph{after} clipping. When we render the fitted GI models on the CPU, these channels account for 97.71\% of pooled SSE for Cholesky and 99.19\% for RS. We evaluate WIPES checkpoints with the original renderer. For WIPES Cholesky, 4.61\% of pixel channels fall outside the range and account for 92.93\% of SSE. Out-of-range predictions account for 52.21\% of SSE for WIPES RS. These measurements leave open which training choices produced the extreme predictions. GI++ and LIG continue to improve over this interval. The declines in GI and WIPES Cholesky therefore do not affect the comparison with the strongest baseline at either budget.

% Give both full-page tables the same top edge regardless of their row count.
\clearpage
\noindent\begin{minipage}{\linewidth}
\captionsetup{type=table}
\centering
\caption{\textbf{Kodak.} Means over 24 images. RS denotes rotation--scale geometry. Bold marks the best value per metric and budget. Timing protocols vary across implementations (Appendix~\ref{app:protocol}).}
\label{tab:kodak}
%
% table/tableD1_kodak.tex
\begingroup
\small
\setlength{\tabcolsep}{0pt}
\renewcommand{\arraystretch}{1.00}
\begin{tabular*}{\linewidth}{@{\extracolsep{\fill}}clcc w{r}{2.75em} c w{r}{3.5em}@{}}
\toprule
Parameter budget & Method & PSNR (dB) $\uparrow$ & MS-SSIM $\uparrow$ & \NumHead{Train (s) $\downarrow$} & Eval (ms) $\downarrow$ & \NumHead{FPS $\uparrow$} \\
\midrule
\GroupCenter{7}{40k} & GaussianImage (Cholesky) & 29.87 & 0.96248 & 187.90 & 1.38 & 736.51 \\
 & GaussianImage (RS) & 29.95 & 0.96306 & 110.05 & 0.65 & 1,535.54 \\
 & WIPES (Cholesky) & 29.34 & 0.95495 & 111.38 & 0.68 & 1,475.16 \\
 & WIPES (RS) & 29.46 & 0.95625 & 121.73 & 0.71 & 1,411.17 \\
 & LIG & 28.50 & 0.94786 & 158.07 & 1.15 & 868.92 \\
 & GaussianImage++ & 31.77 & 0.96013 & 137.90 & 0.65 & 1,540.94 \\
 & \textbf{PearsonImage} & \textbf{34.51} & \textbf{0.97824} & \textbf{12.86} & \textbf{0.14} & \textbf{7,351.48} \\
\midrule
\GroupCenter{7}{80k} & GaussianImage (Cholesky) & 32.48 & 0.98198 & 101.77 & 0.60 & 1,684.19 \\
 & GaussianImage (RS) & 32.58 & 0.98236 & 116.08 & 0.67 & 1,487.30 \\
 & WIPES (Cholesky) & 31.94 & 0.97825 & 112.83 & 0.68 & 1,484.66 \\
 & WIPES (RS) & 32.03 & 0.97869 & 128.64 & 0.77 & 1,312.33 \\
 & LIG & 31.13 & 0.97553 & 161.22 & 1.16 & 863.42 \\
 & GaussianImage++ & 35.27 & 0.98267 & 137.97 & 0.67 & 1,517.45 \\
 & \textbf{PearsonImage} & \textbf{38.55} & \textbf{0.99170} & \textbf{13.27} & \textbf{0.14} & \textbf{7,328.88} \\
\midrule
\GroupCenter{7}{160k} & GaussianImage (Cholesky) & 36.01 & 0.99279 & 102.24 & 0.60 & 1,679.35 \\
 & GaussianImage (RS) & 36.15 & 0.99307 & 116.47 & 0.72 & 1,412.56 \\
 & WIPES (Cholesky) & 35.38 & 0.99113 & 105.94 & 0.62 & 1,632.06 \\
 & WIPES (RS) & 35.48 & 0.99126 & 121.72 & 0.71 & 1,421.40 \\
 & LIG & 34.72 & 0.99087 & 156.48 & 1.13 & 894.85 \\
 & GaussianImage++ & 39.06 & 0.99342 & 133.26 & 0.63 & 1,589.12 \\
 & \textbf{PearsonImage} & \textbf{43.71} & \textbf{0.99764} & \textbf{14.26} & \textbf{0.14} & \textbf{7,039.27} \\
\midrule
\GroupCenter{7}{320k} & GaussianImage (Cholesky) & 40.64 & 0.99748 & 104.41 & 0.60 & 1,673.93 \\
 & GaussianImage (RS) & 41.00 & 0.99774 & 113.90 & 0.67 & 1,484.49 \\
 & WIPES (Cholesky) & 40.03 & 0.99697 & 109.34 & 0.62 & 1,615.27 \\
 & WIPES (RS) & 40.12 & 0.99693 & 122.35 & 0.71 & 1,421.94 \\
 & LIG & 39.90 & 0.99750 & 160.86 & 1.17 & 857.80 \\
 & GaussianImage++ & 43.53 & 0.99780 & 133.01 & 0.67 & 1,515.06 \\
 & \textbf{PearsonImage} & \textbf{50.62} & \textbf{0.99961} & \textbf{16.77} & \textbf{0.16} & \textbf{6,069.76} \\
\midrule
\GroupCenter{7}{480k} & GaussianImage (Cholesky) & 43.53 & 0.99845 & 104.33 & 0.64 & 1,607.43 \\
 & GaussianImage (RS) & 43.64 & 0.99854 & 113.12 & 0.71 & 1,433.94 \\
 & WIPES (Cholesky) & 43.29 & 0.99831 & 114.73 & 0.65 & 1,557.22 \\
 & WIPES (RS) & 43.32 & 0.99829 & 121.46 & 0.70 & 1,431.81 \\
 & LIG & 44.27 & 0.99903 & 162.44 & 1.24 & 807.83 \\
 & GaussianImage++ & 46.64 & 0.99897 & 133.92 & 0.64 & 1,572.17 \\
 & \textbf{PearsonImage} & \textbf{56.92} & \textbf{0.99991} & \textbf{23.31} & \textbf{0.24} & \textbf{4,180.85} \\
\midrule
\GroupCenter{7}{640k} & GaussianImage (Cholesky) & 43.31 & 0.99811 & 101.76 & 0.56 & 1,774.83 \\
 & GaussianImage (RS) & 41.07 & 0.99720 & 118.94 & 0.74 & 1,370.25 \\
 & WIPES (Cholesky) & 45.38 & 0.99864 & 113.27 & 0.62 & 1,616.91 \\
 & WIPES (RS) & 45.44 & 0.99875 & 120.04 & 0.71 & 1,424.94 \\
 & LIG & 48.24 & 0.99955 & 171.90 & 1.27 & 798.80 \\
 & GaussianImage++ & 49.05 & 0.99943 & 129.17 & 0.62 & 1,618.38 \\
 & \textbf{PearsonImage} & \textbf{60.01} & \textbf{0.99995} & \textbf{32.51} & \textbf{0.35} & \textbf{2,922.20} \\
\midrule
\GroupCenter{7}{800k} & GaussianImage (Cholesky) & 38.92 & 0.99471 & 105.57 & 0.58 & 1,746.92 \\
 & GaussianImage (RS) & 35.36 & 0.98831 & 116.93 & 0.72 & 1,404.27 \\
 & WIPES (Cholesky) & 45.35 & 0.99848 & 118.19 & 0.67 & 1,518.86 \\
 & WIPES (RS) & 45.59 & 0.99878 & 125.40 & 0.71 & 1,401.26 \\
 & LIG & 51.38 & 0.99976 & 166.13 & 1.12 & 892.18 \\
 & GaussianImage++ & 51.03 & 0.99962 & 133.31 & 0.64 & 1,558.15 \\
 & \textbf{PearsonImage} & \textbf{66.99} & \textbf{0.99999} & \textbf{44.92} & \textbf{0.51} & \textbf{1,959.03} \\
\midrule
\GroupCenter{7}{960k} & GaussianImage (Cholesky) & 33.71 & 0.98161 & 108.75 & \textbf{0.60} & \textbf{1,673.21} \\
 & GaussianImage (RS) & 30.47 & 0.96308 & 113.58 & 0.66 & 1,523.53 \\
 & WIPES (Cholesky) & 40.90 & 0.99660 & 119.03 & 0.66 & 1,518.71 \\
 & WIPES (RS) & 42.58 & 0.99780 & 124.05 & 0.69 & 1,452.76 \\
 & LIG & 53.70 & 0.99985 & 176.06 & 1.27 & 792.94 \\
 & GaussianImage++ & 52.43 & 0.99969 & 132.82 & 0.62 & 1,603.73 \\
 & \textbf{PearsonImage} & \textbf{69.63} & \textbf{0.99999} & \textbf{53.25} & 0.63 & 1,584.48 \\
\bottomrule
\end{tabular*}%
\endgroup%
\end{minipage}

\clearpage
\noindent\begin{minipage}{\linewidth}
\captionsetup{type=table}
\centering
\caption{\textbf{DIV2K validation.} Means over 100 images. RS denotes rotation--scale geometry. Bold marks the best value per metric and budget. Timing protocols vary across implementations (Appendix~\ref{app:protocol}).}
\label{tab:div2k}
%
% table/tableD2_div2k.tex
\begingroup
\small
\setlength{\tabcolsep}{0pt}
\renewcommand{\arraystretch}{1.00}
\begin{tabular*}{\linewidth}{@{\extracolsep{\fill}}clcc w{r}{2.75em} c w{r}{3.5em}@{}}
\toprule
Parameter budget & Method & PSNR (dB) $\uparrow$ & MS-SSIM $\uparrow$ & \NumHead{Train (s) $\downarrow$} & Eval (ms) $\downarrow$ & \NumHead{FPS $\uparrow$} \\
\midrule
\GroupCenter{7}{80k} & GaussianImage (Cholesky) & 26.54 & 0.91036 & 263.29 & 2.21 & 630.19 \\
 & GaussianImage (RS) & 26.61 & 0.91214 & 281.25 & 2.15 & 660.79 \\
 & WIPES (Cholesky) & 25.91 & 0.89227 & 136.52 & 0.82 & 1,230.50 \\
 & WIPES (RS) & 26.09 & 0.89653 & 142.22 & 0.82 & 1,223.26 \\
 & LIG & 24.79 & 0.85569 & 338.13 & 1.25 & 804.10 \\
 & GaussianImage++ & 28.15 & 0.91361 & 158.60 & 0.75 & 1,333.58 \\
 & \textbf{PearsonImage} & \textbf{29.82} & \textbf{0.93960} & \textbf{47.57} & \textbf{0.59} & \textbf{1,735.89} \\
\midrule
\GroupCenter{7}{400k} & GaussianImage (Cholesky) & 31.45 & 0.97665 & 149.70 & 0.87 & 1,160.45 \\
 & GaussianImage (RS) & 31.55 & 0.97730 & 154.79 & 0.89 & 1,127.40 \\
 & WIPES (Cholesky) & 30.71 & 0.97045 & 160.38 & 0.97 & 1,036.39 \\
 & WIPES (RS) & 30.86 & 0.97133 & 165.66 & 0.98 & 1,024.61 \\
 & LIG & 29.87 & 0.96620 & 355.20 & 1.35 & 743.14 \\
 & GaussianImage++ & 34.17 & 0.97900 & 178.87 & 0.96 & 1,052.85 \\
 & \textbf{PearsonImage} & \textbf{37.33} & \textbf{0.98865} & \textbf{49.38} & \textbf{0.78} & \textbf{1,299.60} \\
\midrule
\GroupCenter{7}{800k} & GaussianImage (Cholesky) & 34.21 & 0.98870 & 175.98 & 1.03 & 1,010.72 \\
 & GaussianImage (RS) & 34.34 & 0.98909 & 181.45 & 1.11 & 991.52 \\
 & WIPES (Cholesky) & 33.35 & 0.98528 & 185.46 & 1.12 & 901.05 \\
 & WIPES (RS) & 33.47 & 0.98540 & 188.42 & 1.11 & 903.86 \\
 & LIG & 32.93 & 0.98506 & 287.87 & 1.46 & 687.91 \\
 & GaussianImage++ & 37.40 & 0.99005 & 184.75 & 1.08 & 934.30 \\
 & \textbf{PearsonImage} & \textbf{42.00} & \textbf{0.99590} & \textbf{50.96} & \textbf{0.84} & \textbf{1,202.03} \\
\midrule
\GroupCenter{7}{2.4M} & GaussianImage (Cholesky) & 39.77 & 0.99649 & 205.13 & 1.33 & 750.42 \\
 & GaussianImage (RS) & 40.05 & 0.99681 & 203.13 & 1.30 & 768.60 \\
 & WIPES (Cholesky) & 38.77 & 0.99557 & 235.67 & 1.52 & 660.75 \\
 & WIPES (RS) & 38.70 & 0.99517 & 234.45 & 1.52 & 660.29 \\
 & LIG & 39.83 & 0.99729 & 380.86 & 1.76 & 570.10 \\
 & GaussianImage++ & 44.07 & 0.99783 & 209.40 & 1.50 & 672.08 \\
 & \textbf{PearsonImage} & \textbf{52.61} & \textbf{0.99968} & \textbf{76.37} & \textbf{1.07} & \textbf{940.21} \\
\midrule
\GroupCenter{7}{4M} & GaussianImage (Cholesky) & 40.65 & 0.99623 & 256.78 & 1.77 & 566.13 \\
 & GaussianImage (RS) & 38.82 & 0.99486 & 256.35 & \textbf{1.75} & \textbf{582.31} \\
 & WIPES (Cholesky) & 41.42 & 0.99689 & 296.18 & 1.99 & 503.81 \\
 & WIPES (RS) & 41.44 & 0.99671 & 289.22 & 1.97 & 506.85 \\
 & LIG & 44.86 & 0.99911 & 437.01 & 2.01 & 497.72 \\
 & GaussianImage++ & 48.06 & 0.99915 & 231.18 & 1.84 & 545.72 \\
 & \textbf{PearsonImage} & \textbf{58.79} & \textbf{0.99992} & \textbf{180.16} & 2.23 & 462.56 \\
\midrule
\GroupCenter{7}{5.6M} & GaussianImage (Cholesky) & 35.53 & 0.98870 & 323.25 & 2.20 & 454.92 \\
 & GaussianImage (RS) & 31.24 & 0.97198 & 331.91 & 2.16 & 471.80 \\
 & WIPES (Cholesky) & 40.88 & 0.99599 & 359.70 & 2.41 & 415.62 \\
 & WIPES (RS) & 42.90 & 0.99717 & 337.83 & 2.36 & 423.56 \\
 & LIG & 48.97 & 0.99962 & 453.31 & 2.32 & 431.74 \\
 & GaussianImage++ & 50.79 & 0.99950 & \textbf{252.40} & \textbf{2.05} & \textbf{489.55} \\
 & \textbf{PearsonImage} & \textbf{66.53} & \textbf{0.99998} & 278.44 & 3.34 & 303.35 \\
\midrule
\GroupCenter{7}{7.2M} & GaussianImage (Cholesky) & 29.75 & 0.95945 & 497.08 & 3.43 & 302.46 \\
 & GaussianImage (RS) & 25.42 & 0.90311 & 451.57 & 3.14 & 329.19 \\
 & WIPES (Cholesky) & 35.98 & 0.98951 & 418.79 & 2.82 & 354.52 \\
 & WIPES (RS) & 42.85 & 0.99706 & 392.63 & 2.79 & 358.38 \\
 & LIG & 52.02 & 0.99980 & 490.53 & 2.58 & 387.35 \\
 & GaussianImage++ & 52.40 & 0.99952 & \textbf{272.35} & \textbf{2.26} & \textbf{445.33} \\
 & \textbf{PearsonImage} & \textbf{70.75} & \textbf{0.99999} & 386.52 & 4.80 & 212.27 \\
\bottomrule
\end{tabular*}%
\endgroup%
\end{minipage}

\clearpage
\subsection{Envelope and Basis Ablations}
\label{app:ablations}
Each ablation uses an independent 6,000-step fit from scratch. The envelope, basis and degree comparisons in Table~\ref{tab:controls} cover 24 Kodak images at 80k and 480k and 100 DIV2K images at 400k and 2.4M. The additional family, ordering and color controls use Kodak at 480k. For Pearson-K8, we use the corresponding fits from the main experiments. We evaluate reloaded FP32 representations and compute paired PSNR differences before rounding.

\begin{table}[htbp]
\centering
\caption{\textbf{Envelope families on Kodak at 480k.} K0 permits only a constant local signal. K8 allows free selection through degree eight. Bold marks the best mean for each metric and degree cap before rounding.}
\label{tab:families-control}
%
% table/tableD3_envelopes.tex
\begingroup
\small
\setlength{\tabcolsep}{0pt}
\renewcommand{\arraystretch}{1.17}
\begin{tabular*}{\linewidth}{@{\extracolsep{\fill}}clll*{5}{c}@{}}
\toprule
Cap & Family & Shape range & Shape parameter & PSNR (dB) $\uparrow$ & MS-SSIM $\uparrow$ & Train (s) $\downarrow$ & Eval (ms) $\downarrow$ & FPS $\uparrow$ \\
\midrule
\GroupCenter{4}{K0} & Gaussian & $\theta=0$ & Fixed & 48.396 & 0.999490 & 33.22 & 0.40 & 2,504.25 \\
 & Student-$t$ & $-2/9<\theta<0$ & Per splat & 46.386 & 0.999205 & 41.24 & 0.45 & 2,246.84 \\
 & Beta & $\theta>0$ & Per splat & 48.996 & 0.999508 & \textbf{23.78} & \textbf{0.23} & \textbf{4,402.03} \\
 & \textbf{Pearson} & $\theta>-2/9$ & Grid + offsets & \textbf{49.366} & \textbf{0.999554} & 27.49 & 0.26 & 3,899.50 \\
\midrule
\GroupCenter{4}{K8} & Gaussian & $\theta=0$ & Fixed & 54.269 & 0.999860 & 23.31 & 0.33 & 3,055.28 \\
 & Student-$t$ & $-2/9<\theta<0$ & Per splat & 43.708 & 0.998303 & 37.45 & 0.50 & 1,986.56 \\
 & Beta & $\theta>0$ & Per splat & 56.160 & 0.999888 & \textbf{21.12} & 0.24 & 4,120.65 \\
 & \textbf{Pearson} & $\theta>-2/9$ & Grid + offsets & \textbf{56.922} & \textbf{0.999907} & 23.31 & \textbf{0.24} & \textbf{4,180.85} \\
\bottomrule
\end{tabular*}%
\endgroup%
\end{table}

\paragraph{Shape constraints and their costs.}
For the Gaussian envelope, we fix $\theta=0$ at no parameter cost. Beta and Student-$t$ each require one shape scalar per splat. For Pearson, the budget includes one shared grid shape parameter and any active local offsets. The family comparisons in Table~\ref{tab:families-control} therefore include both the admissible shapes and their costs.

For Beta and Student-$t$ we map the grid and growth seeds to offsets using Eq.~\eqref{eq:shape}, replace zero by half the smallest nonzero growth magnitude and give all offsets the required sign. We map these offsets back to physical shapes and optimize with a softplus for Beta or a sigmoid scaled to $(-2/9,0)$ for Student-$t$. Both omit the discrete grid shape proposals at step 120.

\paragraph{Fixed Hermite products.}
Pearson--Hermite learns $\theta$ in the envelope and coordinates (Eq.~\eqref{eq:equalcoord}) and fixes the polynomials to the Hermite products of Eq.~\eqref{eq:hermite}. We compute the sampled projections and energies using the basis of each variant. Each fit can change the geometry, active modes and channel groups.

\begin{table}[!ht]
\centering
\caption{\textbf{Paired comparisons at K8.} Envelope compares Pearson--Hermite with Gaussian. Basis compares matched Pearson with Pearson--Hermite. Total compares matched Pearson with Gaussian. The last two columns give shares of nonconstant amplitudes (AC) on splats with default Gaussian or shared grid shape in the matched fit.}
\label{tab:contrasts}
%
% table/tableD4_contrasts.tex
\begingroup
\small
\setlength{\tabcolsep}{5pt}
\renewcommand{\arraystretch}{1.2}
\newcommand{\Metric}[1]{\makebox[35pt]{#1}}
\begin{tabular*}{\linewidth}{@{\extracolsep{\fill}}lc w{r}{2.25em} *{5}{c}*{2}{w{r}{2.25em}}@{}}
\toprule
 & & \multicolumn{3}{c}{PSNR gain (dB)} & \multicolumn{3}{c}{Images improved} & \multicolumn{2}{c@{}}{AC share (\%)} \\
\cmidrule(lr){3-5}\cmidrule(lr){6-8}\cmidrule(l){9-10}
\TwoRowHead{Dataset} & \TwoRowHead{Budget} & \NumHead{\Metric{Envelope}} & \Metric{Basis} & \Metric{Total} & \Metric{Envelope} & \Metric{Basis} & \Metric{Total} & \NumHead{\Metric{Default}} & \multicolumn{1}{c@{}}{\Metric{Grid}} \\
\midrule
Kodak & 80k & 0.030 & 0.086 & 0.117 & 18/24 & 23/24 & 22/24 & 60.43 & 5.09 \\
Kodak & 480k & 0.862 & 1.791 & 2.653 & 22/24 & 24/24 & 24/24 & 2.35 & 94.87 \\
\midrule
DIV2K & 400k & $-$0.022 & 0.068 & 0.047 & 28/100 & 88/100 & 67/100 & 62.28 & 2.54 \\
DIV2K & 2.4M & 0.225 & 0.814 & 1.039 & 80/100 & 94/100 & 98/100 & 4.99 & 76.36 \\
\bottomrule
\end{tabular*}
\endgroup\space
\end{table}

For Table~\ref{tab:envelope-degree}, we compute the K8 minus K0 PSNR gain separately for each family on each Kodak image. At 480k the Pearson gain exceeds the Gaussian gain by 0.720 to 2.998\,dB across images. Both families use the same degree caps and channel grouping rules. Each fit chooses its own splats.

The comparisons labeled Envelope and Basis in Table~\ref{tab:contrasts} use the same Pearson--Hermite-K8 fit for each image. On DIV2K at 400k, Pearson--Hermite-K8 achieves higher PSNR than Gaussian-K8 on 28 images. Pearson-K8 outperforms Pearson--Hermite-K8 on 88 images and Gaussian-K8 on 67.

We pool nonconstant amplitudes across images within each budget. Default counts amplitudes on later splats without a local shape offset. Grid counts those on initial splats without an offset. The remainder belong to splats with local offsets. Each channel group counts once, regardless of how many channels share its amplitude.

\clearpage
\subsection{Degree Selection and Parameter Allocation}
\label{app:sparsity}
\paragraph{Maximum degree under free selection.}
K0, K2, K4, K6 and K8 allow 1, 6, 15, 28 and 45 spatial modes, respectively, including the constant. For every cap the color rule is adaptive. We keep $\theta>-2/9$ even when a lower cap would allow a wider interval.

In the paired fits underlying Table~\ref{tab:degrees}, raising the cap from K6 to K8 improves PSNR on all 24 Kodak images at both 80k and 480k. On DIV2K, PSNR improves on all 100 images at 400k and on 98 of 100 at 2.4M, for a total of 246 of 248 image--budget pairs across both datasets.

\begin{table}[!ht]
\centering
\caption{\textbf{Free selection at different degree caps.} All variants use the same K8 renderer. The cap $K$ limits which modes a splat can select during fitting. AC counts scalar amplitudes on nonconstant modes. We divide the pooled AC count by the total splat count and by the total budget, respectively. The other entries are per-image means. Bold marks the best quality and efficiency within each budget.}
\label{tab:degrees}
%
% table/tableD5_degrees.tex
\begingroup
\small
\setlength{\tabcolsep}{4pt}
\renewcommand{\arraystretch}{1.17}
\begin{tabular*}{\linewidth}{@{\extracolsep{\fill}}lcccc w{r}{3.25em} c w{r}{2.25em} c w{r}{3.5em}@{}}
\toprule
 & & & \multicolumn{2}{c}{Quality} & \multicolumn{3}{c}{Representation} & \multicolumn{2}{c@{}}{Efficiency} \\
\cmidrule(lr){4-5}\cmidrule(lr){6-8}\cmidrule(l){9-10}
\TwoRowHead{Dataset} & \TwoRowHead{Budget} & \TwoRowHead{$K$} & PSNR (dB) $\uparrow$ & MS-SSIM $\uparrow$ & \NumHead{Splats} & AC/splat & \NumHead{AC (\%)} & Train (s) $\downarrow$ & \multicolumn{1}{c@{}}{FPS $\uparrow$} \\
\midrule
\GroupCenter{3}{Kodak} & \GroupCenter{3}{80k} & 4 & 37.660 & 0.990647 & 10,662 & 3.888 & 51.81 & 13.90 & \textbf{8,735.18} \\
 &  & 6 & 38.180 & 0.991266 & 9,310 & 5.173 & 60.20 & 13.52 & 8,081.18 \\
 &  & 8 & \textbf{38.553} & \textbf{0.991705} & 8,365 & 6.218 & 65.01 & \textbf{13.27} & 7,328.88 \\
\midrule
\GroupCenter{5}{Kodak} & \GroupCenter{5}{480k} & 0 & 49.366 & 0.999554 & 73,204 & 0.000 & 0.00 & 27.49 & 3,899.50 \\
 &  & 2 & 50.317 & 0.999664 & 70,736 & 1.961 & 28.90 & 23.78 & 4,800.88 \\
 &  & 4 & 52.755 & 0.999812 & 60,209 & 3.299 & 41.38 & \textbf{21.82} & \textbf{5,122.41} \\
 &  & 6 & 55.483 & 0.999888 & 54,328 & 4.451 & 50.38 & 23.87 & 4,368.84 \\
 &  & 8 & \textbf{56.922} & \textbf{0.999907} & 51,060 & 4.936 & 52.51 & 23.31 & 4,180.85 \\
\midrule
\GroupCenter{3}{DIV2K} & \GroupCenter{3}{400k} & 4 & 36.679 & 0.987970 & 53,269 & 3.923 & 52.24 & 50.73 & \textbf{1,548.53} \\
 &  & 6 & 37.057 & 0.988356 & 46,361 & 5.212 & 60.41 & 49.40 & 1,436.37 \\
 &  & 8 & \textbf{37.331} & \textbf{0.988649} & 41,703 & 6.236 & 65.02 & \textbf{49.38} & 1,299.60 \\
\midrule
\GroupCenter{3}{DIV2K} & \GroupCenter{3}{2.4M} & 4 & 50.183 & 0.999478 & 304,356 & 3.753 & 47.59 & 85.39 & 934.56 \\
 &  & 6 & 51.586 & 0.999607 & 262,120 & 4.952 & 54.09 & 80.30 & 934.03 \\
 &  & 8 & \textbf{52.612} & \textbf{0.999680} & 223,506 & 6.388 & 59.49 & \textbf{76.37} & \textbf{940.21} \\
\bottomrule
\end{tabular*}
\endgroup\space
\end{table}

\paragraph{Ordered selection.}
For a splat with highest active degree $d$, ordered selection requires every spatial mode of degrees $0$ through $d-1$. Any nonempty subset at degree $d$ is allowed. Each mode, including the constant, retains the same choice of channel groups as in free selection. A splat may regroup channels at any degree and remove a mode only at its highest degree. The last amplitude can disappear only with the splat.

At grid initialization, if all three channels prefer first-degree modes, we assign the constant to the channel that loses the least projected gain. A new splat starts with a constant group and may add a second disjoint constant group or a first-degree mode. An existing splat can add a missing mode at its lowest incomplete degree.

If at least two modes are missing from the eligible degree, we also test completing it in one edit. We choose the best one-scalar channel group for each missing mode and sum their individually projected responses. We fit a common multiplier to this sum on pixels and charge one scalar per added mode. This accounts for overlap among the sampled responses.

\paragraph{Where the scalars go.}
On Kodak at 480k, ordered selection at K8 uses 65,348 splats per image on average, compared with 51,060 for free selection at the same cap (Table~\ref{tab:spending}). Six ordered fits reach degree four and 18 reach degree five. Of 1,568,341 splats, only 55 reach degree five and none reaches degree six. Free selection at K4 outperforms ordered selection at K8 on every image, with PSNR gains ranging from 2.717 to 4.206\,dB. Neither model in this comparison uses degrees six through eight.

\begin{table}[!ht]
\centering
\caption{\textbf{Allocation at K8 on Kodak at 480k.} Entries give mean scalar counts per image and pooled budget shares in parentheses (\%). Constant and nonconstant columns count amplitudes after channel grouping. Shape includes the shared grid scalar and local offsets. Counts are rounded independently.}
\label{tab:spending}
%
% table/tableD6_spending.tex
\begingroup
\small
\setlength{\tabcolsep}{0pt}
\renewcommand{\arraystretch}{1.17}
% The geometry shares have different integer widths. Align both fields.
\def\CountShare#1 (#2){#1\ \makebox[2.92em][r]{(#2)}}
\begin{tabular*}{\linewidth}{@{\extracolsep{\fill}}lrrr >{\CountShare}r rc@{}}
\toprule
Selection & \NumHead{Centers} & \NumHead{Constant} & \NumHead{Nonconstant} & \NumHead{Geometry} & \NumHead{Shape} & PSNR (dB) $\uparrow$ \\
\midrule
Free & 102,121 (21.28) & 120,324 (25.07) & 252,054 (52.51) & 3,755 (0.78) & 1,746 (0.36) & \textbf{56.922} \\
Ordered & 130,695 (27.23) & 153,924 (32.07) & 106,483 (22.18) & 48,998 (10.21) & 39,900 (8.31) & 49.355 \\
\bottomrule
\end{tabular*}
\endgroup\space
\end{table}

\begin{figure}[htbp]
\centering
\begingroup\PItext
\pgfplotstableread[col sep=comma,row sep=\\]{%
idx,share\\
0,1.457016979082769\\
1,0.12681066286724293\\
2,0.4402467993364065\\
3,0.52821455646053\\
4,1.871069297865517\\
5,3.3867586492787543\\
6,8.426870477677978\\
7,19.664057826967912\\
8,64.0989547504629\\
}\PIDegree
\pgfplotstableread[col sep=comma,row sep=\\]{%
idx,share\\
1,1.5712285168682367\\
2,5.96346276257161\\
3,11.40585614258434\\
4,15.972246976448123\\
5,17.5511139401655\\
6,15.912030553787396\\
7,12.367663908338638\\
8,8.494716740929345\\
9,10.761680458306811\\
}\PITerms
\newcommand{\SparseHist}[6]{%
\begin{tikzpicture}
\begin{axis}[pi axis,width=.486\linewidth,height=155pt,ybar,bar width=13pt,
  title={#2},xlabel={#3},ylabel={Splats (\%)},
  ymin=0,ymax=#4,enlarge x limits=.09,xtick=data,xticklabels={#5},
  nodes near coords,
  every node near coord/.append style={font=\PItext,fill=white,/pgf/number format/.cd,fixed,precision=1}]
 \addplot[fill=#6,draw=none] table[x=idx,y=share] #1;
\end{axis}
\end{tikzpicture}}
\SparseHist{\PIDegree}{All splats}{Highest active degree}{74}{0,1,2,3,4,5,6,7,8}{PIblue}\hfill
\SparseHist{\PITerms}{Splats using degree eight}{Nonconstant amplitudes}{22}{1,2,3,4,5,6,7,8,9+}{PIteal}
\endgroup
\caption{Highest active degree of all 1,225,449 splats on Kodak at 480k (left) and number of nonconstant amplitudes among the 785,500 splats that reach degree eight (right). Of these, 12,342 use one nonconstant amplitude and 1,872 of those also omit the constant.}
\label{fig:sparse}
\end{figure}
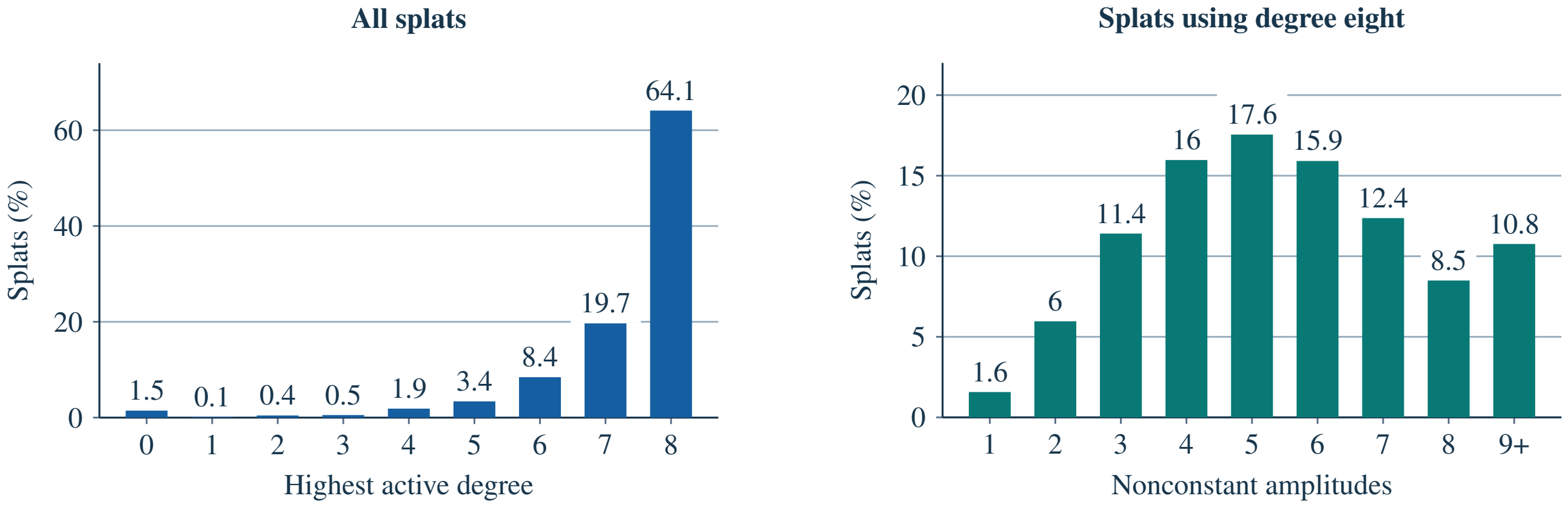

\paragraph{Which degrees coexist in a splat?}
With free selection at K8 on Kodak at 480k, 785,500 of 1,225,449 splats reach degree eight (Figure~\ref{fig:sparse}). Among these, 783,921 skip at least one entire degree between one and seven, and 21,203 skip all seven. Of the latter, 4,033 also omit the constant and thus use only eighth-degree modes. Within this group, 1,872 splats use just one amplitude. Even a single eighth-degree mode can contain lower powers.

%
% figure/figD2_sparse.tex

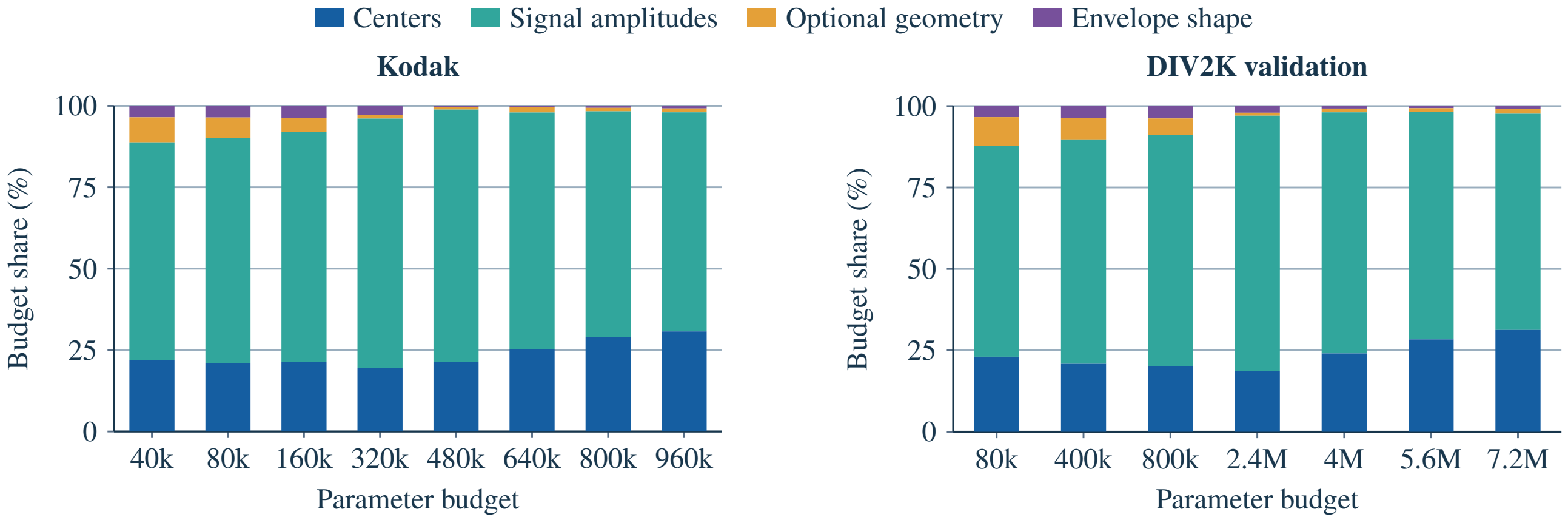
\begin{figure}[!htbp]
\centering
\begingroup\PItext
\pgfplotstableread[col sep=comma,row sep=\\]{%
idx,xy,dc,signal,geometry,shape\\
0,21.885208333333335,4.555625,62.34166666666667,7.694583333333333,3.5229166666666667\\
1,20.9128125,4.169010416666667,65.01395833333333,6.327239583333333,3.576979166666667\\
2,21.331510416666667,7.178828125,63.410390625,4.276197916666667,3.803072916666667\\
3,19.55059895833333,18.558658854166666,57.97350260416667,1.0840755208333333,2.8331640625\\
4,21.27515625,25.067543402777776,52.51122395833333,0.7823263888888888,0.36375\\
5,25.34100260416667,25.058958333333333,47.55080078125,1.5882877604166667,0.4609505208333333\\
6,28.909666666666666,27.452098958333334,41.955645833333335,1.0727604166666667,0.609828125\\
7,30.73198784722222,27.293133680555556,39.97769097222222,1.2055338541666667,0.7916536458333333\\
}\PIKodak
\pgfplotstableread[col sep=comma,row sep=\\]{%
idx,xy,dc,signal,geometry,shape\\
0,23.030375,7.357825,57.2933625,8.9217125,3.396725\\
1,20.85174,3.8865275,65.0158475,6.6726275,3.5732575\\
2,20.113665,4.89356875,66.193,5.00807,3.79169625\\
3,18.6254925,18.927643333333332,59.493431666666666,0.9040666666666667,2.0493658333333333\\
4,24.050903,24.56006975,49.45741625,1.17076975,0.76084125\\
5,28.365416071428573,26.289409642857144,43.56540857142857,1.1332751785714286,0.6464905357142857\\
6,31.25261111111111,25.032585,41.36552291666667,1.4098463888888888,0.9394345833333333\\
}\PIDiv
\definecolor{PIsignalbar}{HTML}{31A69C}
\newcommand{\AllocKey}[2]{\textcolor{#1}{\rule{9pt}{6pt}}\kern3pt#2}
\newcommand{\AllocAxis}[4]{%
\begin{tikzpicture}
\begin{axis}[pi axis,scale only axis,width=.387\linewidth,height=101pt,title={#2},xlabel={Parameter budget},
 ybar stacked,bar width=14pt,axis on top=false,ylabel={Budget share (\%)},
 ymin=0,ymax=100,ytick={0,25,50,75,100},xtick={0,...,#3},xticklabels={#4},
 xmin=-.5,xmax=#3+.5,enlarge x limits=false]
 \addplot[draw=none,fill=PIblue] table[x=idx,y=xy] #1;
 \addplot[draw=none,fill=PIsignalbar] table[x=idx,y expr=\thisrow{dc}+\thisrow{signal}] #1;
 \addplot[draw=none,fill=PIgold] table[x=idx,y=geometry] #1;
 \addplot[draw=none,fill=PIviolet] table[x=idx,y=shape] #1;
\end{axis}
\end{tikzpicture}}
\AllocKey{PIblue}{Centers}\quad
\AllocKey{PIsignalbar}{Signal amplitudes}\quad
\AllocKey{PIgold}{Optional geometry}\quad
\AllocKey{PIviolet}{Envelope shape}\par\smallskip
\AllocAxis{\PIKodak}{Kodak}{7}{40k,80k,160k,320k,480k,640k,800k,960k}\hfill
\AllocAxis{\PIDiv}{DIV2K validation}{6}{80k,400k,800k,2.4M,4M,5.6M,7.2M}
\endgroup
\caption{Allocation of trainable scalars, pooled over images at each budget. Signal amplitudes include all degrees from zero to eight and account for 67.27\% of the budget on Kodak at 960k and 66.40\% on DIV2K at 7.2M. Envelope shape includes the shared grid parameter and local offsets.}
\label{fig:allocation}
\end{figure}

\paragraph{Allocation across budgets.}
Signal amplitudes account for the largest share of every budget (Figure~\ref{fig:allocation}). On Kodak, this share rises from 66.90\% at 40k to a peak of 77.58\% at 480k. On DIV2K, it rises from 64.65\% at 80k to 78.42\% at 2.4M. Beyond these peaks, the share spent on amplitudes falls and the share spent on splat centers grows.

\paragraph{Constant-mode selection.}
Under free selection, the constant mode competes with higher-degree modes for the same budget. On Kodak, 146,814 of 200,763 splats (73.13\%) omit the constant at 80k, compared with 82,839 of 1,225,449 (6.76\%) at 480k. We count a stored constant as present regardless of its amplitude. These fractions pool grid splats and later additions, whose relative numbers change with the budget.

%
% figure/figD3_allocation.tex

\clearpage
\subsection{Adaptive RGB Coefficients}
\label{app:rgb}
On Kodak at 480k, we fit four variants independently using the same Pearson envelope family, matched basis, degree cap and training schedule. The first rule governs the constant mode. The constrained version requires three independent RGB coefficients per splat. The adaptive version lets each splat omit the constant or choose its channel groups. The second rule governs how selected nonconstant modes share amplitudes. Each mode must share one amplitude across RGB under the constrained rule and can use any valid channel grouping under the adaptive rule.

\begin{table}[!ht]
\centering
\caption{\textbf{Color allocation under a common 480k budget.} Each cell is the mean PSNR (dB) of 24 Kodak fits at K8. Adaptive constants can be omitted. Adaptive nonconstant modes can use any disjoint grouping of a subset of RGB.}
\label{tab:rgb}
%
% table/tableD7_rgb.tex
\begingroup
\small
\setlength{\tabcolsep}{0pt}
\renewcommand{\arraystretch}{1.17}
\begin{tabular*}{.88\linewidth}{@{\extracolsep{\fill}}lcc@{}}
\toprule
Constant mode & Shared nonconstant modes & Adaptive nonconstant modes \\
\midrule
Required, independent RGB & 52.645 & 55.814 \\
Adaptive & 52.260 & \textbf{56.922} \\
\bottomrule
\end{tabular*}%
\endgroup%
\end{table}

\paragraph{Grid initialization.}
Both variants with a required constant use all three initial amplitudes for that mode, one per channel. The fully adaptive model selects a mode independently for each channel. With an adaptive constant and shared nonconstant modes, a shared amplitude can affect channels already covered by the constant. We therefore extend the greedy projection in Appendix~\ref{app:projection} to at most three amplitudes per site. At each step, we remove the component of each candidate already explained by the selected terms and choose the candidate with the largest positive additional gain. We then fit the selected amplitudes jointly within each splat. All four variants give each half-resolution sample the weight of four full-resolution pixels (Eq.~\eqref{eq:grid-fit}) and scale the fitted amplitudes by $0.55$.

\paragraph{Proposals for new splats.}
With required constants, a new splat starts with three constant amplitudes and can add one nonconstant amplitude. We account for the overlap between the constant and the proposed mode when fitting them jointly. With adaptive constants, a new splat can start with any one or two allowed amplitudes (Appendix~\ref{app:projection}). In both cases the two center coordinates and all activated fields count toward the same cap.

\begin{table}[!ht]
\centering
\caption{\textbf{Paired effects of changing the color rules.} Gains and image counts use unrounded per-image differences from Table~\ref{tab:rgb}. The interaction subtracts the constant-mode gain under shared nonconstant amplitudes from the corresponding gain under adaptive ones.}
\label{tab:rgb-effects}
%
% table/tableD8_rgb_effects.tex
\begingroup
\small
\setlength{\tabcolsep}{0pt}
\renewcommand{\arraystretch}{1.17}
\begin{tabular*}{.94\linewidth}{@{\extracolsep{\fill}}llc w{r}{2.25em}@{}}
\toprule
Choice enabled & Condition & PSNR gain (dB) & \NumHead{Images improved} \\
\midrule
Adaptive constant & Shared nonconstant modes & $-0.385$ & 5/24 \\
Adaptive constant & Adaptive nonconstant modes & $+1.108$ & 24/24 \\
\midrule
Adaptive nonconstant modes & Required independent constant & $+3.169$ & 24/24 \\
Adaptive nonconstant modes & Adaptive constant & $+4.662$ & 24/24 \\
\midrule
Both & Relative to both constraints & $+4.277$ & 24/24 \\
Interaction & Difference of paired gains & $+1.493$ & 23/24 \\
\bottomrule
\end{tabular*}%
\endgroup%
\end{table}

\paragraph{Interaction between the two choices.}
Allowing splats to omit the constant or regroup its channels improves PSNR on five images when nonconstant modes share an amplitude across RGB and on all 24 images when their channel groups are adaptive. The gain is larger with adaptive grouping on 23 images, with a mean difference of 1.493\,dB across all 24. The fully adaptive model outperforms the model with both constraints by 4.277\,dB on average (Table~\ref{tab:rgb-effects}). These comparisons include each variant's initialization and subsequent parameter allocation.

\paragraph{How many amplitudes does a mode use?}
Across the fully adaptive Pearson-K8 fits at 480k, 5,762,068 active nonconstant spatial modes use 6,049,293 amplitudes, or 1.05 per mode. Of these modes, 38.89\% affect just one channel, 36.13\% share one amplitude across all three channels and 0.16\% have three independent amplitudes. The rest use two channels or split all three into two groups.

\clearpage
\subsection{Individual Responses and Additional Reconstructions}
\label{app:qualitative}
\paragraph{Signed responses.}
Figure~\ref{fig:signed} shows each splat's signed RGB contribution in Eq.~\eqref{eq:render}. For each channel value $x$, the positive, negative and absolute RGB panels show $\max(x,0)$, $\max(-x,0)$ and $|x|$, respectively. The last pair displays signed luminance with channel weights $(0.2126,0.7152,0.0722)$. For each splat, the peak is the largest absolute RGB value across the continuous evaluation and the pixel samples. We divide both views by that peak whether it is above or below one.

\paragraph{Fitted splats.}
Figure~\ref{fig:teaser} shows a $256\times256$ crop with origin $(482,128)$. The individual panels center on the pixel containing each splat center. For A through F the side lengths are 13, 49, 17, 13, 25 and 17 pixels. The panels for D and F show the central portions of their responses. B uses eight amplitudes for six spatial modes. The constant in C affects only red, while D and F share their constants across RGB. The slanted band in D comes from the local signal within an axis-aligned envelope. The fine grid includes all pixel centers in each window. Each pair shows absolute RGB values divided by its joint peak. Black denotes zero.

\paragraph{Analytic example.}
In Figure~\ref{fig:gfes}, the envelope is $\sqrt{(1-u^2-v^2)_+}$. Each RGB channel uses the local signal $\phi_{44}^{(2)}(u,v)+\phi_{51}^{(2)}(u,v)-\phi_{15}^{(2)}(u,v)$. We divide the signal and product luminances by the peak absolute signal luminance inside the disk, then apply $D_{80}$ from Appendix~\ref{app:atlas}.

\paragraph{Mode comparisons.}
Figure~\ref{fig:modes} uses the row scales of Figure~\ref{fig:atlas}. In Figure~\ref{fig:matching}, we divide each mode by its continuous norm and display all four signed responses on the same linear scale over A's full support. The Gram matrices use continuous integrals in Figure~\ref{fig:matching} and sums over pixel centers in Figure~\ref{fig:pixel-gram}. Both axes list $(m,n)$ by increasing $m+n$, then increasing $n$. All four matrices use the same linear scale for the absolute normalized inner product.

\begin{figure}[htbp]
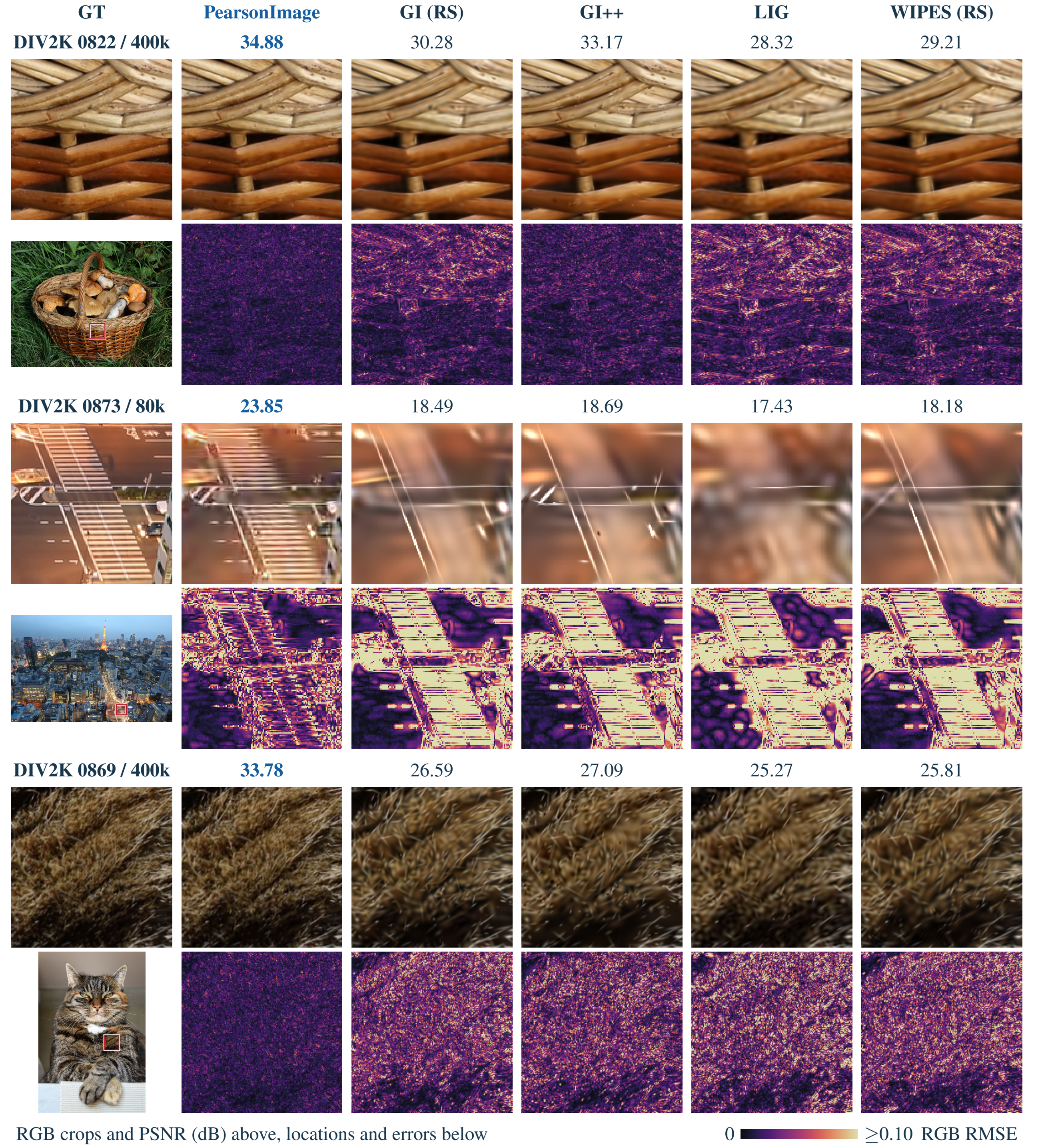

\centering
\PIcropgrid{%
 \PIcropblock{0822}{DIV2K 0822 / 400k}{55}
 \PIcropblock{0873_80k}{DIV2K 0873 / 80k}{60}
 \PIcropblock{0869_400k}{DIV2K 0869 / 400k}{65}}
\caption{Additional reconstructions on DIV2K. From top to bottom, the crops show a woven basket, a striped crosswalk and a cat's fur. Their origins are $(994,1044)$, $(1328,1136)$ and $(832,1056)$, with side lengths of 192, 128 and 192 pixels. Methods share a parameter budget within each example. Error maps use the scale of Figure~\ref{fig:crops}.}
\label{fig:div2k-crops}
\end{figure}

\begin{samepage}
\paragraph{Crop locations and errors.}
Crops use the same coordinates across methods, with zero-based origins $(x,y)$. Figure~\ref{fig:crops} uses $(546,256)$ for Kodak 08 and $(896,768)$ for DIV2K 0826. Both crops have side length 128 pixels. The captions of Figures~\ref{fig:more-crops} and~\ref{fig:div2k-crops} list the crop origins and sizes. We visualize the pixel error
\begin{equation}
 E(\bx)=\left(\frac{1}{3}\sum_{c\in\{R,G,B\}}
       \bigl(I_c(\bx)-\operatorname{clip}(\widehat I_c(\bx),0,1)\bigr)^2\right)^{\frac{1}{2}}.
\end{equation}
In Figures~\ref{fig:crops}, \ref{fig:more-crops} and~\ref{fig:div2k-crops}, the error maps saturate at 0.10. Figure~\ref{fig:control-crops} uses 0.02. Crop PSNR uses the full floating-point errors. On the displayed examples, recomputed full-image scores differ from logged scores by at most 0.0092\,dB.
\end{samepage}

\paragraph{Example selection.}
We selected the crops in Figures~\ref{fig:more-crops} and~\ref{fig:div2k-crops} to show visible differences in edge sharpness and texture. At 400k, the gain over GI++ averages 3.16\,dB across DIV2K and is 1.84\,dB on image 0822 and 1.71\,dB on its basket crop. At 80k, PearsonImage preserves the individual stripes of the crosswalk in DIV2K 0873. The gain over GI++ is 1.93\,dB on the full image and 5.16\,dB on the crop.

\clearpage
%
% figure/figD4_primitives.tex
\newcommand{\PIatomimg}[2]{\PIcell{.101\linewidth}{primitives/#1_#2}}
% Keep the grid aligned across pages even when shape values have different widths.
\newcommand{\PIatomrow}[5]{%
 \makebox[.116\linewidth][l]{\raisebox{-.5\height}{%
   \shortstack[l]{\textbf{\##1}\quad $d=#2$\\$\theta=#3$\\#4\\Peak #5}}}&
 \PIatomimg{#1}{01}&\PIatomimg{#1}{02}&\PIatomimg{#1}{03}&\PIatomimg{#1}{04}&
 \PIatomimg{#1}{05}&\PIatomimg{#1}{06}&\PIatomimg{#1}{07}&\PIatomimg{#1}{08}\\
 \noalign{\vskip 5pt}}

\newcommand{\PIatomgrid}[1]{%
\centering
\begingroup\PItext
\setlength{\cmidrulewidth}{.55pt}
\setlength{\tabcolsep}{1.5pt}
\begin{tabular}{@{}l*{8}{c}@{}}
 &\multicolumn{2}{c}{\GroupCenter{2}{\PIhead{Positive RGB}}}&
 \multicolumn{2}{c}{\GroupCenter{2}{\PIhead{Negative RGB}}}&
 \multicolumn{2}{c}{\GroupCenter{2}{\PIhead{Absolute RGB}}}&
 \multicolumn{2}{c@{}}{\PIhead{Signed luminance}}\\
 \multicolumn{7}{@{}c}{}&
 \multicolumn{2}{c@{}}{\textminus1\kern3pt\raisebox{.15ex}{%
   \includegraphics[width=68pt,height=4.5pt]{figure/assets/signed.png}}\kern3pt+1}\\
 \cmidrule(lr){2-3}\cmidrule(lr){4-5}\cmidrule(lr){6-7}\cmidrule(lr){8-9}
 &Fine grid&Sampled&Fine grid&Sampled&Fine grid&Sampled&Fine grid&Sampled\\
 \noalign{\vskip 4pt}
#1
\end{tabular}\par
\endgroup}

\begin{figure}[p]
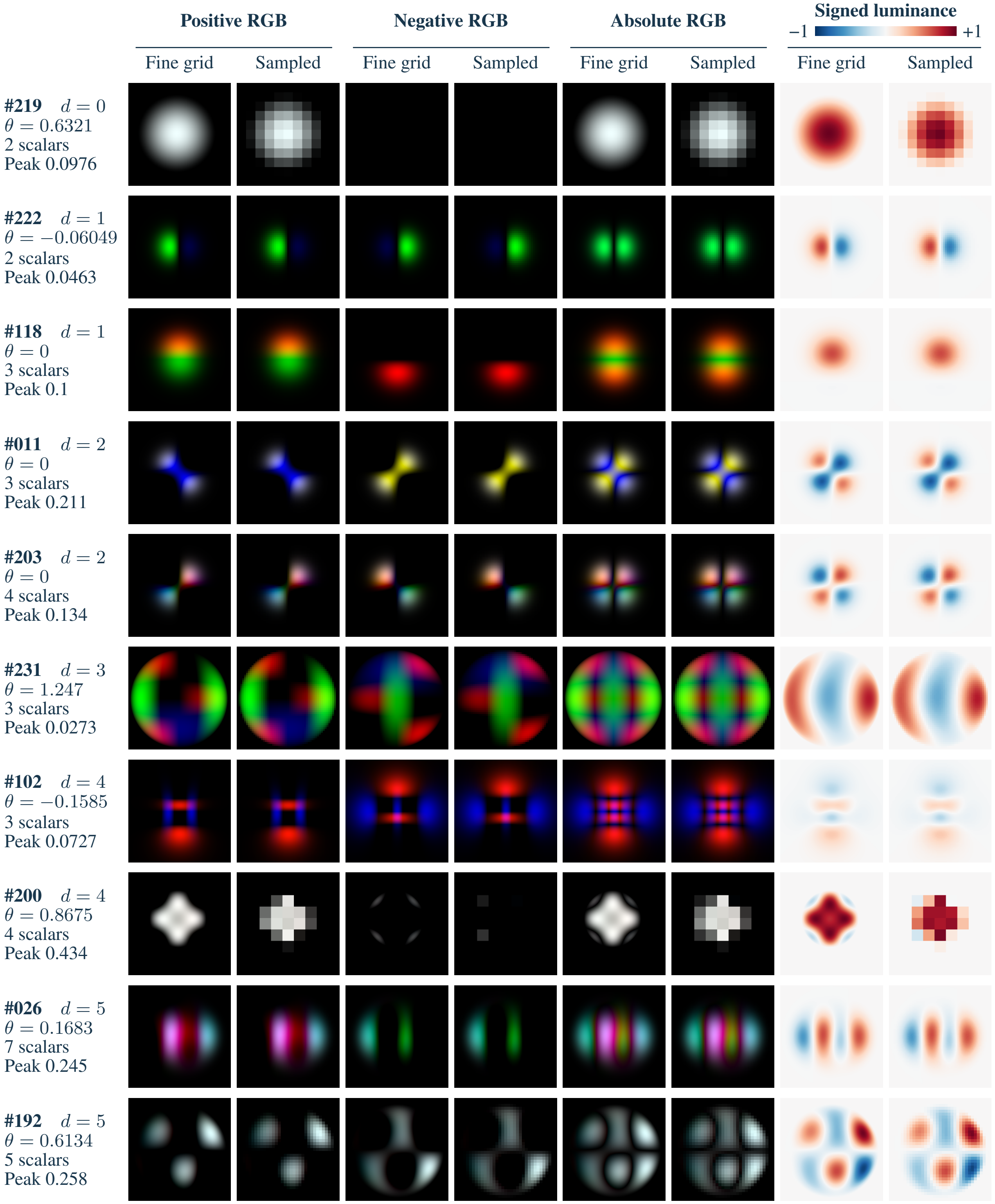

\PIatomgrid{%
 \PIatomrow{219}{0}{0.6321}{2 scalars}{0.0976}
 \PIatomrow{222}{1}{-0.06049}{2 scalars}{0.0463}
 \PIatomrow{118}{1}{0}{3 scalars}{0.1}
 \PIatomrow{011}{2}{0}{3 scalars}{0.211}
 \PIatomrow{203}{2}{0}{4 scalars}{0.134}
 \PIatomrow{231}{3}{1.247}{3 scalars}{0.0273}
 \PIatomrow{102}{4}{-0.1585}{3 scalars}{0.0727}
 \PIatomrow{200}{4}{0.8675}{4 scalars}{0.434}
 \PIatomrow{026}{5}{0.1683}{7 scalars}{0.245}
 \PIatomrow{192}{5}{0.6134}{5 scalars}{0.258}}
\caption{Individual splats fitted to Kodak and DIV2K images. IDs above 225 denote DIV2K examples. Each row shows a fine grid and the original pixel centers in the same window, normalized by their joint peak absolute RGB value. Positive and negative panels show component magnitudes. Labels give the highest active degree $d$, shape $\theta$, signal amplitude count and peak. In \#231, blue, green and red use degrees one, two and three, respectively.}
\label{fig:signed}
\end{figure}

\clearpage
\begin{figure}[p]
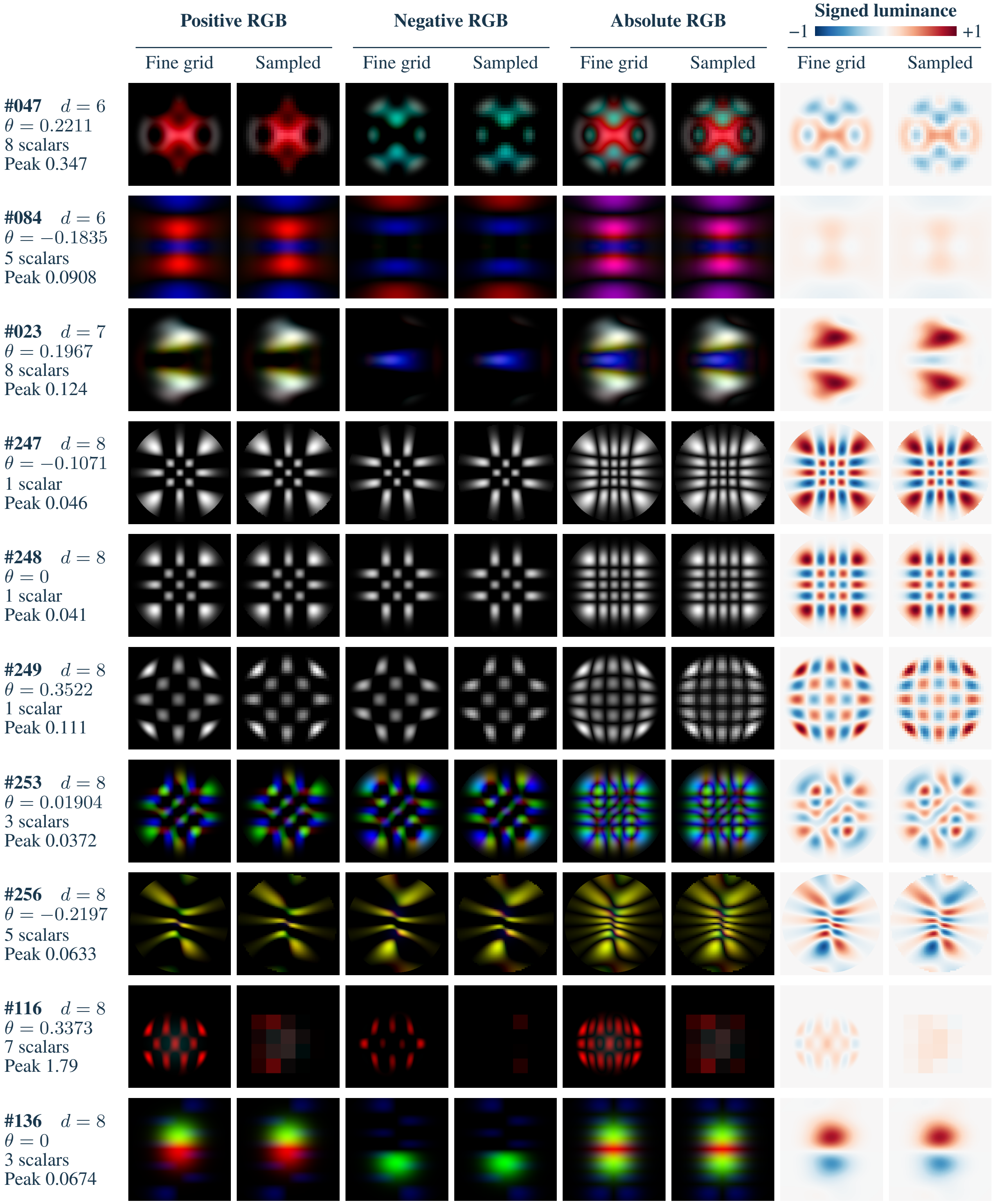

\ContinuedFloat
\PIatomgrid{%
 \PIatomrow{047}{6}{0.2211}{8 scalars}{0.347}
 \PIatomrow{084}{6}{-0.1835}{5 scalars}{0.0908}
 \PIatomrow{023}{7}{0.1967}{8 scalars}{0.124}
 \PIatomrow{247}{8}{-0.1071}{1 scalar}{0.046}
 \PIatomrow{248}{8}{0}{1 scalar}{0.041}
 \PIatomrow{249}{8}{0.3522}{1 scalar}{0.111}
 \PIatomrow{253}{8}{0.01904}{3 scalars}{0.0372}
 \PIatomrow{256}{8}{-0.2197}{5 scalars}{0.0633}
 \PIatomrow{116}{8}{0.3373}{7 scalars}{1.79}
 \PIatomrow{136}{8}{0}{3 scalars}{0.0674}}
\caption[]{Individual fitted splats (continued). Splats \#247--\#249 each use only mode $(4,4)$ with one amplitude shared across RGB. Their fitted envelopes are Student-$t$, Gaussian and Beta, respectively. Scales and sampling positions vary across rows. Splat \#253 uses three eighth-degree modes, $(5,3)$, $(4,4)$ and $(2,6)$, with no lower degrees. The outer edge in \#256 comes from the rendering cutoff. In \#136, red, green and blue use modes $(0,0)$, $(0,1)$ and $(1,7)$, respectively.}
\label{panel:signed-high}
\end{figure}
\clearpage
%
% figure/figD5_reconstruction.tex
\begin{figure}[p]
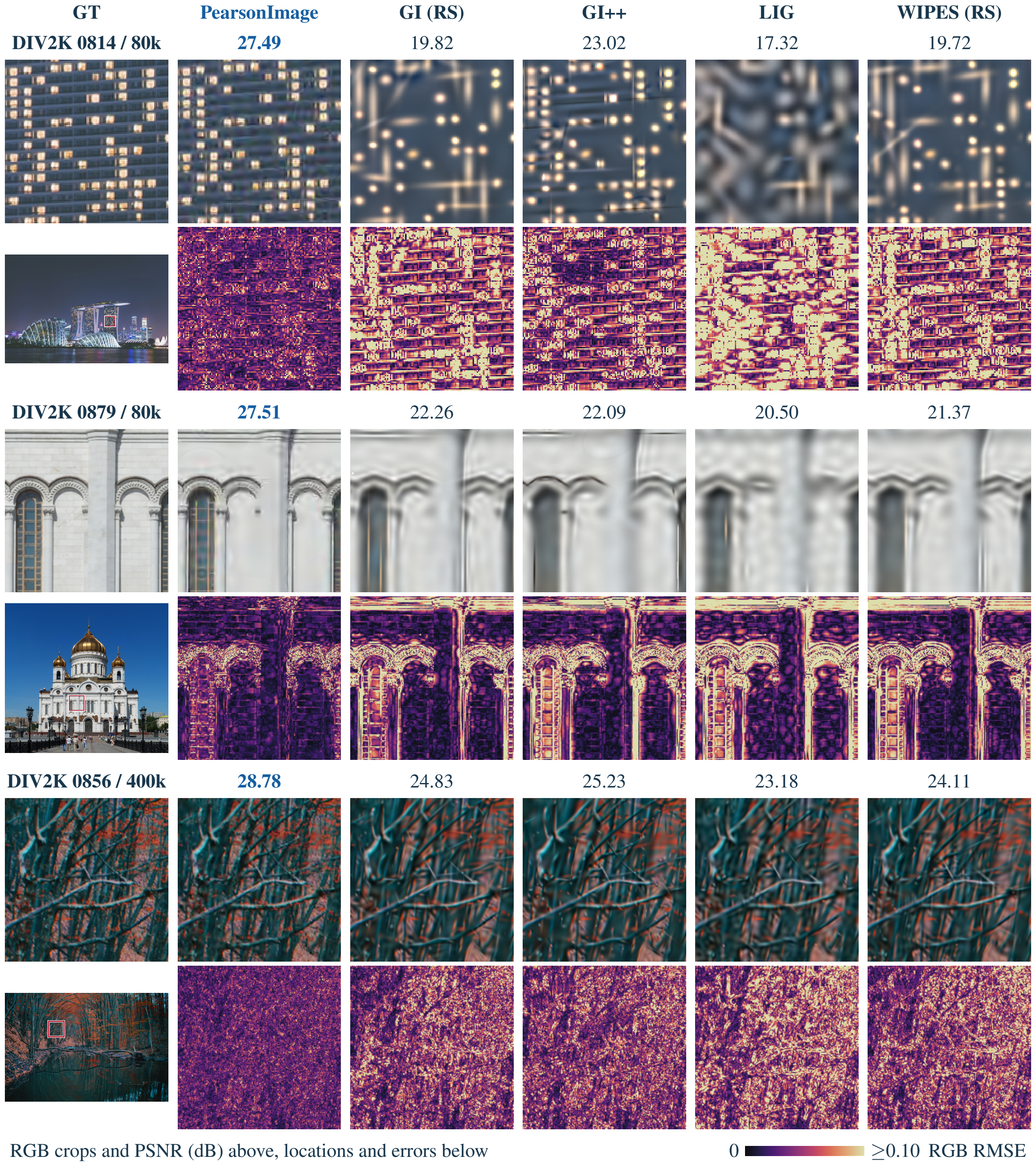

\centering
\PIcropgrid{%
 \PIcropblock{0814_80k}{DIV2K 0814 / 80k}{10}
 \PIcropblock{0879_80k}{DIV2K 0879 / 80k}{15}
 \PIcropblock{0856}{DIV2K 0856 / 400k}{20}}
\caption{Additional reconstructions on Kodak and DIV2K. From top to bottom, the crops show lit windows, arched window frames and crossing branches. Their origins are $(1248,768)$, $(800,1152)$ and $(544,354)$, with side lengths of 128, 192 and 192 pixels. Methods share a parameter budget within each example. Error maps use the scale of Figure~\ref{fig:crops}.}
\label{fig:more-crops}
\end{figure}

\clearpage
\begin{figure}[p]
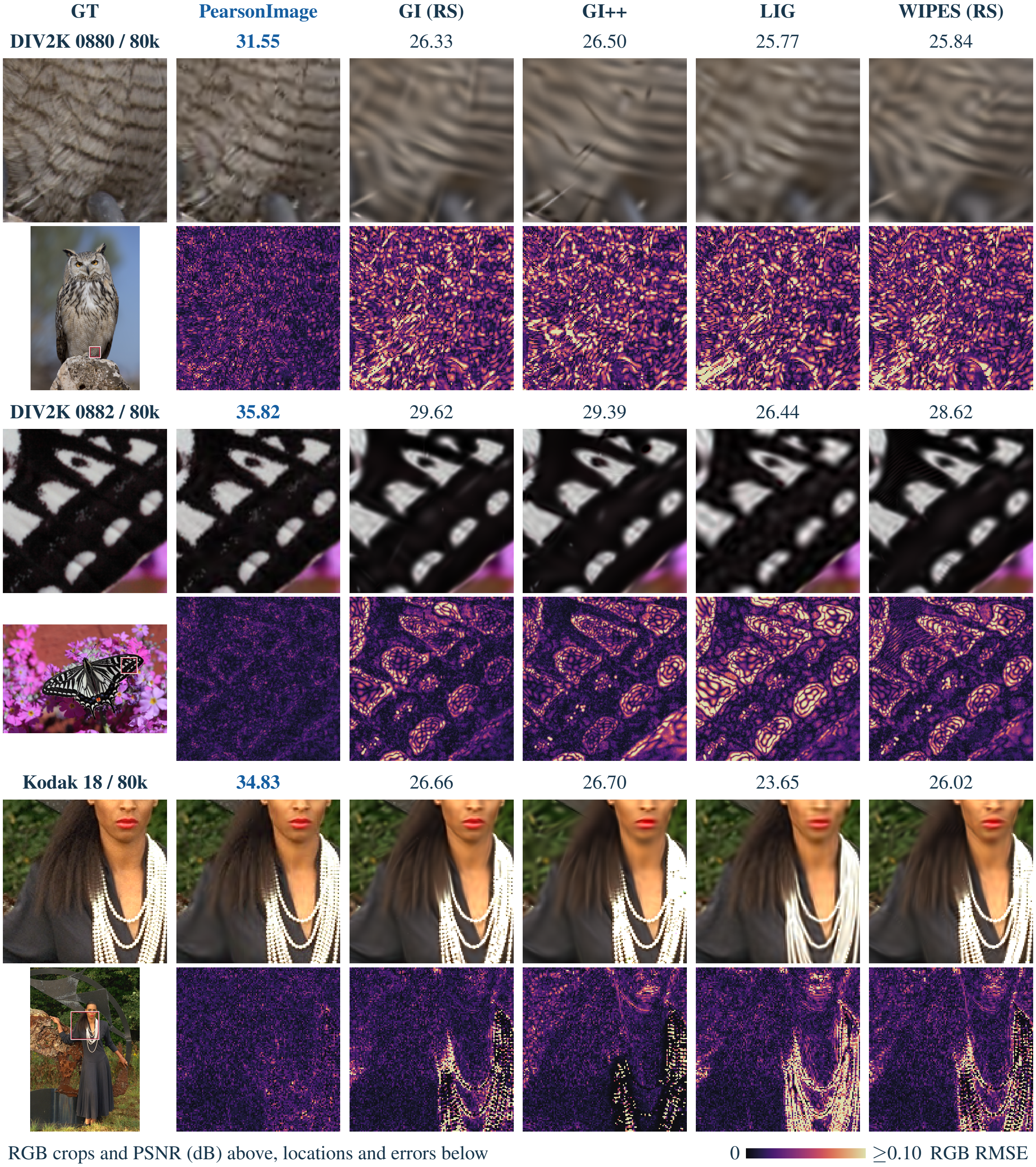

\ContinuedFloat
\centering
\PIcropgrid{%
 \PIcropblock{0880_80k}{DIV2K 0880 / 80k}{25}
 \PIcropblock{0882_80k}{DIV2K 0882 / 80k}{30}
 \PIcropblock{kodim18_80k}{Kodak 18 / 80k}{35}}
\caption[]{Additional reconstructions on Kodak and DIV2K (continued). From top to bottom, the crops show stripes on an owl's feathers, markings on a butterfly wing and strands of a necklace. Their origins are $(736,1504)$, $(1472,416)$ and $(192,208)$, with side lengths of 128, 192 and 128 pixels. The Kodak 18 GT crop is from a photograph by Alan Fink.}
\end{figure}

\clearpage
\begin{figure}[p]
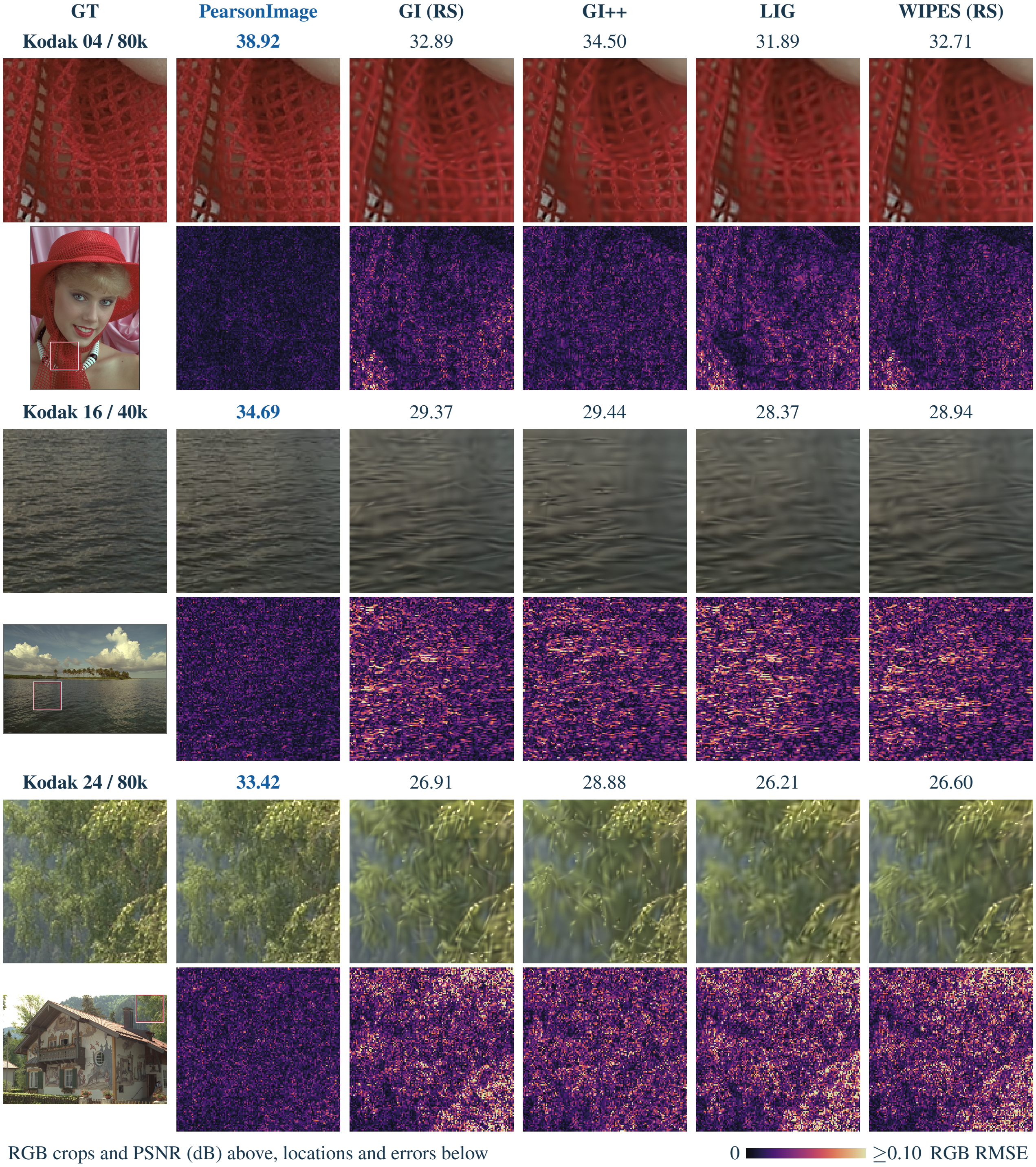

\ContinuedFloat
\centering
\PIcropgrid{%
 \PIcropblock{kodim04_80k}{Kodak 04 / 80k}{40}
 \PIcropblock{kodim16_40k}{Kodak 16 / 40k}{45}
 \PIcropblock{kodim24_80k}{Kodak 24 / 80k}{50}}
\caption[]{Additional reconstructions on Kodak and DIV2K (continued). The $128\times128$ crops show openings in a red mesh, ripples on water and leaves in a tree canopy. Their origins from top to bottom are $(96,544)$, $(144,272)$ and $(624,0)$. The GT crops are from photographs by Bob Clemens (04), Don Cochran (16) and Alfons Rudolph (24).}
\end{figure}
\clearpage
%
% figure/figD6_reconstruction.tex

\clearpage
\subsection{Reconstruction Quality Versus Stored File Size}
\label{app:storage}
We measure the original files for the same fits as in Tables~\ref{tab:kodak} and~\ref{tab:div2k}. Each method stores its learned parameters in FP32. For PearsonImage we measure \texttt{render.bin}, including its header and lossless indices (Appendix~\ref{app:indices}). For GI, GI++, LIG and WIPES we measure the complete \texttt{.pth.tar} files, including any fixed buffers and serialization metadata. For example, GI++ saves a per-splat covariance offset alongside the learned covariance parameters. The comparison therefore reflects both the representation and the file format used by each implementation.

PearsonImage files are smaller on average than GI++ files at seven of eight Kodak budgets and six of seven DIV2K budgets. The exceptions are 960k on Kodak (4.512 versus 4.388\,MB) and 7.2M on DIV2K (33.850 versus 32.337\,MB). LIG files are smaller than PearsonImage files at all 15 budgets.

%
% figure/figD7_storage.tex

\clearpage
\subsection{Where the Matched Basis Helps}
\label{app:control-crops}
For each setting in Figure~\ref{fig:control-crops}, we select the image with the largest full-image PSNR gain over Pearson--Hermite-K8, then the $128\times128$ crop with the largest MSE reduction on a 16-pixel grid. The crop origins are $(48,240)$ for Kodak 13 and $(1216,944)$ for DIV2K 0829. These selected crops illustrate large gains. Table~\ref{tab:contrasts} gives the paired results across all images.

%
% figure/figD7_controls.tex
% Comparison panels and scores use the same fitted models and coordinates.
\pgfplotstableread[col sep=comma,row sep=\\]{%
width,height,x,y,psnr\\
768,512,48,240,51.00069863877769\\
768,512,48,240,50.244164578654306\\
768,512,48,240,53.75153894562341\\
2040,1356,1216,944,44.23402810791168\\
2040,1356,1216,944,43.62229078412931\\
2040,1356,1216,944,46.17627051531861\\
2040,1356,848,480,14.688346223438312\\
2040,1356,848,480,22.807312768493095\\
2040,1356,848,480,26.44226764661638\\
2040,1356,848,480,35.269988888409934\\
2040,1356,848,480,46.988003213204394\\
2040,1356,848,480,44.0343217038394\\
}\PIcases
\newcommand{\PIcaseScore}[1]{%
  \pgfplotstablegetelem{#1}{psnr}\of\PIcases
  \pgfmathprintnumber[fixed,precision=2,fixed zerofill,assume math mode]{\pgfplotsretval}}
\newcommand{\PIscene}[3]{%
  \begin{tikzpicture}[baseline=(scene.center)]
    \node[inner sep=0pt,outer sep=0pt] (scene) {\PIimg{#3}{comparisons/#1_scene}};
    \pgfplotstablegetelem{#2}{x}\of\PIcases\let\PIX\pgfplotsretval
    \pgfplotstablegetelem{#2}{y}\of\PIcases\let\PIY\pgfplotsretval
    \pgfplotstablegetelem{#2}{width}\of\PIcases\let\PIW\pgfplotsretval
    \pgfplotstablegetelem{#2}{height}\of\PIcases\let\PIH\pgfplotsretval
    \begin{scope}[shift={(scene.north west)},
      x={($(scene.north east)-(scene.north west)$)},
      y={($(scene.south west)-(scene.north west)$)}]
      \draw[overlay,line width=.85pt,PIrust,preaction={draw=white,line width=2pt}]
        ({\PIX/\PIW},{\PIY/\PIH}) rectangle ({(\PIX+128)/\PIW},{(\PIY+128)/\PIH});
    \end{scope}
  \end{tikzpicture}}

\begin{figure}[!ht]
\centering
\begingroup\PItext
\setlength{\tabcolsep}{2pt}
\newcommand{\PIunit}{.229\linewidth}
\newcommand{\PIerrorTile}[1]{\raisebox{-.5\height}{\PIsoften{\PIimg{\PIunit}{comparisons/#1_error}}}}
\newcommand{\PIcontrolBlock}[3]{%
  \PIhead{#2}&\PIcaseScore{#3}&\PIcaseScore{\number\numexpr#3+1\relax}&%
    \PIlabel{\PIcaseScore{\number\numexpr#3+2\relax}}\\\noalign{\vskip 2pt}
  \PIcell{\PIunit}{comparisons/#1_gt}&\PIcell{\PIunit}{comparisons/#1_gaussian}&
    \PIcell{\PIunit}{comparisons/#1_hermite}&\PIcell{\PIunit}{comparisons/#1_matched}\\\noalign{\vskip 3pt}
  \PIscene{#1}{#3}{\PIunit}&\PIerrorTile{#1_gaussian}&\PIerrorTile{#1_hermite}&\PIerrorTile{#1_matched}\\}
\begin{tabular}{@{}cccc@{}}
  \PIhead{GT} & \PIhead{Gaussian-K8} & \PIhead{Pearson--Hermite-K8} &
    \PIlabel{Pearson-K8}\\\noalign{\vskip 3pt}
  \PIcontrolBlock{kodak}{Kodak 13 / 480k}{0}
  \noalign{\vskip 11pt}
  \PIcontrolBlock{div2k24}{DIV2K 0829 / 2.4M}{3}
  \noalign{\vskip 7pt}
  \multicolumn{2}{l}{RGB crops and PSNR (dB) above, errors below} &
  \multicolumn{2}{r}{0\kern3pt\raisebox{.15ex}{\PIsoften{\includegraphics[width=72pt,height=5pt]{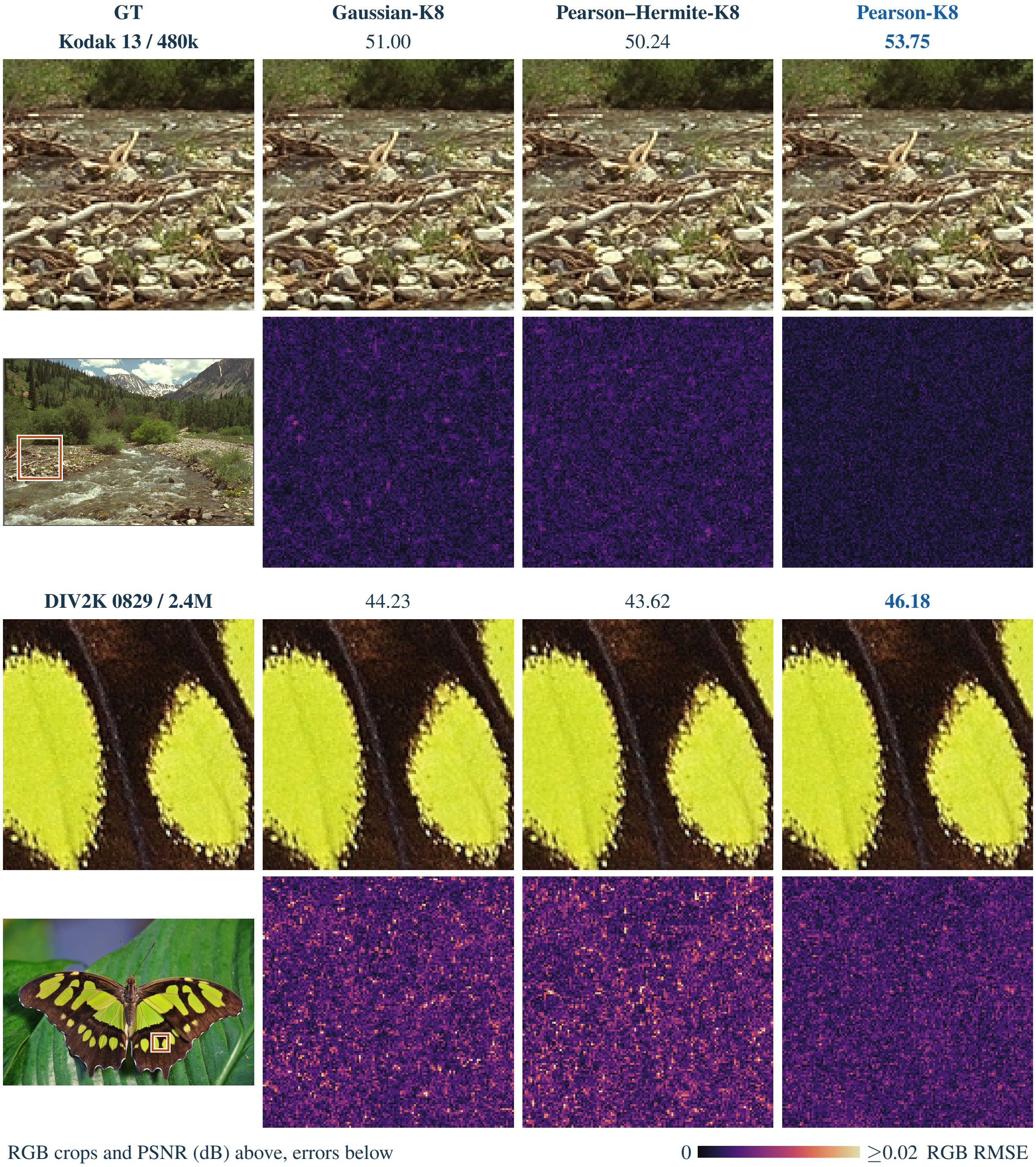}}}\kern3pt$\geq$0.02\kern4pt RGB RMSE}
\end{tabular}
\endgroup
\caption{Envelope and basis ablations on selected Kodak and DIV2K crops. The first two fits use Hermite products. The last two learn a Pearson envelope. The error scale saturates at 0.02 RGB RMSE here and at 0.10 in Figure~\ref{fig:crops}.}
\label{fig:control-crops}
\end{figure}

\clearpage
\subsection{Per-Image Gains and a Failure Case}
\label{app:distribution}
PearsonImage exceeds GI++ on all 192 Kodak image--budget pairs and 693 of 700 DIV2K pairs (Figure~\ref{fig:paired-distribution}). Of the seven losses, two occur at 80k, four at 400k and one at 800k. We chose DIV2K 0828 because it has the largest loss at each of these budgets. The full-image gap changes from $-7.49$\,dB at 80k to $-6.84$\,dB at 400k and $+1.60$\,dB at 2.4M. Figure~\ref{fig:trails} reports crop scores for the same light trails. Our fit merges adjacent lines at 80k and separates them more clearly at 2.4M.

\medskip
%
% figure/figD8_distribution.tex
\noindent\begin{minipage}{\linewidth}
\captionsetup{type=figure}
\centering
\begingroup\PItext
\pgfplotstableread[col sep=comma,row sep=\\]{%
delta,y\\
2.6075216218506405,-0.325\\
2.6247127861009147,0.0767\\
2.5323574832538682,-0.1716\\
2.6800017446319444,0.2302\\
1.3218692261064646,-0.0181\\
3.2867552073781887,-0.2664\\
2.8442950640330835,0.1353\\
2.405132353854139,-0.1129\\
3.465190797811985,0.2888\\
2.713035454456204,0.0405\\
2.550243677573622,-0.2078\\
3.870203396084378,0.1939\\
2.2061967338581816,-0.0543\\
2.1135776956205987,-0.3026\\
3.0517250930074624,0.0991\\
3.6610361534376494,-0.1492\\
2.178349454872624,0.2526\\
3.002337387628142,0.0043\\
2.9848209175389258,-0.244\\
3.05328246466366,0.1577\\
3.6037044356051524,-0.0906\\
2.4005432168711245,0.3112\\
2.2091600289269877,0.0629\\
2.5535275354392546,-0.1854\\
3.7193831247449545,0.675\\
3.039214979265104,1.0767\\
2.9733726807647116,0.8284\\
3.142111569132574,1.2302\\
1.7109759990202278,0.9819\\
4.250384830665006,0.7336\\
2.176917032438233,1.1353\\
3.6758117982782075,0.8871\\
2.4582692705725293,1.2888\\
1.8360302742381052,1.0405\\
3.4048290163668398,0.7922\\
3.9472202547528497,1.1939\\
3.1575737390248015,0.9457\\
2.8554013583503917,0.6974\\
3.5975024368789974,1.0991\\
4.411617281097456,0.8508\\
2.4990295425312112,1.2526\\
4.181298781438443,1.0043\\
4.00524630674937,0.756\\
3.766758908079865,1.1577\\
4.74009999017062,0.9094\\
3.300045550639503,1.3112\\
2.0908241611337246,1.0629\\
3.884743345983612,0.8146\\
6.086112122349633,1.675\\
4.274587158041371,2.0767\\
3.4320633446342583,1.8284\\
4.496336581849093,2.2302\\
3.115810960234832,1.9819\\
5.994860561697955,1.7336\\
2.7183207561358884,2.1353\\
5.095278886937123,1.8871\\
3.5863771866669083,2.2888\\
3.1121539866575105,2.0405\\
5.127052980646447,1.7922\\
4.530266467123802,2.1939\\
5.408078751885789,1.9457\\
4.564764782614553,1.6974\\
4.791780525879716,2.0991\\
5.6958088377110485,1.8508\\
3.607897567747429,2.2526\\
5.691491478496957,2.0043\\
5.41721956656216,1.756\\
4.885415321663942,2.1577\\
5.817164594672974,1.9094\\
4.744837378102822,2.3112\\
3.5628782695838623,2.0629\\
5.973534865572155,1.8146\\
9.536081677094579,2.675\\
5.879605020413379,3.0767\\
5.502289440063045,2.8284\\
6.642462691942079,3.2302\\
5.120505967825025,2.9819\\
7.750220409403838,2.7336\\
5.173905914764475,3.1353\\
7.95133341694612,2.8871\\
6.826425498255105,3.2888\\
6.416001061747458,3.0405\\
7.178296777740194,2.7922\\
6.5088502728904345,3.1939\\
9.584462557228584,2.9457\\
7.5721734073161855,2.6974\\
6.549397071173324,3.0991\\
7.199545065675402,2.8508\\
6.367238923647122,3.2526\\
8.821694445715337,3.0043\\
7.466501134898714,2.756\\
7.456811563809211,3.1577\\
7.253640813465033,2.9094\\
6.834660262504663,3.3112\\
6.084755261341783,3.0629\\
8.493106824502512,2.8146\\
12.151678928921626,3.675\\
7.485226094111546,4.0767\\
9.091384079573942,3.8284\\
9.7139751660617,4.2302\\
8.024900187529852,3.9819\\
10.355661051083658,3.7336\\
9.122066874422202,4.1353\\
11.296457702735097,3.8871\\
10.57282951033691,4.2888\\
10.346735651367709,4.0405\\
10.04755703051233,3.7922\\
10.010236600768849,4.1939\\
13.45733792401326,3.9457\\
10.705675759966212,3.6974\\
8.428094355021074,4.0991\\
9.90331560676357,3.8508\\
10.207498443978594,4.2526\\
12.639992912398988,4.0043\\
9.604305292468908,3.756\\
10.422257971038078,4.1577\\
10.79408887556449,3.9094\\
9.612411982743978,4.3112\\
9.435268382647685,4.0629\\
13.347756507064524,3.8146\\
12.081150926606568,4.675\\
4.481753389341563,5.0767\\
9.531163210104118,4.8284\\
8.590761023454185,5.2302\\
9.097960928380814,4.9819\\
10.050822066494014,4.7336\\
9.674417996691403,5.1353\\
12.684770114212448,4.8871\\
11.4356155371187,5.2888\\
11.284987550511104,5.0405\\
11.461322600890469,4.7922\\
8.854965615479891,5.1939\\
12.464137139488457,4.9457\\
11.090662935222475,4.6974\\
9.71125626662625,5.0991\\
10.724929177443492,4.8508\\
12.781226676923012,5.2526\\
14.619213496128694,5.0043\\
10.624110070624653,4.756\\
14.20516424599608,5.1577\\
11.618346292716815,4.9094\\
10.262612543878959,5.3112\\
9.816928774392707,5.0629\\
15.78755426144265,4.8146\\
14.50264010067798,5.675\\
10.877510764255675,6.0767\\
14.986646117115399,5.8284\\
14.106259824785774,6.2302\\
14.195929042046643,5.9819\\
14.781432566767705,5.7336\\
15.179191099939494,6.1353\\
18.409636291615165,5.8871\\
15.60690574669593,6.2888\\
16.440577153916642,6.0405\\
15.915115527277479,5.7922\\
14.787995386929609,6.1939\\
16.96999282009825,5.9457\\
15.88448619995944,5.6974\\
16.822035325936845,6.0991\\
15.669555263414928,5.8508\\
16.786075394078317,6.2526\\
18.395484460967552,6.0043\\
14.604938409269742,5.756\\
21.815852212095685,6.1577\\
14.89803367773714,5.9094\\
14.610142818304553,6.3112\\
15.697796156130117,6.0629\\
20.980102736257606,5.8146\\
15.022330278466427,6.675\\
10.81409063869362,7.0767\\
16.703793886034248,6.8284\\
15.634727475445466,7.2302\\
16.064723523608286,6.9819\\
15.288295408334584,6.7336\\
15.208222657789456,7.1353\\
22.74139438992524,6.8871\\
15.792345684697707,7.2888\\
16.07032927946213,7.0405\\
16.416266491822824,6.7922\\
14.565460743747515,7.1939\\
17.00837721690452,6.9457\\
16.722030167491937,6.6974\\
19.807056312176698,7.0991\\
16.85758159040065,6.8508\\
17.84571924520771,7.2526\\
22.845439190221043,7.0043\\
14.373647727787151,6.756\\
24.880159086166778,7.1577\\
15.172996884659888,6.9094\\
16.017321385293663,7.3112\\
16.03608017438399,7.0629\\
24.774915324688614,6.8146\\
2.5941872163871302,8.275\\
1.4136183516467753,8.6767\\
0.006860567112518368,8.4284\\
1.347245702150179,8.8302\\
1.9110516142034761,8.5819\\
1.72855738462194,8.3336\\
1.174672433977129,8.7353\\
1.8741409753803495,8.4871\\
2.2305403558365278,8.8888\\
2.008563820245662,8.6405\\
1.7777745435286434,8.3922\\
2.1646651463927498,8.7939\\
2.105886390918439,8.5457\\
3.3756490104499335,8.2974\\
1.7050699278147903,8.6991\\
2.2143090355537964,8.4508\\
2.7804897522571963,8.8526\\
2.423950199250662,8.6043\\
1.7645296914528323,8.356\\
1.8603092771055145,8.7577\\
0.5088200851969589,8.5094\\
0.9759440946608251,8.9112\\
2.4507155615768923,8.6629\\
1.8608446314991234,8.4146\\
1.9846976330262969,8.8163\\
1.906628541175646,8.5681\\
1.6836637240555703,8.3198\\
-7.494576626380724,8.6\\
0.935070879097605,8.4732\\
2.6951948114946163,8.8749\\
1.904620633294428,8.6267\\
2.042518200300222,8.3784\\
1.9733621266779195,8.7801\\
1.9323043824187423,8.5318\\
1.4078881701293398,8.2836\\
2.1020829451186778,8.6853\\
1.5974566101344898,8.437\\
1.4990230411678525,8.8387\\
2.188986532728986,8.5904\\
2.019968828103895,8.3422\\
2.3219876818713736,8.7439\\
2.5354049198772692,8.4956\\
1.6844364593269532,8.8973\\
2.7875035824944234,8.649\\
0.760164043957225,8.4008\\
3.3822791820866307,8.8025\\
1.5018081721921703,8.5542\\
0.8066831944397244,8.3059\\
1.34881650790134,8.7077\\
1.54590277876569,8.4594\\
2.2366757451622483,8.8611\\
1.693507190414568,8.6128\\
2.2358047166118027,8.3645\\
2.0805104022634104,8.7663\\
1.8781716543561089,8.518\\
1.455497336645852,8.9197\\
0.2675676783669374,8.6714\\
1.2608767052598466,8.4232\\
1.8668554436205795,8.8249\\
1.2131573409747816,8.5766\\
2.1360814935308774,8.3283\\
1.869464958300938,8.73\\
2.389201342659362,8.4818\\
1.8036137364374412,8.8835\\
2.0371131458933824,8.6352\\
2.3357149762701646,8.3869\\
1.6988833691400984,8.7887\\
3.683891038918958,8.5404\\
2.038328796554648,8.2921\\
1.9687015929417129,8.6938\\
1.6917934835082526,8.4455\\
1.2554540967612944,8.8473\\
1.9316412778289127,8.599\\
1.8214561481327607,8.3507\\
1.245809701001825,8.7524\\
1.3253157104811173,8.5042\\
0.843557002988895,8.9059\\
1.8435875331023546,8.6576\\
3.2824179190543816,8.4093\\
3.161359103803534,8.811\\
2.190860531171971,8.5628\\
3.2644242168861055,8.3145\\
1.9215773230876287,8.7162\\
1.3393042908662913,8.4679\\
0.7404629198203629,8.8697\\
1.2285567643338382,8.6214\\
1.9852973937295957,8.3731\\
1.4846858360075466,8.7748\\
1.6799868085669587,8.5265\\
1.8763916257427624,8.2783\\
1.2847717522466162,8.68\\
0.1446985606369644,8.4317\\
0.8186716617550189,8.8334\\
2.282363420982371,8.5852\\
1.367816518496106,8.3369\\
1.0322303629397567,8.7386\\
0.7113654476666511,8.4903\\
2.7582516223929545,8.892\\
-1.2206678231764698,8.6438\\
1.095235945941937,8.3955\\
3.73875430017614,9.275\\
2.3570363816975615,9.6767\\
2.460666651732147,9.4284\\
2.437484427596395,9.8302\\
2.4677935099947277,9.5819\\
3.441504907158574,9.3336\\
2.8377465548522878,9.7353\\
4.971467204229704,9.4871\\
3.482472025278888,9.8888\\
4.615642829550183,9.6405\\
3.070493435272631,9.3922\\
3.9482994814618593,9.7939\\
2.3435620757890447,9.5457\\
6.417000926301419,9.2974\\
1.9383737164970896,9.6991\\
3.6377566888477375,9.4508\\
2.752724605022948,9.8526\\
3.9131585169125103,9.6043\\
3.3114194153038525,9.356\\
3.743258624707053,9.7577\\
-0.873597365920979,9.5094\\
1.837040731823322,9.9112\\
4.435053780308078,9.6629\\
4.4500853539394996,9.4146\\
3.3162273149255768,9.8163\\
5.124130122681262,9.5681\\
2.548671501732443,9.3198\\
-6.838148390408534,9.6\\
1.9129588507484314,9.4732\\
5.462108531613232,9.8749\\
2.3407564905405707,9.6267\\
3.111252252814296,9.3784\\
2.5975939234880485,9.7801\\
5.180308347482153,9.5318\\
2.8512735374634453,9.2836\\
4.14101562857504,9.6853\\
3.209154966560142,9.437\\
2.2885221730474257,9.8387\\
4.279169095353787,9.5904\\
3.9183012022943373,9.3422\\
3.1302052326613676,9.7439\\
5.125131819587253,9.4956\\
7.669207460701003,9.8973\\
2.890588259301822,9.649\\
2.114139473093264,9.4008\\
4.914722395943613,9.8025\\
2.7895691570878256,9.5542\\
1.6333924200819183,9.3059\\
2.601071447631057,9.7077\\
3.3306615630726455,9.4594\\
2.4506814043432215,9.8611\\
3.1578288935420815,9.6128\\
2.6537595630124997,9.3645\\
4.175441840916889,9.7663\\
2.4806245859430263,9.518\\
3.112845953043724,9.9197\\
1.8221968576804741,9.6714\\
2.4439339826014432,9.4232\\
3.362714666215563,9.8249\\
3.5722245499942495,9.5766\\
3.3217740864025984,9.3283\\
2.3213833313000976,9.73\\
4.14962524857188,9.4818\\
3.4561533252992547,9.8835\\
4.345855054860184,9.6352\\
4.783292134377557,9.3869\\
2.817038690499416,9.7887\\
9.258599170162427,9.5404\\
5.2549898427430435,9.2921\\
2.9982183378181446,9.6938\\
3.0778089557666988,9.4455\\
2.949472185876015,9.8473\\
3.8919365976983045,9.599\\
3.725150868401677,9.3507\\
2.980971508675225,9.7524\\
2.744486337262906,9.5042\\
2.599241519047503,9.9059\\
2.163280162653379,9.6576\\
5.302964702782262,9.4093\\
5.624933404685656,9.811\\
5.3704329668594895,9.5628\\
2.495957726260187,9.3145\\
3.3693094360526885,9.7162\\
2.5677921852743673,9.4679\\
2.2172261214825966,9.8697\\
1.4781814521358996,9.6214\\
4.439594532056681,9.3731\\
2.1986464728268444,9.7748\\
2.068437421977947,9.5265\\
4.618783076769276,9.2783\\
1.6946685125638723,9.68\\
-0.15763994522358615,9.4317\\
1.4896503461508885,9.8334\\
4.8774667862700625,9.5852\\
3.226490814620739,9.3369\\
1.6295686439657402,9.7386\\
2.6371707020936626,9.4903\\
1.7669796608809705,9.892\\
-0.24248258245809495,9.6438\\
1.9755757492792654,9.3955\\
4.566876117733251,10.275\\
2.9898694554410383,10.6767\\
3.7874285683871634,10.4284\\
3.5992023501704153,10.8302\\
3.668710865736543,10.5819\\
4.889965485582081,10.3336\\
4.061959876103305,10.7353\\
7.180082894659471,10.4871\\
3.939373003367585,10.8888\\
5.322731838297187,10.6405\\
4.126273446338729,10.3922\\
5.044076230565906,10.7939\\
4.21624292211294,10.5457\\
7.726121132337013,10.2974\\
2.485901664158021,10.6991\\
4.965180002818009,10.4508\\
3.941915149345192,10.8526\\
4.880303772453814,10.6043\\
4.450748629010199,10.356\\
4.603874793789252,10.7577\\
1.0139644715321552,10.5094\\
2.8164450114972794,10.9112\\
6.159641644076686,10.6629\\
5.917155813118569,10.4146\\
4.660545031765267,10.8163\\
6.639567894545188,10.5681\\
3.7401858120284928,10.3198\\
-4.304706486916679,10.6\\
3.9090028091582987,10.4732\\
6.940324328692519,10.8749\\
2.9075570082750843,10.6267\\
4.064178081926023,10.3784\\
5.260205952044139,10.7801\\
7.950322050983367,10.5318\\
4.052313721462472,10.2836\\
4.865096226367669,10.6853\\
4.490589661945293,10.437\\
3.8383621149889677,10.8387\\
6.643379353443912,10.5904\\
5.360485654058984,10.3422\\
3.8621491534161265,10.7439\\
6.94920903851493,10.4956\\
15.226838409099571,10.8973\\
3.938670087429216,10.649\\
3.2577134512188763,10.4008\\
7.5546671501040805,10.8025\\
4.001875001163363,10.5542\\
2.974989693460408,10.3059\\
3.9017299091289956,10.7077\\
4.883753790021089,10.4594\\
3.4232835020238355,10.8611\\
4.506603071321109,10.6128\\
3.9566883261625847,10.3645\\
6.558192259156122,10.7663\\
2.949939065760944,10.518\\
4.2364364518313415,10.9197\\
4.194143199025731,10.6714\\
3.286429306382317,10.4232\\
4.628969441158123,10.8249\\
5.452989028098628,10.5766\\
4.480174288659924,10.3283\\
3.8564970027475596,10.73\\
5.390781845821024,10.4818\\
5.072509868216272,10.8835\\
6.272142809894731,10.6352\\
6.450824926148968,10.3869\\
3.4546864899864076,10.7887\\
8.401307840931032,10.5404\\
7.462104117723925,10.2921\\
3.3814724735200414,10.6938\\
4.084117478990159,10.4455\\
4.578495247018672,10.8473\\
5.470038302846902,10.599\\
5.294180096991198,10.3507\\
4.351820925232211,10.7524\\
4.327297459546173,10.5042\\
4.339655944947054,10.9059\\
3.215881938567506,10.6576\\
5.561040652692,10.4093\\
6.901881025160961,10.811\\
8.9822758354316,10.5628\\
3.6547840600942934,10.3145\\
3.7962846750080246,10.7162\\
3.5702411501287514,10.4679\\
3.429443127991501,10.8697\\
3.0536001673995514,10.6214\\
6.347897249114865,10.3731\\
3.5614746729499913,10.7748\\
2.6567463549514514,10.5265\\
7.553099798816213,10.2783\\
2.776077586794912,10.68\\
1.0512783765496394,10.4317\\
3.344104312293375,10.8334\\
6.659112872856483,10.5852\\
4.847299830994739,10.3369\\
3.0681379855912567,10.7386\\
3.996481840035514,10.4903\\
3.0201930499876894,10.892\\
2.2186168445662915,10.6438\\
3.1904377181037376,10.3955\\
7.156179509238854,11.275\\
6.856557033849036,11.6767\\
6.514296213816571,11.4284\\
9.251125999337397,11.8302\\
8.828343122351292,11.5819\\
6.968142869737179,11.3336\\
7.956741445496306,11.7353\\
9.11428532903863,11.4871\\
7.174246750806979,11.8888\\
8.077574960312425,11.6405\\
8.41578535230569,11.3922\\
6.415217749680629,11.7939\\
10.789738125953107,11.5457\\
9.793501393016307,11.2974\\
7.281161813993357,11.6991\\
8.380380601889222,11.4508\\
7.986336797366754,11.8526\\
7.4053364999667295,11.6043\\
7.557161262777633,11.356\\
6.358264454823065,11.7577\\
6.221052095413853,11.5094\\
5.703824259718367,11.9112\\
8.715909324694913,11.6629\\
9.714614296454634,11.4146\\
8.177469107367465,11.8163\\
9.396017206037577,11.5681\\
7.938525686974138,11.3198\\
1.6011654560704969,11.6\\
12.111637753100332,11.4732\\
8.738118253391804,11.8749\\
6.980200577659751,11.6267\\
7.032663597129741,11.3784\\
9.751483031599037,11.7801\\
10.866480974080005,11.5318\\
7.59409329348933,11.2836\\
8.29324439792913,11.6853\\
7.197472536172803,11.437\\
8.375342207627696,11.8387\\
15.867990227435683,11.5904\\
9.50666623896732,11.3422\\
8.666187589426102,11.7439\\
8.534329252059223,11.4956\\
26.416678311097236,11.8973\\
6.777912366097965,11.649\\
10.094794657781428,11.4008\\
12.213007162353307,11.8025\\
7.662557113401107,11.5542\\
8.967388370403022,11.3059\\
8.225415719668021,11.7077\\
8.611699948112964,11.4594\\
8.309121786344122,11.8611\\
10.752875929827724,11.6128\\
7.981970011723341,11.3645\\
10.859408077661996,11.7663\\
7.99749436161806,11.518\\
7.239938352143355,11.9197\\
12.90096085612771,11.6714\\
6.419945067548774,11.4232\\
8.756000675012594,11.8249\\
8.925832962077159,11.5766\\
7.791617148514639,11.3283\\
10.69651810898366,11.73\\
8.195849685274894,11.4818\\
9.590165075720606,11.8835\\
9.928395094296327,11.6352\\
9.440133787056347,11.3869\\
6.4198021769107285,11.7887\\
10.004815825071816,11.5404\\
9.196844560023663,11.2921\\
5.319248808672427,11.6938\\
7.299105016041999,11.4455\\
10.988158507656536,11.8473\\
7.8343565335233265,11.599\\
7.833433080209375,11.3507\\
7.660660392640203,11.7524\\
8.8454774730629,11.5042\\
11.202854107451799,11.9059\\
6.728082379154387,11.6576\\
6.022739271971595,11.4093\\
7.8572518023802616,11.811\\
11.972478469877203,11.5628\\
7.28494419347296,11.3145\\
5.8893885455422605,11.7162\\
5.724091510432579,11.4679\\
6.60335030982403,11.8697\\
9.92940990616463,11.6214\\
8.662104007031019,11.3731\\
8.525026177791318,11.7748\\
6.493910872898589,11.5265\\
10.663442496370472,11.2783\\
5.146565013007958,11.68\\
6.424403722513553,11.4317\\
11.17733261503173,11.8334\\
8.951544812430733,11.5852\\
9.420378581291487,11.3369\\
8.080053290877174,11.7386\\
7.758074715729883,11.4903\\
7.660391094326549,11.892\\
6.792367435430322,11.6438\\
8.227815707472836,11.3955\\
8.144689233207863,12.275\\
8.390564450558841,12.6767\\
6.928427730038436,12.4284\\
9.953538231478696,12.8302\\
12.987437692703153,12.5819\\
6.793086849290063,12.3336\\
12.280028803977004,12.7353\\
8.192699956261848,12.4871\\
7.831167372343863,12.8888\\
11.069820323254916,12.6405\\
11.15084898072486,12.3922\\
9.571597932010185,12.7939\\
12.04554270779969,12.5457\\
10.968256912757788,12.2974\\
10.300079783184032,12.6991\\
9.109010554683294,12.4508\\
10.331277150592108,12.8526\\
7.645192121351187,12.6043\\
8.12016198226759,12.356\\
8.176479166163503,12.7577\\
8.088212221043875,12.5094\\
9.440780469062346,12.9112\\
9.970202813773511,12.6629\\
10.647591866518297,12.4146\\
9.26160476455599,12.8163\\
10.368434810278224,12.5681\\
13.027777405651875,12.3198\\
7.85589489653735,12.6\\
15.93639396344006,12.4732\\
16.38863558790584,12.8749\\
9.183907496825,12.6267\\
8.19092775634546,12.3784\\
12.962457590239815,12.7801\\
9.458438623775017,12.5318\\
11.987469676585391,12.2836\\
9.154340836711832,12.6853\\
8.681813743808355,12.437\\
9.366566306391825,12.8387\\
23.762592087448745,12.5904\\
12.20605841417953,12.3422\\
12.058375167561302,12.7439\\
7.673622353092881,12.4956\\
36.1258018638079,12.8973\\
3.454988860866557,12.649\\
14.418828857200609,12.4008\\
14.693567316392404,12.8025\\
8.914551469721609,12.5542\\
13.92421561237964,12.3059\\
12.359256077968674,12.7077\\
9.171665835301447,12.4594\\
9.711622649023525,12.8611\\
21.384694710844116,12.6128\\
8.532972639846257,12.3645\\
11.46247125671303,12.7663\\
13.431552459091655,12.518\\
12.122821163027062,12.9197\\
14.77277960666531,12.6714\\
10.434963585185393,12.4232\\
9.716220950746333,12.8249\\
12.375973922596764,12.5766\\
14.450089943836538,12.3283\\
12.003074273786694,12.73\\
10.060547479489031,12.4818\\
11.917596562473896,12.8835\\
12.328582945226529,12.6352\\
10.71198152967694,12.3869\\
7.60180296995604,12.7887\\
7.82697327636059,12.5404\\
10.308873355078951,12.2921\\
9.52985866573595,12.6938\\
7.5449292636501895,12.4455\\
12.1468546591624,12.8473\\
8.005312572725579,12.599\\
8.542814612033993,12.3507\\
10.718352196464735,12.7524\\
13.312150278716516,12.5042\\
15.200942709510834,12.9059\\
10.590478912053342,12.6576\\
7.8001395283336095,12.4093\\
8.362836358856391,12.811\\
11.369322596384102,12.5628\\
6.301089870623869,12.3145\\
7.32189400560484,12.7162\\
7.942503739968068,12.4679\\
10.308232202362639,12.8697\\
12.528889123857468,12.6214\\
8.48729483844874,12.3731\\
9.831525240564567,12.7748\\
7.007039587513688,12.5265\\
9.816970179720983,12.2783\\
9.007769668136497,12.68\\
9.355435355361159,12.4317\\
14.64452881634945,12.8334\\
7.653511141259791,12.5852\\
12.695099570947441,12.3369\\
7.924863318974651,12.7386\\
10.19712904640469,12.4903\\
7.078873059185803,12.892\\
8.691038333537193,12.6438\\
13.471581532078233,12.3955\\
16.090760228249913,13.275\\
14.14394608450747,13.6767\\
6.516468194284691,13.4284\\
17.663444049063976,13.8302\\
13.358763948569056,13.5819\\
13.346768068433853,13.3336\\
19.530205406994078,13.7353\\
14.01984932026113,13.4871\\
13.297815064386384,13.8888\\
11.271078728196436,13.6405\\
15.861664797046622,13.3922\\
10.7982464184117,13.7939\\
17.576917380449927,13.5457\\
18.105063724978038,13.2974\\
16.433185823161303,13.6991\\
16.510366148013716,13.4508\\
8.148368078448968,13.8526\\
10.634423905046255,13.6043\\
13.929116061003647,13.356\\
14.81013694870277,13.7577\\
15.568578010153267,13.5094\\
9.690493194155628,13.9112\\
17.20996213556643,13.6629\\
16.87252640224522,13.4146\\
15.663734858308906,13.8163\\
11.024352288957111,13.5681\\
15.70264267863444,13.3198\\
16.68070397909466,13.6\\
18.090066619464608,13.4732\\
16.232574061247632,13.8749\\
14.038563907079755,13.6267\\
14.741976758044274,13.3784\\
15.498656745105663,13.7801\\
16.698231755514392,13.5318\\
13.628920738247515,13.2836\\
10.565373511229247,13.6853\\
13.495514093101022,13.437\\
13.790362200482072,13.8387\\
33.108983489687866,13.5904\\
16.6561196034329,13.3422\\
17.18127845618249,13.7439\\
15.612728504360284,13.4956\\
42.195996337819324,13.8973\\
11.40832479450821,13.649\\
24.48404108303304,13.4008\\
24.150298693840156,13.8025\\
18.596746963865613,13.5542\\
13.750267208072735,13.3059\\
19.411000851724353,13.7077\\
16.06556878194249,13.4594\\
16.522441860186966,13.8611\\
36.10455082175502,13.6128\\
14.263311466184767,13.3645\\
13.140642304602203,13.7663\\
14.267669147283613,13.518\\
16.216004311898693,13.9197\\
16.244991407886573,13.6714\\
15.232694821514606,13.4232\\
13.123110609924304,13.8249\\
11.878503407569355,13.5766\\
23.713176798390073,13.3283\\
15.744848394243313,13.73\\
12.990343620154803,13.4818\\
16.20680589213888,13.8835\\
12.838780402043923,13.6352\\
17.702109075946744,13.3869\\
11.687966580798005,13.7887\\
20.630261141255588,13.5404\\
15.039547102093834,13.2921\\
10.18616353429946,13.6938\\
14.429631110301194,13.4455\\
16.29061895414641,13.8473\\
13.084265042247374,13.599\\
15.955026125172367,13.3507\\
11.2009869230777,13.7524\\
18.00460254692682,13.5042\\
26.169914492818464,13.9059\\
9.71248006741967,13.6576\\
7.633300609572892,13.4093\\
15.442510121369196,13.811\\
16.547309127627933,13.5628\\
12.925208882258467,13.3145\\
11.987504049427827,13.7162\\
11.995398090274001,13.4679\\
12.830744475609734,13.8697\\
18.206500309216672,13.6214\\
15.531206873957558,13.3731\\
16.640180515087664,13.7748\\
12.746708482592489,13.5265\\
14.107323833557551,13.2783\\
8.895437064032905,13.68\\
16.192393732991555,13.4317\\
19.140239795980143,13.8334\\
16.399391910208728,13.5852\\
17.385135228904467,13.3369\\
18.59685076937803,13.7386\\
12.284898983317618,13.4903\\
12.742772733489815,13.892\\
14.54817071969289,13.6438\\
23.16559096375832,13.3955\\
16.937545943235257,14.275\\
16.450403651854494,14.6767\\
13.169178731696029,14.4284\\
19.198524752197585,14.8302\\
19.255752715218385,14.5819\\
13.631438976957234,14.3336\\
26.639506148787653,14.7353\\
15.811032204006423,14.4871\\
12.452387045102256,14.8888\\
16.434188773931695,14.6405\\
16.895612656066966,14.3922\\
16.263607267977108,14.7939\\
22.727942166458156,14.5457\\
19.202795872301195,14.2974\\
16.27533320791516,14.6991\\
15.241166413676666,14.4508\\
14.544921861288074,14.8526\\
17.381287979015653,14.6043\\
15.440631211153445,14.356\\
18.536781621833214,14.7577\\
17.079760842607513,14.5094\\
13.821503746848812,14.9112\\
19.57134436165152,14.6629\\
17.70630930335691,14.4146\\
18.616075808017186,14.8163\\
16.508965542849154,14.5681\\
21.548342708190397,14.3198\\
23.415985144781523,14.6\\
16.34143761277946,14.4732\\
20.559449042254826,14.8749\\
17.79331624491595,14.6267\\
18.390444773860736,14.3784\\
28.464164371041996,14.7801\\
21.9556254451047,14.5318\\
19.06205555803134,14.2836\\
17.486686180387714,14.6853\\
16.407394222956427,14.437\\
15.73942558329663,14.8387\\
29.327926716013238,14.5904\\
17.08916948515413,14.3422\\
20.549661246529972,14.7439\\
16.900726783469167,14.4956\\
37.21967719224196,14.8973\\
8.357639341592943,14.649\\
29.501408916675338,14.4008\\
30.289874040483483,14.8025\\
25.235050874798503,14.5542\\
18.883067018885896,14.3059\\
23.623014794432848,14.7077\\
14.540020333065925,14.4594\\
20.601283751971586,14.8611\\
43.4315268902991,14.6128\\
15.523030774999022,14.3645\\
14.725866678144932,14.7663\\
15.996762565918296,14.518\\
21.442995805802823,14.9197\\
12.694580757716416,14.6714\\
19.960822925590065,14.4232\\
12.577254046661302,14.8249\\
16.173674973558477,14.5766\\
33.95634364581967,14.3283\\
11.656606881219417,14.73\\
18.21656358444313,14.4818\\
17.235898078039668,14.8835\\
18.914300618728774,14.6352\\
18.699914464250178,14.3869\\
12.916267921553981,14.7887\\
12.562360159198413,14.5404\\
16.07865822556738,14.2921\\
15.006881088597659,14.6938\\
15.225636071094158,14.4455\\
15.637852567473068,14.8473\\
12.163946040600024,14.599\\
20.894326282526038,14.3507\\
16.80807640807849,14.7524\\
24.745945415105908,14.5042\\
23.847979940652515,14.9059\\
15.675079244784989,14.6576\\
8.858148518529049,14.4093\\
12.827624953020127,14.811\\
16.04784208810318,14.5628\\
13.015032770465538,14.3145\\
15.440255019855364,14.7162\\
15.807234251373245,14.4679\\
16.510471839902586,14.8697\\
20.831034686299745,14.6214\\
17.8111708699939,14.3731\\
16.721482323865317,14.7748\\
15.338696488739707,14.5265\\
13.894948614661537,14.2783\\
14.170207510020994,14.68\\
17.99034140121909,14.4317\\
20.262727674589918,14.8334\\
19.037318084541496,14.5852\\
19.884741573181856,14.3369\\
18.909767235969355,14.7386\\
15.696232166449597,14.4903\\
10.924899515216048,14.892\\
18.294811273321102,14.6438\\
29.575738344368666,14.3955\\
}\PIDeltas
\pgfplotstableread[col sep=comma,row sep=\\]{%
label,y,q1,q3,mid,wins,n,trail\\
40k,0.0,2.4039850696083853,3.0521144359215118,2.6523572653664296,24,24,\\
80k,1.0,2.7663084043955966,3.9003625731759213,3.3524372835031713,24,24,\\
160k,2.0,3.602517472477299,5.485787544545859,4.768308951991269,24,24,\\
320k,3.0,6.403810527222374,7.6166851578380985,7.006478520122428,24,24,\\
480k,4.0,9.562046065013602,10.727779038865782,10.127527737245462,24,24,\\
640k,5.0,9.702046699142539,12.17689747982704,10.907796056332984,24,24,\\
800k,6.0,14.738610129651917,16.79506537704295,15.638230505055429,24,24,\\
960k,7.0,15.268277220698302,17.21771272398032,16.067526401535208,24,24,\\
80k,8.6,1.345260349329207,2.1432274067463455,1.860576954302319,98,100,-7.494576626380724\\
400k,9.6,2.4173724161216867,3.9964785182401545,3.074151195519665,96,100,-6.838148390408534\\
800k,10.6,3.5680495308340614,5.368059701999494,4.226339686972141,99,100,-4.304706486916679\\
2.4M,11.6,7.191666089831347,9.425317382732702,8.210632702471457,100,100,1.6011654560704969\\
4M,12.6,8.320302258207755,12.161655597916683,9.961870522626104,100,100,7.85589489653735\\
5.6M,13.6,13.060784686724231,16.7418054171971,15.51493180953161,100,100,16.68070397909466\\
7.2M,14.6,15.440537163328925,19.903761911283908,17.008653392921385,100,100,23.415985144781523\\
}\PIstats
\newcommand{\PIfetch}[3]{\pgfplotstablegetelem{#1}{#2}\of\PIstats\let#3\pgfplotsretval}
\tikzset{quartiles/.style={PIblue,line width=2.8pt},
         median point/.style={fill=white,draw=PIink,line width=.8pt}}
\newcommand{\PItrailMark}[1]{%
  \path[fill=PIrust,draw=white,line width=.55pt] #1 ++(0,3pt)
    -- ++(2.8pt,-3pt) -- ++(-2.8pt,-3pt) -- ++(-2.8pt,3pt) -- cycle;}
\newcommand{\PIkey}[2]{\tikz[baseline=-.45ex]{#1}\kern4pt#2}
\makebox[.83\linewidth]{%
  \PIkey{\fill[PIslate!70] (0,0) circle[radius=1.5pt];}{Individual image}\hfill
  \PIkey{\draw[quartiles] (0,0)--(14pt,0);}{Interquartile range}\hfill
  \PIkey{\filldraw[median point] (0,0) circle[radius=2.1pt];}{Median}\hfill
  \PIkey{\PItrailMark{(0,0)}}{DIV2K 0828}}\par\smallskip
\begin{tikzpicture}[font=\PIfont]
 % Identical axes for all budgets. Vertical jitter is for visibility only.
 \begin{axis}[pi axis,scale only axis,width=315pt,height=187.2pt,
   xlabel={PSNR difference (dB)\quad PearsonImage $-$ GI++},
   anchor=north west,at={(0,0)},xmin=-10,xmax=45,ymin=-.5,ymax=15.1,y dir=reverse,
   ytick=\empty,axis y line=none,xtick={-10,0,10,20,30,40},
   axis x line*=bottom, xmajorgrids,grid style={PIline!42,line width=.55pt}]
   \draw[PIink,line width=.65pt] (axis cs:0,-.5) -- (axis cs:0,15.1);
   % Keep the original outer radius (1.075pt) including half the stroke.
   \addplot[only marks,mark=*,mark size=.8pt,color=PIslate!70,
            mark options={line width=.55pt,draw=PIslate!70,fill=PIslate!70}]
     table[x=delta,y=y] \PIDeltas;
 \end{axis}
 \begin{scope}[x=5.7272727pt,y=-12pt,shift={(10,.5)}]
   \node[anchor=east] at (-11.0,-1.18) {\textbf{Budget}};
   \node at (-5,-1.18) {$\leftarrow$ GI++ better};
   \node at (22.5,-1.18) {PearsonImage better $\rightarrow$};
   \node at (49.13,-1.18) {\textbf{Median}};
   \node at (56.18,-1.18) {\textbf{Wins}};
   \node[anchor=west] at (-23.2,3.5) {\textbf{Kodak}};
   \node[anchor=west] at (-23.2,11.6) {\textbf{DIV2K}};
   \draw[PIline!60,line width=.55pt] (-22.8,7.8)--(59.7,7.8);
   \foreach \r in {0,...,14}{
     \PIfetch{\r}{label}{\groupname}\PIfetch{\r}{y}{\pos}
     \PIfetch{\r}{q1}{\quartileL}\PIfetch{\r}{q3}{\quartileR}
     \PIfetch{\r}{mid}{\med}\PIfetch{\r}{wins}{\wins}\PIfetch{\r}{n}{\total}
     \node[anchor=east] at (-11.0,\pos) {\groupname};
     \draw[quartiles] (\quartileL,\pos)--(\quartileR,\pos);
     \filldraw[median point] (\med,\pos) circle[radius=2.1pt];
     \node at (49.13,\pos) {\pgfmathprintnumber[fixed,precision=2,fixed zerofill,assume math mode]{\med}};
     \node at (56.18,\pos) {\wins/\total};
     \ifnum\r>7
       \PIfetch{\r}{trail}{\trail}
       \PItrailMark{(\trail,\pos)}
     \fi
   }
 \end{scope}
\end{tikzpicture}
\endgroup
\caption{PearsonImage has a positive median PSNR gain at all 15 budgets. Wins count images to the right of zero. Figure~\ref{fig:trails} shows the light trails in DIV2K 0828, marked here by orange diamonds.}
\label{fig:paired-distribution}
\end{minipage}\par
\bigskip
%
% figure/figD9_trails.tex
\noindent\begin{minipage}{\linewidth}
\captionsetup{type=figure}
\centering
\begingroup\PItext
\setlength{\tabcolsep}{2pt}
\newcommand{\PItrail}[2]{\PIcell{.204\linewidth}{comparisons/trails#1_#2}}
\begin{tabular}{@{}c@{\hskip 7pt}r@{\hskip 6pt}ccc@{}}
 \PIhead{DIV2K 0828} & & \PIhead{80k} & \PIhead{400k} & \PIhead{2.4M}\\\noalign{\vskip 3pt}
 \PIscene{trails80}{6}{.204\linewidth} & \PIlabel{PearsonImage} &
 \PItrail{80}{matched} & \PItrail{400}{matched} & \PItrail{2400}{matched}\\\noalign{\vskip 2pt}
 Location & & \PIcaseScore{6} & \PIcaseScore{8} & \PIcaseScore{10}\\\noalign{\vskip 5pt}
 \PItrail{80}{gt} & \PIhead{GI++} &
 \PItrail{80}{gipp} & \PItrail{400}{gipp} & \PItrail{2400}{gipp}\\\noalign{\vskip 2pt}
 GT & & \PIcaseScore{7} & \PIcaseScore{9} & \PIcaseScore{11}
\end{tabular}
\endgroup
\caption{Thin light trails on DIV2K 0828. GI++ separates adjacent lines that PearsonImage merges at 80k. Scores are PSNR (dB) on the same $128\times128$ crop at $(848,480)$. Among crop origins spaced 16 pixels apart, this one gives the largest excess MSE over GI++ at 80k.}
\label{fig:trails}
\end{minipage}\par

%
% appendix/D_pixel_modes.tex
\clearpage
\subsection{Mode Correlations and Energy on the Pixel Grid}
\label{app:pixel-modes}
\noindent%
% figure/figD10_pixel_gram.tex
\begin{minipage}[c]{.426\linewidth}
\captionsetup{type=figure}
\centering
\begingroup\PItext
\setlength{\tabcolsep}{4pt}
\begin{tabular}{@{}cc@{}}
  \PIhead{Fixed Hermite} & \PIhead{Matched Pearson}\\\noalign{\vskip 3pt}
  \PIgram{.424\linewidth}{fixed_gram_pixels} &
  \PIgram{.424\linewidth}{matched_gram_pixels}\\\noalign{\vskip 3pt}
  \multicolumn{2}{c}{\PIbar{matching/blue}{0}{1}{absolute correlation}}
\end{tabular}
\endgroup
\caption{Pixel Gram matrices for splat~A. Circles mark the entry for $(0,6)$ and $(0,8)$.}
\label{fig:pixel-gram}
\end{minipage}
\hfill
\begin{minipage}[c]{.54\linewidth}
Figure~\ref{fig:pixel-gram} compares splat~A's active $(0,8)$ mode with a candidate $(0,6)$ at the 69 pixel centers inside the cutoff (Appendix~\ref{app:sampling}). Sampling changes their normalized inner product from $-0.850$ to $-0.794$ with the fixed Hermite basis and from zero to $-0.522$ with the matched Pearson basis.

\medskip
Table~\ref{tab:pixel-modes} compares active nonconstant modes within each splat. We hold geometry, envelope and indices fixed and evaluate both bases at the same pixel centers. Each spatial index counts once regardless of its channel groups. We average absolute normalized inner products over valid pairs, then splats, then images.
\end{minipage}\par

\begin{table}[!ht]
\centering
\caption{\textbf{Mean absolute correlation on pixels.} Spearman's $\rho$ relates the drop in correlation to the PSNR gain from refitting, across images in each row.}
\label{tab:pixel-modes}
%
% table/tableD9_correlations.tex
\begingroup
\small
\setlength{\tabcolsep}{0pt}
\renewcommand{\arraystretch}{1.13}
\begin{tabular*}{\linewidth}{@{\extracolsep{\fill}}lcl w{r}{5em}ccc@{}}
\toprule
Dataset & Budget & Fitted with & \NumHead{Valid pairs} & Fixed Hermite & Matched & \NumHead{Spearman} \\
\midrule
\GroupCenter{2}{Kodak} & \GroupCenter{2}{80k} & Pearson-K8 & 3,970,982 & 0.0411 & 0.0172 & $+0.495$ \\
 &  & Pearson--Hermite-K8 & 3,805,948 & 0.0283 & 0.0184 & $+0.432$ \\
\midrule
\GroupCenter{2}{Kodak} & \GroupCenter{2}{480k} & Pearson-K8 & 13,710,006 & 0.0711 & 0.0184 & $+0.157$ \\
 &  & Pearson--Hermite-K8 & 10,723,410 & 0.0480 & 0.0352 & $+0.004$ \\
\midrule
\GroupCenter{2}{DIV2K} & \GroupCenter{2}{400k} & Pearson-K8 & 82,316,576 & 0.0338 & 0.0122 & $+0.238$ \\
 &  & Pearson--Hermite-K8 & 78,775,475 & 0.0236 & 0.0133 & $+0.396$ \\
\midrule
\GroupCenter{2}{DIV2K} & \GroupCenter{2}{2.4M} & Pearson-K8 & 437,481,453 & 0.0748 & 0.0158 & $+0.172$ \\
 &  & Pearson--Hermite-K8 & 288,976,104 & 0.0499 & 0.0257 & $-0.060$ \\
\bottomrule
\end{tabular*}
\endgroup\space
\end{table}

We retain 919,759,954 of 919,759,959 pairs. Two DIV2K splats at 2.4M cover only one row of pixel centers at $v=0$. Modes odd in $v$ vanish there, leaving five pairs with undefined correlation.

Matching lowers mean absolute correlation on every image in all eight rows. The drop correlates weakly with PSNR gain at 480k and 2.4M ($|\rho|<0.173$). The diagnostic fixes the modes, while refitting can change them.

For each active nonconstant Pearson-K8 mode, we track energy from the plane through the cutoff, image boundary and pixel grid. We use exact radial moments and Gauss--Legendre quadrature over angles split at image boundaries.

\begin{table}[!ht]
\centering
\caption{\textbf{Percentage of modes whose energy changes by more than 10\%.} We compare each stage with the preceding one. The Total column compares the pixel sum with the full integral. Both sampling columns use the same indices.}
\label{tab:pixel-energy}
%
% table/tableD10_energy.tex
\begingroup
\small
\setlength{\tabcolsep}{0pt}
\renewcommand{\arraystretch}{1.17}
\begin{tabular*}{\linewidth}{@{\extracolsep{\fill}}lc w{r}{5em}cccc w{r}{2.25em}@{}}
\toprule
 & & & \multicolumn{4}{c}{Matched Pearson} & \NumHead{Fixed Hermite}\\
\cmidrule{4-7}\cmidrule{8-8}
\TwoRowHead{Dataset} & \TwoRowHead{Budget} & \NumHead{\TwoRowHead{Active terms}} &
 Cutoff & Boundary & Sampling & Total & \NumHead{Sampling} \\
\midrule
Kodak & 80k & 1,209,122 & 1.481 & 3.131 & 21.24 & 24.74 & 16.54 \\
Kodak & 480k & 5,762,068 & 0.065 & 1.289 & 31.69 & 32.31 & 11.09 \\
\midrule
DIV2K & 400k & 24,957,785 & 1.634 & 1.526 & 16.16 & 18.64 & 12.78 \\
DIV2K & 2.4M & 135,117,582 & 0.063 & 0.735 & 16.27 & 16.92 & 3.31 \\
\bottomrule
\end{tabular*}
\endgroup\space
\end{table}

Sampling changes energy by more than 10\% for 77.2--79.0\% of matched modes at $\sqrt{s_xs_y}<1$ pixel and 0.6--1.8\% at $\sqrt{s_xs_y}\geq2$ pixels. Despite lower correlations, matched modes cross this threshold more often than Hermite modes.

At $\theta=-0.20$, the cutoff $q\leq90$ retains 84.8\% of the matched $(0,6)$ energy and 17.2\% for $(0,8)$. Across both Kodak budgets, all 1,622 eighth-degree modes with $\theta\leq-0.20$ retain less than half their energy. Image error also depends on amplitudes and overlap.
%
% appendix/D_normalization_allocation.tex
\clearpage
\subsection{Additional Ablations on Basis Normalization and Parameter Allocation}
\label{app:normalization-allocation}
Table~\ref{tab:normalization-allocation} compares five K8 variants on all 24 Kodak images. We reuse the Pearson--Hermite-K8 (Fixed Hermite) and Pearson-K8 fits from Table~\ref{tab:controls} and fit the other three variants independently from scratch for 6,000 steps. All five learn the Pearson envelope, select modes freely and group RGB channels adaptively. Every fit uses 480,000 trainable scalars.

\begin{table}[!ht]
\centering
\caption{\textbf{Basis normalization and allocation scores on Kodak at 480k.} PSNR and splat counts are per-image means. $\Delta$PSNR is the mean paired difference from Pearson-K8, computed before rounding. AC share is the fraction of the scalar budget spent on nonconstant amplitudes. Bold marks the highest mean PSNR.}
\label{tab:normalization-allocation}
%
% table/tableD11_normalization_allocation.tex
\begingroup
\small
\setlength{\tabcolsep}{0pt}
\renewcommand{\arraystretch}{1.17}
\begin{tabular*}{\linewidth}{@{\extracolsep{\fill}}lcccc@{}}
\toprule
Variant & PSNR (dB) $\uparrow$ & $\Delta$PSNR (dB) & Splats & AC share (\%) \\
\midrule
Fixed Hermite & 55.131 & $-1.791$ & 51,898 & 48.00 \\
Normalized Hermite & 55.152 & $-1.770$ & 51,928 & 47.98 \\
\midrule
Total gain & 52.163 & $-4.759$ & 96,109 & 22.08 \\
Marginal gain & 56.894 & $-0.028$ & 51,103 & 52.48 \\
\midrule
Pearson-K8 (ours) & \textbf{56.922} & --- & 51,060 & 52.51 \\
\bottomrule
\end{tabular*}
\endgroup\space
\end{table}

\paragraph{Basis normalization.}
Pearson-K8 gains 1.791\,dB over fixed Hermite. To measure how much of this gap normalization alone can close, we give each Hermite mode the same continuous energy as its matched counterpart. We rescale each Hermite product from Eq.~\eqref{eq:hermite} using the weight $\rho_\theta$ in Eq.~\eqref{eq:weight},
\begin{equation}
 \widetilde{\mathcal H}_{mn}^{(\theta)}(u,v)
 =\frac{\mathcal H_{mn}(u,v)}
 {\sqrt{\mathbb E_{\rho_\theta}\!\left[\mathcal H_{mn}(u,v)^2\right]}} .
 \label{eq:normalized-hermite}
\end{equation}
We compute the denominator from the moments in Eq.~\eqref{eq:moments} and differentiate through it when updating $\theta$. With the coordinates in Eq.~\eqref{eq:equalcoord}, each rendered mode has energy $\pi s_xs_y$ on the plane. At fixed geometry and shape, rescaling preserves the normalized inner products between modes and the optimal projection gain in Eq.~\eqref{eq:mode-gain}. It changes how much a given amplitude update affects the image.

With the same learning rate schedule, normalization raises mean PSNR by 0.021\,dB and improves 19 of 24 images. Pearson-K8 leads normalized Hermite on all 24 images by 0.702 to 3.284\,dB, with a mean gain of 1.770\,dB.

\paragraph{Gain per scalar.}
We test the role of the cost term in Eq.~\eqref{eq:score} by ranking additions solely by their predicted SSE reduction. This total gain variant changes the ranking during grid revision, growth and exchange. Each addition still costs $\Delta P$ scalars. Candidate generation, removals, equal-cost edits and batch acceptance follow the same rules as in Pearson-K8.

Ranking by gain per scalar reduces the mean splat count from 96,109 to 51,060 and raises the budget share of nonconstant amplitudes from 22.08\% to 52.51\%. PSNR improves on all 24 images, with a mean gain of 4.759\,dB.

\paragraph{Marginal gain from channel refinement.}
We test how much an extra amplitude contributes when refining channel groups during growth. For a mode on an existing splat, we refit the current grouping $\mathcal G$ and the proposed refinement $\mathcal G'$ with all other modes fixed. The marginal gain variant ranks refinements by the difference between their gains in Eq.~\eqref{eq:regroup},
\begin{equation}
 \Delta\SSE_{\mathrm{marginal}}
 =\Delta\SSE(\mathcal G')-\Delta\SSE(\mathcal G).
 \label{eq:marginal-gain}
\end{equation}
The second term vanishes for an inactive mode. All other scores and the initialization of accepted edits follow Pearson-K8.

The two scoring rules yield similar mean PSNR. Relative to Pearson-K8, marginal gain improves PSNR on 8 images and lowers it on 16. The paired differences range from $-0.239$ to $+0.160$\,dB and average $-0.028$\,dB.
\end{document}